\documentclass[letterpaper]{article} % DO NOT CHANGE THIS
\usepackage{aaai2027}  % DO NOT CHANGE THIS
\usepackage[hyphens]{url}  % DO NOT CHANGE THIS
\usepackage{graphicx} % DO NOT CHANGE THIS
\usepackage{natbib}  % DO NOT CHANGE THIS
\usepackage{caption} % DO NOT CHANGE THIS
\usepackage{amsmath}
\usepackage{amssymb}
\usepackage{amsthm}
\usepackage{bm}
\usepackage{booktabs}
\usepackage{colortbl}
\usepackage{algorithm}
\usepackage{algorithmic}

\newcommand{\pmsd}[1]{$\pm$#1}
\newcommand{\Ls}{L_{\mathrm{s}}}

\theoremstyle{plain}
\newtheorem{proposition}{Proposition}
\newtheorem{corollary}{Corollary}
\newtheorem{lemma}{Lemma}

\title{RAGC: Resolution-Adaptive Global Convolution via\\
Coordinate-Generated Kernels}

\author{
Wan Song\textsuperscript{\rm 1}, Yanbin Hao\textsuperscript{\rm 1}, Wei Zhou\textsuperscript{\rm 2}, Rui Wang\textsuperscript{\rm 2}, Jun Yu\textsuperscript{\rm 3},\\
Toru Kurihara\textsuperscript{\rm 3}, Jiajia Xu\textsuperscript{\rm 2}, Huaijuan Zang\textsuperscript{\rm 1}, Shu Zhan\textsuperscript{\rm 1}, Chengtao Peng\textsuperscript{\rm 1}\corresponding
}
\affiliations{
\textsuperscript{\rm 1}Hefei University of Technology, Hefei, China\\
\textsuperscript{\rm 2}Lingyang Industrial Internet Co., Ltd., Hefei, China\\
\textsuperscript{\rm 3}Kochi University of Technology, Kami, Japan\\
pct@mail.ustc.edu.cn
}

\usepackage{multirow}
\newcommand{\pth}[1]{\texttt{\hyphenchar\font=`\-\relax #1}}
\newcommand{\dep}{\rowcolor[gray]{0.92}}
\newcommand{\Gblk}{\textsf{G}}
\newcommand{\Dblk}{\textsf{D}}

\DeclareCaptionJustification{appflex}{\setlength{\rightskip}{0pt plus 6.5pt}}
\begin{document}
\maketitle

\begin{abstract}
Large 2D and cascaded axial kernels retain sliding execution: cost grows with
length and support remains fixed; specialized acceleration has a narrow
regime. We introduce \emph{Resolution-Adaptive Global Convolution} (RAGC),
separating representation from execution. Along each axis of length $N$, an
MLP generates $2N{-}1$ full-support taps from normalized offsets; a static
table adds local detail. The input-independent block-Toeplitz weights admit
exact per-resolution caching and execute as two residual batched matrix
multiplications. Each axial pass exactly implements a full-length grouped 1D
convolution; the width pass followed by the height pass yields separable
full-grid coverage. Existing 1D kernels convert losslessly and run at cost
independent of their original length. Trained at $224^2$, RAGC retains $81.8\%$ ImageNet-1K top-1 at $560^2$
versus $72.4\%$ for its fixed-kernel host. RAGC-T attains $49.3$ single-scale
ADE20K mIoU ($+0.7$ over UniRepLKNet-T). In A800 operator tests at a $56^2$
feature map and $B{=}128$, RAGC with cached matrices delivers
$4.50\times$/$13.40\times$ the throughput of native depthwise
$13{\times}13$ (DW13) in FP32/FP16. The advantage extends to cascaded 1D convolution
and grows with kernel length in FP32/TF32/FP16/BF16. At $224^2$ and $B{=}1$, RAGC
reaches $17.1\times$ in FP16. Tests on a consumer GPU and a CPU reproduce the
trend. Across scales, RAGC classifiers train
$1.27$--$1.80\times$ faster on ImageNet-1K than the native and implicit-GEMM
baselines.
\end{abstract}

\begin{links}
\link{Code}{https://github.com/wansong-s/RAGC}
\end{links}

%==========================================================================
\section{Introduction}
\label{sec:intro}
%==========================================================================

A larger 2D kernel or a cascade of axial filters can extend a convolution's
reach. Sliding execution processes more input samples per output as the
kernel grows. A fixed-size kernel covers a smaller fraction of the feature
map as resolution increases. These observations motivate RAGC, which adapts kernel support to the map and
separates kernel generation from execution. Trained at $224^2$, RAGC-T
retains 81.8\% ImageNet-1K top-1 at $560^2$, compared with 72.4\% for
UniRepLKNet-T. It reaches 49.3 single-scale mIoU on ADE20K ($+0.7$).

\paragraph{Large 2D kernels have a narrow acceleration regime.}
RepLKNet \citep{ding2022scaling}, UniRepLKNet \citep{ding2024unireplknet},
SLaK \citep{liu2022more}, and PeLK \citep{chen2024pelk} extend depthwise
(DW) kernels from $13{\times}13$ to $101{\times}101$. In our A800 sweep,
implicit GEMM (iGEMM) is slower than native DW $13{\times}13$ (DW13) at every
$B{=}1$ setting. At $B{=}128$ it helps only through $56^2$ in FP32 and $14^2$
in FP16 (Table~\ref{tab:speedgrid} and Appendix Sec.~D.4).

Kernel size also affects tasks differently. In UniRepLKNet's controlled sweep
\citep{ding2024unireplknet}, enlarging Stages~2--4 from $13{\times}13$ to
$15{\times}15$ raises ImageNet top-1 from 81.6 to 81.7 but lowers ADE20K
single-scale mIoU from 46.5 to 45.9. The authors attribute the drop to
UPerNet's reliance on local features.

\paragraph{Cascaded 1D kernels retain sliding execution.}
Replacing a large square kernel with two axial filters saves parameters,
but each pass still slides $L$ taps. Increasing $L$ from 13 to 101 slows
the cascade, yet 101 taps cannot cover a length-224 axis.

RAGC combines full-axis mixing with local taps at fixed pixel offsets.
Interleaving $3{\times}3$ DW layers improves ADE20K mIoU over the all-RAGC
layout (Table~\ref{tab:ablation}). Two residual batched matrix multiplications
(BMMs) mix features along width and height. The dense cache (\emph{C3})
reuses the input-independent block-Toeplitz matrices at each resolution.

Our \emph{Fused} implementation uses two Triton kernels to build Toeplitz
tiles from compact taps inside the BMMs, avoiding C3's quadratic weight
storage. Both implementations support CUDA Graph replay (\emph{Graph}),
which reduces host dispatch overhead for repeated inputs of the same
shape, especially at $B{=}1$ (Sec.~\ref{sec:inference}).
\begin{itemize}
\item \textbf{Coordinate-generated kernels whose support follows the map.}
For each axis of length $N$, we evaluate a trained multilayer perceptron
(MLP) at $2N{-}1$ normalized offsets. Sampling the two axes independently
covers rectangular maps without retraining (Appendix Sec.~H.2). A learned
table adds local taps. The stage schedule uses $O(C)$ parameters.
\item \textbf{Lossless conversion of 1D convolution to BMM.}
Depthwise ($k{=}1$), grouped ($1{<}k{<}C$) and dense ($k{=}C$) kernels
convert exactly and bypass the MLP. At fixed map size, BMM cost is
independent of the original kernel length~$L$. We compare RAGC-C3 with two
cascaded \texttt{conv2d} calls in Eager mode on an A800 ($56^2$, $B{=}128$,
$C{=}256$, $k{=}1$). For $L{=}13$ and $101$, C3 delivers $1.63\times$ and
$8.68\times$ the baseline throughput in FP32, and $4.70\times$ and
$25.7\times$ in FP16 (Table~\ref{tab:speedgrid}c).
\item \textbf{Controlled comparisons across platforms.}
We test two DW13 backends, four 1D lengths, three cache levels and four
precisions. Gains over sliding filters grow with $L$ on an A800, an
RTX~4090 and a desktop CPU. At $224^2$, RAGC gains $0.1$--$0.2$ percentage points in
ImageNet-1K top-1 over UniRepLKNet across all four sizes. It trains
$1.52$--$1.80\times$ as fast as the native DW13 host and
$1.27$--$1.43\times$ as fast as the iGEMM host, with 7--11\% lower
peak memory (Table~\ref{tab:imagenet}).
\end{itemize}

%==========================================================================
\section{Related Work}
\label{sec:related}
%==========================================================================

\paragraph{Spatial support and global mixing.}
ConvNeXt, RepLKNet and UniRepLKNet use fixed-size depthwise kernels
\citep{liu2022convnet,ding2022scaling,ding2024unireplknet}.
RepLKNet applies structural reparameterization
\citep{ding2019acnet,ding2021repvgg} to merge training branches at inference. SLaK decomposes large kernels
\citep{liu2022more} and PeLK shares peripheral weights \citep{chen2024pelk}.
VAN uses dilation \citep{guo2023van}, while
InternImage learns sampling offsets \citep{wang2023internimage}.
Global mixers include fixed-grid MLPs
\citep{tolstikhin2021mlpmixer,liu2021gmlp}, spectral filters
\citep{rao2021global}, state-space models \citep{gu2022efficiently,gu2023mamba}
adapted to vision \citep{nguyen2022s4nd,liu2024vmamba,hatamizadeh2025mambavision},
and Hyena's gated long convolutions \citep{poli2023hyena}.
RAGC achieves global coverage by matching each axial kernel to the
corresponding feature-map dimension.

\paragraph{Dynamic weights and position.}
Image content determines filters at each location in Involution
\citep{li2021involution} and for each example in CondConv
\citep{yang2019condconv}. Position provides another cue for mixing.
ViT adds absolute position embeddings \citep{dosovitskiy2020image}.
Swin tabulates relative attention biases \citep{liu2021swin} and Swin V2
predicts them from coordinates \citep{liu2022swin}. In video recognition,
Group Contextualization refines channel groups with distinct axial contexts
\citep{hao2022group}. PosMLP-Video uses relative biases for spatial, temporal
and spatiotemporal gating \citep{hao2024posmlpvideo}. RAGC maps relative
offsets directly to convolution weights. These weights are independent of
image content and can be reused across inputs of the same shape.

\paragraph{Continuous kernels and Toeplitz mixing.}
CKConv samples a continuous kernel at relative positions
\citep{romero2022ckconv}. FlexConv learns the kernel extent with a
multiplicative Gaussian mask \citep{romero2022flexconv}. RAGC samples the
full axis at normalized offsets, scales the taps by $1/(kN)$ and adds local
weights at fixed pixel offsets. The Toeplitz Neural Network (TNN)
also maps relative offsets to mixing weights \citep{qin2023toeplitz}.
Its Toeplitz operator acts per channel. RAGC assigns a $k{\times}k$
weight matrix to each offset, coupling channels within each group.

\paragraph{Axial convolution and execution.}
ParC-Net interpolates $N$-tap circular kernels and absolute position embeddings
\citep{zhang2022parc}. Fast-ParC accelerates this circular convolution with
the fast Fourier transform (FFT) \citep{yang2022fastparc}. RAGC uses $2N{-}1$ taps and zero padding to distinguish offsets $-1$ and $N{-}1$.
FlashFFTConv uses tensor cores for long FFT convolutions
\citep{fu2024flashfftconv}. Appendix Sec.~H.3 compares cuFFT and cached
BMMs for the same zero-padded operator. Our contribution is the joint design of resolution-adaptive global taps,
fixed-pixel local taps and grouped axial mixing. Their block-Toeplitz
form enables exact caching and lossless conversion of existing axial kernels.

%==========================================================================
\section{Method}
\label{sec:method}
%==========================================================================

\subsection{Overview}
\label{sec:overview}
\begin{figure*}[t]
\centering
\includegraphics[width=\textwidth]{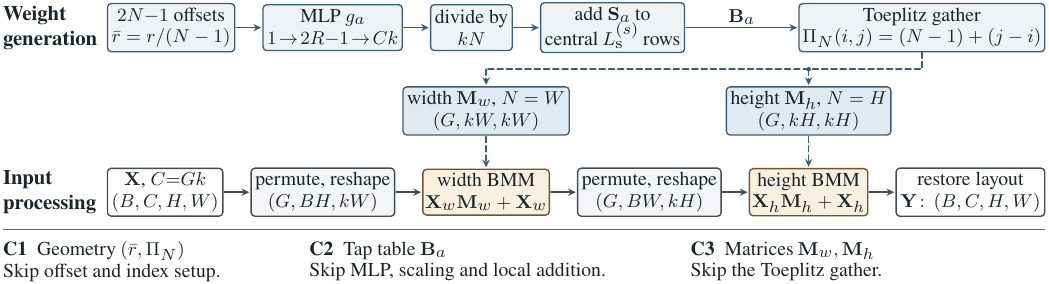}
\caption{The RAGC operator. For each axis of length $N>1$, the upper path constructs its mixing matrix from offsets and learned taps. Dashed arrows carry the two matrices to the width and height BMMs. The lower path groups the input ($G=C/k$) and applies those BMMs in order. Cache savings accumulate from C1 to C3. C1 is reusable during training. C2 and C3 require fixed weights and resolution (Algorithm~\ref{alg:ragc}).}
\label{fig:operator}
\end{figure*}

RAGC combines generated global coefficients (\emph{taps}) with learned
local taps. Converted axial filters use the same BMMs (Fig.~\ref{fig:operator}). Axis $a\in\{h,w\}$ has length $N\in\{H,W\}$.
We denote the 2D kernel size by $K$, the source 1D length by $L$, the
local support by $\Ls$ and the channels per group by $k$.

\subsection{Generating the Taps}
\label{sec:operator}

\paragraph{Coordinate-generated kernel.}
Along an axis of length $N>1$ the relative offsets
$r\!\in\!\{-(N\!-\!1),\dots,N\!-\!1\}$ are normalized to
$\bar r\!=\!r/(N\!-\!1)\!\in\![-1,1]$ and mapped, per axis, by a two-layer MLP
to a per-(grouped-)channel tap value,
\begin{equation}
g_a(\bar r)=\mathbf{W}_2\,\mathrm{ReLU}(\mathbf{w}_1\bar r+\mathbf{b}_1)
\in\mathbb{R}^{Ck},
\label{eq:mlp}
\end{equation}
with $\mathbf{w}_1,\mathbf{b}_1\!\in\!\mathbb{R}^{2R-1}$ and
$\mathbf{W}_2\!\in\!\mathbb{R}^{Ck\times(2R-1)}$ (no second bias, as
implemented). Stacking over the $2N\!-\!1$ offsets gives the tap table
$\mathbf{T}_a\!\in\!\mathbb{R}^{(2N-1)\times Ck}$; the hidden width $2R\!-\!1$
equals the offset count at the reference resolution ($R\!\in\!\{56,28,14,7\}$
for stages $s\!=\!1,\dots,4$), and since the input is one scalar the
architecture is fixed once and reused at any resolution. Generation costs
$(2R\!-\!1)(Ck\!+\!2)$ parameters per axis; because the schedules below hold
$2R_sk_s$ constant at $112$, this is $O(C)$ per stage with a constant that
does not grow with the receptive field---against $K^2C$ for a $K{\times}K$
kernel that reaches only $K$ pixels.

\paragraph{Magnitude normalization.}
Before expansion the table is divided by the number of terms each output
sums, $\hat{\mathbf{T}}_a=\mathbf{T}_a/(kN)$.
\begin{lemma}[Magnitude stability]
\label{lem:magnitude}
Let $\mathbf{M}\!\in\!\mathbb{R}^{n\times n}$ with $|M_{ij}|\!\le\!m$ and
$\|\mathbf{x}\|_\infty\!\le\!\rho$. Then
$\|\mathbf{M}\mathbf{x}\|_\infty\!\le\!mn\rho$, with equality for
$M_{ij}\!\equiv\!m,\;x_j\!\equiv\!\rho$; hence $\hat{\mathbf{M}}=\mathbf{M}/n$
gives $\|\hat{\mathbf{M}}\mathbf{x}\|_\infty\!\le\!m\rho$, independent of $n$.
\end{lemma}
\begin{proof}
$|(\mathbf{M}\mathbf{x})_i|\le\sum_j|M_{ij}||x_j|\le mn\rho$ by the triangle
inequality; the stated instance attains it.
\end{proof}
\noindent We apply the lemma with $n\!=\!kN$, the row length of the expanded
matrices. Division by $kN$ makes the bound independent of axis length while
retaining signed taps, as a convolution kernel requires. Removing the division
lets outputs scale with $N$, which barely affects fixed-resolution
classification but sharply degrades varied-resolution dense prediction
(Sec.~\ref{sec:downstream}).

\paragraph{Static taps.}
For odd $\Ls^{(s)}\le 2N{-}1$, we add a learnable table
$\mathbf{S}_a\!\in\!\mathbb{R}^{\Ls^{(s)}\times Ck}$ to the central rows,
extending it by zero outside its support. At integer offset $r$,
\begin{equation}
\mathbf{B}_a[r]=\hat{\mathbf{T}}_a[r]
+\mathbf{1}\!\left[|r|\le\tfrac{\Ls^{(s)}-1}{2}\right]\mathbf{S}_a[r].
\label{eq:combined}
\end{equation}
Here $\mathbf{1}[P]$ is 1 if $P$ holds and 0 otherwise. Each row includes
the identity and at most $k\Ls^{(s)}$ local terms. Thus one residual axial
pass is bounded by $(1+m+k\Ls^{(s)}\|\mathbf{S}_a\|_{\max})\|\mathbf{x}\|_\infty$,
where $m$ bounds the unnormalized generated taps. We use 13 local taps
in Stages~1--3 and 5 (classification) or 3 (dense prediction) in Stage~4,
keeping local support below $2N{-}1$ at training resolution.
Two-layer MLPs are spectrally biased toward smooth, low-frequency functions
\citep{rahaman2019spectral,tancik2020fourier}, so the generated taps realize a
smooth curve while the unconstrained static table carries sharp local detail.
Trained-weight visualizations confirm this split (Appendix Sec.~A.2), and the
branches are complementary in ablation (Sec.~\ref{sec:downstream}).

\paragraph{Block-Toeplitz expansion.}
Define the Toeplitz lift
$\mathcal{T}_N:\mathbb{R}^{2N-1}\!\to\!\mathbb{R}^{N\times N}$,
$[\mathcal{T}_N(\mathbf{b})]_{ij}=\mathbf{b}[(N\!-\!1)+(j\!-\!i)]$: entry
$(i,j)$ depends only on the offset $j\!-\!i$, so each of the $2N\!-\!1$
diagonals is constant. The lift involves no arithmetic---it is a gather
through $\Pi_N(i,j)=(N\!-\!1)+(j\!-\!i)$, which depends only on $N$. Under
grouping, the $Ck=Gk^2$ table channels factor as $(g,\kappa,\kappa')$ with
$g\!\in\![G]$, $G=C/k$; writing
$\mathbf{b}^{(\kappa,\kappa')}_{a,g}\!\in\!\mathbb{R}^{2N-1}$ for one such
column of $\mathbf{B}_a$, the matrix of group $g$ is the $k\times k$ grid of
Toeplitz blocks
\begin{equation}
\mathbf{M}_a[g]=
\Big[\;\mathcal{T}_N\big(\mathbf{b}^{(\kappa,\kappa')}_{a,g}\big)\;\Big]_{\kappa,\kappa'=1}^{k}
\;\in\;\mathbb{R}^{kN\times kN},
\label{eq:blocktoeplitz}
\end{equation}
with row index $(\kappa,i)$ and column index $(\kappa',j)$.

\paragraph{Separable residual mixing.}
The input is reshaped so the group dimension becomes the BMM batch, the other
spatial axis folds into the sample batch, and the $k$ grouped channels merge
with the mixed axis. With $\mathbf{X}_w\!\in\!\mathbb{R}^{G\times BH\times kW}$
and $\mathbf{X}_h\!\in\!\mathbb{R}^{G\times BW\times kH}$,
\begin{equation}
\mathbf{X}_w\!\leftarrow\!\mathbf{X}_w\mathbf{M}_w+\mathbf{X}_w,
\qquad
\mathbf{X}_h\!\leftarrow\!\mathbf{X}_h\mathbf{M}_h+\mathbf{X}_h,
\label{eq:bmm}
\end{equation}
so each pass applies $\mathbf{M}_a+\mathbf{I}$. Algorithm~\ref{alg:ragc}
shows the residual explicitly. C3 folds it into the matrix diagonal and
Fused into the corresponding zero-offset taps.

\begin{algorithm}[t]
\caption{RAGC forward pass and cache hierarchy}
\label{alg:ragc}
\begin{algorithmic}[1]
\REQUIRE $\mathbf{X}\!\in\!\mathbb{R}^{B\times C\times H\times W}$; grouping
$k$, $G\!=\!C/k$; MLPs $g_h,g_w$; static $\mathbf{S}_h,\mathbf{S}_w$
\STATE \COMMENT{--- C1 geometry: once per (stage, resolution) ---}
\STATE $\bar{\mathbf{r}}_N\!\leftarrow\!(-(N\!-\!1),\dots,N\!-\!1)/(N\!-\!1)$,\;
       $\Pi_N[i,j]\!\leftarrow\!(N\!-\!1)+(j\!-\!i)$, $N\!\in\!\{H,W\}$
\FOR{$a\in\{w{:}\,N\!=\!W,\;\;h{:}\,N\!=\!H\}$}
  \IF{inference \AND $\mathbf{M}_a$ cached for this $N$}
    \STATE fetch $\mathbf{M}_a$ \hfill$\rhd$ C3: MLP and gather skipped
  \ELSE
    \IF{inference \AND $\mathbf{B}_a$ cached for this $N$}
      \STATE fetch $\mathbf{B}_a$ \hfill$\rhd$ C2: MLP skipped
    \ELSE
      \IF{static-only conversion}
        \STATE $\mathbf{B}_a\leftarrow\mathbf{0}$;\;
               $\mathbf{B}_a[\,|r|\le\tfrac{\Ls-1}{2}\,]\leftarrow\mathbf{S}_a$
               \hfill$\rhd$ MLP bypassed
      \ELSE
        \STATE $\mathbf{B}_a\leftarrow g_a(\bar{\mathbf{r}}_N)/(kN)$;\;
               $\mathbf{B}_a[\,|r|\le\tfrac{\Ls-1}{2}\,]\mathrel{+}=\mathbf{S}_a$
      \ENDIF
    \ENDIF
    \STATE reshape to $(G,k,k,2N\!-\!1)$; $\mathbf{M}_a\!\leftarrow$ gather via
           $\Pi_N$, Eq.~\eqref{eq:blocktoeplitz} \hfill$\rhd\,(G,kN,kN)$
    \STATE at inference, cache $\mathbf{B}_a$ (C2) or $\mathbf{M}_a$ (C3)
  \ENDIF
\ENDFOR
\STATE $\mathbf{X}_w\!\leftarrow$ view $(B,G,k,H,W)$, permute $(G,B,H,k,W)$,
       reshape $(G,BH,kW)$;\;
       $\mathbf{X}_w\leftarrow\mathbf{X}_w\mathbf{M}_w+\mathbf{X}_w$
\STATE $\mathbf{X}_h\!\leftarrow$ undo width reshape, permute $(G,B,W,k,H)$,
       reshape $(G,BW,kH)$;\;
       $\mathbf{X}_h\leftarrow\mathbf{X}_h\mathbf{M}_h+\mathbf{X}_h$
\RETURN $\mathbf{Y}\leftarrow$ inverse reshape to $(B,C,H,W)$
\end{algorithmic}
\end{algorithm}

\subsection{RAGC Is a Grouped Global Convolution}
\label{sec:isconv}

Each axial pass is a 1D convolution whose type depends on the group size $k$.

\begin{proposition}[Grouped global 1D convolution]
\label{prop:gconv}
Fix a group $g$ and an axis of length $N$. The operator
$\mathbf{x}\!\mapsto\!\mathbf{x}^{\!\top}\mathbf{M}_a[g]$ of
Eq.~\eqref{eq:blocktoeplitz} equals a 1D convolution with $k$ input and $k$
output channels, kernel length $2N\!-\!1$ and zero padding: for output
channel $\kappa'$,
\begin{equation}
y^{(\kappa')}_j=\sum_{\kappa=1}^{k}\;
\sum_{|\delta|\le N-1} b^{(\kappa,\kappa')}_{a,g}\big[(N{-}1)+\delta\big]\,
x^{(\kappa)}_{j-\delta}.
\label{eq:conv1d}
\end{equation}
Stacking the $G=C/k$ groups gives a grouped 1D convolution over $C$ channels.
Consequently $k{=}1$ is a \emph{depthwise} global convolution; $1{<}k{<}C$ is
\emph{grouped} with $G$ groups; and $k{=}C$ is an \emph{ordinary dense}
convolution mixing all channels.
\end{proposition}
\begin{proof}
$(\mathbf{x}^{\!\top}\mathcal{T}_N(\mathbf{b}))_j=\sum_i x_i\,
\mathbf{b}[(N{-}1)+(j{-}i)]$; substituting $\delta=j-i$ gives
Eq.~\eqref{eq:conv1d}, indices outside $[1,N]$ vanishing, i.e.\ zero padding.
Each scalar Toeplitz block is replaced by the $k{\times}k$ grid of
Eq.~\eqref{eq:blocktoeplitz}, which is exactly multi-channel grouping.
\end{proof}

\noindent Note that $2N\!-\!1$ is not arbitrary: on a zero-padded signal of
length $N$ every tap at $|\delta|\!\ge\!N$ multiplies only out-of-range
samples, so $\{-(N{-}1),\dots,N{-}1\}$ is exactly the set of offsets that can
act at all, and a full-length RAGC table spans the \emph{entire} space of 1D
convolutions on that signal.

\begin{proposition}[Static branch $\equiv$ local convolution]
\label{prop:conv}
Bypass the generator and instantiate a zero full-support tensor,
$\hat{\mathbf{T}}_a\!\equiv\!0$, then scatter $\mathbf{S}_a$ into its central
offsets. Thus $\mathbf{B}_a=\mathbf{S}_a$ padded with zeros. For $k{=}1$ and a fixed
channel the axial pass \emph{including} the explicit residual of
Eq.~\eqref{eq:bmm} is
\begin{equation}
\big(\mathbf{x}^{\!\top}(\mathbf{M}^{\mathrm{stat}}\!+\!\mathbf{I})\big)_j
=\!\!\sum_{|\delta|\le\frac{\Ls-1}{2}}\!\!
\big(s_\delta+\mathbf{1}[\delta{=}0]\big)\,x_{j-\delta},
\label{eq:staticconv}
\end{equation}
an $\Ls$-tap depthwise 1D convolution with zero padding, where
$s_\delta:=\mathbf{S}_a[\delta]$; conversely every such convolution arises
from some $\mathbf{S}_a$, by setting $s_0=w_0-1$ and $s_\delta=w_\delta$
otherwise. For $k{>}1$ the same argument through Prop.~\ref{prop:gconv} gives
a \emph{grouped} $\Ls$-tap convolution.
\end{proposition}
\begin{proof}
Specialize Eq.~\eqref{eq:conv1d} to $k{=}1$ and to a table supported on
$|\delta|\le(\Ls{-}1)/2$; the identity contributes $x_j$, i.e.\ a unit tap at
$\delta{=}0$. The converse is the stated substitution.
\end{proof}

\noindent The implementation never evaluates $g_a$ in this mode: it allocates
the zero tensor, scatters the static table, and caches the result. This is
strictly cheaper than computing an MLP output and then zeroing it, while
yielding Eq.~\eqref{eq:staticconv} identically within the same module.

\begin{corollary}[Lossless conversion of grouped axial kernels]
\label{cor:arbitrary}
Let $\mathcal{K}$ be a channel-preserving, stride-one, same-zero-padded grouped 1D convolution on a
length-$N$ signal, with odd kernel length $L$ and dilation $d$. After reversing
the tap axis if the source API implements correlation, scatter tap $t$ to
$\delta=(t-\tfrac{L-1}{2})d$, discard $|\delta|\!\ge\!N$, and subtract $1$
from each centre diagonal channel entry to cancel Eq.~\eqref{eq:bmm}'s
residual. Add any source bias after its corresponding axial pass. This reproduces $\mathcal{K}$ exactly; sums of axial kernels convert
by summing their tables and subtracting the residual once.
\end{corollary}

\noindent Conversion populates $\mathbf{B}_a$ directly and bypasses the MLP;
only the resolution-specific Toeplitz gather and BMM backend remain.

\begin{corollary}[Cost is independent of kernel length]
\label{cor:lengthfree}
The discarded taps multiply only zero-padded samples, so they neither reach
the output nor receive gradient; dropping them is exact. What remains always
fits the same $(2N{-}1)$-row table, so a converted kernel of \emph{any}
length runs as the same $\Theta(kCHW(H{+}W))$ BMM pair, against
$\Theta(kCLHW)$ per axis for \texttt{conv2d}.
\end{corollary}

\noindent A kernel whose span exceeds $2N{-}1$ is therefore not merely
wasteful but partly untrainable, and maps onto RAGC exactly by discarding only
those inert parameters. We verify Props.~\ref{prop:gconv}--\ref{prop:conv} and
Cor.~\ref{cor:arbitrary} against \texttt{conv1d} across groupings, lengths,
dilations, over-long kernels and summed branches: the maximum FP64 absolute
error is $7.1{\times}10^{-15}$ (Appendix Sec.~A.3).

\paragraph{Full-grid coverage.}
Because the table spans the whole axis while the static term occupies its
centre, one block simultaneously provides local, semi-global and fully global
components. Taking $k\!=\!1$ and viewing the per-channel map as
$\mathbf{Z}\!\in\!\mathbb{R}^{H\times W}$, one RAGC block computes
$\mathbf{Y}=(\mathbf{I}+\mathbf{M}_h)^{\!\top}\mathbf{Z}(\mathbf{I}+\mathbf{M}_w)$,
so $\partial\mathbf{Y}_{i'j'}/\partial\mathbf{Z}_{ij}
=(\mathbf{I}+\mathbf{M}_h)_{ii'}(\mathbf{I}+\mathbf{M}_w)_{jj'}$: if no entry
of either factor vanishes---verified on the trained checkpoint in Appendix
Sec.~A.2---every output depends on every input after two BMMs. The axial
composition is separable, so full-grid \emph{coverage} is not full 2D mixing:
for a fixed input/output channel pair its spatial kernel is a sum over the $k$ intermediate channels of at most $k$ outer products. Its spatial rank is therefore at most $k$ (at most one for depthwise mixing). Nonzero coefficients establish support. Their functional importance at long distances remains unmeasured.

\paragraph{Network integration.}
RAGC retains the host's stage depths and widths, SE blocks \citep{hu2018squeeze}, GRN-FFN and batch normalization \citep{ding2024unireplknet}. The spatial operators and their placement change. With D denoting DW $3{\times}3$, L the $13{\times}13$ Dilated Reparam Block and G RAGC, Tiny changes from DDD/LLL/$(\mathrm{LD})^9$/LLL to GDG/GDG/$(\mathrm{GD})^9$/GDG. Both have 15 large or global positions. At the 15 RAGC positions, the global operators use 1.419M parameters (about 70\% MLP and 30\% local taps), compared with 0.789M for plain DW $13{\times}13$. Appendix Sec.~A.1 gives all schedules. The operator controls in Sec.~\ref{sec:downstream} hold these positions fixed.

\subsection{Complexity, Caching and Resolution Adaptivity}
\label{sec:complexity}

For an $H\!\times\!W$ map with $C$ channels, a $K\!\times\!K$ depthwise
convolution costs $\Theta(CK^2HW)$, and a cascaded pair of length-$L$ axial
convolutions costs $\Theta(kCLHW)$ per pass ($k=1$ for depthwise filters). Both retain fixed pixel support.
RAGC's two BMMs cost
$\mathcal{C}_{\mathrm{RAGC}}=\Theta(kCHW(H\!+\!W))$ per sample and provide
full-axis support with $O(C)$ parameters under the stage schedule. For fixed
$H,W$, this cost is unchanged when an existing kernel's length $L$ changes.
The speedup depends on how efficiently the hardware executes regular BMMs
in place of sliding convolutions. Section~\ref{sec:inference} measures the
crossovers, including cases where BMMs require more arithmetic.

\paragraph{Caching hierarchy.}
At each resolution the matrix
$\mathbf{M}_a=\mathrm{gather}(\mathbf{B}_a(\theta;N),\Pi_N)$ depends only
on the model parameters. All three cache levels are exact.
\textbf{C1} reuses the coordinates $\bar{\mathbf{r}}_N$ and indices
$\Pi_N$ during training and inference. Both learned branches retain
their gradients during training.
With frozen weights, \textbf{C2} caches the combined taps
$\mathbf{B}_a\in\mathbb{R}^{(2N-1)\times Ck}$, skipping the MLP, scaling
and local addition. \textbf{C3} caches the expanded matrices, also skipping
the gather. This leaves just the two BMMs for mixing but stores
$Ck(H^2+W^2)$ weights per block. \emph{Fused} stores $Ck(2H+2W-2)$ taps
and constructs only the tiles needed by each BMM. All four paths implement
the same operator.

\paragraph{Grouping.}
Each stage halves the side and doubles the channels, so $k_s\!=\!2^{s-1}$
keeps both the matrix dimension $k_sN_s$ and group count $C_s/k_s$ constant;
only the folded sample dimension halves, so FLOPs per block decay as
$2^{-(s-1)}$. Deep stages therefore avoid fragmented, increasingly narrow
matrix products.

\paragraph{Resolution adaptivity.}
Because the MLP input is the \emph{normalized} coordinate
$\bar r\!\in\![-1,1]$, the learned kernel is a continuous,
resolution-independent signal; evaluating at resolution $N$ merely samples it
on $2N\!-\!1$ points, so higher resolution is a higher sampling rate rather
than an interpolation or retraining problem. Magnitude normalization
(Lemma~\ref{lem:magnitude}) bounds the output scale as $N$ grows, and the
static term is pinned to \emph{pixel} offsets, remaining a local
high-frequency correction at every resolution.
Appendix Sec.~A.4 evaluates the same trained MLP across resolutions: only the
sampling density changes, while Sec.~A.2 visualizes the Toeplitz weights and
their dynamic/static decomposition.

%==========================================================================
\section{Experiments}
\label{sec:experiments}
%==========================================================================

We use UniRepLKNet's public code and training protocols. The complete
networks differ in mixer type and placement. Tables~\ref{tab:imagenet}
and~\ref{tab:cross_resolution} compare training and zero-shot transfer.
Section~\ref{sec:downstream} includes matched-position controls.
Unless noted, RAGC uses $k{=}[1,2,4,8]$ and timings use one 80\,GB NVIDIA
A800. Appendix Secs.~C--G give protocols, scope and raw measurements.

\subsection{ImageNet-1K Classification}
\label{sec:imagenet}

\begin{table}[t]
\centering
{\footnotesize
\setlength{\tabcolsep}{1.1pt}
\begin{tabular}{@{}lccccc@{}}
\toprule
Model & Par & FLOPs & Mem & Time (spd.) & Top-1 \\
\midrule
UniRepLKNet-P & 10.7 & 1.6 & 9.45 & 5:53 ($1.52\times$) & 80.2 \\
\quad$+$ iGEMM & 10.7 & 1.6 & 9.45 & 4:56 ($1.27\times$) & 80.2 \\
\rowcolor[gray]{0.92} RAGC-P & 10.7 & 1.6 & 8.39 & 3:53 (base) & 80.4 \\
\midrule
UniRepLKNet-N & 18.3 & 2.8 & 11.33 & 7:54 ($1.80\times$) & 81.6 \\
\quad$+$ iGEMM & 18.3 & 2.8 & 11.33 & 6:17 ($1.43\times$) & 81.6 \\
\rowcolor[gray]{0.92} RAGC-N & 18.3 & 2.7 & 10.25 & 4:23 (base) & 81.8 \\
\midrule
UniRepLKNet-T & 31.0 & 4.9 & 16.58 & 11:03 ($1.68\times$) & 83.2 \\
\quad$+$ iGEMM & 31.0 & 4.9 & 16.58 & 9:03 ($1.38\times$) & 83.2 \\
\rowcolor[gray]{0.92} RAGC-T & 31.6 & 4.9 & 14.97 & 6:34 (base) & 83.4 \\
\midrule
UniRepLKNet-S & 55.6 & 9.1 & 22.27 & 14:16 ($1.59\times$) & 83.9 \\
\quad$+$ iGEMM & 55.6 & 9.1 & 22.27 & 12:10 ($1.36\times$) & 83.9 \\
\rowcolor[gray]{0.92} RAGC-S & 56.4 & 9.1 & 20.79 & 8:58 (base) & 84.0 \\
\bottomrule
\end{tabular}}
\caption{ImageNet-1K \citep{deng2009imagenet} at $224^2$ on eight A800s (FP32, 300 epochs, 1024 images per microbatch, 4096 per update). Par in M, FLOPs in G, Mem in peak GB/GPU, Time in min:s per epoch. Parentheses give baseline/RAGC time. Native and iGEMM DW13 share the host's top-1 result. Each model was trained once.}
\label{tab:imagenet}
\end{table}

\begin{table}[t]
\centering
{\footnotesize
\setlength{\tabcolsep}{2.4pt}
\begin{tabular}{lccccccc}
\toprule
Model & $224^2$ & $256^2$ & $320^2$ & $384^2$ & $448^2$ &
$512^2$ & $560^2$ \\
\midrule
UniRepLKNet-T & 83.2 & 83.6 & 83.6 & 83.0 & 81.5 & 77.3 & 72.4 \\
DW13 + Dil.\ Rep.\ & 83.2 & 83.6 & 83.6 & 82.7 & 80.0 & 76.0 & 71.3 \\
Table $+$ interp.\ & 83.1 & 83.4 & 83.8 & 83.5 & 82.9 & 82.2 & 81.2 \\
\rowcolor[gray]{0.92} RAGC-T & 83.4 & 83.7 & 84.0 & 83.8 & 83.4 & 82.7 & 81.8 \\
\bottomrule
\end{tabular}}
\caption{Cross-resolution ImageNet-1K top-1: train at $224^2$ and evaluate
without fine-tuning. Row~2 places UniRepLKNet's reparameterized DW
$13{\times}13$ inside the identical RAGC arrangement. Row~3 removes both the
coordinate MLP and local table, directly learns the full-length axial tables,
and resamples their offset axis by one-dimensional cubic interpolation.}
\label{tab:cross_resolution}
\end{table}

At $224^2$, RAGC achieves higher ImageNet-1K top-1 accuracy than UniRepLKNet
at all four model sizes (Table~\ref{tab:imagenet}). The gains are $0.2$
percentage points for P, N and T, and $0.1$ for S. Training speedups are
$1.52$--$1.80\times$ over native DW13 and $1.27$--$1.43\times$ over iGEMM.
Peak training memory per GPU is 7--11\% lower than with either backend.

\paragraph{Transfer to ConvNeXt-T.}
Under a common recipe, the RAGC/$3{\times}3$ schedule raises top-1
$82.1\!\to\!82.3$ and mIoU $46.0\!\to\!46.5$, while epoch time falls
$8{:}30\!\to\!5{:}19$ ($1.60\times$). Parameters rise from 28.6 to 29.5M
and peak memory from 17.93 to 18.84\,GB ($+5.1\%$, Appendix Sec.~E.5).
RAGC-T/S (83.4/84.0 top-1) also exceed the published results for the
FFT and state-space models in Appendix Sec.~E.6, including VMamba-T/S
(82.6/83.6). Training recipes differ across those models.

\paragraph{Matched operator comparison.}
Table~\ref{tab:ablation} holds block positions fixed when comparing RAGC, plain DW13, the Dilated Reparam Block and a static-only grouped axial kernel (Prop.~\ref{prop:conv}). Appendix Secs.~C.1--C.2 report training costs and operator timings by precision.

\paragraph{Cross-resolution generalization.}
Trained at $224^2$, all models are evaluated at higher resolutions without
fine-tuning (Table~\ref{tab:cross_resolution}); only the learned-table control
resamples parameters. RAGC keeps its MLP fixed and reaches 84.0 at $320^2$,
then retains 82.7/81.8 at $512^2$/$560^2$ against 77.3/72.4 for
UniRepLKNet-T. The identical-layout DW13 control reaches 71.3 at $560^2$. A full-axis cubic table with the same grouping and $1/(kN)$ normalization reaches 81.2. Adding the fixed-pixel local table gives 81.5, compared with 81.8 for RAGC at the same local support. Thus both full-axis models recover most of the transfer. For the table-only model, nearest, linear and cubic interpolation all give 83.1 at $224^2$ and 47.4/47.5/47.9 ADE20K mIoU (Appendix Sec.~B.2). At $384{\times}560$ and $560{\times}384$, RAGC-T reaches 82.9/82.7 top-1 vs.\ 80.9/80.7 for UniRepLKNet-T and 82.7/82.4 for the matched cubic table with local taps (Appendix Table~S39). At $160^2$, the host leads by 0.2 points. Appendix Sec.~H.2 details preprocessing. 

\subsection{Downstream Tasks and Ablations}
\label{sec:downstream}

\begin{table}[t]
\centering
{\footnotesize
\setlength{\tabcolsep}{2.6pt}
\begin{tabular}{@{}lcccc@{}}
\toprule
ADE20K & P & F & SS & MS \\
\midrule
Swin        & 60\,/\,81  & 945\,/\,1038 & 44.5\,/\,47.6 & 45.8\,/\,49.5 \\
ConvNeXt    & 60\,/\,82  & 939\,/\,1027 & 46.0\,/\,48.7 & 46.7\,/\,49.6 \\
VMamba      & 62\,/\,82  & 949\,/\,1028 & 47.9\,/\,50.6 & 48.8\,/\,51.2 \\
InternImage & 59\,/\,80  & 944\,/\,1017 & 47.9\,/\,50.1 & 48.1\,/\,50.9 \\
PeLK$^{\ast}$ & 62\,/\,84  & 970\,/\,1077 & 48.1\,/\,49.7 & --- \\
UniRepLKNet & 61\,/\,86  & 946\,/\,1036 & 48.6\,/\,50.5 & 49.1\,/\,51.0 \\
\rowcolor[gray]{0.92}RAGC & 62\,/\,88 & 943\,/\,1031 &
49.3\,/\,50.9 & 49.9\,/\,51.5 \\
\midrule
COCO & P & F & AP$^{\text{box}}$ & AP$^{\text{mask}}$ \\
\midrule
Swin        & 86\,/\,107 & 745\,/\,838 & 50.4\,/\,51.9 & 43.7\,/\,45.0 \\
ConvNeXt    & 86\,/\,108 & 741\,/\,827 & 50.4\,/\,51.9 & 43.7\,/\,45.0 \\
MambaVision & 86\,/\,108 & 740\,/\,828 & 51.1\,/\,52.3 & 44.3\,/\,45.2 \\
PeLK        & 86\,/\,108 & 770\,/\,874 & 51.4\,/\,52.2 & 44.6\,/\,45.3 \\
UniRepLKNet & 89\,/\,113 & 749\,/\,835 & 51.8\,/\,53.0 & 44.9\,/\,45.9 \\
\rowcolor[gray]{0.92}RAGC & 89\,/\,114 & 746\,/\,831 &
51.9\,/\,53.1 & 45.1\,/\,46.2 \\
\bottomrule
\end{tabular}}
\caption{Downstream comparison at Tiny\,/\,Small scales; non-RAGC entries are
from the cited papers. ADE20K \citep{zhou2019ade20k}: UPerNet
\citep{xiao2018unified} via MMSegmentation
\citep{contributors2020mmsegmentation}, $512^2$/160k, as in VMamba
\citep{liu2024vmamba}. COCO \citep{lin2014coco}: Cascade Mask R-CNN
\citep{cai2018cascade} $3\times$ via MMDetection \citep{chen2019mmdetection}.
P/F: Params (M)/FLOPs (G) of the full segmenter\,/\,detector.
$^{\ast}$PeLK \citep{chen2024pelk} reports SS only under the SLaK recipe.}
\label{tab:downstream}
\end{table}

\begin{table}[t]
\centering
{\footnotesize
\setlength{\tabcolsep}{3pt}
\begin{tabular}{@{}lcc@{}}
\toprule
Configuration & Top-1 & mIoU \\
\midrule
\rowcolor[gray]{0.92}
RAGC-T, full model$^{\dagger}$ & 83.4\pmsd{0.03} & 49.3\pmsd{0.05} \\
\midrule
\multicolumn{3}{@{}l}{\emph{Operator (block arrangement held fixed)}}\\
plain DW $13{\times}13$ (local) & 83.1 & 48.4 \\
\quad$+$ Dilated Reparam$^{\dagger}$ & 83.2\pmsd{0.02} & 48.8\pmsd{0.07} \\
static-only ($\equiv$ grouped 13-tap) & 83.3 & 48.4 \\
\midrule
\multicolumn{3}{@{}l}{\emph{Core components}}\\
w/o static taps (generated only) & 83.2 & 47.6 \\
w/o magnitude normalization & 83.4 & 47.4 \\
\midrule
\multicolumn{3}{@{}l}{\emph{Parameterization and layout}}\\
learned table $+$ 1D cubic interp. & 83.1 & 47.9 \\
uniform $\Ls{=}13$ in all stages & 83.3 & 48.5 \\
grouping $k{=}[1,1,1,1]$, $\Ls^{(4)}{=}3$ & 83.2 & 48.4 \\
all RAGC (no $3{\times}3$ DW)$^{\dagger}$ & 83.1\pmsd{0.04} & 48.1\pmsd{0.06} \\
\bottomrule
\end{tabular}}
\caption{RAGC-T on ImageNet-1K ($224^2$) and ADE20K. Operator rows hold block positions and training fixed. Static-only uses two grouped axial 13-tap kernels. $^\dagger$Mean $\pm$ sample SD over three seeds for both metrics. Other rows are single runs. Appendix Secs.~B.1 and C.1 give additional layouts and training costs.}
\label{tab:ablation}
\end{table}

On ADE20K (Table~\ref{tab:downstream}), RAGC-T reaches 49.3/49.9 SS/MS mIoU, $+0.7$/$+0.8$ over the published UniRepLKNet-T host. The matched-layout DW13 with dilated reparameterization reaches 48.8 SS mIoU, a 0.5-point gap. RAGC-S reaches 50.9/51.5 SS/MS. Under the same UPerNet evaluation, RAGC-T gains 1.4/1.1 mIoU over the published VMamba-T results. On COCO, RAGC-S reaches 53.1/46.2 box/mask AP versus 53.0/45.9 for UniRepLKNet-S and 52.3/45.2 for MambaVision-S (single runs for RAGC).

In Table~\ref{tab:ablation}, top-1 varies by at most 0.3 points, while
mIoU spans 1.9 points. Removing the static table costs 1.7 mIoU. Using
only static taps costs 0.9 and loses global coverage. Magnitude normalization matters most
for variable-resolution deployment: without it, training-resolution
classification is untouched but ADE20K drops 1.9 mIoU
(Lemma~\ref{lem:magnitude}), the largest single-component effect. Every
uniform static support sits 0.8--1.0 mIoU below the task-conditional rule's
49.3 (Appendix Sec.~B.1), including $\Ls{=}13$, which at $N{=}7$ spans the table and
collapses the split. Removing deep-stage coupling ($k{=}[1,1,1,1]$) drops mIoU
to 48.4, while the adopted $k{=}[1,2,4,8]$ reaches 49.3 and is the only
schedule holding the matrix dimension and group count fixed across stages.
Sample SDs in the three marked rows range from 0.02 to 0.04 for top-1
and from 0.05 to 0.07 for mIoU (Appendix Sec.~F).
Replacing every DW $3{\times}3$ block gives 48.1 mIoU. A matched grouped $13{\times}13$ baseline gives 83.0 top-1 and 47.9 mIoU versus 83.4 and 49.3 for RAGC. With layout, grouping and normalization fixed, the MLP gains 0.3 mIoU over cubic interpolation at Stage-4 local support 5 and 1.0 at support 3. The replacement-ratio sweep is consistent with a role for non-separable local processing, but it does not establish the mechanism (Appendix Sec.~H.1).

\subsection{Inference Efficiency}
\label{sec:inference}

\begin{figure}[t]
  \centering
  \includegraphics[width=\linewidth]{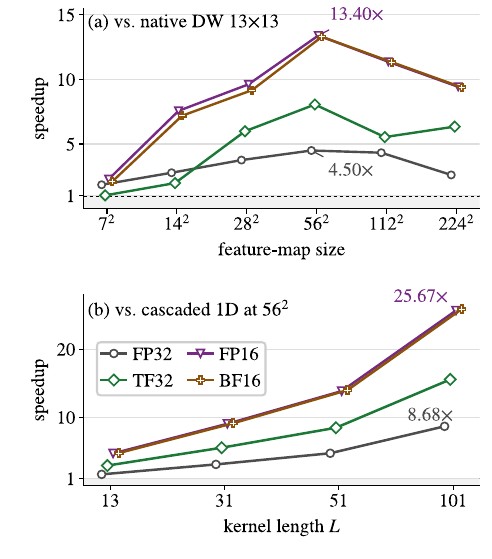}
  \caption{A800 RAGC-C3 throughput in Eager mode at $B{=}128$, $k{=}1$, $C{=}256$ relative to (a) native DW13 and (b) cascaded length-$L$ filters at $56^2$. The legend in (b) applies to both panels.}
  \label{fig:operator_speed}
\end{figure}

\begin{table}[t]
\centering
{\footnotesize
\setlength{\tabcolsep}{2.4pt}
\begin{tabular}{@{}llcccccc@{}}
\toprule
 & & $7^2$ & $14^2$ & $28^2$ & $56^2$ & $112^2$ & $224^2$ \\
\midrule
\multicolumn{8}{@{}l}{\emph{(a) vs.\ native DW $13{\times}13$, same precision}}\\
${B}{=}128$ & FP32 & 1.85 & 2.78 & 3.76 & 4.50 & 4.33 & 2.61 \\
          & TF32 & 1.03 & 1.98 & 5.99 & 8.06 & 5.54 & 6.35 \\
          & FP16 & 2.28 & 7.57 & 9.62 & 13.4 & 11.4 & 9.43 \\
          & BF16 & 2.09 & 7.19 & 9.17 & 13.3 & 11.3 & 9.39 \\
${B}{=}1$ & FP32 & 0.66 & 0.66 & 0.68 & 1.80 & 3.72 & 2.74 \\
          & TF32 & 0.58 & 0.59 & 0.81 & 2.46 & 5.35 & 9.76 \\
          & FP16 & 0.69 & 0.67 & 1.08 & 2.95 & 10.0 & 17.1 \\
          & BF16 & 0.72 & 0.73 & 1.10 & 3.55 & 10.5 & 17.0 \\
\midrule
\multicolumn{8}{@{}l}{\emph{(b) vs.\ iGEMM DW $13{\times}13$, same precision}}\\
${B}{=}128$ & FP32 & 0.42 & 0.64 & 1.30 & 2.57 & 4.50 & 5.16 \\
          & FP16 & 1.47 & 6.47 & 13.9 & 33.7 & 52.3 & 83.6 \\
${B}{=}1$ & FP32 & 0.92 & 2.50 & 8.80 & 43.3 & 228 & 337 \\
\midrule
\multicolumn{8}{@{}l}{\emph{(c) vs.\ cascaded $1{\times}L\!\to\!L{\times}1$, $k{=}1$, same prec.}}\\
$B{=}128$ & FP32, $L{=}13$ & 0.72 & 1.04 & 1.37 & 1.63 & 1.57 & 0.94 \\
          & FP32, $L{=}101$ & 3.30 & 5.11 & 7.05 & 8.68 & 8.47 & 5.12 \\
          & FP16, $L{=}13$ & 0.87 & 2.69 & 3.40 & 4.70 & 3.99 & 3.30 \\
          & FP16, $L{=}101$ & 4.08 & 13.9 & 18.0 & 25.7 & 22.0 & 18.3 \\
  $B{=}1$ & FP32, $L{=}13$ & 0.66 & 0.63 & 0.48 & 0.65 & 1.39 & 1.00 \\
          & FP32, $L{=}101$ & 1.06 & 0.90 & 1.17 & 2.84 & 7.22 & 5.37 \\
          & FP16, $L{=}13$ & 0.69 & 0.64 & 0.68 & 1.26 & 3.63 & 6.07 \\
          & FP16, $L{=}101$ & 1.11 & 1.10 & 1.92 & 5.51 & 19.3 & 33.2 \\
\bottomrule
\end{tabular}}
\caption{A800 Eager throughput of RAGC-C3 ($k{=}1$, $C{=}256$) relative to (a) native DW13, (b) iGEMM DW13 and (c) cascaded axial \texttt{conv2d} at matched precision, batch and map size. Values below one favour the baseline. Appendix Secs.~C--E give the full grids.}
\label{tab:speedgrid}
\end{table}

\paragraph{Operator protocol.}
In \emph{Eager} mode, operations are dispatched individually.
We benchmark in evaluation mode with gradients disabled and caches
built before timing. For
$(B,256,H,W)$ inputs we use CUDA events, 100 warm-up and 100 timed
iterations, five repeats and IQR-filtered medians (CV above 5\% flagged
in Appendix Sec.~G.1).

\paragraph{Effect of caching.}
On A800 at $56^2$ ($k{=}1$, $B{=}1$, FP32), C1, C2 and C3 deliver
$0.55\times$, $1.20\times$ and $1.80\times$ the throughput of native DW13
(Appendix Table~S12). At $B{=}128$, the C3 speedups at $56^2$ are
$4.50\times$ in FP32, $8.06\times$ in TF32, $13.40\times$ in FP16 and
$13.30\times$ in BF16 (Fig.~\ref{fig:operator_speed}). At $224^2$, $B{=}1$ in FP16, the ratio is
$17.10\times$. Against FP32 iGEMM at $B{=}128$, C3 reaches $0.42/0.64\times$
at $7^2/14^2$ and $2.57/5.16\times$ at $56^2/224^2$. Native DW13 beats
iGEMM at every $B{=}1$ point. The tested iGEMM lacks BF16 support.
At $B{=}128$ from $56^2$ to $224^2$, BF16 speedups over DW13 are
within 3\% of those in FP16 (Table~\ref{tab:speedgrid}, Appendix Secs.~C.2 and D.4--D.5).

\paragraph{Grouped execution.}
On the A800 ($B{=}128$, $C{=}256$), C3 with $k_s{=}2^{s-1}$ matches
the highest measured FP32 throughput and comes within $5\%$ of the best
FP16 throughput at each stage-native map size. At $L{=}101$ in FP32, speedup over the direct
cascade ranges from $8.7\times$ at $(56^2,k=1)$ to $23.7\times$ at
$(7^2,k=8)$. Map size and grouping vary together here. We isolate the
effect of length at $k{=}1$, since cuDNN can change algorithms in grouped
convolutions (Appendix Sec.~D.3).
 
\paragraph{Effect of kernel length.}
For fixed $H,W$, BMM cost is independent of $L$ (Cor.~\ref{cor:lengthfree}).
Speedups over \texttt{conv2d} grow with $L\in\{13,31,51,101\}$ at
each tested $k{=}1$ setting in FP32 and FP16. At $B{=}128$ in FP32 the
geometric mean over the four stage-native $(N,k)$ pairs rises from
$2.5$ to $5.6$, $7.7$ and $14.1\times$ (Appendix Secs.~D.3 and E.3).

\paragraph{Eager inference.}
At $B{=}1$, C3 overtakes DW13 on A800 at $28^2$ in FP16/BF16 and $56^2$
in FP32/TF32. In FP32 it reaches $2.73\times$ at $224^2$ on RTX~4090 and
leads at every tested CPU size ($\leq56^2$, Appendix Secs.~E.1--E.3).
In the Eager classifier sweep, C3 leads in all four precisions
from $B{=}8$ at $512^2$ ($1.14$--$1.53\times$) and $B{=}32$ at $224^2$
($1.15$--$1.56\times$). At $B{=}1$ it trails DW13 ($0.84$--$0.96\times$,
Appendix Sec.~E.4).

\paragraph{Fixed-shape inference.}
Graph replays a captured forward pass in one launch to reduce host overhead.
Timing includes a device-to-device input copy before replay.
At $512^2$, $B{=}1$ in FP16 on A800, DW13/C3/Fused classifiers reach
67/65/54 images/s in Eager and 159/193/215 in Graph. With Graph replay, Fused reduces latency by 26\%
relative to DW13, from 6.306 to 4.646\,ms. Fused cuts the C3 weight cache from
75 to 4.45\,MiB and peak allocation from 208 to 136.8\,MiB. A warm
Fused rebuild takes 13 ms and graph setup 141 ms. About 45 same-shape
requests amortize the extra setup over DW13 (Appendix Sec.~H.4).

At $512^2$, $B{=}32$, FP16 Graph, Fused/DW13 reach 841/627 images/s on
RTX~5090 and 1,141/694 on H200. DW13 leads on both at $B{=}1$ in FP16
Eager. In A800 Eager, exact zero-padded cuFFT first beats C3 at sampled
FP32 sides $N{=}160/112$ ($k{=}8$, $B{=}1/8$). All sampled FP16 cases
favour C3 (Appendix Secs.~H.3--H.5, Table~S40).

On A800 ($B{=}1$, AMP FP16, Graph), Fused reaches $1.091$/$1.127\times$
matched DW13 throughput for UPerNet ($512^2$)/Cascade ($800{\times}1344$)
forwards. Inputs are synthetic. Cascade uses fixed proposals and excludes
postprocessing (Appendix Sec.~H.4).

%==========================================================================
\section{Conclusion}
\label{sec:conclusion}
%==========================================================================
RAGC decouples representation from execution. Full-axis taps adapt to
resolution and interleaved $3{\times}3$ depthwise layers provide local
2D mixing. Interpolated full-axis taps recover most of the cross-resolution gain.
At matched local support, coordinate generation further improves ADE20K mIoU.

Existing 1D kernels convert losslessly to two \mbox{BMMs} whose cost is
independent of the original kernel length. In Eager mode, C3 reuses the
matrices and delivers $4.50\times$ and $13.40\times$ the throughput of native DW13
in FP32 and FP16 on A800 ($56^2$, $B{=}128$, $k{=}1$). The Fused Triton kernels build tiles from compact taps, reducing
weight storage from quadratic to linear in axis length.
For repeated inputs of the same shape, CUDA Graph replay reduces the
cost of dispatching individual kernels from the host.

\section*{Acknowledgments}
This work was supported by the Natural Science Foundation of Anhui Province (Grant No.~2508085QF223) and the National Natural Science Foundation of China (Grant No.~62472393). Computation was performed on the HPC Platform of Hefei University of Technology.

\clearpage
\setcounter{section}{0}
\setcounter{subsection}{0}
\setcounter{table}{0}
\setcounter{figure}{0}
\setcounter{equation}{0}
\setcounter{algorithm}{0}
\setcounter{footnote}{0}
\renewcommand{\thesection}{\Alph{section}}
\renewcommand{\thesubsection}{\thesection.\arabic{subsection}}
\renewcommand{\thesubsubsection}{\thesubsection.\arabic{subsubsection}}
\renewcommand{\thetable}{S\arabic{table}}
\renewcommand{\thefigure}{S\arabic{figure}}
\renewcommand{\theequation}{S\arabic{equation}}
\renewcommand{\thealgorithm}{S\arabic{algorithm}}
\def\UrlBreaks{\do\/\do\_\do\-\do\.\do\:\do\?\do\&\do\=\do\#}
\twocolumn[\section*{Technical Appendix}]
\raggedbottom

\captionsetup{skip=6pt}
\noindent This appendix gives the architecture, the training recipes and the
complete measurement record behind the main paper. Section~A specifies every
architectural quantity needed to rebuild the reported models and verifies the
block-Toeplitz structure, the convolution equivalence and the resolution
sampling on the trained checkpoints. Section~B reports the design and accuracy
controls. Sections~C--E report the speed evidence: the controlled A800 operator
and precision grids, lossless kernel conversion against the cascaded and iGEMM
baselines, and transfer to a consumer GPU, a desktop CPU, whole-model inference
and a second backbone family. Section~F states the boundary of that evidence,
and Section~G lists $2{,}544$ operator configurations, including
$2{,}500$ measured throughputs and 44 unsupported cases, and documents
reproducibility. Figures~\ref{fig:speed_map}--\ref{fig:speed_e2e} plot throughput, speedup and memory from the corresponding tables.

Section~H adds matched kernel and placement controls, the smaller and rectangular resolution protocol, an exact FFT comparison, and model and cache measurements for Eager and Graph execution on A800, RTX~5090 and H200. Eager launches kernels individually. Graph replays a captured, fixed-shape forward pass with one CUDA Graph launch. Fused builds Toeplitz tiles from cached taps inside the two axial Triton kernels and supports both modes. In particular, Sec.~H.1 distinguishes the matched generator comparison from the two-component table baseline in Sec.~B.2. Sec.~H.4 distinguishes measured FP16 deployment costs from the shape-derived FP32 cache estimates in Sec.~A.5.

\paragraph{Implementation scope.} RAGC is evaluated as a spatial-mixing
substitution within the corresponding UniRepLKNet configurations
\citep{appendix_ding2024unireplknet}: apart from the operator and the block schedules of
Sec.~\ref{sec:app_config}, every surrounding component and the entire training
and evaluation protocol are the host's (Sec.~\ref{sec:app_train}). The software
environment is likewise the released host environment, not pinned or tuned for
RAGC; Table~\ref{tab:env} records it in full---operating system, compiler,
Python, PyTorch, CUDA, cuDNN, driver and CPU BLAS---and comparisons in Secs.~C--E use matched environments within each hardware sweep. Section~H identifies the platform and backend of each additional comparison.
Section~\ref{sec:app_repro} distinguishes the original research archive from the public code release.

Unless stated otherwise, operator-level measurements follow the protocol of
the main paper: one NVIDIA A800, 256
channels, eval mode, no gradients, 100 warm-up plus 100 timed iterations with
CUDA events, 5 repeats, IQR outlier removal, median reported; the C2/C3 caches
are built once before timing. TF32 tensor cores are enabled only for the TF32
rows; FP16/BF16 rows cast the module and activations to the target dtype.
Unless another comparator is identified, an operator-grid speedup is computed against the standard (un-accelerated) depthwise
$13{\times}13$ convolution measured \emph{in the same precision}, so
precision-induced changes of the baseline never inflate RAGC's numbers.

%==========================================================================
\section{Architecture, Training Setup and Representation Verification}
\subsection{Per-Variant Network Configurations}
\label{sec:app_config}
\begin{table*}[!t]
\centering
\footnotesize
\setlength{\tabcolsep}{8.545pt}
\begin{tabular}{lll llll cc cc}
\toprule
& & & \multicolumn{4}{c}{Per-stage operator schedule} &
\multicolumn{2}{c}{Blocks} & & \\
\cmidrule(lr){4-7}\cmidrule(lr){8-9}
Model & Depths & Channels & S1 & S2 & S3 & S4 &
\Gblk & \Dblk & Par & F \\
\midrule
\multicolumn{11}{l}{\emph{(a) RAGC (this paper); \Gblk\ $=$ RAGC global block, \Dblk\ $=$ DW $3{\times}3$ block}}\\
\dep RAGC-P & 2,\,2,\,6,\,2 & 64,\,128,\,256,\,512 &
\Gblk\Dblk & \Gblk\Dblk & $(\Gblk\Dblk)\!\times\!3$ & \Gblk\Dblk & 6 & 6 & 10.7 & 1.6 \\
\dep RAGC-N & 2,\,2,\,8,\,2 & 80,\,160,\,320,\,640 &
\Gblk\Dblk & \Gblk\Dblk & $(\Gblk\Dblk)\!\times\!4$ & \Gblk\Dblk & 7 & 7 & 18.3 & 2.7 \\
\dep RAGC-T & 3,\,3,\,18,\,3 & 80,\,160,\,320,\,640 &
\Gblk\Dblk\Gblk & \Gblk\Dblk\Gblk & $(\Gblk\Dblk)\!\times\!9$ & \Gblk\Dblk\Gblk & 15 & 12 & 31.6 & 4.9 \\
\dep RAGC-S & 3,\,3,\,27,\,3 & 96,\,192,\,384,\,768 &
\Gblk\Dblk\Gblk & \Gblk\Dblk\Gblk & $(\Gblk\Dblk\Dblk)\!\times\!9$ & \Gblk\Dblk\Gblk & 15 & 21 & 56.4 & 9.1 \\
\midrule
\multicolumn{11}{l}{\emph{(b) UniRepLKNet host \citep{appendix_ding2024unireplknet}; \textsf{L} $=$ DW $13{\times}13$ Dilated Reparam block}}\\
UniRepLKNet-P & 2,\,2,\,6,\,2 & 64,\,128,\,256,\,512 &
\Dblk\Dblk & \textsf{LL} & $\textsf{L}\!\times\!6$ & \textsf{LL} & 10 & 2 & 10.7 & 1.6 \\
UniRepLKNet-N & 2,\,2,\,8,\,2 & 80,\,160,\,320,\,640 &
\Dblk\Dblk & \textsf{LL} & $\textsf{L}\!\times\!8$ & \textsf{LL} & 12 & 2 & 18.3 & 2.8 \\
UniRepLKNet-T & 3,\,3,\,18,\,3 & 80,\,160,\,320,\,640 &
\Dblk\Dblk\Dblk & \textsf{LLL} & $(\textsf{L}\Dblk)\!\times\!9$ & \textsf{LLL} & 15 & 12 & 31.0 & 4.9 \\
UniRepLKNet-S & 3,\,3,\,27,\,3 & 96,\,192,\,384,\,768 &
\Dblk\Dblk\Dblk & \textsf{LLL} & $(\textsf{L}\Dblk\Dblk)\!\times\!9$ & \textsf{LLL} & 15 & 21 & 55.6 & 9.1 \\
\bottomrule
\end{tabular}
\caption{Model specifications and per-stage operator schedules.
Each stage cell lists the operator of every block in that stage, in order:
\Gblk\ a RAGC global block, \Dblk\ a depthwise $3{\times}3$ block, \textsf{L} a
$13{\times}13$ Dilated Reparam block. The \Gblk/\Dblk\ columns count them over
the whole network. Every block carries the SE, GRN-FFN, BatchNorm, layer-scale
and stochastic-depth structure of Eq.~\eqref{eq:block}; the stem and
downsampling layers are the host's. Par in M, F in G at $224^2$, from Table~1
(main paper). Panel~(b) is the public UniRepLKNet schedule at the same depths,
so the redistribution described in the text can be checked: global-block counts
agree at Tiny and Small and differ at Pico and Nano. Dense-prediction variants
use the same schedules with $\Ls^{(4)}{=}3$.}
\label{tab:spec}
\end{table*}
\begin{table}[!htb]
\centering
\footnotesize
\renewcommand{\arraystretch}{0.943}\setlength{\aboverulesep}{0.9pt}\setlength{\belowrulesep}{0.9pt}
\setlength{\tabcolsep}{3.2pt}
\begin{tabular}{@{}lrrrr@{}}
\toprule
Quantity & S1 & S2 & S3 & S4 \\
\midrule
\multicolumn{5}{@{}l}{\emph{(a) Set by hand (three rules, no per-stage tuning)}}\\
Grouping $k_s=2^{\,s-1}$ & 1 & 2 & 4 & 8 \\
Reference resolution $R_s$ & 56 & 28 & 14 & 7 \\
Static support $\Ls^{(s)}$, cls.\ & 13 & 13 & 13 & 5 \\
Static support $\Ls^{(s)}$, dense & 13 & 13 & 13 & 3 \\
\midrule
\multicolumn{5}{@{}l}{\emph{(b) Determined by (a) and the host's widths}}\\
MLP hidden width $2R_s{-}1$ & 111 & 55 & 27 & 13 \\
Feature-map side $N_s$ at $224^2$ & 56 & 28 & 14 & 7 \\
Tap-table rows $2N_s{-}1$ at $224^2$ & 111 & 55 & 27 & 13 \\
Channels $C_s$, Tiny & 80 & 160 & 320 & 640 \\
BMM operand dimension $k_sN_s$ & \textbf{56} & \textbf{56} & \textbf{56} & \textbf{56} \\
BMM batch $G=C_s/k_s$, Tiny & \textbf{80} & \textbf{80} & \textbf{80} & \textbf{80} \\
Table channels $C_sk_s$, Tiny & 80 & 320 & 1280 & 5120 \\
\midrule
\multicolumn{5}{@{}l}{\emph{(c) Cost per RAGC block, Tiny, $224^2$ input}}\\
Parameters, both axes & 20.3k & 43.7k & 102.5k & 184.4k \\
\quad of which coordinate MLP & 18.2k & 35.4k & 69.2k & 133.2k \\
\quad of which static table & 2.1k & 8.3k & 33.3k & 51.2k \\
Multiply--accumulates & 28.1M & 14.1M & 7.0M & 3.5M \\
C2 table cache, KiB & 69 & 138 & 270 & 520 \\
C3 matrix cache, MiB & \textbf{1.91} & \textbf{1.91} & \textbf{1.91} & \textbf{1.91} \\
\bottomrule
\end{tabular}
\caption{Per-stage RAGC hyperparameters and the quantities they determine, at
$224^2$ input. Panel~(a) is the complete list of stage-dependent choices:
three rules and one task-conditional value, with no further per-stage tuning.
Panel~(b) shows the resulting shapes; bold marks the two stage-invariants
that motivate $k_s{=}2^{s-1}$, namely a constant BMM operand dimension and a
constant BMM batch. Panel~(c) is derived arithmetic, not measurement:
parameters follow $2(2R_s{-}1)(C_sk_s{+}2)+2\Ls^{(s)}C_sk_s$ per block, MACs
follow $2C_sk_sN_s^3$, and the caches hold $2(2N_s{-}1)C_sk_s$ and
$2C_sk_sN_s^2$ entries in FP32. At $512^2$ input every $N_s$ scales by
$512/224\!=\!2.29$, so every $N_s^2$---and hence every C3 entry count---scales
by $(512/224)^2\!=\!5.22$.}
\label{tab:stagehyper}
\end{table}
%==========================================================================

This subsection specifies every architectural quantity needed to rebuild the
reported models. Table~\ref{tab:spec} gives depths, widths, the
block-by-block operator schedule and the resulting parameter and FLOP
budgets; Table~\ref{tab:stagehyper} gives the per-stage RAGC hyperparameters
and the derived per-block parameter, arithmetic and cache costs. The
reference implementation these tables describe is \texttt{models/\allowbreak ragc.py}
in the code package; Sec.~\ref{sec:app_impl} specifies the corresponding
implementation details.

\paragraph{Architecture specification.} RAGC-P/N/T/S inherit from the
corresponding UniRepLKNet variants \citep{appendix_ding2024unireplknet}, unchanged:
the four-stage layout and block counts $(2,2,6,2)$/\allowbreak $(2,2,8,2)$/\allowbreak $(3,3,18,3)$/\allowbreak
$(3,3,27,3)$; the stage widths; the convolutional stem and the three
inter-stage downsampling blocks; and, inside every block, the SE
module \citep{appendix_hu2018squeeze} at reduction $4$, the GRN-FFN at expansion $4$,
both BatchNorm layers, the layer-scale initialization $10^{-6}$ and the
stochastic-depth schedule. A block is therefore
\begin{equation}
\mathbf{X}\;\mapsto\;\mathbf{X}+\gamma\odot
\mathrm{FFN}\big(\mathrm{SE}(\mathrm{BN}(\mathcal{O}(\mathbf{X})))\big),
\label{eq:block}
\end{equation}
with only the spatial-mixing operator $\mathcal{O}$ varying within a fixed
block definition. Relative to the host networks, Table~\ref{tab:spec}
specifies two differences.

\textbf{(1) Operator identity.} The host mixes spatial features with DW $3{\times}3$ and $13{\times}13$ Dilated Reparam Blocks. The corresponding RAGC networks use DW $3{\times}3$ and the coordinate-generated axial mixer. Table~\ref{tab:spec} specifies the positions for each network.

\textbf{(2) Placement of the global blocks.} The \emph{number} of global
and of $3{\times}3$ positions matches the host exactly at Tiny and Small
scale---$15$ and $12$ for Tiny, $15$ and $21$ for Small---but their
\emph{distribution over stages} does not. UniRepLKNet-T runs Stage~1 entirely
with $3{\times}3$ blocks and Stages~2 and~4 entirely with large kernels; RAGC-T
uses \Gblk\Dblk\Gblk\ in Stages~1, 2 and~4, moving two global positions into
Stage~1---the highest-resolution stage, where the host has none---and returning
one in each of Stages~2 and~4. Stage~3 keeps the same large/local positions. At Pico and Nano the
totals differ too: $6$ and $7$ global blocks against $10$ and $12$.
Table~\ref{tab:spec} gives both schedules. Consequently, Table~1 of the main
paper compares complete networks at matched depth and width and closely
matched parameters and FLOPs; it is not a matched-position operator ablation.
The \emph{Operator} block of Table~4 and Sec.~\ref{sec:app_dw13} hold block
positions fixed and vary only $\mathcal{O}$, thereby isolating operator
identity from block placement.

\paragraph{Per-stage RAGC hyperparameters.} The only quantities that vary
across the four stages are the grouping factor, the reference resolution and
the static support. All three follow fixed rules:
$k_s\!=\!2^{s-1}$, $R_s\!=\!56/2^{s-1}$, and $\Ls^{(s)}\!=\!13$ for
$s\!\le\!3$ with a task-conditional Stage~4 value $\Ls^{(4)}\!=\!5$
(classification) or $3$ (dense prediction). Table~\ref{tab:stagehyper}
tabulates them together with everything they determine. Three invariants
characterize the adopted schedule.
\emph{(i)} The BMM operand dimension $k_sN_s$ is $56$ in every stage, and the
BMM batch dimension $G\!=\!C_s/k_s$ is $80$ in every stage of RAGC-T, so all
four stages keep those two dimensions fixed while the folded sample dimension halves; this is the sense in which the adopted
schedule ``holds the matrix dimension and group count fixed across stages''
(Sec.~4.2, main paper). \emph{(ii)} Arithmetic per block therefore decays
as $2^{-(s-1)}$: $28.1/14.1/7.0/3.5$ MMAC per block.
\emph{(iii)} The C3 cache stores $2C_sk_sN_s^2$ entries per block, and
$C_sk_sN_s^2$ is likewise stage-invariant, so \emph{every} RAGC block in the
network materializes exactly the same $501{,}760$-entry cache
($1.91$\,MiB in FP32) at $224^2$ input. Sec.~\ref{sec:app_impl} totals this
over the network.

\paragraph{Parameter accounting reconciles with the reported totals.}
Summing Table~\ref{tab:stagehyper}(c) over the schedule of
Table~\ref{tab:spec} gives RAGC operator budgets of $0.445$/$0.658$/$1.419$/%
$1.703$\,M for P/N/T/S, of which $70\%$ is the coordinate MLP and $30\%$ the
static tables, plus $13$/$19$/$34$/$72$\,k for the interleaved $3{\times}3$
kernels. At the same $15$ positions in Tiny, plain depthwise $13{\times}13$
with bias uses $0.789$\,M parameters, so the operator swap accounts for
$+0.63$\,M---which is the $31.0\!\to\!31.6$\,M difference reported in Table~1
of the main paper, and likewise $+0.76$\,M against the reported
$55.6\!\to\!56.4$\,M for Small. At Pico and Nano the smaller global-block
count offsets the larger per-block cost and the totals are unchanged to the
reported precision. Because these are closed-form consequences of
Table~\ref{tab:stagehyper}, they are an independent check on the
parameter column rather than a second measurement of it.

\begingroup\setlength{\rightskip}{0pt plus 2.5pt}
\paragraph{Arithmetic, in both directions.} At the stage-native sizes RAGC
costs \emph{fewer} multiply--accumulates than the $13{\times}13$ depthwise
layer it replaces---$0.155$\,GMAC against $0.233$\,GMAC summed over RAGC-T's
$15$ positions, since $2k_sN_s\!<\!169$ at every deployed stage---which is why
the FLOP columns of Table~\ref{tab:spec} match or slightly favour RAGC. It
costs substantially \emph{more} than a cascaded $13$-tap pair
($0.036$\,GMAC), because a banded operator is executed densely. Both
statements hold simultaneously and neither is the source of the speedups: as
Sec.~\ref{sec:app_convert} states, the gain is utilization, not arithmetic.

\endgroup
%==========================================================================
\subsection{Block-Toeplitz Structure}
\label{sec:app_toeplitz}
\begin{figure*}[!t]
\centering
\includegraphics[width=0.74\linewidth]{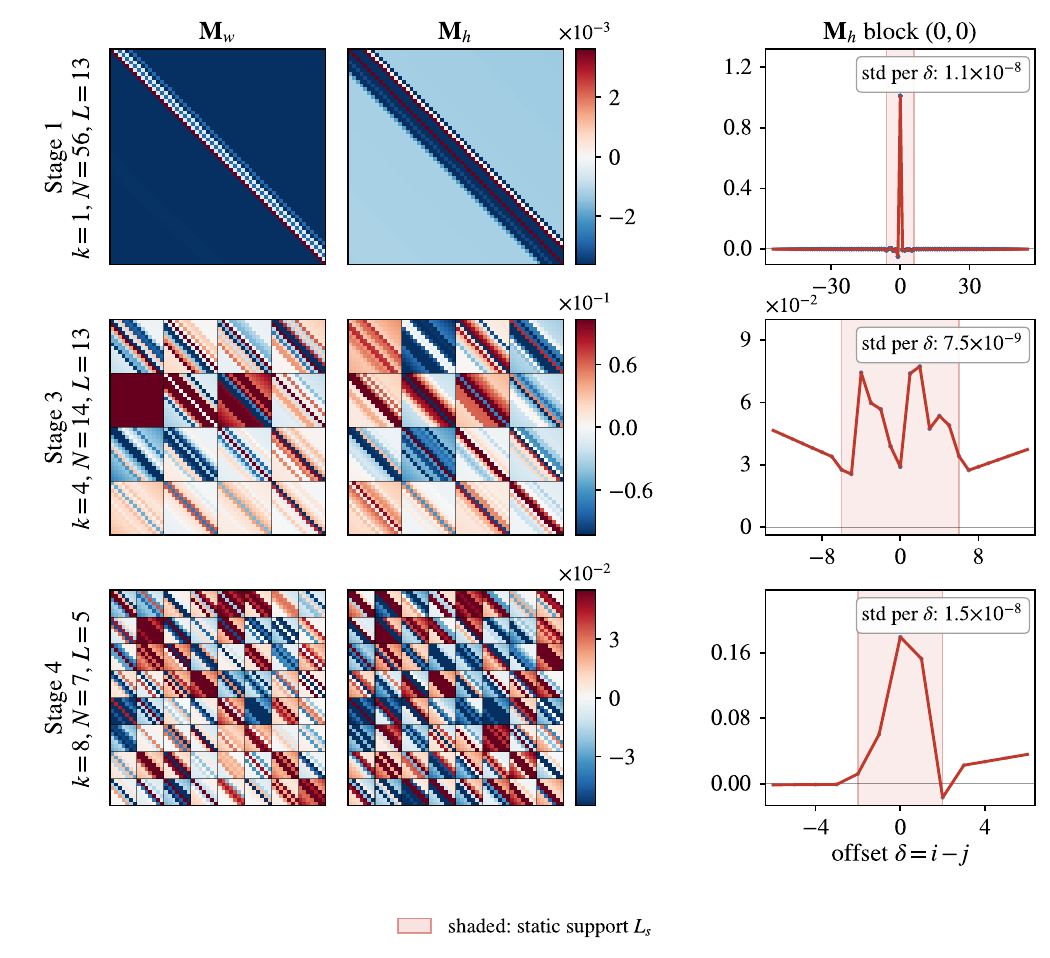}
\caption{Weight matrices from the actual trained RAGC-T checkpoint
verify the block-Toeplitz lift (RAGC-T: depths$=(3,3,18,3)$,
dims$=(80,160,320,640)$, $k=(1,2,4,8)$; $31.6$M total backbone parameters,
of which $1.42$M ($4.5\%$) sit in the RAGC operators; Eq.~3 of the main
paper; all 696/696 operator tensors matched the trained weights used to
produce this figure, with no random-initialization fallback; input $224^2$;
rows: Stages~1/3/4 with
$k\!=\!1/4/8$, $N\!=\!56/14/7$). \emph{Left/middle:} $\mathbf{M}_w,\mathbf{M}_h$: every
$N\!\times\!N$ sub-block shows constant diagonals (per-diagonal std
$3.8\!\times\!10^{-9}$--$1.6\!\times\!10^{-8}$, i.e.\ exact up to
floating-point noise)---the Toeplitz signature---with the bright main
diagonal the static spike of Proposition~2 (main paper) and thin guides
marking the $k\!\times\!k$ block boundaries of Eq.~3; all stages yield
$kN\!=\!56$. \emph{Right:} collapsing the $(0,0)$ sub-block of
$\mathbf{M}_h$ by offset $\delta\!=\!i\!-\!j$ puts all same-$\delta$
entries on one curve (shown as the raw point cloud, not just its mean, so
any Toeplitz violation would appear as vertical scatter---none is
visible)---the smooth dynamic bias plus a central static peak, shaded over
the static support $\Ls^{(s)}$ (Sec.~3.2 of the main paper).}
\label{fig:toeplitz}
\end{figure*}
%==========================================================================

Figure~\ref{fig:toeplitz} confirms, on a trained RAGC-T model, the two
structural claims the main paper proves algebraically: the block-Toeplitz
lift of Eq.~3 (main paper) and the static-bias-as-1D-convolution identity
of Proposition~2 (main paper). It also supplies the empirical basis for
the spectral-complementarity discussion of Sec.~3.2 (main paper): the
right-hand panel collapses one diagonal block by offset and shows a
smooth, low-frequency dynamic curve with a narrow high-magnitude static
spike at the centre, exactly the MLP-is-smooth/static-is-sharp split that
section argues for.

\paragraph{Nonvanishing offset tables.} At $224^2$ we check both axes,
all stages and all groups of the trained RAGC-T checkpoint. The smallest
absolute entry of $\mathbf{I}+\mathbf{M}_a$, divided by the mean absolute
entry of its matrix, is $1.7\times10^{-2}$. No entry falls below $10^{-3}$
of that scale. Thus every pair of positions is connected along each axis.
For $k=1$ the two-axis coefficient is a product of two nonzero entries.
For $k>1$ several channel paths contribute, and their sum can in principle
cancel (Sec.~\ref{sec:app_equiv}).

%==========================================================================
\subsection{Convolution Equivalence}
\label{sec:app_equiv}

%==========================================================================

Propositions~1--2 and Corollary~1 of the main paper claim that the axial RAGC
pass \emph{is} a 1D convolution, that the grouping factor selects
depthwise/grouped/dense, and that any existing kernel converts exactly. All
three are verified by executing the operator of \texttt{models/\allowbreak ragc.py} and
\texttt{torch.nn.functional.conv1d} on identical random inputs in FP64 and
comparing outputs elementwise (Table~\ref{tab:equiv}).

\begin{table}[!htb]
\centering
\footnotesize
\setlength{\tabcolsep}{2pt}
\begin{tabular}{@{}rrrrrlr@{}}
\toprule
$C$ & $N$ & $k$ & $L$ & dil. & \textbf{Regime} & \textbf{max abs.\ err.} \\
\midrule
\multicolumn{7}{@{}l}{\emph{(a) Full operator vs.\ grouped \texttt{conv1d}, $L{=}2N{-}1$}}\\
 8 &  7 & 1 & 13 & 1 & depthwise        & $8.9\times10^{-16}$ \\
 8 &  7 & 2 & 13 & 1 & grouped, $G{=}4$ & $8.9\times10^{-16}$ \\
 8 &  9 & 8 & 17 & 1 & dense            & $3.1\times10^{-15}$ \\
16 & 14 & 4 & 27 & 1 & grouped, $G{=}4$ & $3.6\times10^{-15}$ \\
\midrule
\multicolumn{7}{@{}l}{\emph{(b) Generator zeroed vs.\ local \texttt{conv1d} (Prop.~2)}}\\
 8 &  7 & 1 &  5 & 1 & depthwise        & $4.4\times10^{-16}$ \\
 8 &  8 & 4 &  5 & 1 & grouped, $G{=}2$ & $1.8\times10^{-15}$ \\
 6 & 11 & 6 &  3 & 1 & dense            & $1.8\times10^{-15}$ \\
16 & 14 & 2 & 13 & 1 & grouped, $G{=}8$ & $2.2\times10^{-15}$ \\
\midrule
\multicolumn{7}{@{}l}{\emph{(c) Arbitrary-kernel conversion (Cor.~1)}}\\
 8 & 12 & 1 &  3 & 1 & depthwise           & $8.9\times10^{-16}$ \\
 8 & 12 & 1 & 23 & 1 & depthwise           & $1.8\times10^{-15}$ \\
 8 & 12 & 1 &  5 & 3 & dilated             & $1.3\times10^{-15}$ \\
 8 & 12 & 2 &  7 & 2 & dilated, grouped    & $1.8\times10^{-15}$ \\
 8 & 12 & 8 &  5 & 1 & dense               & $7.1\times10^{-15}$ \\
 6 &  9 & 6 & 17 & 1 & dense, full  & $3.6\times10^{-15}$ \\
\midrule
\multicolumn{7}{@{}l}{\emph{(d) Over-long kernels truncate without loss ($N{=}9$, table $17$)}}\\
 4 &  9 & 1 & 23 & 1 & depthwise           & $1.8\times10^{-15}$ \\
 4 &  9 & 1 & 39 & 1 & depthwise           & $1.1\times10^{-15}$ \\
\midrule
\multicolumn{7}{@{}l}{\emph{(e) Four summed dilated branches, one axis}}\\
 8 & 14 & 1 & \multicolumn{2}{l}{$(13,1)(5,2)(3,3)(3,4)$} & reparam-style & $4.4\times10^{-15}$ \\
\bottomrule
\end{tabular}
\caption{Elementwise agreement between the RAGC axial operator and
\texttt{conv1d} in FP64. Block~(d) confirms the finite-axis observation
following Prop.~1: taps at
$|\delta|\!\ge\!N$ are unreachable on a zero-padded length-$N$ signal, so a
$(2N{-}1)$-row table spans the entire space of 1D convolutions on that signal
and over-long kernels lose nothing when truncated. Block~(e) converts a merged
multi-branch dilated kernel of the kind produced by structural
reparameterization. The same grid is re-run without PyTorch by
\texttt{tests/\allowbreak verify\_toeplitz\_numpy.py} in the original research archive, which rebuilds
the block-Toeplitz lift from the index arithmetic alone and compares it
against an independent explicit-sum grouped convolution; that check reports a
largest error of $1.4\times10^{-15}$ over the $21$ cases of that
superset of the printed grid, the same order as
the entries above. The two checks are not expected to agree cell by cell, and a
superset can report the smaller maximum: the NumPy reference is an explicit
summation rather than \texttt{conv1d}, so the accumulation order---and with it
the round-off path---differs, which is why its bound falls below the
$7.1\times10^{-15}$ of the grid printed here.}
\label{tab:equiv}
\end{table}

Two implementation details matter and are easy to get wrong. First, Eq.~(5)
of the main paper is a \emph{true} convolution (tap index $j{-}\delta$)
whereas \texttt{conv1d} computes a correlation, so the tap axis must be
flipped. Second, the explicit residual contributes a unit tap at $\delta{=}0$
on the diagonal channel, so a converted kernel must have $1$ subtracted from
its centre diagonal entries. With both accounted for, agreement is at the
level of FP64 round-off.

\paragraph{Scope of the equivalence.} Conversion applies to channel-preserving, stride-one, same-zero-padded grouped 1D convolution on each axis, with bias handled separately at the corresponding pass. For a channel pair $(i,o)$ of a group, let $u_{mi}$ and $v_{om}$ denote width and height filters including the residual identity taps. The effective 2D kernel is
\[
K_{oi}(\Delta h,\Delta w)
=\sum_{m=1}^{k} v_{om}(\Delta h)\,u_{mi}(\Delta w).
\]
It has spatial rank at most $k$, and at most one for a depthwise group. Thus two full-axis passes can cover the entire grid while restricting a single linear block's spatial expressivity. A DW $3{\times}3$ filter can add non-separable local structure. The layout experiments in Sec.~H.1 do not isolate that mechanism.

%==========================================================================
\subsection{Resolution-Independent Sampling}
\label{sec:app_sampling}
\begin{figure*}[!t]
\centering
\includegraphics[width=0.98\textwidth]{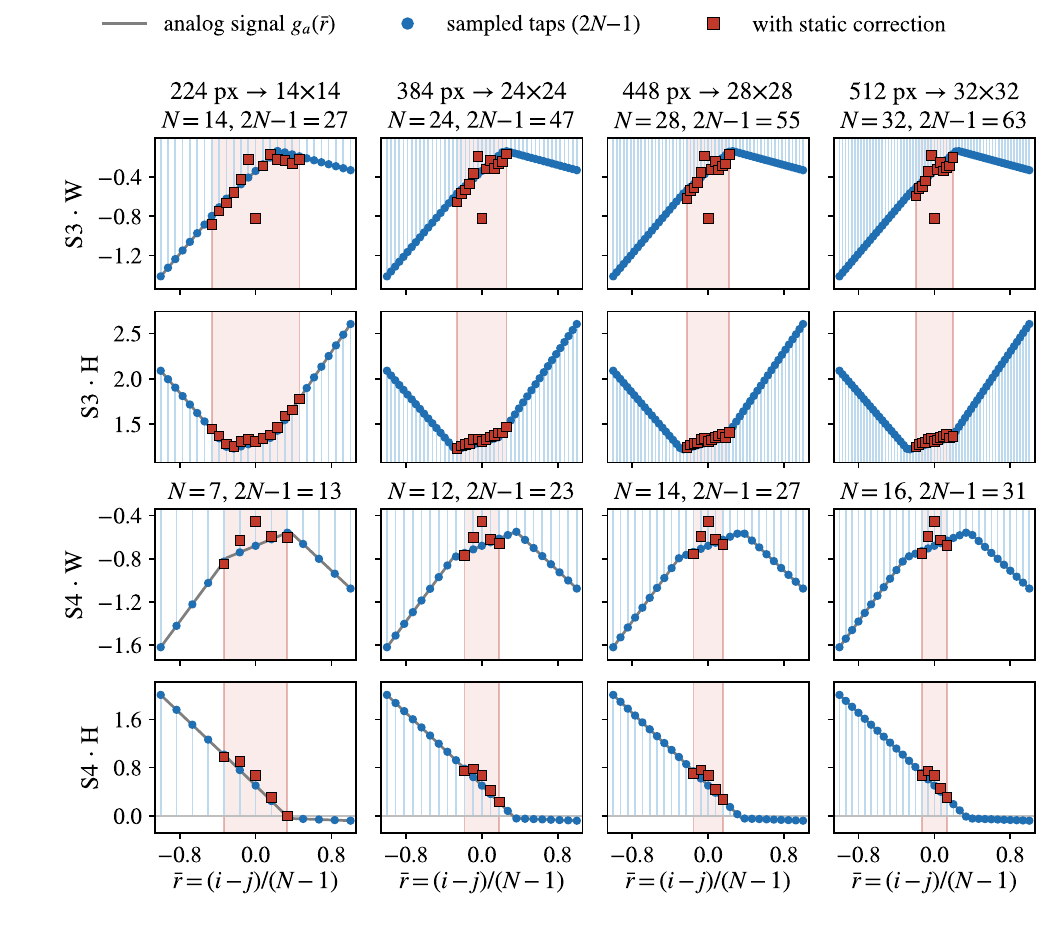}
\caption{The learned coordinate MLP is one fixed continuous
signal, sampled at increasing density as input resolution grows
(trained RAGC-T model; Stage~3 top two rows, Stage~4 bottom two; columns:
$224/384/448/512$\,px input. $N$ is the axis length of the feature map at
that size and $2N{-}1$ the resulting number of tap-table rows: Stage~3 has
$N\!=\!14/24/28/32$ and Stage~4 $N\!=\!7/12/14/16$). Gray: the analog signal
$g_a(\bar r)$ on a dense grid, identical
across every column in its row. Blue: the $2N{-}1$ discrete offsets
actually consumed at that resolution (Eqs.~1--2, main paper). Red: the same
values after the static-table addition of Eq.~2, non-zero only on the
central $\Ls^{(s)}$ rows. This is the mechanism behind cross-resolution
generalization (Table~2, main paper): higher resolution changes only the
sampling density of an already-trained function.}
\label{fig:sampling_grid}
\end{figure*}
%==========================================================================

Figure~\ref{fig:sampling_grid} supplies the empirical counterpart to the
sampling-frequency argument of Sec.~3.4 (main paper): loaded directly from
the trained RAGC-T model's coordinate MLPs $g_h,g_w$, it plots each
MLP's output as a single, fixed function of the normalized offset
$\bar r\!\in\![-1,1]$ (the definition preceding Eq.~1, main paper), then
re-samples that \emph{same}
function at the discrete offsets used by four different input sizes
($224/384/448/512$\,px). The gray analog curve is pixel-identical across
every column in a row---it is the same trained MLP, evaluated on a dense
grid purely for visualization---while the blue dots (the actual
$2N\!-\!1$ table entries used by the forward pass at that size) simply
grow denser as $N$ grows with resolution; no weight is resized,
interpolated, or retrained between columns. The red squares show the
central $\Ls^{(s)}$ rows after the static-table addition of Eq.~2, with
the pronounced spike at $\bar r\!=\!0$ the same static correction verified
structurally in Fig.~\ref{fig:toeplitz}. Values are plotted \emph{before}
the $1/(kN)$ magnitude normalization of Lemma~1, since normalizing would
rescale the same $\bar r$ differently in each column purely from the
$N$-dependent denominator, visually contradicting the identical-function
claim the figure exists to demonstrate. Rows~1--2 show Stage~3 (axis length $N\!=\!14/24/28/32$, tap table
$2N{-}1\!=\!27/47/55/63$) and rows~3--4 Stage~4 ($N\!=\!7/12/14/16$ at
stride~32, tap table $2N{-}1\!=\!13/23/27/31$), each split into the separately
trained $W$- and $H$-axis MLPs $g_w,g_h$, which---despite seeing the same
normalized coordinate input on a square feature map---learn visibly
different curves, confirming the two axes are not weight-tied.

%==========================================================================
\subsection{Reference Implementation and the RAGC\,/\,DW-$3{\times}3$ Interleaving}
\label{sec:app_impl}
\begin{algorithm}[!tb]
\caption{Network forward: per-stage geometry and block interleaving}
\label{alg:net}
\raggedright  % narrow algorithm column: no justification stretch
\begin{algorithmic}[1]
\REQUIRE image $\mathbf{X}$; per-stage lists $\texttt{ks}[s]$ from
Table~\ref{tab:spec}; $k_s\!=\!2^{s-1}$
\FOR{$s=1$ \TO $4$}
  \STATE $\mathbf{X}\leftarrow \mathrm{Downsample}_s(\mathbf{X})$;\;
         $(B,C,H,W)\leftarrow\mathrm{shape}(\mathbf{X})$
  \STATE \COMMENT{--- C1 geometry: once per stage, shared by all its blocks ---}
  \IF{$H=W$}
    \STATE $\bar{\mathbf{r}}\leftarrow(-(H{-}1),\dots,H{-}1)/(H{-}1)$;\;
           $\Pi[i,j]\leftarrow(j{-}i)+(H{-}1)$
    \STATE $\mathrm{params}\leftarrow\{\bar{\mathbf{r}},\,\mathrm{flatten}(\Pi)\}$
           \hfill$\rhd$ one table, both axes
  \ELSE
    \STATE build $\bar{\mathbf{r}}_H,\Pi_H$ and $\bar{\mathbf{r}}_W,\Pi_W$
           separately
  \ENDIF
  \FOR{$j=1$ \TO $\mathrm{depth}_s$}
    \IF{$\texttt{ks}[s][j]=13$}
      \STATE $\mathcal{O}\leftarrow\textsc{RAGC}(\cdot,\mathrm{params})$
             \hfill$\rhd$ \Gblk: Alg.~\ref{alg:op}
    \ELSE
      \STATE $\mathcal{O}\leftarrow\textsc{DWConv}_{3\times3}$
             \hfill$\rhd$ \Dblk
    \ENDIF
    \STATE $\mathbf{X}\leftarrow\mathbf{X}+\mathrm{DropPath}\big(\gamma\odot
           \mathrm{FFN}(\mathrm{SE}(\mathrm{BN}(\mathcal{O}(\mathbf{X}))))\big)$
  \ENDFOR
\ENDFOR
\RETURN $\mathrm{Head}(\mathrm{LN}(\mathrm{GAP}(\mathbf{X})))$
\end{algorithmic}
\end{algorithm}
\begin{algorithm}[!tb]
\caption{Dense RAGC forward on a square map ($\Ls\!=\!\Ls^{(s)}$)}
\label{alg:op}
\raggedright  % narrow algorithm column: no justification stretch
\begin{algorithmic}[1]
\REQUIRE $\mathbf{X}\!\in\!\mathbb{R}^{B\times C\times N\times N}$;
$\bar{\mathbf{r}},\Pi$ from Alg.~\ref{alg:net}; $k$, $G\!=\!C/k$
\STATE $\mathbf{T}\leftarrow[\,g_h(\bar{\mathbf{r}})\;\|\;g_w(\bar{\mathbf{r}})\,]$
       \hfill$\rhd(2N{-}1)\times 2Ck$
\STATE $\mathbf{T}\leftarrow\mathbf{T}/(kN)$
       \hfill$\rhd$ Lemma~1 (main paper)
\STATE $\mathbf{T}[\,(N{-}1)\pm\tfrac{\Ls-1}{2}\,]
        \mathrel{+}=[\,\mathbf{S}_h\;\|\;\mathbf{S}_w\,]$
       \hfill$\rhd$ Eq.~\eqref{eq:staticrows}
\STATE $\mathbf{U}\leftarrow
        \mathrm{index\_select}(\mathbf{T}^{\!\top},\Pi)$;\;
        reshape to $(2,G,k,k,N,N)$
\STATE $\mathbf{M}_h,\mathbf{M}_w\leftarrow
       \mathrm{transpose}(\mathbf{U},-3,-2)$ reshaped to $(2,G,kN,kN)$
       \hfill$\rhd$ one gather, both axes
\STATE split $C=Gk$ and permute to $(G,B,N,k,N)$
\STATE $\mathbf{X}\leftarrow\mathrm{reshape}(\mathbf{X},(G,BN,kN))$
\STATE $\mathbf{X}\leftarrow\mathbf{X}\mathbf{M}_w+\mathbf{X}$
       \hfill$\rhd$ width pass
\STATE $\mathbf{X}\leftarrow\mathrm{reshape}(\mathbf{X},(G,B,N,k,N))$
\STATE $\mathbf{X}\leftarrow\mathrm{reshape}\big(\mathrm{transpose}(
        \mathbf{X},-3,-1),(G,BN,kN)\big)$
\STATE $\mathbf{X}\leftarrow\mathbf{X}\mathbf{M}_h+\mathbf{X}$
       \hfill$\rhd$ height pass
\RETURN inverse reshape to $(B,C,N,N)$
\end{algorithmic}
\end{algorithm}
\begin{table}[!tb]
\centering
\footnotesize
\setlength{\tabcolsep}{2.657pt}
\begin{tabular}{lrrrrrr}
\toprule
Model & \Gblk & C1 & C2 total & C3 total & C3/blk & 4-key bound$^{\ast}$ \\
 & blks & KiB & MiB & MiB & MiB & MiB \\
\midrule
\multicolumn{7}{l}{\emph{(a) $224^2$ input, FP32}}\\
RAGC-P & 6 & 33.3 & 1.23 & 9.2 & 1.53 & 36.9 \\
RAGC-N & 7 & 33.3 & 1.80 & 13.4 & 1.91 & 53.7 \\
\dep RAGC-T & 15 & 33.3 & 3.83 & 28.7 & 1.91 & 115.0 \\
RAGC-S & 15 & 33.3 & 4.58 & 34.5 & 2.30 & 137.9 \\
\midrule
\multicolumn{7}{l}{\emph{(b) $512^2$ input, FP32}}\\
RAGC-P & 6 & 171.9 & 2.99 & 48.2 & 8.00 & 192.7 \\
RAGC-N & 7 & 171.9 & 4.31 & 70.2 & 10.00 & 280.7 \\
\dep RAGC-T & 15 & 171.9 & 9.06 & 150.2 & 10.00 & 600.7 \\
RAGC-S & 15 & 171.9 & 10.84 & 180.2 & 12.00 & 720.7 \\
\bottomrule
\end{tabular}
\captionsetup{justification=appflex}
\caption{Cache footprint of the three levels, computed exactly from the
tensor shapes by \texttt{tools/\allowbreak cache\_footprint.py}. C1 holds one shared
geometry object per stage ($2N{-}1$ coordinates and $N^2$ int64 gather
indices), independent of depth and width; C2 holds two $(2N{-}1)\times C_sk_s$
tap tables per RAGC block; C3 holds two $(C_s/k_s)\times k_sN_s\times k_sN_s$
block-Toeplitz matrices per RAGC block, i.e.\ $2C_sk_sN_s^2$ entries. C2 total
is C1 plus the C2 tables; C3 total is C1 plus the C3 matrices. ``C3/blk'' is
the matrix payload of one RAGC block, which is stage-invariant by construction
(Table~\ref{tab:stagehyper}). $^{\ast}$The four-key bound assumes every resident
key has spatial dimensions no larger than the panel's input; arbitrary mixed
resolutions must be summed individually. FP16 and BF16 halve the C2/C3
floating-point payloads, while C1 retains int64 gather indices. Deployed
configuration shaded.}
\label{tab:cachemem}
\end{table}
%==========================================================================

The public implementation in \texttt{models/\allowbreak ragc.py} uses
the schedules in Table~\ref{tab:spec}. The released RAGC-T backbone for
MMSegmentation and MMDetection uses the same spatial mixer as the
classifier, with Stage-4 static support $\Ls^{(4)}{=}3$ in place of $5$.
The two tasks have separate framework wrappers.

\begingroup\setlength{\rightskip}{0pt plus 8.5pt}
\paragraph{Interleaving.} Each entry of a stage schedule in
\texttt{MODEL\_SPECS} selects the spatial operator in Eq.~\eqref{eq:block}.
The tag $13$ selects a full-axis RAGC block (\Gblk), and $3$ selects a
depthwise $3{\times}3$ convolution (\Dblk). For example, Tiny uses
$(13,3,13)$ in Stage~1 and repeats $(13,3)$ nine times in Stage~3.
The runtime kernel length follows the spatial dimensions. Both block
types share the same SE and GRN-FFN structure, BatchNorm
layers, layer scale, stochastic depth and outer residual.

\endgroup
\paragraph{Shared geometry.}
After downsampling, each stage in Algorithm~\ref{alg:net} obtains the
normalized offset vector $\bar{\mathbf{r}}_N$ and flattened Toeplitz index
map $\Pi_N$ for the current resolution. All blocks in that stage share this
C1 geometry. For each axis length, the stage stores $2N{-}1$ coordinates
and $N^2$ indices. On square maps, both axes share one set of coordinates
and indices. These tensors are independent of the weights and can be
reused across training steps.

\paragraph{Dense execution.} Algorithm~\ref{alg:op} shows the square-map
computation with explicit residuals. We detail the implementation below.

\emph{(i) Fixed hidden width.} The two MLPs are constructed as
$\texttt{Linear}(1,2R_s{-}1)\to\texttt{ReLU}\to\texttt{Linear}(2R_s{-}1,C k_s)$
with a bias on the first layer only. The hidden width uses the
\emph{reference} resolution $R_s$ of Table~\ref{tab:stagehyper}, not the
runtime $N$, so the parameter tensor is fixed at construction and the same
module evaluates at any resolution---this is the mechanism behind
Sec.~\ref{sec:app_sampling}, and it is why no weight is resized when the input
grows.

\emph{(ii) The static-row index range.} The static table is added to the rows
of the full-support table that correspond to offsets
$|\delta|\!\le\!(\Ls^{(s)}{-}1)/2$. Since row $t$ carries offset
$\delta\!=\!t-(N{-}1)$, the affected rows are the closed integer interval
\begin{equation}
\Big[\,(N{-}1)-\tfrac{\Ls^{(s)}-1}{2}\;,\;\;(N{-}1)+\tfrac{\Ls^{(s)}-1}{2}\,\Big],
\label{eq:staticrows}
\end{equation}
i.e.\ \texttt{[N-7:N+6]} for $\Ls{=}13$, \texttt{[N-3:N+2]} for $\Ls{=}5$ and
\texttt{[N-2:N+1]} for $\Ls{=}3$ in half-open Python slice notation. The
local branch covers the entire table when $\Ls{=}13$ and $N{=}7$.
The shorter Stage-4 support keeps the correction local (Table~4 of the
main paper). On a shorter axis, the code keeps only offsets with
$|\delta|\le N{-}1$ and aligns the two center rows.

\emph{(iii) Joint gather on square maps.} For $H=W$, the dense
implementation can gather both tables with one \texttt{index\_select}
using the shared $\Pi_N$. Algorithm~\ref{alg:op} concatenates the two
MLP outputs before scaling and adding the local tables. The released
backbone performs these elementwise operations separately and stacks
the tables before the same gather. For $H\ne W$, the dense path gathers
the two axes separately. The Triton implementation (\emph{Fused}) in
Sec.~\ref{sec:model_deployment} works on both square and rectangular
maps. It forms tiles directly from taps and skips the full matrix gather
in either case.

\begingroup\setlength{\rightskip}{0pt plus 0.5pt}
\emph{(iv) Dense matrix layout.} The flattened index map
$\Pi_N[i,j]=(j-i)+(N-1)$ selects rows along the offset dimension.
For each axis the gathered tensor has shape $(G,k,k,N,N)$. Swapping
the third and fourth dimensions and reshaping to $(G,kN,kN)$ puts input
channel and position on the row axis, and output channel and position
on the column axis, as in Eq.~(3) of the main paper.

\endgroup
\paragraph{Residuals at inference.} Equation~(4) of the main paper and
Algorithm~\ref{alg:op} write each pass as $\mathbf{X}_a\mathbf{M}_a+
\mathbf{X}_a$. The public C3 path caches $\mathbf{M}_a+\mathbf{I}$.
Fused obtains the same map by adding one at offset zero for every diagonal
channel pair in its compact table. Each path thus applies the residual
once. The two forms are algebraically equivalent and can differ by
floating-point rounding.

\paragraph{Training cache level.} All training runs in Table~1 of the
main paper and Sec.~\ref{sec:app_dw13} use C1. Each block recomputes
both MLP outputs and gathers its matrices on every forward pass. This
preserves gradients through the learned weights. During training the code
rejects C2, C3 and Fused, which require frozen parameters. At inference,
\texttt{set\_inference\_method} selects the implementation. C2 reuses
the combined tables, C3 the expanded matrices and Fused the compact
tables with the residual folded in. A separate dispatch option selects
Eager or Graph for the benchmarks (Sec.~\ref{sec:model_deployment}).

\paragraph{Cache footprint.} The cached tensors have shapes fixed by the
architecture and the input size, so their size is exact arithmetic rather than
a measurement, and Table~\ref{tab:cachemem} gives it for every variant. The
C2 and C3 columns report the total active cache at one key: C1 geometry plus,
respectively, the generated tap tables or materialized Toeplitz matrices.
Because $C_sk_sN_s^2$ is stage-invariant, the C3 matrix payload is the same
$1.91$\,MiB in every one of RAGC-T's $15$ RAGC blocks. Including C1 geometry,
the C3 totals are $28.743$\,MiB at $224^2$ and $150.168$\,MiB at $512^2$ in
FP32; the corresponding C2 totals are $3.825$ and $9.058$\,MiB. The table
rounds these totals for readability.

Each least-recently-used cache holds up to four entries. Geometry depends
on shape, device and coordinate precision. The weight caches also track
operand precision, and a parameter change invalidates cached weights. The final
column is therefore a conditional four-entry bound, not a resolution-independent
worst case: it applies only when every resident key has spatial dimensions no
larger than the input size printed in that panel. For an arbitrary set of
resident shapes, the exact bound is the sum of their individually computed
cache sizes. The original research archive computes these totals with
\texttt{tools/\allowbreak cache\_footprint.py}. The public model benchmark reports
the weight payload alone, excluding geometry.
These are cache sizes, not whole-model peak memory; the latter is measured in
Sec.~\ref{sec:app_e2e}.

\paragraph{Interleaving global and local blocks.} The global block factorizes along width and height (Sec.~\ref{sec:app_equiv}). The default Tiny schedule reaches 49.3 mIoU, and replacing all DW $3{\times}3$ positions with RAGC gives 48.1. Section~H.1 varies only Stage~1 to examine this trade-off at intermediate replacement counts. The results support the mixed layout empirically. The role of non-separable local structure remains a possible explanation.

%==========================================================================
\subsection{Training Configurations}
\label{sec:app_train}
\begin{table*}[!t]
\centering
\footnotesize
\setlength{\tabcolsep}{2.2pt}
\begin{minipage}[t]{0.482\textwidth}
\renewcommand{\arraystretch}{1.01}
\begin{tabular*}{\linewidth}[t]{@{\extracolsep{\fill}}lcccc@{}}
\toprule
\multicolumn{5}{@{}l}{\emph{(a) ImageNet-1K classification, $8{\times}$A800, FP32}}\\
\midrule
Setting & P & N & T & S \\
Input resolution & \multicolumn{4}{c}{$224{\times}224$} \\
Images resident per step & \multicolumn{4}{c}{$1024$ \;($8\times128$)} \\
Gradient accumulation & \multicolumn{4}{c}{$4$} \\
Optimizer batch & \multicolumn{4}{c}{$4096$} \\
Epochs & \multicolumn{4}{c}{300} \\
Warmup epochs & \multicolumn{4}{c}{5} \\
Optimizer & \multicolumn{4}{c}{AdamW} \\
Peak learning rate & \multicolumn{4}{c}{$4\!\times\!10^{-3}$} \\
LR schedule & \multicolumn{4}{c}{cosine decay} \\
Weight decay & \multicolumn{4}{c}{$0.05$} \\
Label smoothing & \multicolumn{4}{c}{$0.1$} \\
Random erasing & \multicolumn{4}{c}{$0.25$} \\
RandAugment & \multicolumn{4}{c}{\texttt{rand-m9-mstd0.5-inc1}} \\
Model EMA & \multicolumn{4}{c}{enabled} \\
Layer-scale init & \multicolumn{4}{c}{$1\!\times\!10^{-6}$} \\
Mixup $\alpha$ & 0.3 & 0.5 & 0.8 & 0.8 \\
CutMix $\alpha$ & 0.3 & 0.5 & 1.0 & 1.0 \\
Stochastic depth & 0.1 & 0.1 & 0.2 & 0.4 \\
\bottomrule
\end{tabular*}
\end{minipage}\hfill%
\begin{minipage}[t]{0.482\textwidth}
\renewcommand{\arraystretch}{1.122}
\begin{tabular*}{\linewidth}[t]{@{\extracolsep{\fill}}lc@{}}
\toprule
\multicolumn{2}{@{}l}{\emph{(b) ADE20K semantic segmentation}}\\
\midrule
Framework & \multicolumn{1}{c}{MMSegmentation, UPerNet} \\
Crop size & \multicolumn{1}{c}{$512{\times}512$} \\
Iterations & \multicolumn{1}{c}{160k} \\
Batch size & \multicolumn{1}{c}{16} \\
Optimizer & \multicolumn{1}{c}{AdamW, lr $1\!\times\!10^{-4}$} \\
LR schedule & \multicolumn{1}{c}{polynomial, power $1.0$} \\
Static support $\Ls^{(4)}$ & \multicolumn{1}{c}{$3$} \\
Initialization & \multicolumn{1}{c}{ImageNet-1K weights} \\
\midrule
\multicolumn{2}{@{}l}{\emph{(c) COCO object detection and instance segmentation}}\\
\midrule
Framework & \multicolumn{1}{c}{MMDetection, Cascade Mask R-CNN} \\
Schedule & \multicolumn{1}{c}{$3\times$ (36 epochs)} \\
Batch size & \multicolumn{1}{c}{16} \\
Optimizer & \multicolumn{1}{c}{AdamW, lr $1\!\times\!10^{-4}$} \\
Image scales & \multicolumn{1}{c}{short side 480--800, long $\le\!1333$} \\
Static support $\Ls^{(4)}$ & \multicolumn{1}{c}{$3$} \\
Initialization & \multicolumn{1}{c}{ImageNet-1K weights} \\
\bottomrule
\end{tabular*}
\end{minipage}
\caption{Training configurations for all reported experiments. The
ImageNet-1K hyperparameters and effective optimizer batch follow the public
UniRepLKNet configuration for the matching variant
\citep{appendix_ding2024unireplknet} and are held fixed across operators. The only
RAGC-specific entry is the Stage-4 static support
$\Ls^{(4)}$: $5$ for classification, $3$ for both dense-prediction tasks.
Panel~(a) distinguishes the resident batch ($1024=8\times128$), which governs
the memory and epoch-time measurements, from the optimizer batch ($4096$)
obtained by four-step gradient accumulation. Mixup, CutMix and stochastic depth are
the only settings that vary with model scale.}
\label{tab:train}
\end{table*}
%==========================================================================

% ==========================================================================
% Values below are the shared UniRepLKNet-family ImageNet-1K recipe used for
% every controlled model in this paper.
%
% ==========================================================================

Table~\ref{tab:train} specifies the reported training protocols. The
ImageNet-1K hyperparameters and effective optimizer batch follow the public
UniRepLKNet recipe \citep{appendix_ding2024unireplknet}; the distributed execution used
eight A800 GPUs as recorded in panel~(a). No RAGC-specific recipe search was
performed. All operators in Table~4 (main paper) and
Sec.~\ref{sec:app_dw13} use the same settings.

\paragraph{What is measured under which recipe.} Classification uses
panel~(a), ADE20K panel~(b), COCO panel~(c). The cross-resolution sweep of
Table~2 (main paper) trains once under panel~(a) and only \emph{evaluates} at
the larger sizes---no fine-tuning, no parameter resampling. The efficiency
columns of Table~1 (main paper) and Table~\ref{tab:dw13} are wall-clock and
peak-memory measurements of panel~(a) itself, not of a proxy: same GPUs, batch
and precision, BatchNorm unfused, C1 caching only
(Sec.~\ref{sec:app_impl}).

\paragraph{Seeds and repetition.} Dagger-marked rows of Table~4 (main paper)
give mean and sample SD over three seeds for top-1 and mIoU. Unmarked
ablations and Table~1 report one run per setting. Both host backends share
one accuracy result per size (Sec.~\ref{sec:app_planned}).

%==========================================================================
\section{Design and Accuracy Controls}
\subsection{Extended Ablations}
\label{sec:app_ablation}
\begin{table*}[!t]
\centering
\footnotesize
\setlength{\tabcolsep}{3pt}
\begin{tabular*}{\linewidth}{@{\extracolsep{\fill}}llcc@{}}
\toprule
\textbf{Category} & \textbf{Configuration} & \textbf{Top-1} & \textbf{mIoU} \\
\midrule
\textit{Full model}$^{\dagger}$ & RAGC-T ($\Ls^{(4)}{=}5/3$, cls/seg) &
83.4\pmsd{0.03} & 49.3\pmsd{0.05} \\
\midrule
\textit{Coord.\ encoding} & logarithmic \citep{appendix_liu2022swin} &
83.3 & 48.0 \\
\midrule
\textit{Block design}$^{\dagger}$ & all RAGC (no $3{\times}3$ DW) &
83.1\pmsd{0.04} & 48.1\pmsd{0.06} \\
\midrule
\multirow{2}{*}{\textit{Static support}} & uniform $\Ls{=}3$ & 83.3 & 48.4 \\
 & uniform $\Ls{=}5$ & 83.2 & 48.3 \\
\multirow{2}{*}{(directed swaps)} & $\Ls^{(4)}{=}5$ for both tasks & 83.4 & 48.5 \\
 & $\Ls^{(4)}{=}3$ for both tasks & 83.2 & 49.3 \\
\midrule
\textit{Mixing order} ($\Ls^{(4)}{=}3$ both) & parallel $W{+}H$ (vs.\ sequential; matched to row above) & 83.1 & 48.2 \\
\midrule
\multirow{2}{*}{\textit{Grouping schedule}} & $k{=}[1,2,4,4]$, $\Ls^{(4)}{=}5$ & 83.3 & 48.5 \\
 & $k{=}[1,2,4,4]$, $\Ls^{(4)}{=}3$ & 83.2 & 48.9 \\
\bottomrule
\end{tabular*}
\caption{Extended ablations on RAGC-T. We report ImageNet-1K top-1 at
$224^2$ and ADE20K mIoU with $512^2$ training and arbitrary-size evaluation.
The two rows marked $^{\dagger}$ (full model and all RAGC) report the mean
$\pm$ sample SD over three seeds, as in Table~4 of the main paper.
All other rows report single runs. The mixing-order ablation compares
parallel $W$/$H$ composition with sequential mixing (Eq.~4, main paper)
in the row directly above it, with $\Ls^{(4)}{=}3$ for both tasks.}
\label{tab:ablation_ext}
\end{table*}
%==========================================================================

Table~\ref{tab:ablation_ext} completes the ablation of the main paper
with the rows summarized there in prose: the coordinate-encoding and
block-design alternatives, the uniform static supports $\Ls{=}3$ and
$\Ls{=}5$, the two
directed static-support swaps that validate the task-conditional rule in
both directions, a sequential-vs-parallel composition test, and the
intermediate grouping schedule $k=[1,2,4,4]$
under both Stage-4 supports. Note also how the ``static-only'' row of
the main paper's ablation should be read: with the dynamic branch deleted the
operator reduces by Proposition~2 (main paper) to a \emph{separable
convolution of support exactly $\Ls$}, and that row uses $\Ls{=}13$ in all
four stages, so it measures how much of RAGC's dense global mixing a plain
large kernel recovers---83.3\%/48.4, i.e.\ 0.1\% top-1 and 0.9 mIoU below the
full model. It is distinct from the main paper's ``uniform $\Ls{=}13$ in all
stages'' row (83.3\%/48.5), which \emph{keeps} the coordinate MLP and only
removes the task-conditional Stage-4 rule. The task-conditional rule also improves segmentation under the intermediate grouping schedule ($48.9$ versus $48.5$ mIoU). Removing every interleaved DW $3{\times}3$ block gives 83.1 top-1 and 48.1 mIoU, respectively 0.3 and 1.2 points below the default model. Section~H.1 compares the MLP against a cubic global table while keeping the same local branch and support.

\paragraph{Sequential vs.\ parallel $W$/$H$ composition.} Eq.~4 and
Algorithm~1 (main paper) apply the two axis mixings \emph{sequentially}:
width mixing first, and height mixing on \emph{its} output,
$\mathbf{Y}=(\mathbf{I}+\mathbf{M}_h)^{\top}\mathbf{Z}(\mathbf{I}+\mathbf{M}_w)$.
This is compared with the natural alternative of computing both
mixings from the same block input and summing them,
$\mathbf{Y}=\mathbf{Z}+\mathbf{Z}\mathbf{M}_w+\mathbf{M}_h^{\top}\mathbf{Z}$
(``parallel''), leaving every other hyperparameter---including the
dense-prediction Stage-4 support $\Ls^{(4)}{=}3$, applied here to both
tasks so the comparison isolates composition order alone---unchanged.
The parallel variant reaches 83.1\% top-1 and 48.2 mIoU, a small drop in
classification but a $1.1$-mIoU drop in segmentation relative to the
matched sequential baseline (row above, 83.2\%/49.3). This asymmetry is
exactly what the product structure in Eq.~4 (main paper) predicts: its
full-$H{\times}W$ receptive field relies on the sequential form,
under which every output position's Jacobian factors through both
$\mathbf{I}{+}\mathbf{M}_h$ and $\mathbf{I}{+}\mathbf{M}_w$ jointly. The
parallel sum instead makes position $(i,j)$'s output depend only on row
$i$ (through $\mathbf{M}_w$) or column $j$ (through $\mathbf{M}_h$)
individually---a cross-shaped, $O(H{+}W)$ field rather than the full
$H{\times}W$ grid after one block. Classification's global average pool
at the head can partially compensate for this weaker per-block field
over the network's depth, but dense per-pixel prediction, which reads
intermediate feature maps more directly, is hurt more, matching the
larger mIoU drop.

%==========================================================================
\subsection{Coordinate Generation vs.\ a Learned Table with Test-Time
Interpolation}
\label{sec:app_interp}
\begin{table*}[!t]
\centering
\footnotesize
\setlength{\tabcolsep}{15.33pt}
\begin{tabular}{llccccccc}
\toprule
Rule & Metric & $224^2$ & $256^2$ & $320^2$ & $384^2$ & $448^2$ & $512^2$ &
$560^2$ \\
\midrule
\multirow{2}{*}{nearest}
 & Top-1  & 83.07 & 82.84 & 83.57 & 83.45 & 82.93 & 82.09 & 81.04 \\
 & Top-5  & 96.36 & 96.36 & 96.67 & 96.69 & 96.49 & 96.10 & 95.63 \\
\midrule
\multirow{2}{*}{linear}
 & Top-1  & 83.07 & 83.38 & 83.76 & 83.50 & 82.89 & 82.13 & 81.26 \\
 & Top-5  & 96.36 & 96.58 & 96.77 & 96.71 & 96.46 & 96.07 & 95.68 \\
\midrule
\multirow{2}{*}{cubic}
 & Top-1  & 83.07 & 83.35 & 83.75 & 83.53 & 82.92 & 82.17 & 81.24 \\
 & Top-5  & 96.36 & 96.59 & 96.77 & 96.72 & 96.45 & 96.07 & 95.66 \\
\midrule
\dep & Top-1  & 83.37 & 83.65 & 84.01 & 83.82 & 83.42 & 82.68 & 81.83 \\
\dep & Top-5  & 96.48 & 96.68 & 96.92 & 96.89 & 96.73 & 96.46 & 96.06 \\
\dep & $\Delta$ Top-1 & $+0.30$ & $+0.30$ & $+0.26$ & $+0.29$ &
$+0.50$ & $+0.51$ & $+0.59$ \\
\dep \multirow{-4}{*}{RAGC-T} & $\Delta$ Top-5 & $+0.12$ & $+0.09$ & $+0.15$ & $+0.17$ &
$+0.28$ & $+0.39$ & $+0.40$ \\
\bottomrule
\end{tabular}
\caption{Learned full-length table with test-time interpolation, Tiny scale,
trained at $224^2$ and evaluated without fine-tuning. The coordinate MLP is
deleted, the separate static table is removed, and the $2N{-}1$ offsets are
learned directly. The ImageNet blocks share one checkpoint and differ only in
the resampling rule. The $224^2$ column is identical because source and target
lengths coincide there, so resampling is the identity---an implementation
check rather than a result. ADE20K mIoU is 47.4/47.5/47.9 for
nearest/linear/cubic, against $49.3$ for RAGC-T. The shaded block is the
RAGC-T generalization curve itself, reproduced from
Table~\ref{tab:genscale} so that the control and the operator can be read
against each other at every resolution, followed by the two differences it
forms with the strongest rule (cubic). Top-1 and Top-5 are the two metrics
carried for both the control and RAGC-T; the remaining metrics of the sweep
are stated in the text rather than tabulated, exactly as in
Table~\ref{tab:genscale}, so that no column is printed for one arm and left
blank for the other. RAGC-T leads at every resolution on both metrics, and
both margins widen above $448^2$.}
\label{tab:interp}
\end{table*}
%==========================================================================

The most direct alternative to generating taps from coordinates is to learn
the $2N{-}1$ offsets \emph{directly} at the training resolution and resample
the table at test time. This control matters because it separates two claims
that the main comparison against fixed large kernels leaves entangled: that a
\emph{full-axis} support transfers across resolution, and that generating it
from a coordinate MLP is advantageous. Accordingly, the control trains a
Tiny model in which the coordinate MLP is deleted and
$\mathbf{B}_a\!\in\!\mathbb{R}^{(2N-1)\times Ck}$ is a free parameter
initialized and trained at $224^2$. In this control the single learned table
replaces both the coordinate-MLP output and the separate static table; the
grouping schedule $k{=}[1,2,4,8]$, $1/(kN)$ magnitude normalization, block
layout, optimizer and schedule are unchanged. At evaluation resolution $N'$
the table is resampled from $2N{-}1$ to $2N'{-}1$ rows along the offset axis.

\paragraph{What is and is not interpolated.} The resampling acts on the
offset axis of the table only; it is one-dimensional, applied
per-table-channel, and is \emph{not} a two-dimensional interpolation of a
kernel image. All table lengths are odd, so \texttt{align\_corners=True} maps
the centre offset to the centre offset exactly and the zero-offset tap is
preserved under every rule. Three rules are evaluated: nearest-neighbour, linear,
and cubic-convolution interpolation. At $224^2$ the source and target lengths
coincide, so all three reduce to the identity---which is why the $224^2$ column
of Table~\ref{tab:interp} is bit-identical across the three modes. This
agreement is an implementation check, not an experimental result.

\paragraph{Results.} Table~\ref{tab:interp} gives the full sweep. Three
observations. First, the baseline is strong: it reproduces the qualitative
signature observed for RAGC---accuracy \emph{rising} above the training
resolution, peaking at $320^2$, and degrading gently rather than collapsing,
retaining $81.2\%$ at $560^2$ where the fixed-kernel host falls to $72.4\%$.
The cross-resolution behaviour is therefore attributable in the main to the
full-length support together with the magnitude bound of Lemma~1 (main
paper) rather than specifically to coordinate generation; this control, not
Table~2 of the main paper, is what separates the two.

Second, the complete RAGC parameterization remains better at equal deployed
operator cost. RAGC-T leads the cubic control by $0.30$ at the training
resolution and by $0.59$ at $560^2$. On ADE20K the best table result is
$47.9$ mIoU with cubic interpolation, against $49.3$ for RAGC-T. Because the
control removes both coordinate generation and the explicit local table, this
$1.4$-mIoU gap supports their combined parameterization; it does not isolate
the MLP alone.

Third, classification is only weakly sensitive to the resampling rule: cubic
and linear agree within $0.04$ top-1 at every resolution, while nearest falls
up to $0.54$ below the better of the two ($82.84$ against linear's $83.38$ at
$256^2$) and is marginally \emph{above} both at $448^2$ ($82.93$ against
$82.89$/$82.92$). Dense prediction separates them more clearly:
nearest, linear and cubic obtain 47.4, 47.5 and 47.9 mIoU, respectively.
Accordingly, cubic is used as the strongest learned-table control.

\paragraph{Scope.} The ImageNet resolution sweep uses one checkpoint because
all three rules are the identity at its $224^2$ training resolution and differ
only during resized evaluation. The ADE20K numbers above are measured results
for all three rules, not values inferred from the classification column.

%==========================================================================
\subsection{Cross-Resolution Generalization Across Model Scales}
\label{sec:app_genscale}
\begin{table*}[!t]
\centering
\footnotesize
\setlength{\tabcolsep}{5.23pt}
\begin{tabular}{@{}l *{2}{r} >{\columncolor[gray]{0.94}}r *{4}{r} *{2}{r} >{\columncolor[gray]{0.94}}r *{4}{r}@{}}
\toprule
& \multicolumn{7}{c}{Top-1} & \multicolumn{7}{c}{Top-5} \\
\cmidrule(lr){2-8}\cmidrule(lr){9-15}
Model & $224^2$ & $256^2$ & $320^2$ & $384^2$ & $448^2$ & $512^2$ & $560^2$ & $224^2$ & $256^2$ & $320^2$ & $384^2$ & $448^2$ & $512^2$ & $560^2$ \\
\midrule
RAGC-P (10.7\,M) & 80.42 & 80.56 & 81.22 & 81.03 & 80.49 & 79.56 & 78.36 & 95.05 & 95.25 & 95.63 & 95.57 & 95.24 & 94.78 & 94.18 \\
RAGC-N (18.3\,M) & 81.79 & 82.00 & 82.60 & 82.42 & 81.89 & 81.19 & 80.13 & 95.78 & 95.99 & 96.30 & 96.20 & 95.99 & 95.57 & 95.07 \\
RAGC-T (31.6\,M) & 83.37 & 83.65 & 84.01 & 83.82 & 83.42 & 82.68 & 81.83 & 96.48 & 96.68 & 96.92 & 96.89 & 96.73 & 96.46 & 96.06 \\
RAGC-S (56.4\,M) & 84.02 & 84.42 & 84.70 & 84.45 & 83.94 & 83.31 & 82.62 & 96.65 & 96.94 & 97.17 & 97.09 & 96.95 & 96.60 & 96.24 \\
\bottomrule
\end{tabular}
\caption{Cross-resolution generalization of all four RAGC classification
scales. One ImageNet-1K checkpoint per scale, trained at $224^2$ under the
recipe of Table~\ref{tab:train} and evaluated without fine-tuning or test-time
augmentation at each listed resolution; the coordinate MLP
resamples its offset axis as specified in Sec.~\ref{sec:app_sampling}, so no
weight is re-learned. Rows and columns follow Table~2 of the main paper. All
values are percentages on the balanced 1000-class validation split. Shading
marks the common $320^2$ optimum, which is the optimum at every scale. The
MCA and Recall coincide exactly with Top-1, and Precision exceeds Top-1 by at
most $0.9$; these redundant metrics are omitted. The $320^2$ gain over $224^2$
and the $560^2/224^2$ retention are discussed in the text. The $224^2$ Top-1
column reproduces the P/N/T/S entries of Table~1
(main paper) at the single decimal printed there
($80.4$/$81.8$/$83.4$/$84.0$), and the RAGC-T Top-1 and Top-5 rows are the
same two rows shaded in Table~\ref{tab:interp}, printed there beside the
learned-table control they are differenced against.}
\label{tab:genscale}
\end{table*}
%==========================================================================

The cross-resolution result of the main paper is reported at Tiny scale. This
subsection asks whether it is a property of that particular capacity or of the
operator, by running the identical evaluation on all four trained
classification models. Each scale contributes one checkpoint trained at
$224^2$ and is then evaluated at seven resolutions without fine-tuning or
test-time augmentation. Table~\ref{tab:genscale} reports Top-1 and Top-5
for all four scales.

\paragraph{The same curve appears at every scale.} All four models rise from
$224^2$ to a common optimum at $320^2$, then decline monotonically. Neither
the location of the optimum nor the ordering of the models changes with
capacity: the four curves are vertical translations of one another, separated
by the scale gaps already present at $224^2$. Reading the two summary
quantities off the table: the gain at the optimum, $320^2$ minus $224^2$, is
$+0.80$, $+0.81$, $+0.64$ and $+0.68$ top-1 for P, N, T and S, and the $560^2$
retention relative to $224^2$, i.e.\ the ratio of the last Top-1 column to the
first, is
$97.4\%$, $98.0\%$, $98.2\%$ and $98.3\%$. Retention improves weakly and
monotonically with capacity, but the spread across a $5.3\times$ parameter
range is under one point, so the effect is a property of the operator rather
than of model size. Top-5 stays above $94$ at every scale and resolution.

\paragraph{Comparison with the reparameterized baseline.} RAGC-P, the smallest
model of the family ($10.7$\,M, $2.9\times$ below the $31.0$\,M Tiny host),
retains $78.4$ top-1 at $560^2$, above the $71.3$
that the Tiny-scale Dilated Reparam Block host reaches at the same resolution
(Table~2, main paper). This is a cross-scale observation and not a controlled
comparison---the two models differ in capacity as well as in operator---but it
locates the effect: a fixed $13$-tap support loses more from a $2.5\times$
resolution change than three model scales separate the RAGC family.

\paragraph{Scope.} One training run per scale, one fixed evaluation protocol,
classification only. The three-seed estimates in Sec.~\ref{sec:app_planned}
apply only to the marked ablations. Throughput recorded alongside these
sweeps used a separate harness and is not reported here: every efficiency
number in this appendix comes from the two harnesses documented in
Secs.~\ref{sec:app_precision} and~\ref{sec:app_e2e}.

%==========================================================================
\section{Controlled A800 Benchmarks}
\subsection{Operator-Replacement Training Cost}
\label{sec:app_dw13}
\begin{table}[!tb]
\centering
\footnotesize
\setlength{\tabcolsep}{2.4pt}
\begin{tabular}{l@{~}lcccc}
\toprule
Operator & Accel. & Mem & Time & Top-1 & mIoU \\
\midrule
\multicolumn{6}{l}{\emph{Training cost, $8{\times}$A800, batch 1024, FP32}}\\
DW $13^2$ plain & Std & \textbf{14.77} & 8:54 & 83.1 & 48.4 \\
DW $13^2$ plain & iGEMM & \textbf{14.77} & 6:44 & 83.1 & 48.4 \\
DW $13^2$ reparam & Std & 17.17 & 12:35 & 83.2 & 48.8 \\
DW $13^2$ reparam & iGEMM & 17.17 & 10:13 & 83.2 & 48.8 \\
\dep RAGC (C1 geometry only) & --- & 14.97 & \textbf{6:34} &
\textbf{83.4} & \textbf{49.3} \\
\bottomrule
\end{tabular}
\caption{FP32 training costs for the operator ablation in Table~4 (main
paper). All rows use the RAGC block positions (Table~\ref{tab:spec}) and
the training recipe in Table~\ref{tab:train}(a). Mem is peak GB per GPU and
Time is minutes and seconds per epoch. We report the top-1 and mIoU from
Table~4 for each operator across both backends. Reparameterization adds
$2.40$\,GB. iGEMM reduces epoch time by $19$--$24\%$ at unchanged peak
memory. RAGC caches only C1 geometry during training (Sec.~\ref{sec:app_impl}).
With the RAGC layout, reparameterized DW13 uses $17.17$\,GB and takes
$12{:}35$ (Std) or $10{:}13$ (iGEMM). With the original host layout,
UniRepLKNet-T uses $16.58$\,GB and takes $11{:}03$ or $9{:}03$ (Table~1,
main paper). Both tables use the same RAGC-T measurement ($14.97$\,GB,
$6{:}34$). Tables~\ref{tab:e2e}--\ref{tab:e2e_ratio} report inference
throughput with $k_s=[1,2,4,8]$.}
\label{tab:dw13}
\end{table}
%==========================================================================

Table~4 (main paper) isolates the spatial-mixing operator under the
identical RAGC arrangement (Sec.~\ref{sec:app_config}), reporting Top-1
and mIoU for four operators: RAGC, plain $13{\times}13$ depthwise
convolution, $13{\times}13$ depthwise convolution with UniRepLKNet's
Dilated Reparam Block, and the static-only table of Prop.~2 (main paper).
The static-only row comprises two grouped axial 13-tap filters. Table~\ref{tab:dw13} times the square depthwise alternative. A separate matched grouped square $13{\times}13$ control is reported in Sec.~H.1. Table~\ref{tab:dw13} reports FP32 training costs.
Section~\ref{sec:app_precision} compares operator throughput across precisions.
We vary the training architecture (plain or reparameterized DW13) and
the backend (standard \texttt{nn.Conv2d} or iGEMM) independently.
This gives four training configurations. The two architectures have
different accuracy results in Table~4. For each architecture, we repeat
its reported accuracy across backends and measure time and memory separately.
Because UniRepLKNet's
structural reparameterization is merged into a single dense kernel before
deployment \citep{appendix_ding2021repvgg}, the two reparameterization choices are
computationally identical to each other \emph{at inference}---all four
training-time cost variants deploy as one of only two inference-time
computational graphs (plain $13{\times}13$, Std or Acc). Training cost is
reported below; native stage-wise whole-model inference is reported in
Sec.~\ref{sec:app_e2e}.

\paragraph{Training cost.} Table~\ref{tab:dw13} reports peak
per-GPU training memory and per-epoch wall-clock time for all four
variants, measured with the same protocol as Table~1 (main paper:
$8{\times}$A800, batch 1024, FP32) but with every block position held at the
RAGC schedule, so that the rows differ only in the operator.
Reparameterization costs 2.40\,GB
of additional peak memory regardless of acceleration (17.17\,GB
vs.\ 14.77\,GB), the price of keeping UniRepLKNet's five parallel
dilated branches live for backpropagation; iGEMM cuts training time by
19--24\% within each reparameterization setting (plain: 8:54$\to$6:44;
reparameterized: 12:35$\to$10:13) without changing memory, consistent
with it being a kernel-implementation choice rather than an algorithmic
one. RAGC (last row, reproduced from Table~1) trains faster than all four
convolutional variants and uses less memory than the two reparameterized
variants; its 14.97\,GB peak is 0.20\,GB above plain DW. It also reaches the
highest accuracy.

%==========================================================================
\subsection{Numeric-Precision Benchmark Grids}
\label{sec:app_precision}
\begin{figure*}[!t]
\centering
\includegraphics[width=\textwidth]{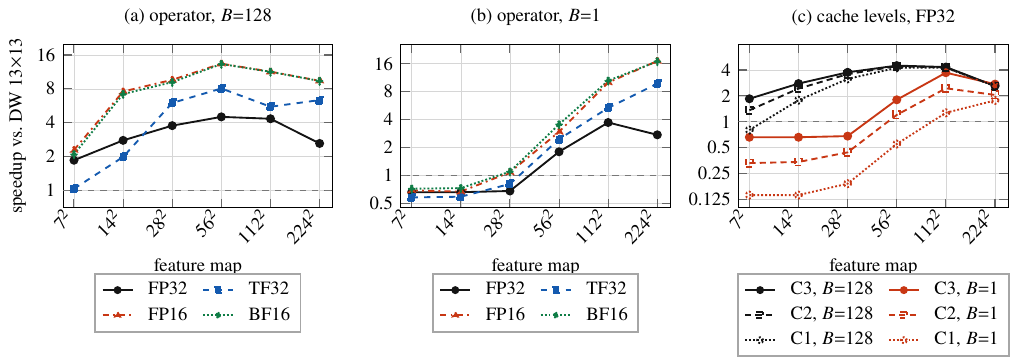}
\caption{Operator-level speedup of cached RAGC-C3 on one A800
($256$ channels, $k{=}1$; ${>}1$ favours RAGC; both axes logarithmic; the gray
dashed line is parity). \emph{(a)} Batched regime: every one of the $24$
cells favours RAGC, the advantage is unimodal in map size, and lower precision
lifts the whole curve. \emph{(b)} Single-image regime: the same operator
crosses parity at $56^2$ in FP32/TF32 and at $28^2$ in FP16/BF16, then rises
to $17.10\times$; the sub-parity left-hand end is launch overhead, not
arithmetic. \emph{(c)} The cache hierarchy in FP32, plotted for both regimes:
C1${\le}$C2${\le}$C3 everywhere, with the separation between the levels
largest where the maps are smallest---that is, where a fixed per-launch cost
is the largest fraction of runtime. Panels~(a)--(b) plot
Table~\ref{tab:ratios}(a); panel~(c) plots the $k{=}1$ rows of
Table~\ref{tab:d1grid}. No point here is a new measurement.}
\label{fig:speed_map}
\end{figure*}
\begin{table*}[!t]
\centering
\footnotesize
\setlength{\tabcolsep}{5.25pt}
\renewcommand{\arraystretch}{1.0}
\begin{tabular}[t]{ll cccccc}
\toprule
$B$ & Prec. & $7^2$ & $14^2$ & $28^2$ & $56^2$ & $112^2$ & $224^2$ \\
\midrule
\multicolumn{8}{l}{\emph{(a) RAGC-C3 over native DW $13^2$}}\\
128 & FP32 & 1.85 & 2.78 & 3.76 & 4.50 & 4.33 & 2.61 \\
 & TF32 & 1.03 & 1.98 & 5.99 & 8.06 & 5.54 & 6.35 \\
 & FP16 & 2.28 & 7.57 & 9.62 & \textbf{13.40} & 11.37 & 9.43 \\
 & BF16 & 2.09 & 7.19 & 9.17 & 13.30 & 11.34 & 9.39 \\
1 & FP32 & 0.66 & 0.66 & 0.68 & 1.80 & 3.72 & 2.74 \\
 & TF32 & 0.58 & 0.59 & 0.81 & 2.46 & 5.35 & 9.76 \\
 & FP16 & 0.69 & 0.67 & 1.08 & 2.95 & 10.03 & \textbf{17.10} \\
 & BF16 & 0.72 & 0.73 & 1.10 & 3.55 & 10.49 & 16.96 \\
\midrule
\multicolumn{8}{l}{\emph{(b) iGEMM over native DW $13^2$}}\\
128 & FP32 & 4.41 & 4.34 & 2.89 & 1.75 & 0.96 & 0.51 \\
 & TF32 & 4.39 & 4.32 & 2.89 & 1.75 & 0.96 & 0.51 \\
 & FP16 & 1.55 & 1.17 & 0.69 & 0.40 & 0.22 & 0.11 \\
 & BF16 & --- & --- & --- & --- & --- & --- \\
1 & FP32 & 0.72 & 0.26 & 0.08 & 0.04 & 0.02 & 0.008 \\
 & TF32 & 0.74 & 0.31 & 0.09 & 0.04 & 0.02 & 0.008 \\
 & FP16 & 0.26 & 0.08 & 0.02 & 0.008 & 0.004 & 0.002 \\
 & BF16 & --- & --- & --- & --- & --- & --- \\
\midrule
\multicolumn{8}{l}{\emph{(c) RAGC-C3 over iGEMM $=$ (a)\,$\div$\,(b)}}\\
128 & FP32 & 0.42 & 0.64 & 1.30 & 2.57 & 4.50 & 5.16 \\
 & TF32 & 0.23 & 0.46 & 2.08 & 4.60 & 5.74 & 12.56 \\
 & FP16 & 1.47 & 6.47 & 13.87 & 33.66 & 52.27 & 83.57 \\
 & BF16 & --- & --- & --- & --- & --- & --- \\
1 & FP32 & 0.92 & 2.50 & 8.80 & 43.30 & 228 & 337 \\
 & TF32 & 0.78 & 1.90 & 9.23 & 62.83 & 328 & 1200 \\
 & FP16 & 2.62 & 8.38 & 52.91 & 376 & 2683 & 9192 \\
 & BF16 & --- & --- & --- & --- & --- & --- \\
\bottomrule
\end{tabular}\hfill\setlength{\tabcolsep}{3.19pt}%
\renewcommand{\arraystretch}{1.51}%
\begin{tabular}[t]{ll cccccc}
\toprule
$B$ & $k$ & $7^2$ & $14^2$ & $28^2$ & $56^2$ & $112^2$ & $224^2$ \\
\midrule
\multicolumn{8}{l}{\emph{(d) RAGC-C3 over iGEMM, FP32, all $k$}}\\
128 & 1 & 0.42 & 0.64 & 1.30 & \textbf{2.57} & 4.50 & 5.16 \\
 & 2 & 0.48 & 0.70 & \textbf{1.31} & 2.08 & 2.33 & 2.69 \\
 & 4 & 0.53 & \textbf{0.77} & 1.26 & 1.31 & 1.42 & 1.70 \\
 & 8 & \textbf{0.53} & 0.74 & 0.78 & 0.79 & 0.89 & 0.91 \\
1 & 1 & 0.92 & 2.50 & 8.80 & \textbf{43.30} & 228.03 & 337.06 \\
 & 2 & 0.62 & 1.74 & \textbf{7.41} & 32.62 & 101.61 & 143.31 \\
 & 4 & 0.59 & \textbf{1.74} & 6.74 & 21.56 & 60.99 & 87.56 \\
 & 8 & \textbf{0.58} & 1.68 & 4.59 & 12.66 & 34.14 & 46.59 \\
\midrule
\multicolumn{8}{l}{\emph{(e) Own-precision: operator $\div$ own FP32, $B{=}128$}}\\
\dep \multicolumn{2}{l}{RAGC-C3 $k{=}1$, FP16} & 1.17 & 2.59 & 2.43 & 2.83 & 2.49 & \textbf{3.43} \\
\multicolumn{2}{l}{DW-Std $13^2$, FP16} & 0.95 & 0.95 & 0.95 & 0.95 & 0.95 & 0.95 \\
\multicolumn{2}{l}{iGEMM, FP16} & 0.33 & 0.26 & 0.23 & 0.22 & 0.21 & 0.21 \\
\multicolumn{2}{l}{S1D $k{=}1$, FP16} & 0.98 & 1.00 & 0.98 & 0.98 & 0.98 & 0.98 \\
\multicolumn{2}{l}{S1D $k{=}1$, BF16} & 0.81 & 0.99 & 0.97 & 0.97 & 0.96 & 0.97 \\
\multicolumn{2}{l}{S1D $k{=}2$, BF16} & 0.001 & 0.002 & 0.007 & 0.03 & 0.10 & 0.35 \\
\multicolumn{2}{l}{S1D $k{=}4$, BF16} & 0.002 & 0.007 & 0.02 & 0.07 & 0.24 & 0.36 \\
\multicolumn{2}{l}{S1D $k{=}8$, BF16} & 0.006 & 0.009 & 0.03 & 0.10 & 0.32 & 0.33 \\
\bottomrule
\end{tabular}
\caption{Operator-level speedup grids on one A800 ($256$ channels): all three
pairwise comparisons and both controls in a single float. Values ${>}1$ favour
the first-named operator; bold marks the two headline cells quoted in the
abstract. Panels~(a) and~(b) share the same DW-Std $13{\times}13$ denominator
at matched precision, which makes panel~(c) their exact quotient, so any
RAGC/iGEMM entry can be verified without re-deriving it; panel~(c) is what
Table~5(b) of the main paper reports, and its largest entries reflect the
denominator collapsing---iGEMM is below the un-accelerated convolution at
every $B{=}1$ cell---so no claim relies on them. Grouping is $k{=}1$ in
panels~(a)--(c). Panel~(d) sweeps grouping at fixed FP32; bold marks the
stage-native $(\text{size},k)$ cells of the deployed schedule
$k_s{=}2^{s-1}$ on a $224^2$ input, which is the deployment-relevant reading.
Panel~(e) divides each operator by \emph{itself} at FP32 and therefore
isolates how well an operator exploits reduced precision independently of any
baseline: only RAGC gains, the standard and decomposed convolutions are flat,
the iGEMM kernel regresses, and the three \emph{grouped} ($k{>}1$) Serial-1D
BF16 rows are the library cliff of Sec.~\ref{sec:app_bf16}; the $k{=}1$
Serial-1D BF16 row is normal ($0.81$--$0.99$) and is not part of it.
``---'': iGEMM provides no BF16 path. Every entry can be recomputed from the
absolute throughputs of
Tables~\ref{tab:raw_a800_b128_a}--\ref{tab:raw_a800_b1_b}.}
\label{tab:ratios}
\end{table*}
%==========================================================================

Table~\ref{tab:ratios} collects, in one float, every A800 ratio grid the main
paper uses: panels~(a)--(c) give RAGC-C3, the native $13{\times}13$ depthwise
convolution and the bespoke implicit-GEMM (iGEMM) kernel in all three pairwise
directions, for both batch regimes and all four precisions; panel~(d) sweeps
the grouping factor; panel~(e) divides each operator by its own FP32 self.
Figure~\ref{fig:speed_map} plots panels~(a) and~(d) together with the cache
levels of Table~\ref{tab:d1grid}. Section~\ref{sec:app_raw} prints the
absolute throughputs behind every cell. These endpoint grids are the precision controls cited by Fig.~2 and
Sec.~4.3 of the main paper; the complete intermediate-batch crossover sweep is
reported in Sec.~\ref{sec:app_batch}.

\paragraph{Where the operator advantage lives.} Panel~(a) has $48$ cells
($4$~precisions $\times$ $6$~sizes $\times$ $2$~batch regimes). RAGC-C3 leads
the native depthwise convolution in $38$ of them. The split is clean rather
than scattered: \emph{all $24$ batched cells} favour RAGC, with a geometric
mean of $5.21\times$ and a median of $6.17\times$ over that block, whereas the
ten losses are \emph{all} at $B{=}1$ and all on maps of $28^2$ or smaller,
which is the launch-bound corner analysed in Sec.~\ref{sec:app_e2e}. Within
the batched block the peak is $13.40\times$ at $56^2$/FP16; within the
single-image block it is $17.10\times$ at $224^2$/FP16, the largest ratio
reported anywhere in this paper against the layer RAGC actually replaces.
Two regularities run across the panel and are visible in
Fig.~\ref{fig:speed_map}(a)--(b). At $B{=}128$ the advantage peaks at $56^2$
in all four precisions---large enough to saturate the tensor cores, small
enough that the matrices stay cache-resident---and falls away on either side,
the only departure being a slight TF32 recovery at $224^2$. At $B{=}1$ it
instead rises with map size, from sub-parity on the smallest maps to its
maximum on one of the two largest, because in that regime the only question is
whether there is enough work to amortize the launch.

\paragraph{Effect of caching.}
Table~\ref{tab:d1grid} compares all three cache levels in FP32 on the
A800. For $k{=}1$, the C3-to-C1 throughput ratio ranges from $1.00$ to
$2.31\times$ at $B{=}128$ and from $1.55$ to $4.71\times$ at $B{=}1$.
C2 skips tap generation and C3 also skips the Toeplitz gather. At fixed
map size, these steps are independent of batch size, so caching is
particularly useful for small batches. At $56^2$ and $B{=}1$, C1, C2
and C3 achieve $0.55\times$, $1.20\times$ and $1.80\times$ the throughput
of native DW13, respectively. Figure~\ref{fig:speed_map}(c) shows how
the C3-to-C1 ratio at $B{=}1$ narrows from $4.71\times$ at $7^2$ to
$1.55\times$ at $224^2$.

\paragraph{Precision and grouping.} Panel~(d) holds precision at FP32 and
varies $k$; its bold cells are the four stage-native $(N,k)$ pairs. Panel~(e)
divides each operator's reduced-precision throughput by its own FP32
throughput and is the cleanest statement of why lower precision widens RAGC's
margin: of the four operators, RAGC-C3 is the only one that converts reduced
precision into throughput at all, improving by $1.17$--$3.43\times$, while
DW-Std and Serial-1D are flat to within $5\%$ and iGEMM \emph{regresses} to
$0.21$--$0.33\times$ of its own FP32 speed. Section~\ref{sec:app_e2e} shows
this surviving to the whole model, where the FP16 margin at $224^2$ is
$1.41$--$1.56\times$ against $1.15$--$1.17\times$ under FP32. The grouped
Serial-1D BF16 anomaly of panel~(e) is documented in
Sec.~\ref{sec:app_bf16}.

%==========================================================================
\subsection{Where the Batch Crossover Lies}
\label{sec:app_batch}
\begin{table}[!htb]
\centering
\footnotesize
\setlength{\tabcolsep}{2.052pt}
\begin{tabular}{lrrrrrrrrc}
\toprule
& \multicolumn{8}{c}{batch size $B$} & \\
\cmidrule(lr){2-9}
Baseline & $1^{\dagger}$ & $2$ & $4$ & $8$ & $16$ & $32$ & $64$ &
$128^{\dagger}$ & $B^{\star}$ \\
\midrule
\multicolumn{10}{l}{\emph{(a) $14^2$, FP32}}\\
\dep DW $13{\times}13$ & 0.66 & 0.51 & 0.79 & \textbf{1.36} & 1.91 & 2.12 & 2.68 & 2.78 & 8 \\
S1D $L{=}13$  & 0.63 & 0.48 & 0.49 & 0.66 & 0.80 & 0.83 & \textbf{1.01} & 1.04 & 64 \\
S1D $L{=}101$ & 0.90 & 0.81 & \textbf{1.32} & 2.41 & 2.84 & 3.84 & 4.92 & 5.11 & 4 \\
\midrule
\multicolumn{10}{l}{\emph{(b) $14^2$, FP16}}\\
\dep DW $13{\times}13$ & 0.67 & 0.54 & 0.85 & \textbf{1.46} & 1.84 & 2.75 & 5.35 & 7.57 & 8 \\
S1D $L{=}13$  & 0.64 & 0.50 & 0.51 & 0.69 & 0.74 & \textbf{1.05} & 1.93 & 2.69 & 32 \\
S1D $L{=}101$ & \textbf{1.10} & 0.86 & 1.45 & 2.58 & 2.73 & 4.98 & 9.77 & 13.91 & 1 \\
\midrule
\multicolumn{10}{l}{\emph{(c) $28^2$, FP32}}\\
\dep DW $13{\times}13$ & 0.68 & \textbf{1.28} & 1.99 & 2.57 & 2.98 & 3.43 & 3.63 & 3.76 & 2 \\
S1D $L{=}13$  & 0.48 & 0.63 & 0.83 & \textbf{1.02} & 1.12 & 1.28 & 1.33 & 1.37 & 8 \\
S1D $L{=}101$ & \textbf{1.17} & 2.30 & 3.09 & 4.76 & 5.58 & 6.44 & 6.80 & 7.05 & 1 \\
\midrule
\multicolumn{10}{l}{\emph{(d) $28^2$, FP16}}\\
\dep DW $13{\times}13$ & \textbf{1.08} & 1.47 & 2.70 & 2.76 & 5.31 & 7.99 & 9.05 & 9.62 & 1 \\
S1D $L{=}13$  & 0.68 & 0.70 & \textbf{1.03} & 1.07 & 1.93 & 2.85 & 3.23 & 3.40 & 4 \\
S1D $L{=}101$ & \textbf{1.92} & 2.64 & 4.10 & 5.08 & 9.86 & 14.94 & 16.95 & 18.04 & 1 \\
\bottomrule
\end{tabular}
\caption{Operator throughput of RAGC-C3 relative to each baseline on one
A800 ($256$ channels, $k{=}1$). Values above 1 favour RAGC. Shading marks
the native depthwise baseline. Bold entries identify $B^{\star}$, the
smallest measured batch size with a ratio above 1. A later point can fall
below 1, as at $B{=}2$ for $14^2$ in FP16 against the $L{=}101$ cascade.
$^{\dagger}$The two endpoint columns use Tables~\ref{tab:ratios}(a)
and~\ref{tab:len_a800}. The six interior columns come from a separate
batch sweep. All twelve rows are non-decreasing from $B{=}4$ onward.}
\label{tab:batchcross}
\end{table}
\begin{figure*}[t]
\centering
\includegraphics[width=\textwidth]{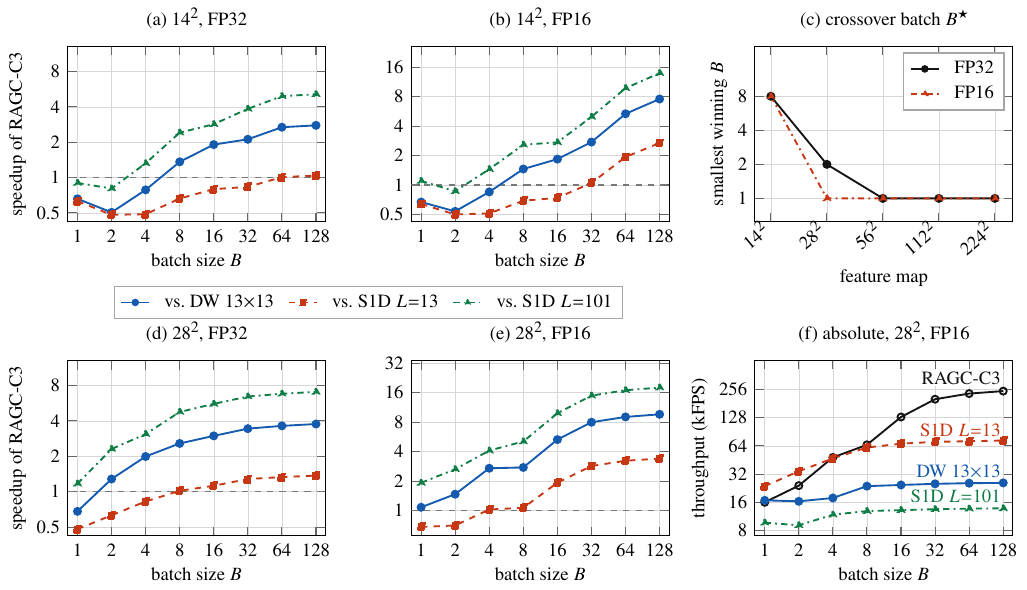}
\caption{Batch-size dependence on one A800 ($256$ channels, $k{=}1$).
Both axes are logarithmic. Panels~(a), (b), (d) and (e) plot the ratios
in Table~\ref{tab:batchcross}. The dashed gray line marks parity.
\emph{(a)--(b)} At $14^2$ all six curves dip at $B{=}2$. The FP16 ratio
against the $L{=}101$ cascade starts above 1, falls below 1 and then recovers.
\emph{(d)--(e)} At $28^2$ the first win over native DW13 occurs at $B{=}2$
in FP32 and $B{=}1$ in FP16.
\emph{(c)} First measured win against DW13 by map size. For $56^2$ and
larger, the $B{=}1$ measurements in Table~\ref{tab:ratios}(a) already
exceed parity. \emph{(f)} Absolute throughputs at $28^2$ in FP16 use the
separate batch sweep at all eight batch sizes, including the endpoints.
Panel~(e) uses the original endpoint ratios.}
\label{fig:speed_batch}
\end{figure*}
%==========================================================================

Section~\ref{sec:app_precision} reports two batch sizes, $B{=}1$ and
$B{=}128$. On $14^2$ maps RAGC-C3 trails the native depthwise
$13{\times}13$ convolution at $B{=}1$ and leads at $B{=}128$ in both FP32
and FP16. On $28^2$ maps the same pattern holds in FP32, while in FP16
the original $B{=}1$ measurement already favours RAGC-C3 ($1.08\times$).
To locate the first measured win at each size, we benchmark all three
baselines at $B\in\{1,2,4,8,16,32,64,128\}$ in FP32 and FP16.
We use the protocol of Sec.~\ref{sec:app_precision} with one A800,
$256$ channels, $k{=}1$, evaluation mode, gradients and TF32 disabled,
and caches built before timing. We run 100 warm-up iterations and 100
timed iterations with CUDA events, repeat five times and report the
median after IQR outlier removal. Table~\ref{tab:batchcross} and
Fig.~\ref{fig:speed_batch} summarize the results.

\paragraph{Provenance of the endpoint columns.} Table~\ref{tab:batchcross}
retains the $B{=}1$ and $B{=}128$ ratios from Tables~\ref{tab:ratios}(a)
and~\ref{tab:len_a800}. The separate sweep supplies the six intermediate
columns and lets us check reproducibility at the endpoints.
At $B{=}128$ in FP32, the new and original ratios for the three baselines
at $14^2$ and then $28^2$, in table order, are $2.77$ against $2.78$, $1.03$ against
$1.04$, $5.11$ against $5.11$, $3.75$ against $3.76$, $1.36$ against $1.37$
and $7.04$ against $7.05$. Each pair differs by at most $0.01$.
In FP16 the new and original ratios against DW13 at $B{=}128$ are
$8.28$ and $7.57$ at $14^2$, and $9.54$ and $9.62$ at $28^2$.
Near parity the choice of run can affect which method leads, as
Fig.~\ref{fig:speed_batch}(e)--(f) illustrates at $B{=}1$.

\paragraph{First measured win against DW13.} At $14^2$, RAGC-C3 first
leads at $B{=}8$ in both precisions. At $28^2$ the first win in
Table~\ref{tab:batchcross} occurs at $B{=}2$ in FP32 and $B{=}1$ in FP16.
At $56^2$, Table~\ref{tab:ratios}(a) reports $B{=}1$ ratios of $1.80$,
$2.46$, $2.95$ and $3.55$ across the four precisions. At $56^2$ and
larger, both measured endpoints favour RAGC-C3 over DW13. For these sizes,
$B^{\star}{=}1$ in Fig.~\ref{fig:speed_batch}(c) records the result at
the first sampled batch. The two endpoints alone do not establish the
ratios at intermediate batch sizes. This comparison holds $k{=}1$ fixed
throughout, whereas the network varies $k$ by stage.

\paragraph{Absolute throughput.} Figure~\ref{fig:speed_batch}(f) uses the
separate sweep throughout. At $28^2$ in FP16, DW13 rises from $16.8$ to
$25.8$\,kFPS between $B{=}1$ and $B{=}128$ ($1.5\times$), with little
change beyond $B{=}8$. RAGC-C3 rises from $16.0$ to $246.1$\,kFPS
($15.4\times$). The $B{=}1$ ratio in this sweep is therefore
$16.0/16.8\approx0.95$, compared with the original $1.08$ in panel~(e).
The two runs place the methods close to parity at this batch size.

At $14^2$ in FP32, single-image latency is $0.0645$\,ms for RAGC-C3 and
$0.0420$\,ms for DW13. Doubling the batch raises DW13 throughput from
$23.8$ to $46.5$\,kFPS (about $1.95\times$), while the median RAGC-C3
batch latency rises from $0.0645$ to $0.0850$\,ms. Thus DW13 gains more
throughput at this step and the relative speedup dips. All six $14^2$
curves in Fig.~\ref{fig:speed_batch}(a)--(b) show a dip at $B{=}2$.

\paragraph{Against the cascaded baselines.} For $L{=}13$, the first
measured wins at $14^2$ occur at $B{=}64$ in FP32 and $B{=}32$ in FP16.
At $28^2$ they occur at $B{=}8$ and $B{=}4$, respectively.
For $L{=}101$, RAGC-C3 leads at $28^2$ for every sampled batch in both
precisions. At $14^2$ in FP32 it first leads at $B{=}4$. In FP16 the
first three ratios are $1.10$, $0.86$ and $1.45$, so the first win at
$B{=}1$ is followed by a loss at $B{=}2$. At $B{=}128$, the $L{=}101$
speedups at $14^2$ and $28^2$ are $5.11\times$ and $7.05\times$ in FP32,
and $13.91\times$ and $18.04\times$ in FP16
(Table~\ref{tab:batchcross}). The earlier wins against longer kernels
are consistent with Cor.~2 (main paper). The cascade requires
$\Theta(kCLHW)$ work per axis, while the RAGC matrix products have
a cost independent of $L$ at fixed shape.

%==========================================================================
\section{Lossless Kernel Conversion and Baselines}
\subsection{Decomposed Cascaded-Convolution Baseline}
\label{sec:app_serial}
\begin{table}[!tb]
\centering
\footnotesize
\setlength{\tabcolsep}{5.25pt}
\begin{tabular}{ll cccccc}
\toprule
Operator & $k$ & $7^2$ & $14^2$ & $28^2$ & $56^2$ & $112^2$ & $224^2$ \\
\midrule
\multicolumn{8}{l}{\emph{(a) $B{=}128$}}\\
RAGC-C1 & $k{=}1$ & 0.80 & 1.78 & 3.15 & 4.24 & 4.25 & 2.60 \\
RAGC-C1 & $k{=}2$ & 0.80 & 1.82 & 3.11 & 3.45 & 2.21 & 1.35 \\
RAGC-C1 & $k{=}4$ & 0.80 & 1.92 & 3.01 & 2.21 & 1.35 & 0.85 \\
RAGC-C1 & $k{=}8$ & 0.84 & 1.91 & 2.00 & 1.33 & 0.85 & 0.46 \\
RAGC-C2 & $k{=}1$ & 1.36 & 2.43 & 3.58 & 4.43 & 4.28 & 2.60 \\
RAGC-C2 & $k{=}2$ & 1.38 & 2.52 & 3.53 & 3.55 & 2.23 & 1.35 \\
RAGC-C2 & $k{=}4$ & 1.45 & 2.71 & 3.40 & 2.25 & 1.36 & 0.85 \\
RAGC-C2 & $k{=}8$ & 1.50 & 2.61 & 2.17 & 1.35 & 0.85 & 0.46 \\
\dep RAGC-C3 & $k{=}1$ & 1.85 & 2.78 & 3.76 & 4.50 & 4.33 & 2.61 \\
\dep RAGC-C3 & $k{=}2$ & 2.10 & 3.04 & 3.78 & 3.64 & 2.25 & 1.36 \\
\dep RAGC-C3 & $k{=}4$ & 2.35 & 3.33 & 3.63 & 2.29 & 1.37 & 0.86 \\
\dep RAGC-C3 & $k{=}8$ & 2.35 & 3.20 & 2.26 & 1.37 & 0.86 & 0.46 \\
\cmidrule(l){1-8}
Serial-1D & $k{=}1$ & 2.57 & 2.68 & 2.75 & \textbf{2.77} & 2.77 & 2.77 \\
Serial-1D & $k{=}2$ & 1.40 & 1.56 & \textbf{1.61} & 1.62 & 1.63 & 1.63 \\
Serial-1D & $k{=}4$ & 0.86 & \textbf{0.88} & 1.43 & 1.27 & 1.22 & 1.80 \\
Serial-1D & $k{=}8$ & \textbf{0.57} & 1.27 & 1.54 & 1.62 & 1.64 & 2.56 \\
\midrule
\multicolumn{8}{l}{\emph{(b) $B{=}1$}}\\
RAGC-C1 & $k{=}1$ & 0.14 & 0.14 & 0.19 & 0.55 & 1.27 & 1.77 \\
RAGC-C1 & $k{=}2$ & 0.12 & 0.11 & 0.16 & 0.44 & 0.76 & 0.78 \\
RAGC-C1 & $k{=}4$ & 0.12 & 0.12 & 0.16 & 0.40 & 0.49 & 0.46 \\
RAGC-C1 & $k{=}8$ & 0.11 & 0.12 & 0.15 & 0.26 & 0.29 & 0.24 \\
RAGC-C2 & $k{=}1$ & 0.33 & 0.34 & 0.44 & 1.20 & 2.45 & 2.05 \\
RAGC-C2 & $k{=}2$ & 0.22 & 0.24 & 0.30 & 0.89 & 1.00 & 0.83 \\
RAGC-C2 & $k{=}4$ & 0.23 & 0.25 & 0.30 & 0.59 & 0.58 & 0.48 \\
RAGC-C2 & $k{=}8$ & 0.24 & 0.23 & 0.24 & 0.33 & 0.32 & 0.25 \\
\dep RAGC-C3 & $k{=}1$ & 0.66 & 0.66 & 0.68 & 1.80 & 3.72 & 2.74 \\
\dep RAGC-C3 & $k{=}2$ & 0.45 & 0.46 & 0.57 & 1.36 & 1.66 & 1.17 \\
\dep RAGC-C3 & $k{=}4$ & 0.43 & 0.46 & 0.52 & 0.90 & 1.00 & 0.71 \\
\dep RAGC-C3 & $k{=}8$ & 0.42 & 0.44 & 0.36 & 0.53 & 0.56 & 0.38 \\
\cmidrule(l){1-8}
Serial-1D & $k{=}1$ & 1.02 & 1.00 & 1.12 & \textbf{2.79} & 2.68 & 2.72 \\
Serial-1D & $k{=}2$ & 0.50 & 0.53 & \textbf{0.68} & 1.60 & 1.57 & 1.60 \\
Serial-1D & $k{=}4$ & 0.48 & \textbf{0.10} & 0.14 & 0.49 & 1.19 & 1.38 \\
Serial-1D & $k{=}8$ & \textbf{0.38} & 0.40 & 0.39 & 0.80 & 1.01 & 1.49 \\
\bottomrule
\end{tabular}
\caption{FP32 speedup over native DW $13{\times}13$ for all three
RAGC cache levels, the decomposed Serial-1D baseline
($1{\times}13\!\to\!13{\times}1$, groups $=C/k$), every grouping factor and both
batch regimes (single A800). Merging the cache-level and Serial-1D grids puts
RAGC and the baseline it is divided by at matched $k$ in the same column. The
cache ordering C1${\le}$C2${\le}$C3 holds at all 48 cells (ties only after
rounding), and the largest relative C2$\to$C3 step is where the matrices are
smallest---where the Toeplitz gather is the largest fraction of runtime. The
numerator and denominator of every displayed FP32 ratio are printed, together
with the same ratio, in Tables~\ref{tab:raw_a800_b128_a}
and~\ref{tab:raw_a800_b1_a}.}
\label{tab:d1grid}
\end{table}
%==========================================================================

\begingroup\setlength{\rightskip}{0pt plus 0.5pt}
The Serial-1D baseline factorizes the $13{\times}13$ depthwise
convolution into a $1{\times}13$ convolution followed in series by a
$13{\times}1$ convolution---the classic spatial factorization
\citep{appendix_szegedy2016rethinking}---implemented as two grouped
\texttt{nn.Conv2d} layers with groups $=C/k$ so that its channel-coupling
factor $k$ matches RAGC's grouping exactly. It is the natural
``cheap local'' counterpart to RAGC: the same separable two-pass
structure, but with a fixed 13-tap kernel and hence a receptive field
capped at $13{\times}13$, versus RAGC's full $H{\times}W$.
Table~\ref{tab:d1grid} gives the full FP32 grid alongside the
matching RAGC-C3 rows, and the stage-native comparison below summarizes
the schedule the deployed model actually executes.

\endgroup
\paragraph{Stage-native comparison ($B{=}128$, FP32).}
At the (size, $k$) pairs the schedule $k_s{=}2^{s-1}$ selects on a
$224^2$ input, RAGC-C3 over Serial-1D is: $56^2$/$k{=}1$: $4.50\times$
vs.\ $2.77\times$; $28^2$/$k{=}2$: $3.78\times$ vs.\ $1.61\times$;
$14^2$/$k{=}4$: $3.33\times$ vs.\ $0.88\times$; $7^2$/$k{=}8$:
$2.35\times$ vs.\ $0.57\times$---an advantage of $1.6$--$4.1\times$ that
\emph{widens} with grouping, because the grouped small-channel
convolutions fall off the fast cuDNN paths while grouped BMM does not. At
$B{=}1$ the picture is more mixed (Serial-1D leads at $56^2$/$k{=}1$,
$2.79\times$ vs.\ $1.80\times$; RAGC leads at $14^2$/$k{=}4$), consistent
with the launch-overhead-dominated latency regime; and, at every
configuration, Serial-1D remains a strictly local operator.

\subsection{Re-Executing an Existing Kernel with RAGC}
\label{sec:app_convert}

Corollary~1 of the main paper turns RAGC into an exact \emph{execution
strategy} for convolutions that already exist. Given a trained 1D kernel
$\mathbf{w}\!\in\!\mathbb{R}^{C\times k\times L}$ with dilation $d$ acting on
an axis of length $N$, build the table
$\mathbf{B}_a\!\in\!\mathbb{R}^{(2N-1)\times Ck}$ by (i)~flipping the tap axis
of $\mathbf{w}$ (correlation $\to$ convolution); (ii)~permuting
$(g,\kappa,\kappa')$ so the output channel is the minor index, matching Eq.~(3)
of the main paper; (iii)~accumulating tap $t$ into row
$(N{-}1)+(t-\tfrac{L-1}{2})d$, discarding rows outside $[0,2N{-}2]$; and
(iv)~subtracting $1$ from the entries
$\big(N{-}1,\,(gk{+}\kappa)k{+}\kappa\big)$ to cancel the explicit residual.
Sums of kernels convert by summing tables, with the residual subtracted once
rather than per branch. The result is the same operator in exact arithmetic;
in floating point the outputs differ only by summation order, which
Table~\ref{tab:equiv} bounds at FP64 round-off.

\paragraph{Why it can be faster.} The C3 cache stores $\mathbf{M}_a$ densely,
so a converted banded kernel executes at exactly the cost of a full-length
RAGC layer: the RAGC-C3 rows of Table~\ref{tab:d1grid} transfer to the
converted operator unchanged. The comparison of interest is therefore against
the natural \texttt{conv2d} route for the same separable kernel, i.e.\ the
Serial-1D baseline above. At the stage-native (size,\,$k$) pairs and
$B{=}128$, FP32, RAGC-C3 over Serial-1D is $1.63\times$ at $56^2$/$k{=}1$,
$2.35\times$ at $28^2$/$k{=}2$, $3.78\times$ at $14^2$/$k{=}4$ and
$4.12\times$ at $7^2$/$k{=}8$. These use the Serial-1D $L{=}13$ measurements of
the operator grid; the kernel-length grid measured the same configuration in a
separate run, and at $7^2$/$k{=}8$ the two differ by $1.48\times$
($227$ against $335$ kFPS), which is why Table~\ref{tab:len_a800} reads
$2.80\times$ at that cell. Both runs are printed in Sec.~\ref{sec:app_raw} and
neither is averaged away. These are formed from the absolute throughputs
in the unrounded medians behind
Tables~\ref{tab:raw_a800_b128_a}--\ref{tab:raw_a800_b1_b}, not from the
three-significant-figure cells printed there, which is why the first differs in
the second decimal from the quotient $4.50/2.77$ of the printed entries; the main paper's
Table~5(c) uses the same raw-throughput convention.

\paragraph{Scope of the conversion claim.} (i)~At $B{=}1$ the picture
is mixed, as Table~\ref{tab:d1grid} shows directly; the claim concerns throughput,
not latency. (ii)~The win is a hardware-utilization effect, not an arithmetic
one: executing a banded matrix densely spends strictly \emph{more} FLOPs than
a $13$-tap convolution, and the speedup exists only because dense BMM
saturates tensor cores that a memory-bound grouped depthwise kernel leaves
idle. A sparsity-aware banded kernel would change this comparison.
(iii)~\textbf{Inference only.} No claim is made that conversion
accelerates \emph{training}; the backward pass through a materialized dense
$kN{\times}kN$ matrix has a different cost profile and was not benchmarked.

%==========================================================================
\subsection{Kernel-Length Sweep}
\label{sec:app_length}
\begin{table*}[!t]
\centering
\footnotesize
\setlength{\tabcolsep}{8.496pt}
\begin{tabular}{ll cccccc cccccc}
\toprule
& & \multicolumn{6}{c}{FP32} & \multicolumn{6}{c}{FP16} \\
\cmidrule(lr){3-8}\cmidrule(lr){9-14}
$L$ & $k$ & $7^2$ & $14^2$ & $28^2$ & $56^2$ & $112^2$ & $224^2$ & $7^2$ & $14^2$ & $28^2$ & $56^2$ & $112^2$ & $224^2$ \\
\midrule
\multicolumn{14}{l}{\emph{(a) $B{=}128$}}\\
\dep 13 & 1 & 0.72 & 1.04 & 1.37 & 1.63 & 1.57 & 0.94 & 0.87 & 2.69 & 3.40 & 4.70 & 3.99 & 3.30 \\
13 & 2 & 1.44 & 1.95 & 2.35 & 2.24 & 1.38 & 0.83 & 1.66 & 5.11 & 6.42 & 4.85 & 4.40 & 3.80 \\
13 & 4 & 2.71 & 3.77 & 2.59 & 1.80 & 1.12 & 0.48 & 1.60 & 6.83 & 2.69 & 3.13 & 3.25 & 2.40 \\
13 & 8 & 2.80 & 2.53 & 1.47 & 0.85 & 0.53 & 0.18 & 1.91 & 12.68 & 2.27 & 1.37 & 2.87 & 1.24 \\
\dep 31 & 1 & 1.24 & 1.92 & 2.57 & 3.09 & 2.97 & 1.79 & 1.53 & 5.07 & 6.48 & 9.05 & 7.65 & 6.36 \\
31 & 2 & 2.46 & 3.73 & 4.67 & 4.54 & 2.66 & 1.10 & 2.49 & 8.75 & 9.65 & 8.11 & 6.74 & 3.82 \\
31 & 4 & 5.02 & 7.64 & 8.50 & 3.85 & 1.34 & 0.48 & 1.68 & 3.61 & 4.01 & 2.97 & 4.71 & 2.40 \\
31 & 8 & 8.60 & 11.76 & 3.08 & 1.70 & 0.55 & 0.18 & 4.04 & 3.74 & 3.36 & 2.05 & 2.95 & 1.24 \\
\dep 51 & 1 & 1.83 & 2.83 & 3.93 & 4.73 & 4.57 & 2.76 & 2.25 & 7.60 & 9.93 & 13.85 & 11.80 & 9.80 \\
51 & 2 & 3.62 & 5.46 & 7.16 & 7.03 & 3.10 & 1.83 & 4.16 & 12.54 & 48.58 & 19.12 & 9.82 & 6.88 \\
51 & 4 & 7.60 & 8.19 & 9.32 & 4.53 & 1.36 & 0.82 & 2.06 & 4.82 & 5.44 & 4.07 & 3.40 & 3.02 \\
51 & 8 & 12.59 & 14.21 & 6.01 & 1.70 & 0.57 & 0.30 & 6.06 & 4.95 & 5.72 & 2.82 & 2.47 & 1.74 \\
\dep 101 & 1 & 3.30 & 5.11 & 7.05 & 8.68 & 8.47 & 5.12 & 4.08 & 13.91 & 18.04 & 25.67 & 22.03 & 18.33 \\
101 & 2 & 6.50 & 9.80 & 12.59 & 9.74 & 3.65 & 2.10 & 7.49 & 15.61 & 60.80 & 23.54 & 9.84 & 6.89 \\
101 & 4 & 14.06 & 15.11 & 14.55 & 4.54 & 1.37 & 0.83 & 8.01 & 7.80 & 11.11 & 8.62 & 4.09 & 3.64 \\
101 & 8 & 23.66 & 18.36 & 5.97 & 1.70 & 0.56 & 0.30 & 10.65 & 8.04 & 9.48 & 4.57 & 3.03 & 2.08 \\
\midrule
\multicolumn{14}{l}{\emph{(b) $B{=}1$}}\\
\dep 13 & 1 & 0.66 & 0.63 & 0.48 & 0.65 & 1.39 & 1.00 & 0.69 & 0.64 & 0.68 & 1.26 & 3.63 & 6.07 \\
13 & 2 & 0.85 & 0.87 & 0.80 & 0.85 & 1.05 & 0.73 & 0.87 & 0.89 & 0.90 & 1.44 & 2.92 & 3.29 \\
13 & 4 & 0.91 & 5.24 & 4.48 & 1.67 & 0.83 & 0.51 & 0.87 & 0.88 & 1.00 & 2.09 & 3.56 & 2.21 \\
13 & 8 & 1.09 & 1.02 & 0.77 & 0.56 & 0.55 & 0.25 & 1.13 & 1.54 & 1.77 & 2.23 & 1.82 & 1.96 \\
\dep 31 & 1 & 0.66 & 0.64 & 0.59 & 1.12 & 2.60 & 1.89 & 0.69 & 0.65 & 0.81 & 2.14 & 6.85 & 11.58 \\
31 & 2 & 0.92 & 0.90 & 0.95 & 1.51 & 2.08 & 1.48 & 0.91 & 0.97 & 1.09 & 2.26 & 5.88 & 5.71 \\
31 & 4 & 1.10 & 4.33 & 4.48 & 2.86 & 1.64 & 1.01 & 1.01 & 1.08 & 1.86 & 1.88 & 7.19 & 3.91 \\
31 & 8 & 1.55 & 1.45 & 1.38 & 1.05 & 1.59 & 0.56 & 1.64 & 1.97 & 2.17 & 2.22 & 1.58 & 1.66 \\
\dep 51 & 1 & 0.76 & 0.82 & 0.78 & 1.62 & 3.95 & 2.90 & 0.79 & 0.71 & 1.05 & 3.14 & 10.46 & 17.79 \\
51 & 2 & 1.03 & 1.01 & 1.13 & 2.22 & 3.21 & 2.30 & 0.99 & 1.07 & 1.29 & 3.81 & 9.10 & 10.40 \\
51 & 4 & 1.30 & 3.11 & 2.67 & 2.02 & 2.52 & 1.85 & 1.36 & 1.43 & 2.44 & 5.20 & 11.84 & 3.02 \\
51 & 8 & 2.14 & 1.97 & 1.71 & 1.59 & 2.04 & 0.65 & 1.92 & 2.32 & 3.28 & 2.32 & 2.50 & 2.28 \\
\dep 101 & 1 & 1.06 & 0.90 & 1.17 & 2.84 & 7.22 & 5.37 & 1.11 & 1.10 & 1.92 & 5.51 & 19.29 & 33.15 \\
101 & 2 & 1.34 & 1.24 & 1.72 & 3.87 & 5.94 & 4.31 & 1.33 & 1.40 & 1.93 & 6.61 & 16.86 & 24.37 \\
101 & 4 & 2.08 & 3.38 & 3.64 & 3.56 & 6.97 & 2.12 & 1.83 & 1.88 & 3.29 & 8.82 & 15.55 & 5.05 \\
101 & 8 & 3.30 & 3.24 & 2.83 & 2.90 & 2.20 & 0.63 & 3.88 & 3.29 & 5.05 & 2.82 & 4.07 & 3.80 \\
\bottomrule
\end{tabular}
\caption{Kernel-length sweep on one A800: speedup of RAGC-C3
over the cascaded $1{\times}L\!\to\!L{\times}1$ baseline at matched grouping and
precision (${>}1$ favours RAGC), FP32 and FP16 side by side. RAGC-C3 is not
re-measured per $L$: its cost is $L$-independent by construction (Cor.~2, main
paper), so each column is one RAGC measurement over four baseline
measurements. Shaded $k{=}1$ rows carry the length claim and increase
monotonically in $L$ without exception in both precisions. Grouped rows are
printed as measured and are subject to the cuDNN algorithm-reselection
irregularity discussed in the text, so no exponent is fitted to them. The same
ratios are printed beside their own absolute numerators and denominators in
Tables~\ref{tab:raw_a800_b128_a}--\ref{tab:rawlen_a800_b1_b}, which also
extend the sweep to TF32 and BF16; the underlying values are in the CSV
identified in Sec.~\ref{sec:app_raw}.}
\label{tab:len_a800}
\end{table*}
\begin{figure*}[!t]
\centering
\includegraphics[width=\textwidth]{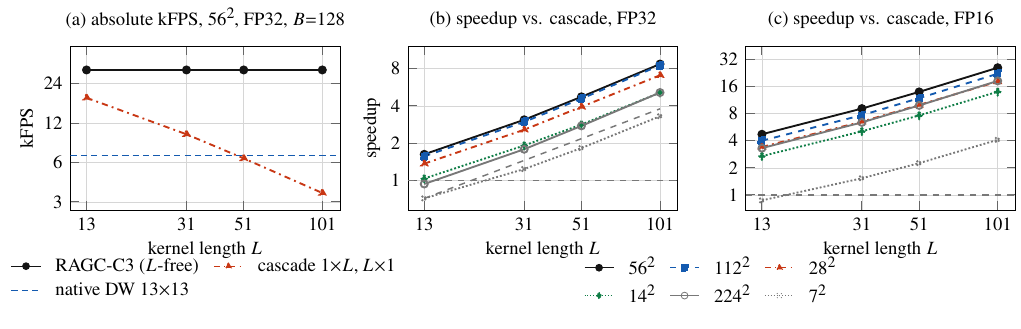}
\caption{Kernel length is the decisive variable (one A800, $B{=}128$,
$k{=}1$; both axes logarithmic). \emph{(a)} The two sides of the ratio, plotted
separately at $56^2$ in FP32. RAGC-C3 is a horizontal line because its cost
does not read $L$ (Cor.~2, main paper), so one measurement, $30.5$\,kFPS,
serves every length; the cascaded $1{\times}L\!\to\!L{\times}1$ baseline loses
$5.33\times$ across the sweep; the native $13{\times}13$ depthwise layer exists
only at $L{=}13$ and is drawn as a constant reference. \emph{(b)} The resulting
speedup at every measured map size; the gray dashed line is a slope guide at
the $L^{0.81}$ exponent fitted in the text, not a fit to any one curve.
\emph{(c)} The same
in FP16, where the whole fan is lifted by roughly a factor of three. Every
$k{=}1$ curve increases monotonically in $L$ without exception, and the
crossings of the parity line are the $L_0$ values quoted in the text. Panel~(a)
plots cells of Tables~\ref{tab:raw_a800_b128_a}
and~\ref{tab:rawlen_a800_b128_a}; panels~(b)--(c) plot the shaded rows of
Table~\ref{tab:len_a800}.}
\label{fig:speed_len}
\end{figure*}
%==========================================================================

Cor.~2 of the main paper states that a converted kernel executes at a cost
that does not read its length $L$, whereas the cascaded \texttt{conv2d} route
pays $\Theta(kCLHW)$ per axis. This section reports the sweep that tests it.
The Serial-1D baseline is re-benchmarked at $L\!\in\!\{13,31,51,101\}$ under
the identical harness; the $L{=}13$ rows reproduce the earlier run to a median
ratio of $1.000$ (deviations appear only at $7^2$--$28^2$, where absolute
times are ${\approx}0.1$\,ms and launch overhead dominates), so the two runs
are directly comparable. RAGC-C3 is not re-measured because its cost is
independent of $L$ by construction: the same $(2N{-}1)$-row table absorbs
every kernel length.

\paragraph{Reading the grids.}
Table~\ref{tab:len_a800} gives the full
$L\times k\times$ size grid at FP32 and FP16. Three regularities hold.
(i)~Along any column, the ratio increases monotonically in $L$ at $k{=}1$
without exception. (ii)~The growth is close to, but slower than, linear in
$L$. Fitting $\mathrm{speedup}\propto L^\alpha$ at $k{=}1$ on maps of $56^2$
and above gives $\alpha=0.81\pm0.04$ (range $0.72$--$0.84$, $n{=}24$ over four
precisions and both batch regimes); the exponent falls short of $1$ because
the cascaded baseline is partly memory-bound at short $L$, so its runtime
grows sublinearly before the arithmetic dominates. Pooling all six map sizes
instead gives $\alpha=0.67\pm0.23$: the small-map cells are launch-bound and
depress the fit. The exponent is therefore reported only for $\ge\!56^2$;
the main text summarizes the sweep by the stage-geometric mean of
Table~\ref{tab:stagecross} instead, which needs no fitted model. (iii)~At matched $L$ the advantage grows with grouping \emph{along the
stage-native diagonal}---at $L{=}101$, $B{=}128$, FP32 the schedule reads
$8.68\times$ ($k{=}1$, $56^2$), $12.59\times$ ($k{=}2$, $28^2$),
$15.11\times$ ($k{=}4$, $14^2$), $23.66\times$ ($k{=}8$, $7^2$)---because
grouped small-channel convolutions fall off the fast cuDNN paths while grouped
BMM does not. Along this diagonal, $k$ rises as the map shrinks (Sec.~4.3 of the main
paper). Reading down a fixed-size column instead isolates the effect of
grouping at one resolution. The direction depends on the map size.
At the large maps
($112^2$, $224^2$) a column falls with $k$ ($8.47\!\to\!3.65\!\to\!1.37\!\to\!0.56$
at $112^2$), whereas at the small maps the deployed schedule pairs with large
$k$ ($7^2$, $14^2$) a column rises with $k$
($3.30\!\to\!6.50\!\to\!14.06\!\to\!23.66$ at $7^2$); $56^2$ and $28^2$ turn
over in between. The stage-native diagonal takes the large-$k$ entries from the
small maps, which is why it increases.

\paragraph{The claim in absolute terms.} A ratio is a quotient of two
measured throughputs, and it is worth separating them, because the growth is
entirely on the baseline's side.
Figure~\ref{fig:speed_len}(a) plots both at $56^2$, $B{=}128$, FP32. RAGC-C3
runs at $30.5$\,kFPS at every $L$---one measurement, reused, because the same
$(2N{-}1)$-row table absorbs any kernel length---while the cascaded baseline
falls $18.7\!\to\!9.85\!\to\!6.45\!\to\!3.51$\,kFPS across $L{=}13/31/51/101$,
a loss of $5.33\times$ over the sweep, and the native $13{\times}13$ depthwise
layer, which exists only at $L{=}13$, sits at $6.78$\,kFPS. RAGC therefore does
not become faster as the kernel grows; it declines to become slower, which is
what Cor.~2 (main paper) asserts and what the fan of curves in
Fig.~\ref{fig:speed_len}(b)--(c) is a picture of. Under TF32 the cascade is
unchanged to the printed precision ($18.7\!\to\!3.51$\,kFPS: a grouped
$1{\times}L$ convolution does not reach the tensor cores) while RAGC-C3 rises
to $54.6$\,kFPS, so the ratio grows by the same mechanism from a higher level.

\begingroup\setlength{\rightskip}{0pt plus 0.5pt}
\paragraph{The parity length.} An existing kernel is worth re-executing through
RAGC once the ratio exceeds one, so the informative summary of a losing cell is
not its value but the length at which it stops losing. Interpolating
log-linearly between the two bracketing measured lengths of each $k{=}1$
column gives a parity length $L_0$. At $B{=}128$/FP32 the operator already
leads at $L{=}13$ from $14^2$ through $112^2$, and elsewhere
$L_0\!\approx\!22$ at $7^2$ and $L_0\!\approx\!14$ at $224^2$; under FP16 only
$7^2$ still needs a longer kernel ($L_0\!\approx\!16$). At $B{=}1$ the parity
lengths are longer, exactly as the launch-bound reading predicts: under FP32,
$L_0\!\approx\!26$ at $56^2$, $\approx\!78$ at $28^2$ and $\approx\!90$ at
$7^2$, with $14^2$ not reaching parity inside the measured range, while $112^2$
and $224^2$ lead from $L{=}13$ onward. $L_0$ is an interpolation between
measured points rather than a measurement, and is used only to locate the
crossing, never as evidence of a value.

\endgroup
\paragraph{Why the length claim rests on $k{=}1$.}
Grouped configurations are noticeably less regular than $k{=}1$: cuDNN
reselects algorithms per (size,\,$k$,\,precision,\,$L$) tuple, and several
cells break monotonicity in $L$ (for example FP16, $B{=}128$, $28^2$,
$k{=}2$ jumps from $5.20$\,ms at $L{=}31$ to $26.16$\,ms at $L{=}51$ on the
baseline side, with CV${<}0.2\%$ in both). Accordingly, the length-scaling
claim is restricted to the $k{=}1$ rows; the grouped grid is presented without
an exponent fit. The BF16 grouped pathology of
Sec.~\ref{sec:app_bf16} persists at every $L$ and those rows are excluded
throughout.

\paragraph{A summary statistic for the deployed schedule.}
A single cell of Table~\ref{tab:len_a800} can always be
read selectively, and the grouped rows are noisy for the reason just given.
The aggregate used instead is the geometric mean over the four
stage-native $(N,k)$ pairs the deployed schedule $k_s{=}2^{s-1}$ actually
selects on a $224^2$ input---$56^2/k{=}1$, $28^2/k{=}2$, $14^2/k{=}4$,
$7^2/k{=}8$---which is one number per (batch, precision, $L$) taken over the
diagonal the model executes rather than over cells it never visits.
Table~\ref{tab:stagecross} of Sec.~\ref{sec:app_stage} reports it for every
measured platform beside the four per-stage ratios it is formed from, so its
A800 blocks \emph{are} the aggregate of this sweep and it is not tabulated
twice. At $B{=}128$ it rises
$2.52\!\to\!5.55\!\to\!7.69\!\to\!14.06\times$ in FP32 across
$L{=}13/31/51/101$ and reaches $19.27\times$/$18.97\times$ at $L{=}101$ in
TF32/FP16, so every deployed FP32 stage improves with $L$ and the aggregate
grows by $5.6\times$ over the sweep. At $B{=}1$ the same aggregate rises only
$1.31\!\to\!2.72\times$ (FP32), consistent with the launch-bound reading of
that regime throughout this appendix. For completeness the A800 BF16 aggregate
is $251.8\!\to\!398.4\!\to\!560.3\!\to\!936.1\times$ at $B{=}128$ and
$12.1\!\to\!15.5\!\to\!20.3\!\to\!32.0\times$ at $B{=}1$; those figures are
dominated by the grouped-BF16 library pathology of Sec.~\ref{sec:app_bf16}, in
which the $k{>}1$ baseline runs two to three orders of magnitude below its own
FP32. They are stated here to document precision coverage, are for that reason
excluded from Table~\ref{tab:stagecross}, and no claim relies on them.

\paragraph{Exactness at large $L$.}
Independently of speed, the conversion becomes \emph{more} favourable as $L$
grows relative to the map. At $L{=}101$ a $224^2$ map still admits every tap
($2N{-}1=447>101$), whereas by $28^2$ the table holds only $55$ offsets and
the outer taps of the original kernel are inert---they multiply zero-padded
samples, contribute nothing to the output, and receive no gradient. RAGC's
truncation discards exactly that set, so the converted operator is the
canonical form of an over-long kernel rather than an approximation of it.

%==========================================================================
\subsection{Accelerated Large-Kernel Baseline}
\label{sec:app_igemm}
%==========================================================================

Reporting speedups only against the un-accelerated depthwise convolution
would flatter RAGC wherever the bespoke implicit-GEMM kernel (iGEMM) shipped
with UniRepLKNet is the operator a practitioner would actually deploy. This
section gives both directions.

\paragraph{Both directions, read off Table~\ref{tab:ratios}.} Panel~(b) is
iGEMM against the native implementation: in FP32/TF32 at $B{=}128$ it is a real
accelerator on small maps ($4.4\times$ at $7^2$, $4.3\times$ at $14^2$,
$2.9\times$ at $28^2$), is near parity at $112^2$ ($0.96\times$) and falls to
$0.51\times$ at $224^2$. Its window is narrow but genuine, and it closes
entirely in two settings: at $B{=}1$ it is below native at every size, down to
$0.002\times$ in FP16, and in FP16 it is below native from $28^2$ onward,
because its half-precision path is untuned rather than because the map is
large. Panel~(c) is the direct comparison. RAGC \emph{loses} exactly where
iGEMM is at its best---FP32/TF32, $B{=}128$, $7^2$ and $14^2$
($0.42$--$0.64\times$ in FP32)---crosses parity at $28^2$, and leads from there
upward by $5.16\times$ at $224^2$; under FP16 it leads at every measured size,
and at $B{=}1$ in FP32/TF32 it trails only at $7^2$. The three-figure margins
of panel~(c) reflect the denominator collapsing rather than RAGC improving,
which is why the main paper quotes the native comparison in that regime and
why those entries are not in the abstract. The grid itself is not repeated
here.

%==========================================================================
\subsection{Precision-Coverage Limits of the Baselines}
\label{sec:app_bf16}
%==========================================================================

Two failure modes surfaced only under the precision sweep, both on the
baselines rather than on RAGC.

\paragraph{iGEMM: FP16 regression, BF16 unsupported.}
The implicit-GEMM depthwise kernel accepts only FP32 and FP16 inputs;
requesting BF16 raises an unsupported-dtype error, recorded as
``unavailable'' without substituting the standard
convolution. Under FP16 the kernel runs, but about $3$--$5\times$ slower than
its own FP32 configuration across feature sizes and batch regimes
(Table~\ref{tab:ratios}(e)): the half-precision path of this bespoke
kernel is evidently untuned. TF32 changes nothing---the kernel bypasses
the accelerated matmul units entirely. The practical consequence is that
iGEMM's already-narrow advantage window (small maps, large batch, FP32)
closes completely in any reduced-precision deployment.

\begingroup\setlength{\rightskip}{0pt plus 0.55pt}
\paragraph{Grouped Serial-1D: three-orders-of-magnitude BF16 cliff.}
The decomposed baseline behaves normally at $k{=}1$ in every precision,
but once grouped ($k\in\{2,4,8\}$, i.e.\ groups $<$ channels) its BF16
throughput falls to $10^{-3}$--$10^{-1}$ of its own FP32 value on the
smaller maps and remains at most $0.36\times$ even at $224^2$
(Table~\ref{tab:ratios}(e)), with per-iteration times of hundreds of
milliseconds at even $7^2$ inputs; the same configurations run normally
under FP16. The measurements are highly stable (CV $<0.1\%$), so this is
a genuine kernel-selection pathology---cuDNN in the host
software environment evidently lacks a fast BF16 path
for grouped small-channel 1D convolutions and falls back to a
degenerate implementation. The result may be specific to that environment. The supported
structural conclusion is that operators
built from bespoke or corner-case convolution configurations inherit the
precision coverage of those kernels, whereas RAGC's pure-BMM data path
inherits the uniformly maintained precision coverage of the BLAS
backend---FP32, TF32, FP16, and BF16 all run, with the clearest
reduced-precision gains on medium and large maps
(Table~\ref{tab:ratios}(e)).

\endgroup
%==========================================================================
\section{Transfer and Deployment Evidence}
\subsection{Consumer RTX 4090}
\label{sec:app_4090}
\begin{table*}[!t]
\centering
\footnotesize
\setlength{\tabcolsep}{5.7pt}
\begin{tabular}{llcccccccccccc}
\toprule
& & \multicolumn{2}{c}{$7^2$} & \multicolumn{2}{c}{$14^2$} &
\multicolumn{2}{c}{$28^2$} & \multicolumn{2}{c}{$56^2$} &
\multicolumn{2}{c}{$112^2$} & \multicolumn{2}{c}{$224^2$} \\
\cmidrule(lr){3-4}\cmidrule(lr){5-6}\cmidrule(lr){7-8}\cmidrule(lr){9-10}\cmidrule(lr){11-12}\cmidrule(lr){13-14}
\textbf{Prec.} & Method & kFPS & $\Delta$ & kFPS & $\Delta$ & kFPS & $\Delta$ &
kFPS & $\Delta$ & kFPS & $\Delta$ & kFPS & $\Delta$ \\
\midrule
\multirow{5}{*}{FP32}
 & DW-Std     & 30.5$^\dagger$ & base & 30.5$^\dagger$ & base & 34.1 & base & 12.0 & base & 3.75 & base & 0.950 & base \\
 & RAGC-C1    & 8.80 & $-$71\% & 9.30$^\dagger$ & $-$70\% & 8.49 & $-$75\% & 7.88 & $-$34\% & 5.74 & $+$53\% & 1.68 & $+$77\% \\
 & RAGC-C2    & 22.7 & $-$26\% & 21.7 & $-$29\% & 20.5 & $-$40\% & 17.8$^\dagger$ & $+$48\% & 10.1 & $+$169\% & 1.85 & $+$94\% \\
 & \cellcolor[gray]{0.92}RAGC-C3 & \cellcolor[gray]{0.92}39.1 & \cellcolor[gray]{0.92}$+$28\% & \cellcolor[gray]{0.92}37.6$^\dagger$ & \cellcolor[gray]{0.92}$+$23\% & \cellcolor[gray]{0.92}33.7 & \cellcolor[gray]{0.92}$-$1\% & \cellcolor[gray]{0.92}27.9 & \cellcolor[gray]{0.92}$+$133\% & \cellcolor[gray]{0.92}13.2 & \cellcolor[gray]{0.92}$+$252\% & \cellcolor[gray]{0.92}2.60 & \cellcolor[gray]{0.92}$+$173\% \\
 & S1D $k{=}1$ & 65.9$^\dagger$ & $+$116\% & 65.8$^\dagger$ & $+$116\% & 30.5$^\dagger$ & $-$11\% & 21.2$^\dagger$ & $+$77\% & 8.00 & $+$114\% & 2.00 & $+$111\% \\
\midrule
\multirow{5}{*}{TF32}
 & DW-Std     & 57.4 & base & 25.0$^\dagger$ & base & 28.7 & base & 11.2 & base & 3.74 & base & 0.912 & base \\
 & RAGC-C1    & 8.22 & $-$86\% & 8.08 & $-$68\% & 8.88$^\dagger$ & $-$69\% & 8.72 & $-$22\% & 6.98 & $+$86\% & 1.75 & $+$91\% \\
 & RAGC-C2    & 19.5 & $-$66\% & 19.8 & $-$21\% & 18.8 & $-$35\% & 18.8$^\dagger$ & $+$67\% & 9.77 & $+$161\% & 1.99 & $+$118\% \\
 & \cellcolor[gray]{0.92}RAGC-C3 & \cellcolor[gray]{0.92}34.9 & \cellcolor[gray]{0.92}$-$39\% & \cellcolor[gray]{0.92}35.1 & \cellcolor[gray]{0.92}$+$40\% & \cellcolor[gray]{0.92}31.5 & \cellcolor[gray]{0.92}$+$10\% & \cellcolor[gray]{0.92}31.5 & \cellcolor[gray]{0.92}$+$181\% & \cellcolor[gray]{0.92}20.1 & \cellcolor[gray]{0.92}$+$436\% & \cellcolor[gray]{0.92}2.84 & \cellcolor[gray]{0.92}$+$212\% \\
 & S1D $k{=}1$ & 65.1$^\dagger$ & $+$13\% & 65.1$^\dagger$ & $+$160\% & 54.3 & $+$89\% & 24.4$^\dagger$ & $+$117\% & 8.07 & $+$116\% & 2.00 & $+$119\% \\
\midrule
\multirow{5}{*}{FP16}
 & DW-Std     & 29.6 & base & 51.4$^\dagger$ & base & 31.5 & base & 10.6 & base & 3.34 & base & 0.833 & base \\
 & RAGC-C1    & 9.48$^\dagger$ & $-$68\% & 8.35 & $-$84\% & 8.58 & $-$73\% & 7.52 & $-$29\% & 7.18 & $+$115\% & 2.53 & $+$204\% \\
 & RAGC-C2    & 22.7 & $-$23\% & 22.3 & $-$57\% & 22.7 & $-$28\% & 22.7 & $+$114\% & 12.8 & $+$284\% & 3.09 & $+$271\% \\
 & \cellcolor[gray]{0.92}RAGC-C3 & \cellcolor[gray]{0.92}20.8$^\dagger$ & \cellcolor[gray]{0.92}$-$30\% & \cellcolor[gray]{0.92}42.5 & \cellcolor[gray]{0.92}$-$17\% & \cellcolor[gray]{0.92}42.5 & \cellcolor[gray]{0.92}$+$35\% & \cellcolor[gray]{0.92}42.5 & \cellcolor[gray]{0.92}$+$299\% & \cellcolor[gray]{0.92}25.0 & \cellcolor[gray]{0.92}$+$649\% & \cellcolor[gray]{0.92}5.37 & \cellcolor[gray]{0.92}$+$544\% \\
 & S1D $k{=}1$ & 66.7 & $+$125\% & 65.1 & $+$27\% & 54.3 & $+$72\% & 20.8$^\dagger$ & $+$95\% & 7.57 & $+$126\% & 2.08 & $+$150\% \\
\midrule
\multirow{5}{*}{BF16}
 & DW-Std     & 29.6$^\dagger$ & base & 29.6 & base & 26.4$^\dagger$ & base & 9.96 & base & 3.29 & base & 0.860 & base \\
 & RAGC-C1    & 8.35 & $-$72\% & 9.30$^\dagger$ & $-$69\% & 9.30$^\dagger$ & $-$65\% & 8.80 & $-$12\% & 5.66 & $+$72\% & 2.54 & $+$196\% \\
 & RAGC-C2    & 20.4 & $-$31\% & 22.7$^\dagger$ & $-$23\% & 22.7 & $-$14\% & 22.2 & $+$123\% & 11.5 & $+$249\% & 3.07 & $+$257\% \\
 & \cellcolor[gray]{0.92}RAGC-C3 & \cellcolor[gray]{0.92}36.3$^\dagger$ & \cellcolor[gray]{0.92}$+$23\% & \cellcolor[gray]{0.92}40.7 & \cellcolor[gray]{0.92}$+$38\% & \cellcolor[gray]{0.92}42.5 & \cellcolor[gray]{0.92}$+$61\% & \cellcolor[gray]{0.92}40.7$^\dagger$ & \cellcolor[gray]{0.92}$+$308\% & \cellcolor[gray]{0.92}19.1 & \cellcolor[gray]{0.92}$+$482\% & \cellcolor[gray]{0.92}5.61 & \cellcolor[gray]{0.92}$+$553\% \\
 & S1D $k{=}1$ & 65.1 & $+$120\% & 65.1 & $+$120\% & 54.3 & $+$106\% & 23.3 & $+$133\% & 7.45 & $+$127\% & 2.03 & $+$137\% \\
\bottomrule
\end{tabular}
\caption{Cross-hardware check on a consumer RTX~4090, $B{=}1$: throughput
(kFPS) and speedup $\Delta$ relative to DW-Std $13{\times}13$ in the same
precision, side by side, over the full cache-level $\times$ precision grid,
using the kFPS/speedup convention of Sec.~\ref{sec:app_precision}. The
complete grouping grid, in the same raw-plus-ratio form, is in
Tables~\ref{tab:raw_4090_a} and~\ref{tab:raw_4090_b}. As in the aggregate
tables of Secs.~\ref{sec:app_precision}--\ref{sec:app_stage}, $\Delta$ is
formed from the unrounded medians, whereas the $\times$ columns of
Tables~\ref{tab:raw_4090_a}--\ref{tab:raw_4090_b} are the quotients of the two
printed three-significant-figure throughputs; the two may therefore differ by
one unit in the last printed digit (for example $224^2$/FP32 reads $+173\%$
here against $2.74\times$ there, and $224^2$/TF32 $+212\%$ against
$3.11\times$).
$\dagger$: cell fails the $5\%$ CV stability bar. iGEMM (DW-Acc) is
unavailable at every precision on this platform and is omitted; RAGC-C3
(shaded) is the deployed cache level.}
\label{tab:4090}
\end{table*}
\begin{table}[!tb]
\centering
\footnotesize
\setlength{\tabcolsep}{6.95pt}
\begin{tabular}{@{}ll cccccc@{}}
\toprule
Prec. & $L$ & $7^2$ & $14^2$ & $28^2$ & $56^2$ & $112^2$ & $224^2$ \\
\midrule
\multirow{4}{*}{FP32}
 & 13 & 0.56 & 0.58 & 0.59 & 1.31 & 1.64 & 1.32 \\
 & 31 & 0.64 & 0.66 & 1.31 & 1.86 & 2.91 & 2.32 \\
 & 51 & 0.72 & 0.73 & 1.34 & 2.72 & 4.28 & 3.41 \\
 & 101 & 1.52 & 1.46 & 1.86 & 4.26 & 7.35 & 6.09 \\
\midrule
\multirow{4}{*}{TF32}
 & 13 & 0.54 & 0.53 & 0.58 & 1.39 & 2.45 & 1.44 \\
 & 31 & 0.61 & 0.65 & 0.78 & 2.03 & 4.44 & 2.53 \\
 & 51 & 0.68 & 0.68 & 1.13 & 3.09 & 6.44 & 3.73 \\
 & 101 & 1.36 & 1.36 & 1.74 & 4.77 & 11.41 & 6.66 \\
\midrule
\multirow{4}{*}{FP16}
 & 13 & 0.30 & 0.65 & 0.78 & 1.72 & 3.28 & 2.57 \\
 & 31 & 0.34 & 0.74 & 1.13 & 2.96 & 5.72 & 4.62 \\
 & 51 & 0.38 & 0.83 & 1.48 & 4.00 & 8.31 & 6.97 \\
 & 101 & 0.81 & 1.65 & 2.39 & 6.43 & 14.38 & 12.75 \\
\midrule
\multirow{4}{*}{BF16}
 & 13 & 0.55 & 0.62 & 0.78$^{\ast}$ & 1.83 & 2.51 & 2.71 \\
 & 31 & 0.60 & 0.75 & 1.91$^{\ast}$ & 2.67 & 4.41 & 5.03 \\
 & 51 & 0.71 & 0.83 & 1.50$^{\ast}$ & 3.88 & 6.51 & 7.53 \\
 & 101 & 1.00 & 1.58 & 2.39$^{\ast}$ & 6.29 & 11.37 & 13.53 \\
\bottomrule
\end{tabular}
\caption{Kernel-length sweep on one consumer RTX~4090, $B{=}1$, $k{=}1$: speedup
of RAGC-C3 over the cascaded $1{\times}L\!\to\!L{\times}1$ baseline at matched
precision, all four precisions in one table. RAGC-C3 is not re-measured per
$L$, so each column is one RAGC measurement over four baseline measurements.
Twenty-three of the twenty-four columns increase monotonically in $L$, as
Cor.~2 (main paper) predicts; $^{\ast}$ marks the exception, the BF16 $28^2$
column, which dips once at $L{=}51$ and is inside the $B{=}1$ stability caveat
of the text. The grouped ($k{>}1$) rows of this sweep are not repeated here:
they are printed beside their absolute numerators and denominators in
Tables~\ref{tab:rawlen_4090_a}--\ref{tab:rawlen_4090_b} and are aggregated on
the deployed stage diagonal in Table~\ref{tab:stagecross}. Absolute
throughputs for the rows above are in Tables~\ref{tab:raw_4090_a}
and~\ref{tab:rawlen_4090_a}.}
\label{tab:len4090}
\end{table}
%==========================================================================

To evaluate whether the cache-hierarchy result is A800-specific, the
$B{=}1$ protocol is repeated (256 channels, identical RAGC
module definitions and software environment) on one consumer NVIDIA
RTX~4090, now across \emph{all three} cache levels, the Serial-1D
baseline, and \emph{all four} numeric precisions, with raw kFPS reported
alongside every ratio (superseding an earlier, ratio-only, FP32-only
pass on this card). Table~\ref{tab:4090} gives the compact $k{=}1$
raw-plus-speedup view; Tables~\ref{tab:raw_4090_a} and
\ref{tab:raw_4090_b} give the complete grouping grid. The cache
ordering C1${\le}$C2${\le}$C3 and the widening-with-lower-precision trend
both replicate qualitatively at almost every cell, with RAGC-C3 reaching
$2.73\times$ ($2.60$ kFPS) at $224^2$ (FP32)---the number quoted in the
main text---and climbing to $3.12\times$/$6.44\times$/$6.53\times$
($2.84$/$5.37$/$5.61$ kFPS) at the same size under TF32/FP16/BF16, reproducing
the strong reduced-precision advantage seen on the A800
(Sec.~\ref{sec:app_precision}). The rare exceptions to strict
C1${\le}$C2${\le}$C3 ordering occur only at the smallest, most
launch-overhead-dominated maps ($7^2$/$14^2$) and are flagged by the
stability marker below rather than indicating a real crossover. iGEMM
(implicit-GEMM DW-Acc) raised an unsupported-configuration error at
\emph{every} size and precision tested here, unlike on the A800 where
only BF16 fails (Sec.~\ref{sec:app_bf16}). It is recorded as unavailable
without substituting the standard convolution and is omitted from the
table below since every cell would read identically.

\paragraph{Measurement noise on a consumer card.} At $B{=}1$ the timed
iterations are sub-millisecond, and a substantial fraction of the cells
below exceed the $5\%$ CV stability threshold applied throughout this
appendix (marked $\dagger$; a cell is marked if either the operator or
the DW-Std-13 denominator is unstable)---higher than on the datacenter
A800. This variation tracks the consumer card's less deterministic clock
and power management under the tiny, launch-overhead-dominated kernels
this regime produces rather than any change in the operators
themselves, and marked cells are read as directional rather than
exact. The FP32 RAGC-C3 and DW-Std cells at
$28^2$ and above are clean; some auxiliary C2/S1D cells remain marked.
The qualitative story---cache hierarchy improves throughput, and
lower precision widens RAGC's own advantage---holds regardless.

\paragraph{Kernel-length sweep.} The complete $B{=}1$ cascade sweep is
repeated on the RTX~4090 for $L\in\{13,31,51,101\}$, all grouping factors and
all four precisions. Table~\ref{tab:len4090} gives the $k{=}1$ rows, which are
the rows that carry the length claim, in all four precisions at once; the
grouped rows are printed beside their own absolute numerators and denominators
in Tables~\ref{tab:rawlen_4090_a}--\ref{tab:rawlen_4090_b} and are aggregated
on the deployed diagonal in Table~\ref{tab:stagecross}, so they are not
tabulated a third time as bare ratios. Every $k{=}1$ column increases
monotonically with $L$ in FP32, TF32 and FP16; the single exception in the
whole $k{=}1$ grid is the BF16 $28^2$ column, which reads
$0.78/1.91/1.50/2.39$ and dips once at $L{=}51$. The stage-geometric mean
rises from $0.93$ to $2.98\times$ in FP32 and from $1.07$ to $3.41\times$ in
FP16 between $L{=}13$ and $L{=}101$. The $B{=}1$ stability qualification above
applies to this sweep, so these cells are directional.

%==========================================================================
\subsection{Desktop CPU}
\label{sec:app_cpu}
\begin{table*}[!t]
\centering
\footnotesize
\setlength{\tabcolsep}{10.9pt}
\begin{tabular}{llrrrrrrrr}
\toprule
& & \multicolumn{2}{c}{$7^2$} & \multicolumn{2}{c}{$14^2$} &
\multicolumn{2}{c}{$28^2$} & \multicolumn{2}{c}{$56^2$} \\
\cmidrule(lr){3-4}\cmidrule(lr){5-6}\cmidrule(lr){7-8}\cmidrule(lr){9-10}
\textbf{Prec.} & \textbf{Method} & kFPS & $\Delta$ & kFPS & $\Delta$ & kFPS & $\Delta$ & kFPS & $\Delta$ \\
\midrule
\multirow{4}{*}{FP32}
 & DW-Std & 3.23 & base & 1.28 & base & 0.381 & base & 0.0894 & base \\
 & RAGC-C1 & 9.69 & $+$200\% & 6.80 & $+$429\% & 3.25 & $+$752\% & 0.744$^\dagger$ & $+$732\% \\
 & RAGC-C2 & 14.8$^\dagger$ & $+$359\% & 10.6 & $+$725\% & 4.11 & $+$977\% & 1.03 & $+$1055\% \\
 & \cellcolor[gray]{0.92}RAGC-C3 & \cellcolor[gray]{0.92}\textbf{26.9} & \cellcolor[gray]{0.92}$+$734\% & \cellcolor[gray]{0.92}\textbf{32.7} & \cellcolor[gray]{0.92}$+$2444\% & \cellcolor[gray]{0.92}\textbf{14.4} & \cellcolor[gray]{0.92}$+$3681\% & \cellcolor[gray]{0.92}\textbf{2.81} & \cellcolor[gray]{0.92}$+$3045\% \\
\midrule
\multirow{4}{*}{BF16}
 & DW-Std & 0.205$^\dagger$ & base & 0.182$^\dagger$ & base & 0.0561 & base & 0.0158 & base \\
 & RAGC-C1 & 2.10 & $+$925\% & 0.276 & $+$52\% & 0.0479 & $-$15\% & 0.0066 & $-$58\% \\
 & RAGC-C2 & 6.17 & $+$2919\% & 0.340 & $+$87\% & 0.0510 & $-$9\% & 0.0067 & $-$58\% \\
 & \cellcolor[gray]{0.92}RAGC-C3 & \cellcolor[gray]{0.92}9.42 & \cellcolor[gray]{0.92}$+$4507\% & \cellcolor[gray]{0.92}0.354 & \cellcolor[gray]{0.92}$+$94\% & \cellcolor[gray]{0.92}0.0522 & \cellcolor[gray]{0.92}$-$7\% & \cellcolor[gray]{0.92}0.0068 & \cellcolor[gray]{0.92}$-$57\% \\
\bottomrule
\end{tabular}
\caption{Desktop CPU (Intel i7-13700K, 4 threads, $B{=}1$, 256 channels):
throughput (kFPS) and speedup $\Delta$ relative to DW-Std $13{\times}13$ in the
same precision, side by side (same convention as
Sec.~\ref{sec:app_precision}). TF32 does not apply on CPU; FP16 is unavailable
(PyTorch CPU kernel gap, both operators); DW-Acc (iGEMM) is unavailable
(requires CUDA) and is omitted. RAGC-C3 (shaded) is the deployed cache level;
bold marks where it is fastest in absolute terms. $^\dagger$: within-cell CV
above the $3\%$ bar requested on the command line.}
\label{tab:cpu}
\end{table*}
\begin{table}[!tb]
\centering
\footnotesize
\setlength{\tabcolsep}{3.798pt}
\begin{tabular}{ll cccc cccc}
\toprule
& & \multicolumn{4}{c}{FP32} & \multicolumn{4}{c}{BF16} \\
\cmidrule(lr){3-6}\cmidrule(lr){7-10}
$L$ & $k$ & $7^2$ & $14^2$ & $28^2$ & $56^2$ & $7^2$ & $14^2$ & $28^2$ & $56^2$ \\
\midrule
\dep 13 & 1 & 2.10 & 4.30 & 4.21 & 3.16 & 20.49 & 0.90 & 0.23 & 0.09 \\
13 & 2 & 1.86 & 2.45 & 3.60 & 2.70 & 2.37 & 0.47 & 0.16 & 0.12 \\
13 & 4 & 1.72 & 2.26 & 2.33 & 1.59 & 2.18 & 0.32 & 0.24 & 0.18 \\
13 & 8 & 1.84 & 1.79 & 1.28 & 0.68 & 1.96 & 0.49 & 0.36 & 0.18 \\
\dep 31 & 1 & 3.07 & 6.92 & 8.79 & 6.23 & 28.77 & 1.18 & 0.52 & 0.18 \\
31 & 2 & 2.73 & 4.07 & 6.89 & 5.85 & 4.35 & 1.07 & 0.34 & 0.28 \\
31 & 4 & 2.68 & 4.03 & 4.71 & 3.04 & 4.45 & 0.69 & 0.56 & 0.43 \\
31 & 8 & 2.55 & 3.04 & 2.69 & 1.56 & 4.51 & 1.23 & 0.84 & 0.42 \\
\dep 51 & 1 & 4.00 & 9.26 & 13.03 & 9.62 & 38.17 & 1.57 & 0.63 & 0.28 \\
51 & 2 & 3.79 & 5.61 & 10.18 & 8.50 & 6.54 & 1.33 & 0.55 & 0.46 \\
51 & 4 & 3.76 & 5.72 & 7.54 & 4.88 & 7.00 & 1.10 & 0.89 & 0.70 \\
51 & 8 & 3.47 & 4.14 & 4.18 & 2.51 & 7.36 & 1.83 & 1.37 & 0.69 \\
\dep 101 & 1 & 6.21 & 16.10 & 21.19 & 17.78 & 61.35 & 2.49 & 1.16 & 0.54 \\
101 & 2 & 6.36 & 9.52 & 17.00 & 15.34 & 11.65 & 2.18 & 1.01 & 0.89 \\
101 & 4 & 6.58 & 10.13 & 13.02 & 9.33 & 13.53 & 2.14 & 1.75 & 1.38 \\
101 & 8 & 5.41 & 6.91 & 6.72 & 4.76 & 14.48 & 3.51 & 2.71 & 1.36 \\
\bottomrule
\end{tabular}
\caption{Desktop CPU (Intel Core~i7-13700K, 4 threads,
$B{=}1$, 256 channels): speedup of RAGC-C3 over the cascaded
$1{\times}L\!\to\!L{\times}1$ baseline at matched grouping and precision, both
available precisions side by side. RAGC-C3's timing is $L$-independent
(Cor.~2, main paper), so each column is one RAGC measurement over four baseline
measurements. All sixteen $(k,\text{size})$ columns increase monotonically in
$L$ under FP32, and all sixteen under BF16, though the BF16 level is depressed
by the precision pathology discussed with Table~\ref{tab:cpu}. This setting
isolates the length prediction without CUDA, tensor cores or a vendor-tuned
depthwise kernel. FP16 is unavailable on this backend. Table~\ref{tab:raw_cpu}
provides all available absolute CPU values; the $k\in\{2,4\}$ and
$L\in\{31,51\}$ entries are reported as ratios only.}
\label{tab:cpu_serial}
\end{table}
%==========================================================================

To evaluate hardware generalization at the opposite extreme from a
datacenter GPU---no CUDA, no tensor cores, no bespoke kernels at
all---the single-operator protocol is repeated on one desktop CPU (Intel
Core~i7-13700K, FP32/BF16; $B{=}1$; 256 channels). The CPU driver keeps
the same warm-up/IQR/median methodology but differs from the GPU protocol
in four necessary ways: timing uses \texttt{time.\allowbreak perf\_counter()} in
place of CUDA events; stability requires low coefficient of variation
\emph{both} within a run and across repeated runs (adaptively extending
from 10 up to 16 repeats if needed, versus a fixed 5 on GPU); memory is
process RSS (\texttt{psutil}), an approximation flagged as such rather
than the exact allocator statistics available on GPU; and tasks run
strictly sequentially on one process, since concurrent CPU workers would
contend for the same physical cores and defeat the stability goal. TF32
does not exist on CPU and is dropped from the sweep; the accelerated
iGEMM kernel requires the CUDA-only \texttt{depthwise\_\allowbreak conv2d\_\allowbreak implicit\_gemm}
extension and is unavailable on every CPU cell (\texttt{requires\_\allowbreak cuda\_igemm}),
recorded as such rather than substituted.

\paragraph{Source data and provenance.} The tables below come from a single
fully specified sweep, executed in two passes ($7^2$--$28^2$ and $56^2$) with
one fixed configuration: CPU device, four compute threads and one interop
thread, batch size $1$, precisions FP32/BF16/FP16, feature sizes
$7^2/14^2/28^2/56^2$, Serial-1D kernel lengths $\{13,31,51,101\}$ at
$k\!\in\!\{1,2,4,8\}$, ten timed runs extensible by up to six more until a
$3\%$ stability threshold is met, and a $20$\,ms minimum timing window with at
most $1000$ inner loops. Thread count is pinned, which matters: an earlier unpinned exploratory sweep
disagreed with a pinned one by up to $1.5\times$ on shared cells---a property
of the thread configuration, not of the operator---and is excluded. Every
number in this section, including every ratio, comes
from the single pinned sweep above; nothing is mixed across runs. Of the $360$
requested cells ($30$ configurations $\times$ $4$ sizes $\times$ $3$
precisions), $232$ succeeded and $128$ were declined by the harness for two
reasons it reports explicitly. Every FP16 cell fails with an unimplemented
\texttt{Half} error---for RAGC the matrix multiply
(\texttt{"addmm\_impl\_cpu\_"}), for the convolution baselines the convolution
itself (\texttt{"slow\_conv2d\_cpu"})---so this is an ecosystem gap affecting
both operators identically rather than an RAGC limitation. Every DW-Acc cell
fails with \texttt{requires\_\allowbreak cuda\_igemm}, the implicit-GEMM extension being
CUDA-only. Both are recorded as unavailable rather than substituted. Median
within-cell CV is $0.8\%$ and $48$ of the $232$ successful cells exceed the
$3\%$ bar requested on the command line; those are concentrated at $7^2$ and
$14^2$, where absolute times are sub-millisecond, and are treated as
directional. A $224^2$ pass was also attempted but did not complete---its BF16
half was truncated. The reported CPU range is therefore limited to $7^2$
through $56^2$, and no CPU claim is made above $56^2$.

\paragraph{Results.} Under FP32 RAGC leads the standard convolution at every
size this sweep covers, and by a far wider margin than on either GPU:
$8.34\times$ at $7^2$, rising to $25.44\times$ at $14^2$ and a peak of
$37.81\times$ at $28^2$, then easing to $31.45\times$ at $56^2$, with the cache
hierarchy ordered C1${<}$C2${<}$C3 at every size (ratios use the unrounded
measurements underlying Table~\ref{tab:cpu}). The reason is the absence of
the thing RAGC competes against on GPU: there is no vendor-tuned depthwise
kernel here, so the baseline runs a generic grouped convolution while RAGC runs
the same BLAS \texttt{gemm} the platform has optimized for decades. This sweep
stops at $56^2$ and therefore does \emph{not} test the large-map
regime where the GPU results are strongest, and no CPU claim above $56^2$
appears anywhere in this paper. Under BF16 the picture inverts: RAGC is
dramatically faster at $7^2$ ($46.1\times$, because its BMM path stays fast
while the standard convolution's CPU BF16 kernel is already comparatively slow
at this size) but \emph{loses} to the standard convolution from $28^2$ on
($0.93\times$ at $28^2$, $0.43\times$ at $56^2$), because RAGC's own BF16
throughput falls far more steeply with map size than the convolution's does.
Every displayed BF16 cell is also slower than its own
FP32 counterpart, but the slowdown is not uniform---for RAGC-C3 it ranges from
$2.9\times$ at $7^2$ to more than $400\times$ at $56^2$. BF16 is therefore
not a useful deployment precision in this software/hardware configuration,
and the ratio between two slow paths is of limited practical interest. The
measured pattern indicates that PyTorch's CPU BMM kernel has a less mature
large-BF16 path than its
long-optimized (MKL-DNN/oneDNN) convolution kernel in this
environment---the same class of ecosystem-coverage observation as the iGEMM and
grouped-Serial-1D BF16 findings of Sec.~\ref{sec:app_bf16}, not a change in
RAGC's own algorithm. FP32 remains the relevant CPU deployment precision given
this.

\paragraph{The kernel-length prediction replicates without a GPU.}
The same sweep measures the cascaded $1{\times}L\!\to\!L{\times}1$ baseline at
every $L\!\in\!\{13,31,51,101\}$ and every $k$, which lets us test Cor.~2 on a
device with no tensor cores, no CUDA and no vendor-tuned depthwise kernel.
Because the sweep now reaches $56^2$ it covers \emph{all four} stage-native
$(N,k)$ pairs the deployed schedule executes on a $224^2$
input---$(56^2,k{=}1)$, $(28^2,k{=}2)$, $(14^2,k{=}4)$, $(7^2,k{=}8)$---so the
CPU aggregate uses exactly the same definition as the GPU aggregates of
Table~\ref{tab:stagecross} and the three are directly comparable. Averaged
geometrically over those four pairs, RAGC-C3's advantage over the cascade is
$2.62\times$ at $L{=}13$, $4.58\times$ at $31$, $6.64\times$ at $51$ and
$11.35\times$ at $101$ in FP32: monotone in $L$, exactly as predicted, and
never once reversing---indeed all sixteen individual $(k,\text{size})$ columns
of Table~\ref{tab:cpu_serial} are monotone in $L$ under FP32, and so are all
sixteen under BF16. At matched
batch the growth from $L{=}13$ to $L{=}101$ is $2.07\times$ on the A800,
$3.19\times$ on the RTX~4090 and $4.33\times$ on this CPU, all at $B{=}1$; the
A800 reaches $5.58\times$ at $B{=}128$, the regime the CPU cannot exercise. The
\emph{level} at $L{=}13$, by contrast, is platform- and batch-dependent and is
not claimed to agree: at $B{=}1$ it is $2.62\times$ on this CPU, $1.31\times$ on
the A800 and $0.93\times$ on the RTX~4090, a spread of $2.8\times$, while the
A800 reads $2.52\times$ at $B{=}128$. What a datacenter GPU, a consumer GPU and
a four-thread desktop CPU agree on is the \emph{rate}, to within a factor of
$2.1$---consistent with the arithmetic length dependence in Cor.~2 rather
than an effect confined to one vendor library. Under BF16 the comparison
inherits the pathology above: at $L{=}13$ RAGC falls below the cascade from
$14^2$ onward, while longer kernels recover because their baseline cost grows
with $L$. Table~\ref{tab:cpu_serial} retains the full grid, including BF16;
the $L$-scaling predicted by the corollary remains monotonic even where the
ratio is below one.

\paragraph{Raw-record boundary.}
Table~\ref{tab:raw_cpu} prints every CPU throughput held in the submitted
measurement record: the $k\in\{1,8\}$ and $L\in\{13,101\}$ endpoints, but not
the intermediate $k\in\{2,4\}$ or $L\in\{31,51\}$ cells of
Table~\ref{tab:cpu_serial}, which are reported as ratios only. The CPU
conclusions above rest on the endpoints, which the record backs in full.

%==========================================================================
\subsection{Cross-Platform Stage Summary}
\label{sec:app_stage}
\begin{figure*}[!t]
\centering
\includegraphics[width=\textwidth]{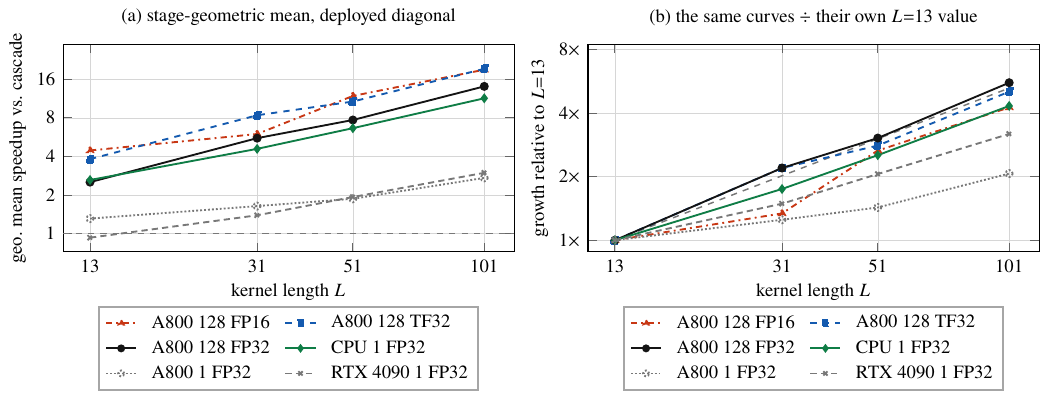}
\caption{RAGC-C3 speedup over the cascaded baseline as kernel length
increases. Both axes are logarithmic. The panels show the same six
of the eleven blocks in Table~\ref{tab:stagecross}.
\emph{(a)} Geometric mean over the four stage-native $(N,k)$ pairs.
\emph{(b)} Each mean divided by its own value at $L{=}13$. The dashed
gray line shows the $L^{0.81}$ trend from Sec.~\ref{sec:app_length}.
Between $L{=}13$ and $101$, the six plotted means grow by
$2.07$--$5.58\times$. The full table spans $2.07$--$6.77\times$.
The number after each device in the legend gives the batch size.
CPU denotes the Intel Core~i7-13700K.}
\label{fig:speed_platform}
\end{figure*}
\begin{table*}[p]
\centering
\footnotesize
\setlength{\tabcolsep}{15.5pt}
\begin{tabular}{@{}lll cccc rr@{}}
\toprule
Prec. & Platform & $L$ & $56^2$ & $28^2$ & $14^2$ & $7^2$ & geo. & growth \\
      &          &     & $k{=}1$ & $k{=}2$ & $k{=}4$ & $k{=}8$ & mean & vs.\ $L{=}13$ \\
\midrule
\multirow{16}{*}{FP32}
 & \multirow{4}{*}{A800 $B{=}128$}
      & 13  & 1.63 & 2.35 & 3.77 & 2.80 & 2.52 & $1.00\times$ \\
 &    & 31  & 3.09 & 4.67 & 7.64 & 8.60 & 5.55 & $2.20\times$ \\
 &    & 51  & 4.73 & 7.16 & 8.19 & 12.59 & 7.69 & $3.05\times$ \\
 &    & 101 & 8.68 & 12.59 & 15.11 & 23.66 & 14.06 & $5.58\times$ \\
\cmidrule(l){2-9}
 & \multirow{4}{*}{A800 $B{=}1$}
      & 13  & 0.65 & 0.80 & 5.24$^{\ast}$ & 1.09 & 1.31 & $1.00\times$ \\
 &    & 31  & 1.12 & 0.95 & 4.33$^{\ast}$ & 1.55 & 1.64 & $1.25\times$ \\
 &    & 51  & 1.62 & 1.13 & 3.11$^{\ast}$ & 2.14 & 1.87 & $1.43\times$ \\
 &    & 101 & 2.84 & 1.72 & 3.38$^{\ast}$ & 3.30 & 2.72 & $2.07\times$ \\
\cmidrule(l){2-9}
 & \multirow{4}{*}{RTX~4090 $B{=}1$}
      & 13  & 1.31 & 0.76 & 0.75 & 1.02 & 0.93 & $1.00\times$ \\
 &    & 31  & 1.86 & 1.13 & 1.11 & 1.60 & 1.39 & $1.49\times$ \\
 &    & 51  & 2.72 & 1.51 & 1.50 & 2.23 & 1.93 & $2.06\times$ \\
 &    & 101 & 4.26 & 2.24 & 2.17 & 3.82 & 2.98 & $3.19\times$ \\
\cmidrule(l){2-9}
 & \multirow{4}{*}{i7-13700K $B{=}1$}
      & 13  & 3.16 & 3.60 & 2.26 & 1.84 & 2.62 & $1.00\times$ \\
 &    & 31  & 6.23 & 6.89 & 4.03 & 2.55 & 4.58 & $1.75\times$ \\
 &    & 51  & 9.62 & 10.18 & 5.72 & 3.47 & 6.64 & $2.53\times$ \\
 &    & 101 & 17.78 & 17.00 & 10.13 & 5.41 & 11.35 & $4.33\times$ \\
\midrule
\multirow{8}{*}{TF32}
 & \multirow{4}{*}{A800 $B{=}128$}
      & 13  & 2.92 & 3.78 & 5.20 & 3.68 & 3.81 & $1.00\times$ \\
 &    & 31  & 5.54 & 7.50 & 11.96 & 9.89 & 8.37 & $2.20\times$ \\
 &    & 51  & 8.47 & 11.54 & 12.84 & 10.47 & 10.71 & $2.81\times$ \\
 &    & 101 & 15.56 & 20.27 & 23.66 & 18.49 & 19.27 & $5.06\times$ \\
\cmidrule(l){2-9}
 & \multirow{4}{*}{A800 $B{=}1$}
      & 13  & 0.94 & 0.73 & 4.08$^{\ast}$ & 1.16 & 1.34 & $1.00\times$ \\
 &    & 31  & 1.62 & 0.87 & 2.28$^{\ast}$ & 1.67 & 1.52 & $1.13\times$ \\
 &    & 51  & 2.35 & 1.05 & 3.23$^{\ast}$ & 2.34 & 2.08 & $1.55\times$ \\
 &    & 101 & 4.11 & 1.56 & 3.38$^{\ast}$ & 3.32 & 2.91 & $2.17\times$ \\
\midrule
\multirow{12}{*}{FP16}
 & \multirow{4}{*}{A800 $B{=}128$}
      & 13  & 4.70 & 6.42 & 6.83$^{\ast}$ & 1.91 & 4.45 & $1.00\times$ \\
 &    & 31  & 9.05 & 9.65 & 3.61$^{\ast}$ & 4.04 & 5.98 & $1.34\times$ \\
 &    & 51  & 13.85 & 48.58 & 4.82$^{\ast}$ & 6.06 & 11.84 & $2.66\times$ \\
 &    & 101 & 25.67 & 60.80 & 7.80$^{\ast}$ & 10.65 & 18.97 & $4.26\times$ \\
\cmidrule(l){2-9}
 & \multirow{4}{*}{A800 $B{=}1$}
      & 13  & 1.26 & 0.90 & 0.88 & 1.13 & 1.03 & $1.00\times$ \\
 &    & 31  & 2.15 & 1.09 & 1.08 & 1.64 & 1.43 & $1.39\times$ \\
 &    & 51  & 3.15 & 1.29 & 1.43 & 1.92 & 1.83 & $1.78\times$ \\
 &    & 101 & 5.52 & 1.92 & 1.88 & 3.88 & 2.97 & $2.88\times$ \\
\cmidrule(l){2-9}
 & \multirow{4}{*}{RTX~4090 $B{=}1$}
      & 13  & 1.72 & 0.81 & 0.72 & 1.31 & 1.07 & $1.00\times$ \\
 &    & 31  & 2.96 & 1.28 & 1.16 & 1.78 & 1.67 & $1.56\times$ \\
 &    & 51  & 4.00 & 1.58 & 1.43 & 2.34 & 2.14 & $2.00\times$ \\
 &    & 101 & 6.43 & 2.36 & 2.17 & 4.09 & 3.41 & $3.19\times$ \\
\midrule
\multirow{8}{*}{BF16}
 & \multirow{4}{*}{RTX~4090 $B{=}1$}
      & 13  & 1.83 & 1.79$^{\ast}$ & 0.80 & 1.14 & 1.32 & $1.00\times$ \\
 &    & 31  & 2.67 & 1.38$^{\ast}$ & 1.23 & 1.75 & 1.68 & $1.27\times$ \\
 &    & 51  & 3.88 & 1.74$^{\ast}$ & 1.69 & 2.57 & 2.32 & $1.76\times$ \\
 &    & 101 & 6.29 & 2.66$^{\ast}$ & 2.45 & 4.29 & 3.64 & $2.76\times$ \\
\cmidrule(l){2-9}
 & \multirow{4}{*}{i7-13700K $B{=}1$}
      & 13  & 0.09 & 0.16 & 0.32 & 1.96 & 0.30 & $1.00\times$ \\
 &    & 31  & 0.18 & 0.34 & 0.69 & 4.51 & 0.67 & $2.23\times$ \\
 &    & 51  & 0.28 & 0.55 & 1.10 & 7.36 & 1.06 & $3.53\times$ \\
 &    & 101 & 0.54 & 1.01 & 2.14 & 14.48 & 2.03 & $6.77\times$ \\
\bottomrule
\end{tabular}
\caption{Speedup of RAGC-C3 over the cascaded
$1{\times}L\!\to\!L{\times}1$ baseline at matched grouping, resolved per
deployed stage, on every platform, for the precisions listed. The four numeric
columns are the sizes the deployed network runs on a $224^2$ input---the stem
downsamples to $56^2$, each stage halves the map, and $k_s{=}2^{s-1}$ doubles
the grouping---so each row is the diagonal the model actually executes.
``geo.\ mean'' is $\big(\prod_{s=1}^{4}r_s\big)^{1/4}$; the geometric mean is
the right average for ratios because it is invariant under inverting the
comparison. ``growth'' divides it by the $L{=}13$ value of the same block,
separating the rate Cor.~2 (main paper) predicts from the platform-dependent
level. Figure~\ref{fig:speed_platform} plots both columns for six blocks.
All eleven geometric means increase with $L$. The ratio of the largest
to the smallest value across blocks is $14.8$ for the means at $L{=}13$
and about $3.3$ for the growth factors at $L{=}101$.
$^{\ast}$ marks the four stage columns that decrease at one or more
steps. FP16 is unavailable on the CPU backend. The A800 BF16 block is
omitted.}
\label{tab:stagecross}
\end{table*}
%==========================================================================

Sections~\ref{sec:app_length}--\ref{sec:app_cpu} run the same length sweep on
three devices. Now that the CPU sweep reaches $56^2$ and therefore covers all
four stage-native $(N,k)$ pairs, one aggregate can be formed on every measured
platform and they can be placed side by side. Table~\ref{tab:stagecross} is
that comparison and is also the single home of the stage-geometric mean in this
appendix: it reports the four per-stage ratios together with their aggregate
and the aggregate's growth, for FP32, TF32, FP16 and BF16, so every geometric
mean quoted anywhere above can be checked against the cells printed beside it.

\paragraph{Growth across platforms.} At $L{=}13$, the FP32 geometric
means in Table~\ref{tab:stagecross} are $0.93\times$ on the RTX~4090,
$2.62\times$ on the CPU and $2.52\times$ on the A800 at $B{=}128$.
Across all eleven blocks, the lowest initial mean is $0.30\times$
(CPU BF16) and the highest is $4.45\times$ (A800 FP16, $B{=}128$).
Each mean increases at every measured step in $L$.
Dividing by the corresponding $L{=}13$ mean gives growth factors at
$L{=}101$ from $2.07\times$ to $6.77\times$. Their ratio is about
$3.3$, compared with $14.8$ for the initial means.
Figure~\ref{fig:speed_platform}(b) compares six of these growth curves
with the $L^{0.81}$ trend fitted in Sec.~\ref{sec:app_length}. The
direction of the effect agrees across devices and precisions, although
its magnitude varies.

The A800 and RTX rows are fully reconstructible from
Tables~\ref{tab:raw_a800_b128_a}--\ref{tab:rawlen_4090_b}. The CPU blocks inherit
the raw-record boundary stated with Table~\ref{tab:cpu_serial}.

\paragraph{Non-monotone stage ratios.} Four of the 44 per-stage
series decrease at one or more steps as $L$ increases from 13 to 31,
51 and 101. Table~\ref{tab:stagecross} marks them with $^{\ast}$.
On the A800 at $B{=}1$, the $14^2$/$k{=}4$ ratios are
$5.24$, $4.33$, $3.11$, $3.38$ in FP32 and
$4.08$, $2.28$, $3.23$, $3.38$ in TF32. In the FP32 series, the
cascaded baseline rises from $2.03$\,kFPS at $L{=}13$ to $2.45$ and
$3.41$\,kFPS at $L{=}31$ and $51$
(Table~\ref{tab:rawlen_a800_b1_a}). The faster baseline lowers the
ratio at fixed RAGC-C3 throughput. The other two series are the
A800 at $B{=}128$ in FP16 on $14^2$/$k{=}4$
($6.83$, $3.61$, $4.82$, $7.80$) and the RTX~4090 at $B{=}1$ in
BF16 on $28^2$/$k{=}2$ ($1.79$, $1.38$, $1.74$, $2.66$).
The geometric means include these values. The analysis of kernel
length in Sec.~\ref{sec:app_length} isolates $k{=}1$.

\paragraph{Why a geometric mean.} The four stages run at different feature-map
sizes and different groupings, so RAGC's advantage differs from stage to stage
and a single summary number must combine four ratios. The geometric mean
$\big(\prod_{s=1}^{4} r_s\big)^{1/4}$ is the appropriate average for ratios:
it is unchanged when the comparison is inverted, i.e.\ the mean of $1/r_s$ is
the reciprocal of the mean of $r_s$, which is false for an arithmetic mean, and
it cannot be dominated by a single large cell. This statistic aggregates one
operator along the diagonal executed by the model; it is not
weighted by each stage's share of whole-model runtime, and it therefore does
not predict the end-to-end figures of Sec.~\ref{sec:app_e2e}, which are
measured directly.

%==========================================================================
\subsection{End-to-End Whole-Model Inference}
\label{sec:app_e2e}
\begin{table*}[!t]
\centering
\footnotesize
\setlength{\tabcolsep}{8.12pt}
\begin{tabular}{l rrrrrrr rrrrrrr}
\toprule
& \multicolumn{7}{c}{$224^2$ input} & \multicolumn{7}{c}{$512^2$ input} \\
\cmidrule(lr){2-8}\cmidrule(lr){9-15}
Operator & $1$ & $8$ & $16$ & $32$ & $64$ & $128$ & $256$ & $1$ & $8$ & $16$ & $32$ & $64$ & $128$ & $256$ \\
\midrule
\multicolumn{15}{l}{\emph{(a) FP32}}\\
DW-Std & 77 & 531 & 679 & 770 & 836 & 871 & 891 & 77 & 157 & 166 & 171 & 175 & 175 & 175 \\
DW-iGEMM & 74 & 436 & 641 & 819 & 965 & 1005 & 1053 & 16 & 85 & 124 & 160 & 188 & 190 & 191 \\
RAGC-C1 & 52 & 433 & 714 & 849 & 946 & 1003 & 1048 & 50 & 172 & 187 & 194 & 202 & 205 & 203 \\
RAGC-C2 & 58 & 492 & 743 & 869 & 959 & 1010 & 1050 & 59 & 175 & 190 & 197 & 202 & 205 & 203 \\
\dep RAGC-C3 & 71 & 548 & 766 & 882 & 966 & 1014 & 1046 & 65 & 178 & 191 & 197 & 204 & 205 & 205 \\
\midrule
\multicolumn{15}{l}{\emph{(b) TF32}}\\
DW-Std & 74 & 606 & 1057 & 1244 & 1355 & 1416 & 1444 & 76 & 243 & 261 & 275 & 276 & 276 & 283 \\
DW-iGEMM & 72 & 580 & 949 & 1386 & 1734 & 1814 & 1845 & 17 & 105 & 170 & 248 & 318 & 313 & 320 \\
RAGC-C1 & 50 & 405 & 802 & 1536 & 1760 & 1887 & 1948 & 47 & 296 & 329 & 356 & 368 & 365 & 379 \\
RAGC-C2 & 56 & 462 & 917 & 1610 & 1800 & 1909 & 1929 & 58 & 301 & 334 & 360 & 371 & 366 & 377 \\
\dep RAGC-C3 & 64 & 522 & 1006 & 1663 & 1825 & 1909 & 1964 & 65 & 319 & 340 & 364 & 372 & 371 & 372 \\
\midrule
\multicolumn{15}{l}{\emph{(c) FP16}}\\
DW-Std & 70 & 534 & 1101 & 1361 & 1515 & 1569 & 1621 & 67 & 277 & 297 & 308 & 315 & 318 & 320 \\
DW-iGEMM & 33 & 253 & 464 & 792 & 1250 & 1297 & 1313 & 4 & 30 & 58 & 104 & 174 & 174 & 174 \\
RAGC-C1 & 46 & 372 & 736 & 1565 & 2190 & 2388 & 2460 & 46 & 362 & 420 & 451 & 470 & 484 & 478 \\
RAGC-C2 & 54 & 418 & 839 & 1714 & 2252 & 2421 & 2507 & 52 & 377 & 414 & 457 & 473 & 485 & 491 \\
\dep RAGC-C3 & 62 & 493 & 947 & 1924 & 2297 & 2444 & 2529 & 65 & 401 & 441 & 456 & 473 & 487 & 490 \\
\midrule
\multicolumn{15}{l}{\emph{(d) BF16}}\\
DW-Std & 93 & 602 & 890 & 974 & 1041 & 1062 & 1075 & 94 & 259 & 272 & 280 & 285 & 286 & 288 \\
DW-iGEMM & --- & --- & --- & --- & --- & --- & --- & --- & --- & --- & --- & --- & --- & --- \\
RAGC-C1 & 58 & 405 & 723 & 1190 & 1302 & 1354 & 1394 & 54 & 334 & 369 & 390 & 403 & 413 & 417 \\
RAGC-C2 & 69 & 470 & 804 & 1210 & 1327 & 1382 & 1401 & 68 & 346 & 375 & 395 & 406 & 413 & 416 \\
\dep RAGC-C3 & 81 & 538 & 881 & 1269 & 1349 & 1388 & 1399 & 80 & 363 & 385 & 402 & 410 & 415 & 418 \\
\bottomrule
\end{tabular}
\caption{Eager inference throughput (img/s) with a reused input tensor for the full
deployed UniRepLKNet-Tiny-shaped network at both input resolutions (single
A800, BatchNorm and GRN/layer-scale fused, eval mode, no gradients; headings
are batch size). Reading one row across both resolutions shows the mechanism:
at $B{=}1$/FP32 the DW-Std host gives $77$ img/s at $224^2$ and $77$ at $512^2$
for $5.2\times$ the pixels, so single-image inference is launch-bound and
RAGC's extra launches cost it the cell; the cache hierarchy removes them
($51.7\!\to\!58.0\!\to\!70.7$ across C1$\to$C2$\to$C3 at $224^2$/FP32/$B{=}1$).
The $B\!\in\!\{8,16\}$ columns come from a two-repeat sweep reported as the
mean; on the overlapping $B{=}32$ column the two protocols agree within $2\%$
on the DW-Std and RAGC-C3 rows. Deployed parameter counts $31{,}729{,}984$
(RAGC at uniform $\Ls\!=\!13$; see the text) and $30{,}935{,}580$ (plain DW).
``---'': no BF16 path. Ratios:
Table~\ref{tab:e2e_ratio}.}
\label{tab:e2e}
\end{table*}
\begin{table}[!tb]
\centering
\footnotesize
\setlength{\tabcolsep}{2pt}
\begin{tabular}{@{}llrrrrrrr@{}}
\toprule
Input & Prec. & $B{=}1$ & $B{=}8$ & $B{=}16$ & $B{=}32$ & $B{=}64$ & $B{=}128$ & $B{=}256$ \\
\midrule
\multirow{4}{*}{$224^2$}
 & FP32 & 0.92 & \textbf{1.03} & 1.13 & 1.15 & 1.16 & 1.16 & 1.17 \\
 & TF32 & 0.87 & 0.86 & 0.95 & \textbf{1.34} & 1.35 & 1.35 & 1.36 \\
 & FP16 & 0.88 & 0.92 & 0.86 & \textbf{1.41} & 1.52 & 1.56 & 1.56 \\
 & BF16 & 0.88 & 0.89 & 0.99 & \textbf{1.30} & 1.29 & 1.31 & 1.30 \\
\midrule
\multirow{4}{*}{$512^2$}
 & FP32 & 0.84 & \textbf{1.14} & 1.15 & 1.15 & 1.17 & 1.17 & 1.17 \\
 & TF32 & 0.85 & \textbf{1.31} & 1.30 & 1.33 & 1.35 & 1.35 & 1.31 \\
 & FP16 & 0.96 & \textbf{1.45} & 1.48 & 1.48 & 1.50 & 1.53 & 1.53 \\
 & BF16 & 0.85 & \textbf{1.40} & 1.41 & 1.44 & 1.44 & 1.45 & 1.45 \\
\bottomrule
\end{tabular}
\caption{End-to-end speedup of RAGC-C3 over the plain DW $13{\times}13$
host, formed from Table~\ref{tab:e2e}. Values ${>}1$ favour RAGC; \textbf{bold} marks the first tabulated batch at which a row crosses $1$. The crossover is set by input size rather than by one universal batch: at $512^2$ every precision has crossed by $B{=}8$ and leads by $1.14$--$1.53\times$ from there on, whereas at $224^2$ only FP32 has crossed by $B{=}8$, $B{=}16$ is parity ($0.86$--$1.13\times$) and the lead becomes uniform at $B{=}32$ ($1.15$--$1.56\times$). Every $B{=}1$ cell trails ($0.84$--$0.96\times$), because single-image inference of a backbone this size is kernel-launch-bound rather than compute-bound (Sec.~\ref{sec:app_e2e}).}
\label{tab:e2e_ratio}
\end{table}
\begin{figure*}[!t]
\centering
\includegraphics[width=\textwidth]{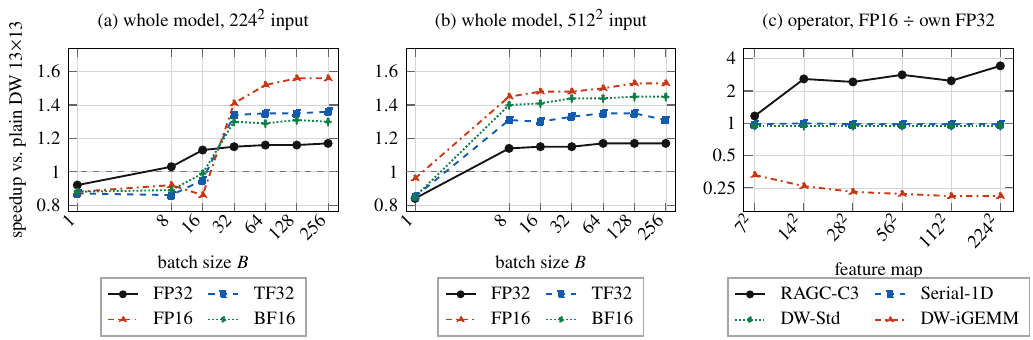}
\caption{The whole-model picture, and the operator behaviour that produces it
(single A800; horizontal axis logarithmic in batch size; the gray dashed line
is parity). \emph{(a)--(b)} End-to-end speedup of the deployed RAGC-C3 network
over the plain DW $13{\times}13$ host at both input resolutions, plotting
Table~\ref{tab:e2e_ratio}. The crossover is set by input size, not by one
universal batch: at $512^2$ every precision has crossed by $B{=}8$, whereas at
$224^2$ only FP32 has, and the lead becomes uniform only at $B{=}32$---a
factor of about four in batch for a $5.2\times$ change in pixels per image,
which is what a fixed per-launch cost predicts. Every $B{=}1$ cell trails.
\emph{(c)} The operator-level reason the reduced-precision curves sit highest:
each operator divided by its own FP32 throughput at $B{=}128$
(Table~\ref{tab:ratios}(e)). RAGC-C3 is the only one of the four that converts
FP16 into throughput; the two convolutional baselines are flat and the bespoke
iGEMM kernel regresses by a factor of three to five.}
\label{fig:speed_e2e}
\end{figure*}
%==========================================================================

The preceding operator grids isolate the spatial mixer. Figure~\ref{fig:speed_e2e} and Tables~\ref{tab:e2e}--\ref{tab:e2e_ratio} report Eager timings for the
\emph{whole} deployed network---stem, four stages and classification
head---for the RAGC-Tiny and DW-$13{\times}13$-Tiny models
(depths $(3,3,18,3)$, dims $(80,160,320,640)$). Everything algebraically
fusible at deploy time is fused before timing: BatchNorm into the preceding
depthwise convolution or RAGC operator, and GRN bias, BatchNorm and
layer-scale into the second pointwise linear; a numeric self-check reproduces
the fused against the unfused computation for $k\!\in\!\{1,2,4,8\}$ and aborts
on mismatch. Each task runs on a \emph{single} GPU, exactly as a single-GPU
inference job would; multiple GPUs only run different tasks concurrently. The
deployed models measure $31{,}729{,}984$ parameters (RAGC, with the static
support held at $\Ls\!=\!13$ in all four stages for this deployment sweep
rather than the classification default $\Ls^{(4)}\!=\!5$; the two differ by
$163{,}840$ parameters in a table that is summed into the tap rows before the
Toeplitz lift, so every tensor shape and every multiply in the timed path is
identical and the throughput and memory columns are unaffected) and
$30{,}935{,}580$ (plain DW $13{\times}13$). The $B{\in}\{8,16\}$ columns of
Tables~\ref{tab:e2e}--\ref{tab:e2e_ratio} were added afterwards to locate
the crossover batch; they come from a two-repeat sweep of the same driver on
the same host and are reported as the mean of the two repeats. On the
overlapping $B{=}32$ column the two protocols agree to within $2\%$ on the
DW-Std and RAGC-C3 rows---the two the speedup is formed from---with a $7\%$
worst case elsewhere (RAGC-C1 under FP16).

% --- inlined from the former gen_tables.tex (no longer a separate file) ---

% --- end inlined tables ---

\paragraph{Batched regime, and where the crossover falls.} RAGC-C3 does not
overtake the plain-DW host at one universal batch: the crossover is set by the
input resolution, as the intermediate columns of Table~\ref{tab:e2e_ratio}
make visible. At $512^2$ it has happened by $B{=}8$ in all four precisions,
and RAGC-C3 leads by $1.14$--$1.53\times$ in every cell from there on;
the sweep resolves batch only at the tabulated points, so we place the
crossing no later than $B{=}8$ rather than interpolating between $B{=}1$ and
$B{=}8$. At
$224^2$ the same crossing costs four times the batch: FP32 crosses at $B{=}8$
($1.03\times$), $B{=}16$ is parity across the four precisions
($0.86$--$1.13\times$; two of the four lie within $5\%$ of unity and all four
within $15\%$), and only at
$B{=}32$ does the lead become uniform, $1.15$--$1.56\times$ thereafter. This
is the batch counterpart of the map-size crossover of
Sec.~\ref{sec:app_precision}: what has to be amortized is a fixed per-launch
cost, so the crossing point is governed by work per launch, and a $512^2$
image carries $5.2\times$ the pixels of a $224^2$ one. Measured, the batch at
which the lead becomes uniform moves from $B{=}32$ at $224^2$ to $B{=}8$ at
$512^2$, a factor of about four, consistent with that pixel ratio; the sweep
resolves batch only at its tabulated points and cannot place the shift more
finely. Within the batched regime the margin is generally larger on
tensor-core paths and is maximal under FP16 (at $224^2$, $1.15$--$1.17\times$
under FP32 against $1.41$--$1.56\times$ under FP16). Against the bespoke
implicit-GEMM kernel the gap is larger still at $512^2$, where that kernel
degrades sharply.

\paragraph{Latency regime, and why it differs.} At $B{=}1$ RAGC-C3 trails the
plain-DW host, at $0.84$--$0.96\times$. The cause is visible in the
\emph{baseline}, not in RAGC: under FP32 the DW host takes $13.01$\,ms per
image at $224^2$ and $12.95$\,ms at $512^2$---a $5.2\times$ increase in pixel
count for no increase in latency at all. Single-image inference of a 31M
backbone is therefore bounded by kernel-launch and scheduling overhead rather
than arithmetic, and in that regime what is compared is the number of
dispatched kernels, not the work they do. RAGC's weight path adds launches,
which the cache hierarchy exists to remove: at $224^2$/FP32/$B{=}1$ throughput
rises $51.7\to58.0\to70.7$ img/s across C1$\to$C2$\to$C3 as first the MLP and
then the gather are eliminated, recovering most but not all of the gap to
DW-Std's $76.9$. Two qualifications keep this from being a general weakness.
First, against the implicit-GEMM kernel---the configuration a large-kernel
deployment would actually ship---RAGC-C3 wins at $B{=}1$ by $4.1\times$ (FP32)
and $16.2\times$ (FP16) at $512^2$, where that kernel falls to $15.9$ and
$4.0$ img/s. Second, the deficit is a fixed per-launch cost and is
amortized quickly in the measured dense-prediction/offline regime---by $B{=}8$
at $512^2$ and by $B{=}32$ at $224^2$ across all four precisions, and, under
FP32 alone, already by $B{=}8$ at both resolutions.
This sweep reuses the input tensor for repeated Eager forwards. Section~H.4 reports a separate deployment benchmark in which Graph replay timing includes a device-to-device input refresh.

\paragraph{Inference memory.} C3 materializes the Toeplitz matrices, so
RAGC's peak allocated memory sits slightly above the baseline: at
$224^2$/FP32, $2.02$ vs.\ $1.99$\,GB at $B{=}128$ and $0.16$ vs.\ $0.13$\,GB
at $B{=}1$---a fixed, batch-independent overhead of ${\approx}30$\,MB,
negligible in the batch regime and proportionally largest at $B{=}1$. The
overhead is the cache itself and is therefore predictable rather than
empirical: Table~\ref{tab:cachemem} gives $28.7$\,MiB of C3 for RAGC-T at
$224^2$ in FP32, which is what the measured ${\approx}30$\,MB gap consists of.
This is
the \emph{inference} picture; the \emph{training} memory saving of Table~1
(main paper) has a different origin---the removal of the Dilated Reparam
Block's stored activations---and the two should not be conflated.

%==========================================================================
\subsection{Cross-Architecture Validation on ConvNeXt-T}
\label{sec:app_convnext}
\begin{table}[!tb]
\centering
\footnotesize
\setlength{\tabcolsep}{3.0pt}
\begin{tabular}{lcccccc}
\toprule
Model & Par & F & Mem & Top-1 & mIoU & Time \\
\midrule
ConvNeXt-T ($7{\times}7$ DW) & 28.6 & 4.5 & \textbf{17.93} & 82.1 & 46.0 & 8:30 \\
\dep $\to$ RAGC ($3{\times}3$ mix) &
29.5 & 4.6 & 18.84 & \textbf{82.3} & \textbf{46.5} & \textbf{5:19} \\
\bottomrule
\end{tabular}
\caption{Controlled cross-architecture substitution on
ConvNeXt-T \citep{appendix_liu2022convnet}: every $7{\times}7$ depthwise convolution
replaced by RAGC, interleaved with $3{\times}3$ blocks as in the
UniRepLKNet-based variants, classification static support. Both rows were
measured under one protocol ($8\times$A800, batch as in
Table~\ref{tab:train}(a), FP32), so all columns are directly comparable. Par in
M, F in G, Mem $=$ peak per-GPU training memory (GB), Time $=$ per-epoch
training time (m:s).}
\label{tab:convnext}
\end{table}
%==========================================================================

A controlled operator substitution on ConvNeXt-T evaluates whether RAGC's
gains extend beyond UniRepLKNet's block design
\citep{appendix_liu2022convnet}: every $7{\times}7$ depthwise convolution in all four
stages is replaced by RAGC, interleaved with fast $3{\times}3$ depthwise mixing
blocks exactly as in the UniRepLKNet-based variants, using the classification
static support ($\Ls^{(4)}{=}5$, $\Ls{=}13$ elsewhere;
Sec.~\ref{sec:app_config}). No other change is made to the ConvNeXt training
recipe, and---unlike a comparison against published figures---\emph{both} rows
of Table~\ref{tab:convnext} were measured under one protocol
($8\times$A800, batch 1024, FP32), so the time and memory columns are directly
comparable.

Per-epoch training time falls from $8{:}30$ to $5{:}19$, a
$\mathbf{1.60\times}$ speedup, at $+0.2$ top-1 and $+0.5$ mIoU for $0.9$M
additional parameters. The training speedup also holds on this second
backbone, which uses a smaller native kernel. The observed top-1 gain
is comparable to the $0.1$--$0.2$ percentage point gains at $224^2$ across
the four UniRepLKNet sizes (Table~1, main paper). On ADE20K, the gain is
$0.5$ mIoU for ConvNeXt-T. In the matched-layout UniRepLKNet-T ablation,
RAGC gains $0.5$ mIoU over the Dilated Reparam Block and $0.9$ over plain DW13
(Table~4, main paper).

\paragraph{Why the memory saving is host-dependent.} Peak training memory moves
in the \emph{opposite} direction here, $17.93\!\to\!18.84$\,GB ($+5.1\%$), whereas on
UniRepLKNet hosts RAGC \emph{saves} $6.6$--$11.2\%$, which Table~1 of the main
paper rounds to $7$--$11\%$. The two
hosts have different things to remove: UniRepLKNet's Dilated Reparam Block
stores activations for five parallel branches, and deleting it more than pays
for the Toeplitz matrices; ConvNeXt's single $7{\times}7$ depthwise layer is
already cheap, so the same matrices are a net addition. The speed advantage
transfers across both tested hosts; the memory advantage is specific to hosts
carrying expensive large-kernel branches.

%==========================================================================
\subsection{Published Global-Mixer Context}
\label{sec:app_mixers}
\begin{table}[!tb]
\centering
\footnotesize
\setlength{\tabcolsep}{1.4pt}
\begin{tabular}{llccc}
\toprule
\textbf{Model} & \textbf{Global mixer} & \textbf{Par} & \textbf{FLOPs} & \textbf{Top-1} \\
\midrule
\multicolumn{5}{l}{\emph{Tiny scale ($\approx$\,26--35\,M)}}\\
GFNet-H-S$^\dagger$        & FFT global filter    & 32   & 4.6 & 81.5 \\
Vim-S$^\dagger$            & bidirectional SSM    & 26   & 5.3 & 80.5 \\
S4ND-ConvNeXt-T$^\dagger$  & multidimensional SSM & 30   & 5.2 & 82.2 \\
VMamba-T$^\dagger$         & selective SSM (SS2D) & 30   & 4.9 & 82.6 \\
MambaVision-T$^\dagger$    & SSM$+$attention      & 31.8 & 4.4 & 82.3 \\
MambaVision-T2$^\dagger$   & SSM$+$attention      & 35.1 & 5.1 & 82.7 \\
\rowcolor[gray]{0.92}\textbf{RAGC-T} & block-Toeplitz BMM & 31.6 & 4.9 & \textbf{83.4} \\
\midrule
\multicolumn{5}{l}{\emph{Small scale ($\approx$\,50--57\,M)}}\\
GFNet-H-B$^\dagger$        & FFT global filter    & 54   & 8.6 & 82.9 \\
MambaVision-S$^\dagger$    & SSM$+$attention      & 50.1 & 7.5 & 83.3 \\
VMamba-S$^\dagger$         & selective SSM (SS2D) & 50   & 8.7 & 83.6 \\
\rowcolor[gray]{0.92}\textbf{RAGC-S} & block-Toeplitz BMM & 56.4 & 9.1 & \textbf{84.0} \\
\bottomrule
\end{tabular}
\captionsetup{justification=appflex}
\caption{Published sub-quadratic global mixers on ImageNet-1K at
$224^2$. $\dagger$ denotes numbers copied from the original papers:
GFNet \citep{appendix_rao2021global}, Vim \citep{appendix_zhu2024vim}, S4ND
\citep{appendix_nguyen2022s4nd}, VMamba \citep{appendix_liu2024vmamba}, MambaVision
\citep{appendix_hatamizadeh2025mambavision}. S4ND and Vim report parameter counts
but no FLOPs; the FLOPs shown for those two rows are the ones tabulated
for them by \citet{appendix_liu2024vmamba}. Recipes and host architectures differ
across rows, as the text states. Par in M, FLOPs in G. MambaVision is a
Mamba--attention \emph{hybrid} and is labelled as such rather than as a
pure SSM.}
\label{tab:mixers_full}
\end{table}
%==========================================================================

Table~\ref{tab:mixers_full} situates RAGC among published sub-quadratic
global-mixing backbones at Tiny/Small scale. RAGC-T and RAGC-S reach $83.4$ and
$84.0$ top-1 within the parameter and FLOP budgets of that scale band, above
every listed model. Each non-RAGC value is copied from the cited publication
under that paper's own recipe, epoch budget, augmentation and host
architecture, so the table places RAGC among alternative routes to a global
receptive field rather than isolating the operator; the controlled operator
experiment is Table~4 (main paper), which swaps RAGC, plain DW $13{\times}13$
and the Dilated Reparam Block one-for-one inside one fixed architecture and
training recipe.

\paragraph{Axial circular convolution.}
ParC-Net-S reports 78.6\% ImageNet-1K top-1 with 5.0M parameters \citep{appendix_zhang2022parc}. Its mobile-scale backbone is smaller than the 31.6M-parameter RAGC-T. Fast-ParC computes its circular operator in the Fourier domain \citep{appendix_yang2022fastparc}. A matched-training comparison with ParC at RAGC-T scale remains open. The cuFFT experiment in Sec.~H.3 instead fixes the learned taps, grouping and zero-padded boundary condition to compare two execution methods for the very same RAGC operator.

%==========================================================================
\begin{table*}[!t]
\centering
\footnotesize
\setlength{\tabcolsep}{3.4pt}
\begin{minipage}[t]{0.482\textwidth}
\renewcommand{\arraystretch}{1.06}
\begin{tabular}[t]{@{}>{\raggedright\arraybackslash}p{.34\linewidth}>{\raggedright\arraybackslash}p{\dimexpr.66\linewidth-2\tabcolsep\relax}@{}}
\toprule
\multicolumn{2}{@{}l}{\emph{(a) Devices}}\\
\midrule
Classification training & $8{\times}$ NVIDIA A800-SXM4 80\,GB on one node; FP32; 1024 resident images per step; optimizer batch 4096 \\
A800 operator and whole-model timing & one NVIDIA A800-SXM4 80\,GB \\
Consumer-GPU timing & one NVIDIA GeForce RTX 4090 \\
CPU timing & Intel Core i7-13700K; four compute threads; one interop thread \\
Dense prediction & host UPerNet and Cascade Mask R-CNN configurations; backbone override only \\
\bottomrule
\end{tabular}
\end{minipage}\hfill%
\begin{minipage}[t]{0.482\textwidth}
\renewcommand{\arraystretch}{1.06}
\begin{tabular}[t]{@{}>{\raggedright\arraybackslash}p{.285\linewidth}>{\raggedright\arraybackslash}p{\dimexpr.715\linewidth-2\tabcolsep\relax}@{}}
\toprule
\multicolumn{2}{@{}l}{\emph{(b) Software stack of the A800 node}}\\
\midrule
Operating system & CentOS Linux 7.9.2009, x86\_64; kernel 4.18.0-80.7.1.el8\_0; glibc 2.17; GCC 4.8.5 \\
Python & 3.7.16 \\
PyTorch & 1.11.0, conda build \pth{py3.7\_\allowbreak cuda11.3\_\allowbreak cudnn8.2.0\_0}; torchvision 0.12.0 \\
CUDA & built against 11.3, with the cuDNN 8.2.0 that build ships; host toolkit 11.8.89; driver 525.60.13 \\
CPU numerics & NumPy 1.21.5 on MKL 2021.4.0 \\
Pinning & none: the stack is the one released for the host architecture \citep{appendix_ding2024unireplknet} \\
\bottomrule
\end{tabular}
\end{minipage}
\caption{Computing environment for the original experiments (Secs.~A--G). Panel~(b) records the A800 training and benchmark node. The PyTorch build supplies cuDNN and uses CUDA~11.3. The host toolkit is 11.8.89. The RTX~4090 and CPU runs use separate workstations. Original operator ratios compare methods on the same device at the same precision. Section~H describes the additional deployment measurements.}
\label{tab:env}
\end{table*}
\section{Scope of the Current Evidence}
\label{sec:app_planned}
The deployment measurements depend on the residency of shape-specific caches. The accuracy evidence also depends on the spatial factorization and on how global blocks are distributed through the network.

\paragraph{(i) A C3 cache is built for one resolution.}
Secs.~C--E measure steady-state throughput. C3 stores $C_sk_s(H_s^2+W_s^2)$ entries per block. A separate cache is needed for each resident shape. Table~\ref{tab:cachemem} gives the FP32 estimates for Tiny: 28.7 MiB at $224^2$, 150.2 MiB at $512^2$, and up to 600.7 MiB for four keys bounded by the latter shape. C2 stores tap tables and has linear floating-point payload in axis length. For the $512^2$ FP16 classifier, Sec.~H.4 reports warm build and capture times, the setup amortization estimate, and the smaller payload of the fused tap-cache path. Section~\ref{sec:model_deployment} also times a controlled alternating two-shape workload. Performance on a live request stream remains unmeasured.

\paragraph{(ii) One RAGC mixer has a spatial-rank constraint.}
Each input/output channel pair sees at most $k$ separable spatial terms (Sec.~\ref{sec:app_equiv}). Replacing the mixed Tiny layout by all-RAGC changes top-1 from 83.4 to 83.1 and single-scale mIoU from 49.3 to 48.1 (Table~\ref{tab:ablation_ext}). Selective stage replacement gives intermediate results (Sec.~H.1). These observations support the choice of layout. A causal attribution to local filter rank would require a separate rank-controlled experiment.

\paragraph{Basis of the numbers.} In the three dagger-marked rows of Table~4
(main paper), the sample standard deviations over three seeds range from
$0.02$ to $0.04$ for top-1 and from $0.05$ to $0.07$ for mIoU.
Unmarked ablations, the P/N/T/S classification sweep and COCO results
use one run per setting. At $224^2$, the observed top-1 gains over UniRepLKNet
are $0.2$ percentage points for P, N and T and $0.1$ for S.
We did not test these single-run differences for statistical significance.
The speed comparisons cover the cached BMM,
native convolution, cascaded 1D and iGEMM backends. Section~H adds cuFFT, Fused and graph-replay measurements. COCO-S differs from the host by 0.1 box AP and 0.3 mask AP in single runs. Distance-masking ablations of the learned taps, target-trained accuracy ceilings and whole application-pipeline latency are unmeasured.

%==========================================================================
\section{Measurement Record and Reproducibility}
\subsection{Complete Raw Measurement Record}
\label{sec:app_raw}
%==========================================================================

The original research archive lists 2,544 operator configurations in
\texttt{measurements/\allowbreak reported\_\allowbreak operator\_\allowbreak throughput.csv}.
It contains 2,500 median throughputs. The remaining 44 configurations
use unsupported DW-iGEMM settings (12 on the A800, 24 on the RTX~4090
and 8 on the CPU).
Each row is uniquely identified by device, batch size, precision, method,
kernel length, grouping, spatial size and source table. The table identifier
distinguishes 288 pairs of measurements at $L{=}13$ that appear in both
the operator and length sweeps. We keep the two runs separate. Each row
also records the platform-specific stability flag and whether the
configuration is supported. For throughput in kFPS, the median iteration
time is $B/\text{kFPS}$ milliseconds.

Tables~\ref{tab:raw_a800_b128_a}--\ref{tab:raw_a800_b1_b} give the A800
operator grids. The length sweeps follow for $B{=}128$
(Tables~\ref{tab:rawlen_a800_b128_a}--\ref{tab:rawlen_a800_b128_b}) and
$B{=}1$ (Tables~\ref{tab:rawlen_a800_b1_a}--\ref{tab:rawlen_a800_b1_b}).
Tables~\ref{tab:raw_4090_a}--\ref{tab:rawlen_4090_b} cover the RTX~4090 and
Table~\ref{tab:raw_cpu} covers the CPU. The 2,500 measured entries
include 80 reference throughputs and 2,420 entries with speedup ratios.

The operator tables use DW-Std $13{\times}13$ as the denominator at the
same precision, size and batch. The length sweeps divide the
$L$-independent RAGC-C3 throughput by the adjacent cascaded baseline.
These ratios use the displayed three-significant-figure values. The
aggregate tables in Secs.~\ref{sec:app_precision}--\ref{sec:app_stage}
use unrounded medians, which can lead to small rounding differences. A dash
indicates an unsupported configuration. We leave those cells unfilled.

\paragraph{Coverage.} The RTX~4090 record covers only $B{=}1$. For the
CPU, we retain the $k\in\{1,8\}$ and $L\in\{13,101\}$ endpoints.
Table~\ref{tab:cpu_serial} gives only ratios at intermediate settings
(Table~\ref{tab:raw_cpu}). The archive provides medians and stability flags.
It omits per-iteration samples, the timing harness, checkpoints and
training logs.

%==========================================================================
\subsection{Reproducibility Notes}
\label{sec:app_repro}
%==========================================================================

\paragraph{Measurement protocol.} One operator-level benchmark harness
produces every cell of Secs.~\ref{sec:app_precision}--\ref{sec:app_bf16}: a
task grid over method, grouping, feature size, batch regime and precision,
CUDA-event timing, IQR outlier removal, an OOM pre-screen, and one module
definition per configuration (RAGC C1/C2/C3, DW-Std, DW-Acc, Serial-1D). It
covers $432$ configurations per A800 batch regime (3 cache levels
$\times$ 4 groupings, 2 depthwise variants and 4 Serial-1D groupings,
each at 6 feature sizes and 4 precisions). For each supported configuration
it records the median, mean, standard deviation,
min/max and 25/75/95/99th-percentile iteration times, the coefficient of
variation, a stability flag, and parameter, buffer, input, peak-allocated and
activation-peak memory. We use a base seed of 42 with a per-GPU offset.
Daggers flag measurements that fail the stability check. The CV
threshold is $5\%$ on the A800 and RTX~4090 and $3\%$ on the CPU.
The RTX~4090 uses the same harness
(Sec.~\ref{sec:app_4090}). The CPU adaptation runs sequentially in one
process and records wall-clock time and process memory
(Sec.~\ref{sec:app_cpu}). A separate driver times whole-model Eager
inference after algebraic layer fusion (Sec.~\ref{sec:app_e2e}).

\newpage
\paragraph{Research archive and public code.}
The original research archive records the operator medians in
Sec.~\ref{sec:app_raw}, the NumPy equivalence checks in
Sec.~\ref{sec:app_equiv} and the cache calculations in
Sec.~\ref{sec:app_impl}. The public repository linked in the main paper
provides the P/N/T/S classifiers, the Tiny dense-prediction backbone,
training and evaluation scripts, and checkpoint links. The blocks follow
the host architecture \citep{appendix_ding2024unireplknet} with the schedules
of Table~\ref{tab:spec}.

In the public repository, \texttt{models/\allowbreak ragc.py} selects C1,
C2, C3 or Fused. The \texttt{benchmarks/} directory contains the operator
driver \texttt{benchmark\_ragc.py}, the Triton kernels in
\texttt{\_cuda/\allowbreak fused\_triton.py} and the Eager/Graph
wrapper in \texttt{execution.py}. The model driver
\texttt{benchmark\_\allowbreak model\_\allowbreak inference.py} compares
RAGC implementations on a common checkpoint and reports synchronized
wall-clock medians. The deployment tables in Secs.~H.4--H.5 use separate
timing drivers with matched DW13 baselines and deploy-time layer fusions.
Their absolute throughputs depend on those protocols.

\paragraph{Computing environment.}
Table~\ref{tab:env} lists the hardware and software for the original benchmarks. The A800 runs use the released host stack. Its cuDNN algorithm choices and iGEMM support affect the cases identified in Secs.~\ref{sec:app_length}, \ref{sec:app_igemm}, \ref{sec:app_bf16} and~\ref{sec:app_stage}. Training and timing protocols appear in Secs.~\ref{sec:app_train}, \ref{sec:app_precision}, \ref{sec:app_4090} and~\ref{sec:app_cpu}.
 
%==========================================================================
\clearpage
%==========================================================================

% BEGIN GENERATED RAW-THROUGHPUT TABLES
% Generated mechanically from measurements/reported_operator_throughput.csv
% by gen_tables.py.  Every printed throughput is a verbatim CSV cell; every
% printed ratio is the quotient of two printed cells.

\begin{table*}[p]
\centering
\footnotesize
\setlength{\tabcolsep}{2.92pt}
\captionsetup{skip=5pt}
\renewcommand{\arraystretch}{0.924}
\setlength{\aboverulesep}{1.1pt}
\setlength{\belowrulesep}{1.1pt}
\begin{tabular}{ll *{12}{r}}
\toprule
\makebox[23.5pt][l]{Prec.} & \makebox[59pt][l]{Configuration} & \multicolumn{2}{c}{$7^2$} & \multicolumn{2}{c}{$14^2$} & \multicolumn{2}{c}{$28^2$} & \multicolumn{2}{c}{$56^2$} & \multicolumn{2}{c}{$112^2$} & \multicolumn{2}{c}{$224^2$} \\
\cmidrule(lr){3-4}\cmidrule(lr){5-6}\cmidrule(lr){7-8}\cmidrule(lr){9-10}\cmidrule(lr){11-12}\cmidrule(lr){13-14}
 & & \makebox[28pt][r]{kFPS} & \makebox[28.5pt][r]{$\times$} & \makebox[28pt][r]{kFPS} & \makebox[28.5pt][r]{$\times$} & \makebox[28pt][r]{kFPS} & \makebox[28.5pt][r]{$\times$} & \makebox[28pt][r]{kFPS} & \makebox[28.5pt][r]{$\times$} & \makebox[28pt][r]{kFPS} & \makebox[28.5pt][r]{$\times$} & \makebox[28pt][r]{kFPS} & \makebox[28.5pt][r]{$\times$} \\
\midrule
 & DW-Std & 399 & base & 107 & base & 27.1 & base & 6.78 & base & 1.69 & base & 0.421 & base \\
 & DW-iGEMM & 1761 & 4.41 & 463 & 4.33 & 78.3 & 2.89 & 11.9 & 1.76 & 1.62 & 0.96 & 0.213 & 0.51 \\
 & RAGC-C1 $k{=}1$ & 321 & 0.80 & 190 & 1.78 & 85.6 & 3.16 & 28.7 & 4.23 & 7.18 & 4.25 & 1.09 & 2.59 \\
 & RAGC-C1 $k{=}2$ & 319 & 0.80 & 194 & 1.81 & 84.5 & 3.12 & 23.4 & 3.45 & 3.74 & 2.21 & 0.569 & 1.35 \\
 & RAGC-C1 $k{=}4$ & 320 & 0.80 & 205 & 1.92 & 81.8 & 3.02 & 15.0 & 2.21 & 2.28 & 1.35 & 0.359 & 0.85 \\
 & RAGC-C1 $k{=}8$ & 334 & 0.84 & 204 & 1.91 & 54.3 & 2.00 & 9.03 & 1.33 & 1.43 & 0.85 & 0.192 & 0.46 \\
 & RAGC-C2 $k{=}1$ & 543 & 1.36 & 259 & 2.42 & 97.0 & 3.58 & 30.1 & 4.44 & 7.23 & 4.28 & 1.09 & 2.59 \\
 & RAGC-C2 $k{=}2$ & 551 & 1.38 & 268 & 2.50 & 95.8 & 3.54 & 24.1 & 3.55 & 3.76 & 2.22 & 0.569 & 1.35 \\
 & RAGC-C2 $k{=}4$ & 579 & 1.45 & 289 & 2.70 & 92.3 & 3.41 & 15.3 & 2.26 & 2.29 & 1.36 & 0.359 & 0.85 \\
 & RAGC-C2 $k{=}8$ & 601 & 1.51 & 278 & 2.60 & 58.9 & 2.17 & 9.15 & 1.35 & 1.44 & 0.85 & 0.192 & 0.46 \\
\rowcolor[gray]{0.94}  & RAGC-C3 $k{=}1$ & 740 & 1.85 & 296 & 2.77 & 102 & 3.76 & 30.5 & 4.50 & 7.31 & 4.33 & 1.10 & 2.61 \\
\rowcolor[gray]{0.94}  & RAGC-C3 $k{=}2$ & 839 & 2.10 & 325 & 3.04 & 102 & 3.76 & 24.7 & 3.64 & 3.79 & 2.24 & 0.571 & 1.36 \\
\rowcolor[gray]{0.94}  & RAGC-C3 $k{=}4$ & 940 & 2.36 & 355 & 3.32 & 98.4 & 3.63 & 15.5 & 2.29 & 2.31 & 1.37 & 0.360 & 0.86 \\
\rowcolor[gray]{0.94}  & RAGC-C3 $k{=}8$ & 940 & 2.36 & 342 & 3.20 & 61.4 & 2.27 & 9.31 & 1.37 & 1.45 & 0.86 & 0.193 & 0.46 \\
 & S1D-13 $k{=}1$ & 1025 & 2.57 & 285 & 2.66 & 74.6 & 2.75 & 18.7 & 2.76 & 4.67 & 2.76 & 1.17 & 2.78 \\
 & S1D-13 $k{=}2$ & 561$^{\dagger}$ & 1.41 & 166 & 1.55 & 43.6 & 1.61 & 11.0 & 1.62 & 2.76 & 1.63 & 0.684 & 1.62 \\
 & S1D-13 $k{=}4$ & 343$^{\dagger}$ & 0.86 & 94.1 & 0.88 & 38.7 & 1.43 & 8.61 & 1.27 & 2.06 & 1.22 & 0.757 & 1.80 \\
\multirow{-18}{*}{FP32} & S1D-13 $k{=}8$ & 227 & 0.57 & 135 & 1.26 & 41.9 & 1.55 & 11.0 & 1.62 & 2.76 & 1.63 & 1.08 & 2.57 \\
\midrule
 & DW-Std & 401 & base & 107 & base & 27.1 & base & 6.78 & base & 1.69 & base & 0.421 & base \\
 & DW-iGEMM & 1761 & 4.39 & 461 & 4.31 & 78.3 & 2.89 & 11.9 & 1.76 & 1.62 & 0.96 & 0.213 & 0.51 \\
 & RAGC-C1 $k{=}1$ & 230 & 0.57 & 150 & 1.40 & 124 & 4.58 & 49.9 & 7.36 & 9.14 & 5.41 & 2.64 & 6.27 \\
 & RAGC-C1 $k{=}2$ & 260 & 0.65 & 237 & 2.21 & 122 & 4.50 & 28.6 & 4.22 & 7.51 & 4.44 & 1.54 & 3.66 \\
 & RAGC-C1 $k{=}4$ & 320 & 0.80 & 257 & 2.40 & 97.1 & 3.58 & 30.3 & 4.47 & 6.44 & 3.81 & 1.16 & 2.76 \\
 & RAGC-C1 $k{=}8$ & 318 & 0.79 & 237 & 2.21 & 104 & 3.84 & 25.6 & 3.78 & 4.70 & 2.78 & 0.828 & 1.97 \\
 & RAGC-C2 $k{=}1$ & 347 & 0.87 & 191 & 1.79 & 150 & 5.54 & 53.4 & 7.88 & 9.26 & 5.48 & 2.66 & 6.32 \\
 & RAGC-C2 $k{=}2$ & 433 & 1.08 & 361 & 3.37 & 149 & 5.50 & 29.8 & 4.40 & 7.63 & 4.51 & 1.55 & 3.68 \\
 & RAGC-C2 $k{=}4$ & 625 & 1.56 & 403 & 3.77 & 113 & 4.17 & 31.9 & 4.71 & 6.36 & 3.76 & 1.15 & 2.73 \\
 & RAGC-C2 $k{=}8$ & 628 & 1.57 & 350 & 3.27 & 121 & 4.46 & 26.1 & 3.85 & 4.63 & 2.74 & 0.820 & 1.95 \\
\rowcolor[gray]{0.94}  & RAGC-C3 $k{=}1$ & 411$^{\dagger}$ & 1.02 & 212 & 1.98 & 163 & 6.01 & 54.6 & 8.05 & 9.33 & 5.52 & 2.67 & 6.34 \\
\rowcolor[gray]{0.94}  & RAGC-C3 $k{=}2$ & 563 & 1.40 & 475 & 4.44 & 165 & 6.09 & 30.4 & 4.48 & 7.72 & 4.57 & 1.58 & 3.75 \\
\rowcolor[gray]{0.94}  & RAGC-C3 $k{=}4$ & 1078 & 2.69 & 556 & 5.20 & 123 & 4.54 & 33.3 & 4.91 & 6.49 & 3.84 & 1.16 & 2.76 \\
\rowcolor[gray]{0.94}  & RAGC-C3 $k{=}8$ & 1078 & 2.69 & 455 & 4.25 & 131 & 4.83 & 27.5 & 4.06 & 4.84 & 2.86 & 0.823 & 1.95 \\
 & S1D-13 $k{=}1$ & 1016 & 2.53 & 286 & 2.67 & 74.6 & 2.75 & 18.7 & 2.76 & 4.67 & 2.76 & 1.17 & 2.78 \\
 & S1D-13 $k{=}2$ & 534 & 1.33 & 166 & 1.55 & 43.6 & 1.61 & 11.0 & 1.62 & 2.75 & 1.63 & 0.684 & 1.62 \\
 & S1D-13 $k{=}4$ & 344 & 0.86 & 107 & 1.00 & 49.2 & 1.82 & 10.5 & 1.55 & 2.51 & 1.49 & 0.896 & 2.13 \\
\multirow{-18}{*}{TF32} & S1D-13 $k{=}8$ & 302 & 0.75 & 135 & 1.26 & 51.9 & 1.92 & 13.5 & 1.99 & 3.40 & 2.01 & 1.09 & 2.59 \\
\bottomrule
\end{tabular}
\caption{Absolute operator throughput and speedup on one A800 (kFPS; 256 channels; $B{=}128$), FP32 and TF32. $\times$ is the speedup over DW-Std $13{\times}13$ at the same precision, size and batch. ``---'': the kernel does not support the configuration; no value is imputed. $^{\dagger}$: CV above the recorded 5\% threshold. Shading marks the deployed C3 level.}
\label{tab:raw_a800_b128_a}
\end{table*}

\begin{table*}[p]
\centering
\footnotesize
\setlength{\tabcolsep}{2.92pt}
\captionsetup{skip=5pt}
\renewcommand{\arraystretch}{0.924}
\setlength{\aboverulesep}{1.1pt}
\setlength{\belowrulesep}{1.1pt}
\begin{tabular}{ll *{12}{r}}
\toprule
\makebox[23.5pt][l]{Prec.} & \makebox[59pt][l]{Configuration} & \multicolumn{2}{c}{$7^2$} & \multicolumn{2}{c}{$14^2$} & \multicolumn{2}{c}{$28^2$} & \multicolumn{2}{c}{$56^2$} & \multicolumn{2}{c}{$112^2$} & \multicolumn{2}{c}{$224^2$} \\
\cmidrule(lr){3-4}\cmidrule(lr){5-6}\cmidrule(lr){7-8}\cmidrule(lr){9-10}\cmidrule(lr){11-12}\cmidrule(lr){13-14}
 & & \makebox[28pt][r]{kFPS} & \makebox[28.5pt][r]{$\times$} & \makebox[28pt][r]{kFPS} & \makebox[28.5pt][r]{$\times$} & \makebox[28pt][r]{kFPS} & \makebox[28.5pt][r]{$\times$} & \makebox[28pt][r]{kFPS} & \makebox[28.5pt][r]{$\times$} & \makebox[28pt][r]{kFPS} & \makebox[28.5pt][r]{$\times$} & \makebox[28pt][r]{kFPS} & \makebox[28.5pt][r]{$\times$} \\
\midrule
 & DW-Std & 380 & base & 101 & base & 25.8 & base & 6.43 & base & 1.60 & base & 0.399 & base \\
 & DW-iGEMM & 590 & 1.55 & 119 & 1.18 & 17.9 & 0.69 & 2.56 & 0.40 & 0.349 & 0.22 & 0.0451 & 0.11 \\
 & RAGC-C1 $k{=}1$ & 303 & 0.80 & 300 & 2.97 & 162 & 6.28 & 73.2 & 11.38 & 17.4 & 10.87 & 3.74 & 9.37 \\
 & RAGC-C1 $k{=}2$ & 285 & 0.75 & 275 & 2.72 & 157 & 6.09 & 51.5 & 8.01 & 10.1 & 6.31 & 1.86 & 4.66 \\
 & RAGC-C1 $k{=}4$ & 283 & 0.74 & 293 & 2.90 & 158 & 6.12 & 42.7 & 6.64 & 7.73 & 4.83 & 1.80 & 4.51 \\
 & RAGC-C1 $k{=}8$ & 339 & 0.89 & 303 & 3.00 & 144 & 5.58 & 29.7 & 4.62 & 7.47 & 4.67 & 1.35 & 3.38 \\
 & RAGC-C2 $k{=}1$ & 604 & 1.59 & 579 & 5.73 & 219 & 8.49 & 82.8 & 12.88 & 17.8 & 11.12 & 3.67 & 9.20 \\
 & RAGC-C2 $k{=}2$ & 514 & 1.35 & 455 & 4.50 & 206 & 7.98 & 56.1 & 8.72 & 10.2 & 6.37 & 1.90 & 4.76 \\
 & RAGC-C2 $k{=}4$ & 536 & 1.41 & 523 & 5.18 & 211 & 8.18 & 44.8 & 6.97 & 7.83 & 4.89 & 1.80 & 4.51 \\
 & RAGC-C2 $k{=}8$ & 683 & 1.80 & 546 & 5.41 & 184 & 7.13 & 31.1 & 4.84 & 7.50 & 4.69 & 1.33 & 3.33 \\
\rowcolor[gray]{0.94}  & RAGC-C3 $k{=}1$ & 868 & 2.28 & 767 & 7.59 & 248 & 9.61 & 86.2 & 13.41 & 18.2 & 11.37 & 3.77 & 9.45 \\
\rowcolor[gray]{0.94}  & RAGC-C3 $k{=}2$ & 933 & 2.46 & 661 & 6.54 & 238 & 9.22 & 57.7 & 8.97 & 10.3 & 6.44 & 1.89 & 4.74 \\
\rowcolor[gray]{0.94}  & RAGC-C3 $k{=}4$ & 940 & 2.47 & 791 & 7.83 & 244 & 9.46 & 46.9 & 7.29 & 8.20 & 5.12 & 1.86 & 4.66 \\
\rowcolor[gray]{0.94}  & RAGC-C3 $k{=}8$ & 1250 & 3.29 & 828$^{\dagger}$ & 8.20 & 208 & 8.06 & 33.0 & 5.13 & 7.92 & 4.95 & 1.38 & 3.46 \\
 & S1D-13 $k{=}1$ & 1000 & 2.63 & 285 & 2.82 & 72.9 & 2.83 & 18.4 & 2.86 & 4.57 & 2.86 & 1.14 & 2.86 \\
 & S1D-13 $k{=}2$ & 470 & 1.24 & 130 & 1.29 & 37.0 & 1.43 & 11.9 & 1.85 & 2.34 & 1.46 & 0.499 & 1.25 \\
 & S1D-13 $k{=}4$ & 498 & 1.31 & 116 & 1.15 & 90.6 & 3.51 & 15.0 & 2.33 & 2.52 & 1.57 & 0.776 & 1.94 \\
\multirow{-18}{*}{FP16} & S1D-13 $k{=}8$ & 635 & 1.67 & 65.3 & 0.65 & 91.5 & 3.55 & 24.1 & 3.75 & 2.76 & 1.72 & 1.11 & 2.78 \\
\bottomrule
\end{tabular}
\caption{As Table~\ref{tab:raw_a800_b128_a}, FP16 and BF16 at $B{=}128$. DW-iGEMM has no BF16 path, so its BF16 row is recorded as unsupported rather than substituted, and no BF16 speedup against it is formed anywhere in this appendix.}
\label{tab:raw_a800_b128_b}
\end{table*}

\begin{table*}[p]
\centering
\footnotesize
\setlength{\tabcolsep}{2.92pt}
\captionsetup{skip=5pt}
\renewcommand{\arraystretch}{0.967}
\setlength{\aboverulesep}{1.1pt}
\setlength{\belowrulesep}{1.1pt}
\begin{tabular}{ll *{12}{r}}
\toprule
\multicolumn{2}{l}{\emph{Table~\ref{tab:raw_a800_b128_b} (continued)}} & \multicolumn{2}{c}{$7^2$} & \multicolumn{2}{c}{$14^2$} & \multicolumn{2}{c}{$28^2$} & \multicolumn{2}{c}{$56^2$} & \multicolumn{2}{c}{$112^2$} & \multicolumn{2}{c}{$224^2$} \\
\cmidrule(lr){3-4}\cmidrule(lr){5-6}\cmidrule(lr){7-8}\cmidrule(lr){9-10}\cmidrule(lr){11-12}\cmidrule(lr){13-14}
\makebox[23.5pt][l]{Prec.} & \makebox[59pt][l]{Configuration} & \makebox[28pt][r]{kFPS} & \makebox[28.5pt][r]{$\times$} & \makebox[28pt][r]{kFPS} & \makebox[28.5pt][r]{$\times$} & \makebox[28pt][r]{kFPS} & \makebox[28.5pt][r]{$\times$} & \makebox[28pt][r]{kFPS} & \makebox[28.5pt][r]{$\times$} & \makebox[28pt][r]{kFPS} & \makebox[28.5pt][r]{$\times$} & \makebox[28pt][r]{kFPS} & \makebox[28.5pt][r]{$\times$} \\
\midrule
 & DW-Std & 379$^{\dagger}$ & base & 102 & base & 25.9 & base & 6.48 & base & 1.62 & base & 0.403 & base \\
 & DW-iGEMM & --- & --- & --- & --- & --- & --- & --- & --- & --- & --- & --- & --- \\
 & RAGC-C1 $k{=}1$ & 325 & 0.86 & 304 & 2.98 & 159 & 6.14 & 71.9 & 11.10 & 17.6 & 10.86 & 3.72 & 9.23 \\
 & RAGC-C1 $k{=}2$ & 306 & 0.81 & 275 & 2.70 & 159 & 6.14 & 51.4 & 7.93 & 10.1 & 6.23 & 1.89 & 4.69 \\
 & RAGC-C1 $k{=}4$ & 307 & 0.81 & 293 & 2.87 & 158 & 6.10 & 42.7 & 6.59 & 7.73 & 4.77 & 1.82 & 4.52 \\
 & RAGC-C1 $k{=}8$ & 321 & 0.85 & 290 & 2.84 & 144 & 5.56 & 29.8 & 4.60 & 7.53 & 4.65 & 1.37 & 3.40 \\
 & RAGC-C2 $k{=}1$ & 625 & 1.65 & 584 & 5.73 & 212 & 8.19 & 82.7 & 12.76 & 17.9 & 11.05 & 3.74 & 9.28 \\
 & RAGC-C2 $k{=}2$ & 584 & 1.54 & 458 & 4.49 & 205 & 7.92 & 56.3 & 8.69 & 10.4 & 6.42 & 1.90 & 4.71 \\
 & RAGC-C2 $k{=}4$ & 573 & 1.51 & 527 & 5.17 & 211 & 8.15 & 45.3 & 6.99 & 7.83 & 4.83 & 1.81 & 4.49 \\
 & RAGC-C2 $k{=}8$ & 665 & 1.75 & 536 & 5.25 & 185 & 7.14 & 31.1 & 4.80 & 7.78 & 4.80 & 1.36 & 3.37 \\
\rowcolor[gray]{0.94}  & RAGC-C3 $k{=}1$ & 791 & 2.09 & 731$^{\dagger}$ & 7.17 & 238 & 9.19 & 86.2 & 13.30 & 18.3 & 11.30 & 3.78 & 9.38 \\
\rowcolor[gray]{0.94}  & RAGC-C3 $k{=}2$ & 1016 & 2.68 & 635 & 6.23 & 238 & 9.19 & 58.5 & 9.03 & 10.3 & 6.36 & 1.94 & 4.81 \\
\rowcolor[gray]{0.94}  & RAGC-C3 $k{=}4$ & 1008 & 2.66 & 791 & 7.75 & 246 & 9.50 & 47.4 & 7.31 & 8.12 & 5.01 & 1.85 & 4.59 \\
\rowcolor[gray]{0.94}  & RAGC-C3 $k{=}8$ & 1225 & 3.23 & 753$^{\dagger}$ & 7.38 & 209 & 8.07 & 33.0 & 5.09 & 8.04 & 4.96 & 1.41 & 3.50 \\
 & S1D-13 $k{=}1$ & 833 & 2.20 & 282 & 2.76 & 72.0 & 2.78 & 18.1 & 2.79 & 4.50 & 2.78 & 1.13 & 2.80 \\
 & S1D-13 $k{=}2$ & 0.462 & 0.001 & 0.385 & 0.004 & 0.308 & 0.01 & 0.287 & 0.04 & 0.263 & 0.16 & 0.242 & 0.60 \\
 & S1D-13 $k{=}4$ & 0.854 & 0.002 & 0.662 & 0.006 & 0.588 & 0.02 & 0.577 & 0.09 & 0.492 & 0.30 & 0.274 & 0.68 \\
\multirow{-18}{*}{BF16} & S1D-13 $k{=}8$ & 1.47 & 0.004 & 1.22 & 0.01 & 1.14 & 0.04 & 1.08 & 0.17 & 0.871 & 0.54 & 0.357 & 0.89 \\
\bottomrule
\end{tabular}
\end{table*}

\begin{table*}[p]
\centering
\footnotesize
\setlength{\tabcolsep}{2.92pt}
\captionsetup{skip=5pt}
\renewcommand{\arraystretch}{0.967}
\setlength{\aboverulesep}{1.1pt}
\setlength{\belowrulesep}{1.1pt}
\begin{tabular}{ll *{12}{r}}
\toprule
\makebox[23.5pt][l]{Prec.} & \makebox[59pt][l]{Configuration} & \multicolumn{2}{c}{$7^2$} & \multicolumn{2}{c}{$14^2$} & \multicolumn{2}{c}{$28^2$} & \multicolumn{2}{c}{$56^2$} & \multicolumn{2}{c}{$112^2$} & \multicolumn{2}{c}{$224^2$} \\
\cmidrule(lr){3-4}\cmidrule(lr){5-6}\cmidrule(lr){7-8}\cmidrule(lr){9-10}\cmidrule(lr){11-12}\cmidrule(lr){13-14}
 & & \makebox[28pt][r]{kFPS} & \makebox[28.5pt][r]{$\times$} & \makebox[28pt][r]{kFPS} & \makebox[28.5pt][r]{$\times$} & \makebox[28pt][r]{kFPS} & \makebox[28.5pt][r]{$\times$} & \makebox[28pt][r]{kFPS} & \makebox[28.5pt][r]{$\times$} & \makebox[28pt][r]{kFPS} & \makebox[28.5pt][r]{$\times$} & \makebox[28pt][r]{kFPS} & \makebox[28.5pt][r]{$\times$} \\
\midrule
 & DW-Std & 23.8 & base & 23.3 & base & 16.8 & base & 4.67 & base & 1.60 & base & 0.415 & base \\
 & DW-iGEMM & 17.1 & 0.72 & 6.10 & 0.26 & 1.31 & 0.08 & 0.194 & 0.04 & 0.0261 & 0.02 & 0.0034 & 0.008 \\
 & RAGC-C1 $k{=}1$ & 3.32 & 0.14 & 3.32 & 0.14 & 3.16 & 0.19 & 2.57 & 0.55 & 2.03 & 1.27 & 0.733 & 1.77 \\
 & RAGC-C1 $k{=}2$ & 2.89 & 0.12 & 2.66 & 0.11 & 2.74 & 0.16 & 2.06 & 0.44 & 1.21 & 0.76 & 0.322 & 0.78 \\
 & RAGC-C1 $k{=}4$ & 2.87 & 0.12 & 2.68 & 0.12 & 2.63 & 0.16 & 1.87 & 0.40 & 0.785 & 0.49 & 0.191 & 0.46 \\
 & RAGC-C1 $k{=}8$ & 2.68 & 0.11 & 2.79 & 0.12 & 2.52 & 0.15 & 1.22 & 0.26 & 0.463 & 0.29 & 0.101 & 0.24 \\
 & RAGC-C2 $k{=}1$ & 7.75 & 0.33 & 7.88 & 0.34 & 7.45 & 0.44 & 5.61 & 1.20 & 3.92 & 2.45 & 0.852 & 2.05 \\
 & RAGC-C2 $k{=}2$ & 5.34 & 0.22 & 5.58 & 0.24 & 5.11 & 0.30 & 4.14 & 0.89 & 1.60 & 1.00 & 0.344 & 0.83 \\
 & RAGC-C2 $k{=}4$ & 5.40 & 0.23 & 5.78 & 0.25 & 5.03 & 0.30 & 2.74 & 0.59 & 0.927 & 0.58 & 0.198 & 0.48 \\
 & RAGC-C2 $k{=}8$ & 5.64 & 0.24 & 5.37 & 0.23 & 4.05 & 0.24 & 1.55 & 0.33 & 0.505 & 0.32 & 0.103 & 0.25 \\
\rowcolor[gray]{0.94}  & RAGC-C3 $k{=}1$ & 15.8 & 0.66 & 15.3 & 0.66 & 11.5 & 0.68 & 8.42 & 1.80 & 5.95 & 3.72 & 1.14 & 2.75 \\
\rowcolor[gray]{0.94}  & RAGC-C3 $k{=}2$ & 10.6 & 0.45 & 10.6 & 0.45 & 9.67 & 0.58 & 6.34 & 1.36 & 2.65 & 1.66 & 0.484 & 1.17 \\
\rowcolor[gray]{0.94}  & RAGC-C3 $k{=}4$ & 10.2 & 0.43 & 10.6 & 0.45 & 8.80 & 0.52 & 4.19 & 0.90 & 1.59 & 0.99 & 0.296 & 0.71 \\
\rowcolor[gray]{0.94}  & RAGC-C3 $k{=}8$ & 9.96 & 0.42 & 10.3 & 0.44 & 5.99 & 0.36 & 2.46 & 0.53 & 0.892 & 0.56 & 0.157 & 0.38 \\
 & S1D-13 $k{=}1$ & 24.4 & 1.03 & 23.3 & 1.00 & 18.8$^{\dagger}$ & 1.12 & 13.0 & 2.78 & 4.28 & 2.67 & 1.13 & 2.72 \\
 & S1D-13 $k{=}2$ & 11.9 & 0.50 & 12.4 & 0.53 & 11.5 & 0.68 & 7.45 & 1.60 & 2.51 & 1.57 & 0.665 & 1.60 \\
 & S1D-13 $k{=}4$ & 11.4 & 0.48 & 2.42 & 0.10 & 2.44 & 0.15 & 2.30 & 0.49 & 1.91 & 1.19 & 0.573 & 1.38 \\
\multirow{-18}{*}{FP32} & S1D-13 $k{=}8$ & 9.13 & 0.38 & 9.21 & 0.40 & 6.64$^{\dagger}$ & 0.40 & 3.76 & 0.81 & 1.62 & 1.01 & 0.618 & 1.49 \\
\midrule
 & DW-Std & 23.3 & base & 23.3 & base & 14.8 & base & 4.96$^{\dagger}$ & base & 1.60 & base & 0.415 & base \\
 & DW-iGEMM & 17.1 & 0.73 & 7.23 & 0.31 & 1.31 & 0.09 & 0.194 & 0.04 & 0.0261 & 0.02 & 0.0034 & 0.008 \\
 & RAGC-C1 $k{=}1$ & 3.01 & 0.13 & 2.95 & 0.13 & 2.81 & 0.19 & 2.60 & 0.52 & 2.47 & 1.54 & 1.37 & 3.30 \\
 & RAGC-C1 $k{=}2$ & 2.66 & 0.11 & 2.64 & 0.11 & 2.45 & 0.17 & 2.23 & 0.45 & 1.54 & 0.96 & 0.570 & 1.37 \\
 & RAGC-C1 $k{=}4$ & 2.82 & 0.12 & 2.78 & 0.12 & 2.59 & 0.17 & 2.47 & 0.50 & 1.13 & 0.71 & 0.359 & 0.87 \\
 & RAGC-C1 $k{=}8$ & 2.81 & 0.12 & 2.78 & 0.12 & 2.61 & 0.18 & 1.87 & 0.38 & 0.738 & 0.46 & 0.203 & 0.49 \\
 & RAGC-C2 $k{=}1$ & 7.29 & 0.31 & 7.29 & 0.31 & 6.60 & 0.45 & 6.51 & 1.31 & 4.98 & 3.11 & 1.89 & 4.55 \\
 & RAGC-C2 $k{=}2$ & 5.46 & 0.23 & 5.43 & 0.23 & 4.86 & 0.33 & 4.93 & 0.99 & 2.30 & 1.44 & 0.643 & 1.55 \\
 & RAGC-C2 $k{=}4$ & 5.58 & 0.24 & 5.37 & 0.23 & 4.74 & 0.32 & 4.56 & 0.92 & 1.46 & 0.91 & 0.386 & 0.93 \\
 & RAGC-C2 $k{=}8$ & 5.58 & 0.24 & 5.40 & 0.23 & 4.91 & 0.33 & 2.75 & 0.55 & 0.857 & 0.54 & 0.209 & 0.50 \\
\rowcolor[gray]{0.94}  & RAGC-C3 $k{=}1$ & 13.4 & 0.58 & 13.8 & 0.59 & 12.1 & 0.82 & 12.2 & 2.46 & 8.57 & 5.36 & 4.05 & 9.76 \\
\rowcolor[gray]{0.94}  & RAGC-C3 $k{=}2$ & 10.7 & 0.46 & 10.6 & 0.45 & 8.88 & 0.60 & 8.72 & 1.76 & 5.17 & 3.23 & 1.40 & 3.37 \\
\rowcolor[gray]{0.94}  & RAGC-C3 $k{=}4$ & 10.2 & 0.44 & 10.6 & 0.45 & 8.80 & 0.59 & 8.88 & 1.79 & 4.21 & 2.63 & 1.02 & 2.46 \\
\rowcolor[gray]{0.94}  & RAGC-C3 $k{=}8$ & 10.9 & 0.47 & 10.6 & 0.45 & 8.49 & 0.57 & 7.69 & 1.55 & 3.20 & 2.00 & 0.698 & 1.68 \\
 & S1D-13 $k{=}1$ & 25.0 & 1.07 & 23.3 & 1.00 & 18.4$^{\dagger}$ & 1.24 & 13.0 & 2.62 & 4.28 & 2.67 & 1.13 & 2.72 \\
 & S1D-13 $k{=}2$ & 12.1 & 0.52 & 12.1 & 0.52 & 12.1 & 0.82 & 7.45 & 1.50 & 2.52 & 1.57 & 0.666 & 1.60 \\
 & S1D-13 $k{=}4$ & 11.1 & 0.48 & 5.22 & 0.22 & 3.28 & 0.22 & 3.09 & 0.62 & 1.91 & 1.19 & 0.574 & 1.38 \\
\multirow{-18}{*}{TF32} & S1D-13 $k{=}8$ & 9.30 & 0.40 & 9.21 & 0.40 & 6.60 & 0.45 & 4.34 & 0.88 & 1.17 & 0.73 & 0.613 & 1.48 \\
\bottomrule
\end{tabular}
\caption{Absolute operator throughput and speedup on one A800 (kFPS; 256 channels; $B{=}1$), FP32 and TF32; conventions as in Table~\ref{tab:raw_a800_b128_a}. Single-image execution is launch-bound on the smallest maps, so $\times$ falls below unity there for every cache level.}
\label{tab:raw_a800_b1_a}
\end{table*}

\begin{table*}[p]
\centering
\footnotesize
\setlength{\tabcolsep}{2.92pt}
\captionsetup{skip=5pt}
\renewcommand{\arraystretch}{0.912}
\setlength{\aboverulesep}{1.1pt}
\setlength{\belowrulesep}{1.1pt}
\begin{tabular}{ll *{12}{r}}
\toprule
\makebox[23.5pt][l]{Prec.} & \makebox[59pt][l]{Configuration} & \multicolumn{2}{c}{$7^2$} & \multicolumn{2}{c}{$14^2$} & \multicolumn{2}{c}{$28^2$} & \multicolumn{2}{c}{$56^2$} & \multicolumn{2}{c}{$112^2$} & \multicolumn{2}{c}{$224^2$} \\
\cmidrule(lr){3-4}\cmidrule(lr){5-6}\cmidrule(lr){7-8}\cmidrule(lr){9-10}\cmidrule(lr){11-12}\cmidrule(lr){13-14}
 & & \makebox[28pt][r]{kFPS} & \makebox[28.5pt][r]{$\times$} & \makebox[28pt][r]{kFPS} & \makebox[28.5pt][r]{$\times$} & \makebox[28pt][r]{kFPS} & \makebox[28.5pt][r]{$\times$} & \makebox[28pt][r]{kFPS} & \makebox[28.5pt][r]{$\times$} & \makebox[28pt][r]{kFPS} & \makebox[28.5pt][r]{$\times$} & \makebox[28pt][r]{kFPS} & \makebox[28.5pt][r]{$\times$} \\
\midrule
 & DW-Std & 23.3 & base & 23.3 & base & 14.4 & base & 5.34 & base & 1.52 & base & 0.394 & base \\
 & DW-iGEMM & 6.10 & 0.26 & 1.85 & 0.08 & 0.293 & 0.02 & 0.0419 & 0.008 & 0.0057 & 0.004 & 0.0007 & 0.002 \\
 & RAGC-C1 $k{=}1$ & 2.97 & 0.13 & 3.11 & 0.13 & 3.09 & 0.21 & 2.71 & 0.51 & 2.77 & 1.82 & 1.56 & 3.96 \\
 & RAGC-C1 $k{=}2$ & 2.71 & 0.12 & 2.64 & 0.11 & 2.64 & 0.18 & 2.29 & 0.43 & 1.72 & 1.13 & 0.662 & 1.68 \\
 & RAGC-C1 $k{=}4$ & 2.54 & 0.11 & 2.53 & 0.11 & 2.50 & 0.17 & 2.58 & 0.48 & 1.24 & 0.82 & 0.419 & 1.06 \\
 & RAGC-C1 $k{=}8$ & 2.77 & 0.12 & 2.74 & 0.12 & 2.57 & 0.18 & 1.99$^{\dagger}$ & 0.37 & 0.828 & 0.54 & 0.249 & 0.63 \\
 & RAGC-C2 $k{=}1$ & 7.88 & 0.34 & 7.81 & 0.34 & 7.94 & 0.55 & 7.94 & 1.49 & 6.93 & 4.56 & 2.33 & 5.91 \\
 & RAGC-C2 $k{=}2$ & 5.61 & 0.24 & 5.61 & 0.24 & 5.61 & 0.39 & 5.34 & 1.00 & 2.76 & 1.82 & 0.768 & 1.95 \\
 & RAGC-C2 $k{=}4$ & 5.37 & 0.23 & 5.68 & 0.24 & 5.55 & 0.39 & 4.52 & 0.85 & 1.71 & 1.12 & 0.467 & 1.19 \\
 & RAGC-C2 $k{=}8$ & 5.52 & 0.24 & 5.49 & 0.24 & 5.19 & 0.36 & 3.30 & 0.62 & 0.995 & 0.65 & 0.262 & 0.66 \\
\rowcolor[gray]{0.94}  & RAGC-C3 $k{=}1$ & 16.0 & 0.69 & 15.5 & 0.67 & 15.5 & 1.08 & 15.8 & 2.96 & 15.3 & 10.07 & 6.73 & 17.08 \\
\rowcolor[gray]{0.94}  & RAGC-C3 $k{=}2$ & 10.4 & 0.45 & 10.5 & 0.45 & 10.5 & 0.73 & 10.4 & 1.95 & 7.18 & 4.72 & 1.96 & 4.97 \\
\rowcolor[gray]{0.94}  & RAGC-C3 $k{=}4$ & 10.2 & 0.44 & 10.1 & 0.43 & 10.2 & 0.71 & 9.30 & 1.74 & 5.95 & 3.91 & 1.63 & 4.14 \\
\rowcolor[gray]{0.94}  & RAGC-C3 $k{=}8$ & 10.3 & 0.44 & 10.4 & 0.45 & 9.77 & 0.68 & 9.57 & 1.79 & 4.61 & 3.03 & 1.23 & 3.12 \\
 & S1D-13 $k{=}1$ & 23.3 & 1.00 & 24.4 & 1.05 & 23.8 & 1.65 & 12.7 & 2.38 & 4.19 & 2.76 & 1.11 & 2.82 \\
 & S1D-13 $k{=}2$ & 12.1 & 0.52 & 11.9 & 0.51 & 11.1 & 0.77 & 6.07 & 1.14 & 2.45 & 1.61 & 0.597 & 1.52 \\
 & S1D-13 $k{=}4$ & 11.2 & 0.48 & 11.4 & 0.49 & 10.1 & 0.70 & 4.40 & 0.82 & 1.67 & 1.10 & 0.740 & 1.88 \\
\multirow{-18}{*}{FP16} & S1D-13 $k{=}8$ & 9.30 & 0.40 & 6.26 & 0.27 & 5.11 & 0.35 & 4.28 & 0.80 & 2.53 & 1.66 & 0.623 & 1.58 \\
\midrule
 & DW-Std & 22.7 & base & 22.2 & base & 14.4 & base & 4.44 & base & 1.53 & base & 0.397 & base \\
 & DW-iGEMM & --- & --- & --- & --- & --- & --- & --- & --- & --- & --- & --- & --- \\
 & RAGC-C1 $k{=}1$ & 3.34 & 0.15 & 3.14 & 0.14 & 3.13 & 0.22 & 2.56 & 0.58 & 2.54 & 1.66 & 1.54 & 3.88 \\
 & RAGC-C1 $k{=}2$ & 2.69 & 0.12 & 2.80 & 0.13 & 2.65 & 0.18 & 2.44 & 0.55 & 1.74 & 1.14 & 0.668 & 1.68 \\
 & RAGC-C1 $k{=}4$ & 2.79 & 0.12 & 2.67 & 0.12 & 2.66 & 0.18 & 2.44 & 0.55 & 1.23 & 0.80 & 0.423 & 1.07 \\
 & RAGC-C1 $k{=}8$ & 2.64 & 0.12 & 2.45 & 0.11 & 2.58 & 0.18 & 1.99 & 0.45 & 0.832 & 0.54 & 0.250 & 0.63 \\
 & RAGC-C2 $k{=}1$ & 7.94 & 0.35 & 8.00 & 0.36 & 7.94 & 0.55 & 7.88 & 1.77 & 6.83 & 4.46 & 2.33 & 5.87 \\
 & RAGC-C2 $k{=}2$ & 5.40 & 0.24 & 5.52 & 0.25 & 5.52 & 0.38 & 5.46 & 1.23 & 2.77 & 1.81 & 0.768 & 1.93 \\
 & RAGC-C2 $k{=}4$ & 5.61 & 0.25 & 5.55 & 0.25 & 5.37 & 0.37 & 4.54 & 1.02 & 1.71 & 1.12 & 0.468 & 1.18 \\
 & RAGC-C2 $k{=}8$ & 5.40 & 0.24 & 5.17 & 0.23 & 5.28 & 0.37 & 3.28$^{\dagger}$ & 0.74 & 0.994 & 0.65 & 0.262 & 0.66 \\
\rowcolor[gray]{0.94}  & RAGC-C3 $k{=}1$ & 16.3 & 0.72 & 16.3 & 0.73 & 15.8 & 1.10 & 15.8 & 3.56 & 16.0 & 10.46 & 6.73 & 16.95 \\
\rowcolor[gray]{0.94}  & RAGC-C3 $k{=}2$ & 10.6 & 0.47 & 10.4 & 0.47 & 10.5 & 0.73 & 10.5 & 2.36 & 7.18 & 4.69 & 1.96 & 4.94 \\
\rowcolor[gray]{0.94}  & RAGC-C3 $k{=}4$ & 10.3 & 0.45 & 10.2 & 0.46 & 10.4 & 0.72 & 9.39 & 2.11 & 5.92 & 3.87 & 1.66 & 4.18 \\
\rowcolor[gray]{0.94}  & RAGC-C3 $k{=}8$ & 10.5 & 0.46 & 10.6 & 0.48 & 9.67 & 0.67 & 9.48 & 2.14 & 4.63 & 3.03 & 1.23 & 3.10 \\
 & S1D-13 $k{=}1$ & 25.0 & 1.10 & 24.4 & 1.10 & 22.7 & 1.58 & 12.5 & 2.82 & 4.17 & 2.73 & 1.09 & 2.75 \\
 & S1D-13 $k{=}2$ & 0.199 & 0.009 & 0.202 & 0.009 & 0.202 & 0.01 & 0.209 & 0.05 & 0.203 & 0.13 & 0.156$^{\dagger}$ & 0.39 \\
 & S1D-13 $k{=}4$ & 0.429 & 0.02 & 0.429 & 0.02 & 0.429 & 0.03 & 0.396 & 0.09 & 0.341$^{\dagger}$ & 0.22 & 0.252 & 0.63 \\
\multirow{-18}{*}{BF16} & S1D-13 $k{=}8$ & 0.842 & 0.04 & 0.841 & 0.04 & 0.828 & 0.06 & 0.629 & 0.14 & 0.605 & 0.40 & 0.339 & 0.85 \\
\bottomrule
\end{tabular}
\caption{As Table~\ref{tab:raw_a800_b1_a}, FP16 and BF16 at $B{=}1$.}
\label{tab:raw_a800_b1_b}
\end{table*}

\begin{table*}[p]
\centering
\footnotesize
\setlength{\tabcolsep}{2.92pt}
\captionsetup{skip=5pt}
\renewcommand{\arraystretch}{0.912}
\setlength{\aboverulesep}{1.1pt}
\setlength{\belowrulesep}{1.1pt}
\begin{tabular}{lll *{12}{r}}
\toprule
\makebox[23.5pt][l]{Prec.} & \makebox[25pt][l]{$L$} & \makebox[28pt][l]{$k$} & \multicolumn{2}{c}{$7^2$} & \multicolumn{2}{c}{$14^2$} & \multicolumn{2}{c}{$28^2$} & \multicolumn{2}{c}{$56^2$} & \multicolumn{2}{c}{$112^2$} & \multicolumn{2}{c}{$224^2$} \\
\cmidrule(lr){4-5}\cmidrule(lr){6-7}\cmidrule(lr){8-9}\cmidrule(lr){10-11}\cmidrule(lr){12-13}\cmidrule(lr){14-15}
 & & & \makebox[28pt][r]{kFPS} & \makebox[28.5pt][r]{$\times$} & \makebox[28pt][r]{kFPS} & \makebox[28.5pt][r]{$\times$} & \makebox[28pt][r]{kFPS} & \makebox[28.5pt][r]{$\times$} & \makebox[28pt][r]{kFPS} & \makebox[28.5pt][r]{$\times$} & \makebox[28pt][r]{kFPS} & \makebox[28.5pt][r]{$\times$} & \makebox[28pt][r]{kFPS} & \makebox[28.5pt][r]{$\times$} \\
\midrule
\rowcolor[gray]{0.94}  & 13 & 1 & 1025 & 0.72 & 286 & 1.03 & 74.7 & 1.37 & 18.7 & 1.63 & 4.67 & 1.57 & 1.17 & 0.94 \\
 & 13 & 2 & 584 & 1.44 & 166 & 1.96 & 43.6 & 2.34 & 11.0 & 2.25 & 2.75 & 1.38 & 0.684 & 0.83 \\
 & 13 & 4 & 346 & 2.72 & 94.2 & 3.77 & 38.0 & 2.59 & 8.61 & 1.80 & 2.06 & 1.12 & 0.757 & 0.48 \\
 & 13 & 8 & 335 & 2.81 & 135 & 2.53 & 41.9 & 1.47 & 10.9 & 0.85 & 2.76 & 0.53 & 1.07 & 0.18 \\
\cmidrule(l){2-15}
\rowcolor[gray]{0.94}  & 31 & 1 & 595 & 1.24 & 154 & 1.92 & 39.6 & 2.58 & 9.85 & 3.10 & 2.46 & 2.97 & 0.612 & 1.80 \\
 & 31 & 2 & 342 & 2.45 & 87.0 & 3.74 & 21.9 & 4.66 & 5.43 & 4.55 & 1.43 & 2.65 & 0.517 & 1.10 \\
 & 31 & 4 & 187 & 5.03 & 46.5 & 7.63 & 11.6 & 8.48 & 4.03 & 3.85 & 1.72 & 1.34 & 0.756 & 0.48 \\
 & 31 & 8 & 109 & 8.62 & 29.0 & 11.79 & 19.9 & 3.09 & 5.47 & 1.70 & 2.64 & 0.55 & 1.07 & 0.18 \\
\cmidrule(l){2-15}
\rowcolor[gray]{0.94}  & 51 & 1 & 405 & 1.83 & 105 & 2.82 & 25.9 & 3.94 & 6.45 & 4.73 & 1.60 & 4.57 & 0.398 & 2.76 \\
 & 51 & 2 & 232 & 3.62 & 59.4 & 5.47 & 14.3 & 7.13 & 3.51 & 7.04 & 1.22 & 3.11 & 0.312 & 1.83 \\
 & 51 & 4 & 124 & 7.58 & 43.3 & 8.20 & 10.6 & 9.28 & 3.43 & 4.52 & 1.70 & 1.36 & 0.438 & 0.82 \\
 & 51 & 8 & 74.6 & 12.60 & 24.0 & 14.25 & 10.2 & 6.02 & 5.48 & 1.70 & 2.55 & 0.57 & 0.651 & 0.30 \\
\cmidrule(l){2-15}
\rowcolor[gray]{0.94}  & 101 & 1 & 224 & 3.30 & 57.9 & 5.11 & 14.5 & 7.03 & 3.51 & 8.69 & 0.863 & 8.47 & 0.214 & 5.14 \\
 & 101 & 2 & 129 & 6.50 & 33.1 & 9.82 & 8.14 & 12.53 & 2.53 & 9.76 & 1.04 & 3.64 & 0.271 & 2.11 \\
 & 101 & 4 & 66.8 & 14.07 & 23.5 & 15.11 & 6.76 & 14.56 & 3.42 & 4.53 & 1.69 & 1.37 & 0.436 & 0.83 \\
\multirow{-16}{*}{FP32} & 101 & 8 & 39.7 & 23.68 & 18.6 & 18.39 & 10.3 & 5.96 & 5.47 & 1.70 & 2.58 & 0.56 & 0.647 & 0.30 \\
\bottomrule
\end{tabular}
\caption{Absolute throughput of the cascaded $1{\times}L\!\to\!L{\times}1$ baseline on one A800 (kFPS; $B{=}128$), FP32 and TF32, for every kernel length, grouping and size, with the matched speedup of RAGC-C3 over it. RAGC-C3 is not re-measured per $L$: its cost is $L$-independent by construction (Cor.~2, main paper), so each $\times$ column divides one RAGC-C3 measurement from Table~\ref{tab:raw_a800_b128_a} or \ref{tab:raw_a800_b128_b} by the baseline printed beside it. Shaded $k{=}1$ rows carry the length claim. Grouped rows are printed as measured and are subject to the cuDNN algorithm-reselection irregularity discussed in Sec.~\ref{sec:app_length}, so no exponent is fitted to them. $^{\dagger}$: CV above the recorded 5\% threshold.}
\label{tab:rawlen_a800_b128_a}
\end{table*}

\begin{table*}[p]
\centering
\footnotesize
\setlength{\tabcolsep}{2.92pt}
\captionsetup{skip=5pt}
\renewcommand{\arraystretch}{1}
\setlength{\aboverulesep}{1.1pt}
\setlength{\belowrulesep}{1.1pt}
\begin{tabular}{lll *{12}{r}}
\toprule
\multicolumn{3}{l}{\emph{Table~\ref{tab:rawlen_a800_b128_a} (continued)}} & \multicolumn{2}{c}{$7^2$} & \multicolumn{2}{c}{$14^2$} & \multicolumn{2}{c}{$28^2$} & \multicolumn{2}{c}{$56^2$} & \multicolumn{2}{c}{$112^2$} & \multicolumn{2}{c}{$224^2$} \\
\cmidrule(lr){4-5}\cmidrule(lr){6-7}\cmidrule(lr){8-9}\cmidrule(lr){10-11}\cmidrule(lr){12-13}\cmidrule(lr){14-15}
\makebox[23.5pt][l]{Prec.} & \makebox[25pt][l]{$L$} & \makebox[28pt][l]{$k$} & \makebox[28pt][r]{kFPS} & \makebox[28.5pt][r]{$\times$} & \makebox[28pt][r]{kFPS} & \makebox[28.5pt][r]{$\times$} & \makebox[28pt][r]{kFPS} & \makebox[28.5pt][r]{$\times$} & \makebox[28pt][r]{kFPS} & \makebox[28.5pt][r]{$\times$} & \makebox[28pt][r]{kFPS} & \makebox[28.5pt][r]{$\times$} & \makebox[28pt][r]{kFPS} & \makebox[28.5pt][r]{$\times$} \\
\midrule
\rowcolor[gray]{0.94}  & 13 & 1 & 1025 & 0.40 & 287 & 0.74 & 74.6 & 2.18 & 18.7 & 2.92 & 4.67 & 2.00 & 1.17 & 2.28 \\
 & 13 & 2 & 590 & 0.95 & 166 & 2.86 & 43.7 & 3.78 & 11.0 & 2.76 & 2.76 & 2.80 & 0.684 & 2.31 \\
 & 13 & 4 & 346 & 3.12 & 107 & 5.20 & 49.3 & 2.49 & 10.5 & 3.17 & 2.51 & 2.59 & 0.758 & 1.53 \\
 & 13 & 8 & 293 & 3.68 & 135 & 3.37 & 51.8 & 2.53 & 13.5 & 2.04 & 3.40 & 1.42 & 1.08 & 0.76 \\
\cmidrule(l){2-15}
\rowcolor[gray]{0.94}  & 31 & 1 & 592 & 0.69 & 155 & 1.37 & 39.6 & 4.12 & 9.85 & 5.54 & 2.46 & 3.79 & 0.612 & 4.36 \\
 & 31 & 2 & 342 & 1.65 & 87.1 & 5.45 & 22.0 & 7.50 & 5.44 & 5.59 & 1.43 & 5.40 & 0.517 & 3.06 \\
 & 31 & 4 & 187 & 5.76 & 46.5 & 11.96 & 11.6 & 10.60 & 4.04 & 8.24 & 1.72 & 3.77 & 0.758 & 1.53 \\
 & 31 & 8 & 109 & 9.89 & 105 & 4.33 & 19.9 & 6.58 & 7.73 & 3.56 & 2.83 & 1.71 & 1.08 & 0.76 \\
\cmidrule(l){2-15}
\rowcolor[gray]{0.94}  & 51 & 1 & 403 & 1.02 & 105 & 2.02 & 25.9 & 6.29 & 6.45 & 8.47 & 1.60 & 5.83 & 0.398 & 6.71 \\
 & 51 & 2 & 232 & 2.43 & 59.4 & 8.00 & 14.3 & 11.54 & 3.51 & 8.66 & 1.22 & 6.33 & 0.312 & 5.06 \\
 & 51 & 4 & 124 & 8.69 & 43.3 & 12.84 & 10.6 & 11.60 & 3.43 & 9.71 & 1.69 & 3.84 & 0.438 & 2.65 \\
 & 51 & 8 & 103 & 10.47 & 28.9 & 15.74 & 10.2 & 12.84 & 5.49 & 5.01 & 2.57 & 1.88 & 0.651 & 1.26 \\
\cmidrule(l){2-15}
\rowcolor[gray]{0.94}  & 101 & 1 & 224 & 1.83 & 57.8 & 3.67 & 14.5 & 11.24 & 3.51 & 15.56 & 0.863 & 10.81 & 0.214 & 12.48 \\
 & 101 & 2 & 129 & 4.36 & 33.1 & 14.35 & 8.14 & 20.27 & 2.53 & 12.02 & 1.04 & 7.42 & 0.271 & 5.83 \\
 & 101 & 4 & 66.8 & 16.14 & 23.5 & 23.66 & 6.76 & 18.20 & 3.41 & 9.77 & 1.69 & 3.84 & 0.436 & 2.66 \\
\multirow{-16}{*}{TF32} & 101 & 8 & 58.3 & 18.49 & 18.7 & 24.33 & 10.3 & 12.72 & 5.47 & 5.03 & 2.57 & 1.88 & 0.647 & 1.27 \\
\bottomrule
\end{tabular}
\end{table*}

\begin{table*}[p]
\centering
\footnotesize
\setlength{\tabcolsep}{2.92pt}
\captionsetup{skip=5pt}
\renewcommand{\arraystretch}{1}
\setlength{\aboverulesep}{1.1pt}
\setlength{\belowrulesep}{1.1pt}
\begin{tabular}{lll *{12}{r}}
\toprule
\makebox[23.5pt][l]{Prec.} & \makebox[25pt][l]{$L$} & \makebox[28pt][l]{$k$} & \multicolumn{2}{c}{$7^2$} & \multicolumn{2}{c}{$14^2$} & \multicolumn{2}{c}{$28^2$} & \multicolumn{2}{c}{$56^2$} & \multicolumn{2}{c}{$112^2$} & \multicolumn{2}{c}{$224^2$} \\
\cmidrule(lr){4-5}\cmidrule(lr){6-7}\cmidrule(lr){8-9}\cmidrule(lr){10-11}\cmidrule(lr){12-13}\cmidrule(lr){14-15}
 & & & \makebox[28pt][r]{kFPS} & \makebox[28.5pt][r]{$\times$} & \makebox[28pt][r]{kFPS} & \makebox[28.5pt][r]{$\times$} & \makebox[28pt][r]{kFPS} & \makebox[28.5pt][r]{$\times$} & \makebox[28pt][r]{kFPS} & \makebox[28.5pt][r]{$\times$} & \makebox[28pt][r]{kFPS} & \makebox[28.5pt][r]{$\times$} & \makebox[28pt][r]{kFPS} & \makebox[28.5pt][r]{$\times$} \\
\midrule
\rowcolor[gray]{0.94}  & 13 & 1 & 1000 & 0.87 & 285 & 2.69 & 73.0 & 3.40 & 18.4 & 4.68 & 4.57 & 3.98 & 1.14 & 3.31 \\
 & 13 & 2 & 563 & 1.66 & 129 & 5.12 & 37.0 & 6.43 & 11.9 & 4.85 & 2.34 & 4.40 & 0.499 & 3.79 \\
 & 13 & 4 & 587 & 1.60 & 116 & 6.82 & 90.6 & 2.69 & 15.0 & 3.13 & 2.52 & 3.25 & 0.776 & 2.40 \\
 & 13 & 8 & 654 & 1.91 & 65.3 & 12.68 & 91.5 & 2.27 & 24.1 & 1.37 & 2.76 & 2.87 & 1.11 & 1.24 \\
\cmidrule(l){2-15}
\rowcolor[gray]{0.94}  & 31 & 1 & 568 & 1.53 & 151 & 5.08 & 38.3 & 6.48 & 9.53 & 9.05 & 2.38 & 7.65 & 0.593 & 6.36 \\
 & 31 & 2 & 374 & 2.49 & 75.6 & 8.74 & 24.6 & 9.67 & 7.11 & 8.12 & 1.53 & 6.73 & 0.497 & 3.80 \\
 & 31 & 4 & 558 & 1.68 & 219 & 3.61 & 60.8 & 4.01 & 15.8 & 2.97 & 1.74 & 4.71 & 0.777 & 2.39 \\
 & 31 & 8 & 309 & 4.05 & 221 & 3.75 & 61.9 & 3.36 & 16.1 & 2.05 & 2.69 & 2.94 & 1.11 & 1.24 \\
\cmidrule(l){2-15}
\rowcolor[gray]{0.94}  & 51 & 1 & 386 & 2.25 & 101 & 7.59 & 25.0 & 9.92 & 6.23 & 13.84 & 1.54 & 11.82 & 0.384 & 9.82 \\
 & 51 & 2 & 224 & 4.17 & 52.7 & 12.54 & 4.89 & 48.67 & 3.02 & 19.11 & 1.05 & 9.81 & 0.275 & 6.87 \\
 & 51 & 4 & 456 & 2.06 & 164 & 4.82 & 44.8 & 5.45 & 11.5 & 4.08 & 2.42 & 3.39 & 0.617 & 3.01 \\
 & 51 & 8 & 206 & 6.07 & 167 & 4.96 & 36.3 & 5.73 & 11.7 & 2.82 & 3.20 & 2.47 & 0.794 & 1.74 \\
\cmidrule(l){2-15}
\rowcolor[gray]{0.94}  & 101 & 1 & 213 & 4.08 & 55.1 & 13.92 & 13.7 & 18.10 & 3.36 & 25.65 & 0.827 & 22.01 & 0.206 & 18.30 \\
 & 101 & 2 & 125 & 7.46 & 42.4 & 15.59 & 3.91 & 60.87 & 2.45 & 23.55 & 1.05 & 9.81 & 0.275 & 6.87 \\
 & 101 & 4 & 117 & 8.03 & 101 & 7.83 & 21.9 & 11.14 & 5.44 & 8.62 & 2.01 & 4.08 & 0.511 & 3.64 \\
\multirow{-16}{*}{FP16} & 101 & 8 & 117 & 10.68 & 103 & 8.04 & 21.9 & 9.50 & 7.22 & 4.57 & 2.62 & 3.02 & 0.666 & 2.07 \\
\midrule
\rowcolor[gray]{0.94}  & 13 & 1 & 992 & 0.80 & 282 & 2.59 & 72.0 & 3.31 & 18.1 & 4.76 & 4.51 & 4.06 & 1.13 & 3.35 \\
 & 13 & 2 & 0.485 & 2094.85 & 0.376 & 1688.83 & 0.304 & 782.89 & 0.287 & 203.83 & 0.262 & 39.31 & 0.236 & 8.22 \\
 & 13 & 4 & 0.850 & 1185.88 & 0.661 & 1196.67 & 0.596 & 412.75 & 0.574 & 82.58 & 0.484 & 16.78 & 0.274 & 6.75 \\
 & 13 & 8 & 1.36 & 900.74 & 1.22 & 617.21 & 1.15 & 181.74 & 1.10 & 30.00 & 0.863 & 9.32 & 0.353 & 3.99 \\
\cmidrule(l){2-15}
\rowcolor[gray]{0.94}  & 31 & 1 & 566 & 1.40 & 150 & 4.87 & 37.8 & 6.30 & 9.44 & 9.13 & 2.35 & 7.79 & 0.585 & 6.46 \\
 & 31 & 2 & 0.374 & 2716.58 & 0.296 & 2145.27 & 0.212 & 1122.64 & 0.201 & 291.04 & 0.184 & 55.98 & 0.157 & 12.36 \\
 & 31 & 4 & 0.615 & 1639.02 & 0.459 & 1723.31 & 0.405 & 607.41 & 0.393 & 120.61 & 0.322 & 25.22 & 0.171 & 10.82 \\
 & 31 & 8 & 0.859 & 1426.08 & 0.790 & 953.16 & 0.757 & 276.09 & 0.741 & 44.53 & 0.641 & 12.54 & 0.214 & 6.59 \\
\cmidrule(l){2-15}
\rowcolor[gray]{0.94}  & 51 & 1 & 383 & 2.07 & 100 & 7.31 & 24.7 & 9.64 & 6.16 & 13.99 & 1.53 & 11.96 & 0.381 & 9.92 \\
 & 51 & 2 & 0.298 & 3409.40 & 0.235 & 2702.13 & 0.157 & 1515.92 & 0.151 & 387.42 & 0.132 & 78.03 & 0.117 & 16.58 \\
 & 51 & 4 & 0.470 & 2144.68 & 0.330 & 2396.97 & 0.296 & 831.08 & 0.287 & 165.16 & 0.226 & 35.93 & 0.118 & 15.68 \\
 & 51 & 8 & 0.631 & 1941.36 & 0.558 & 1349.46 & 0.575 & 363.48 & 0.556 & 59.35 & 0.476 & 16.89 & 0.131 & 10.76 \\
\cmidrule(l){2-15}
\rowcolor[gray]{0.94}  & 101 & 1 & 211 & 3.75 & 54.8 & 13.34 & 13.7 & 17.37 & 3.33 & 25.89 & 0.822 & 22.26 & 0.204 & 18.53 \\
 & 101 & 2 & 0.201 & 5054.73 & 0.148 & 4290.54 & 0.0948 & 2510.55 & 0.0917 & 637.95 & 0.0806 & 127.79 & 0.0686 & 28.28 \\
 & 101 & 4 & 0.310 & 3251.61 & 0.199 & 3974.87 & 0.178 & 1382.02 & 0.173 & 273.99 & 0.136 & 59.71 & 0.0563 & 32.86 \\
\multirow{-16}{*}{BF16} & 101 & 8 & 0.411 & 2980.54 & 0.336 & 2241.07 & 0.349 & 598.85 & 0.348 & 94.83 & 0.290 & 27.72 & 0.0728 & 19.37 \\
\bottomrule
\end{tabular}
\caption{As Table~\ref{tab:rawlen_a800_b128_a}, FP16 and BF16 at $B{=}128$. The anomalously slow grouped-BF16 baseline cells are preserved exactly as measured and are analysed in Sec.~\ref{sec:app_bf16}; they are not corrected, removed or replaced.}
\label{tab:rawlen_a800_b128_b}
\end{table*}

\begin{table*}[p]
\centering
\footnotesize
\setlength{\tabcolsep}{2.92pt}
\captionsetup{skip=5pt}
\renewcommand{\arraystretch}{1}
\setlength{\aboverulesep}{1.1pt}
\setlength{\belowrulesep}{1.1pt}
\begin{tabular}{lll *{12}{r}}
\toprule
\makebox[23.5pt][l]{Prec.} & \makebox[25pt][l]{$L$} & \makebox[28pt][l]{$k$} & \multicolumn{2}{c}{$7^2$} & \multicolumn{2}{c}{$14^2$} & \multicolumn{2}{c}{$28^2$} & \multicolumn{2}{c}{$56^2$} & \multicolumn{2}{c}{$112^2$} & \multicolumn{2}{c}{$224^2$} \\
\cmidrule(lr){4-5}\cmidrule(lr){6-7}\cmidrule(lr){8-9}\cmidrule(lr){10-11}\cmidrule(lr){12-13}\cmidrule(lr){14-15}
 & & & \makebox[28pt][r]{kFPS} & \makebox[28.5pt][r]{$\times$} & \makebox[28pt][r]{kFPS} & \makebox[28.5pt][r]{$\times$} & \makebox[28pt][r]{kFPS} & \makebox[28.5pt][r]{$\times$} & \makebox[28pt][r]{kFPS} & \makebox[28.5pt][r]{$\times$} & \makebox[28pt][r]{kFPS} & \makebox[28.5pt][r]{$\times$} & \makebox[28pt][r]{kFPS} & \makebox[28.5pt][r]{$\times$} \\
\midrule
\rowcolor[gray]{0.94}  & 13 & 1 & 23.8 & 0.66 & 24.4 & 0.63 & 23.8 & 0.48 & 13.0 & 0.65 & 4.28 & 1.39 & 1.13 & 1.01 \\
 & 13 & 2 & 12.5 & 0.85 & 12.2 & 0.87 & 12.1 & 0.80 & 7.45 & 0.85 & 2.53 & 1.05 & 0.666 & 0.73 \\
 & 13 & 4 & 11.2 & 0.91 & 2.03 & 5.22 & 1.96 & 4.49 & 2.51 & 1.67 & 1.91 & 0.83 & 0.575 & 0.51 \\
 & 13 & 8 & 9.13 & 1.09 & 10.1 & 1.02 & 7.81 & 0.77 & 4.38 & 0.56 & 1.63 & 0.55 & 0.620 & 0.25 \\
\cmidrule(l){2-15}
\rowcolor[gray]{0.94}  & 31 & 1 & 23.8 & 0.66 & 23.8 & 0.64 & 19.5 & 0.59 & 7.51 & 1.12 & 2.29 & 2.60 & 0.601 & 1.90 \\
 & 31 & 2 & 11.5 & 0.92 & 11.8 & 0.90 & 10.2 & 0.95 & 4.19 & 1.51 & 1.27 & 2.09 & 0.327 & 1.48 \\
 & 31 & 4 & 9.21 & 1.11 & 2.45 & 4.33 & 1.96 & 4.49 & 1.46 & 2.87 & 0.974 & 1.63 & 0.292 & 1.01 \\
 & 31 & 8 & 6.42 & 1.55 & 7.08 & 1.45 & 4.34 & 1.38 & 2.35 & 1.05 & 0.559 & 1.60 & 0.279 & 0.56 \\
\cmidrule(l){2-15}
\rowcolor[gray]{0.94}  & 51 & 1 & 20.8 & 0.76 & 18.6$^{\dagger}$ & 0.82 & 14.8 & 0.78 & 5.19 & 1.62 & 1.51 & 3.94 & 0.392 & 2.91 \\
 & 51 & 2 & 10.3 & 1.03 & 10.5 & 1.01 & 8.57 & 1.13 & 2.86 & 2.22 & 0.826 & 3.21 & 0.210 & 2.30 \\
 & 51 & 4 & 7.81 & 1.31 & 3.41 & 3.11 & 3.29 & 2.67 & 2.08 & 2.01 & 0.632 & 2.52 & 0.160 & 1.85 \\
 & 51 & 8 & 4.65 & 2.14 & 5.22 & 1.97 & 3.50 & 1.71 & 1.55 & 1.59 & 0.438 & 2.04 & 0.241 & 0.65 \\
\cmidrule(l){2-15}
\rowcolor[gray]{0.94}  & 101 & 1 & 14.8 & 1.07 & 17.0 & 0.90 & 9.86 & 1.17 & 2.96 & 2.84 & 0.826 & 7.20 & 0.212 & 5.38 \\
 & 101 & 2 & 7.94 & 1.34 & 8.57 & 1.24 & 5.61 & 1.72 & 1.64 & 3.87 & 0.447 & 5.93 & 0.112 & 4.32 \\
 & 101 & 4 & 4.88 & 2.09 & 3.14 & 3.38 & 2.42 & 3.64 & 1.18 & 3.55 & 0.228 & 6.97 & 0.139 & 2.13 \\
\multirow{-16}{*}{FP32} & 101 & 8 & 3.01$^{\dagger}$ & 3.31 & 3.17 & 3.25 & 2.11 & 2.84 & 0.847 & 2.90 & 0.405 & 2.20 & 0.249 & 0.63 \\
\midrule
\rowcolor[gray]{0.94}  & 13 & 1 & 23.8 & 0.56 & 23.8 & 0.58 & 22.7 & 0.53 & 13.0 & 0.94 & 4.28 & 2.00 & 1.13 & 3.58 \\
 & 13 & 2 & 12.2 & 0.88 & 11.9 & 0.89 & 12.1 & 0.73 & 7.51 & 1.16 & 2.52 & 2.05 & 0.667 & 2.10 \\
 & 13 & 4 & 11.4 & 0.89 & 2.60 & 4.08 & 2.78 & 3.17 & 2.70 & 3.29 & 1.92 & 2.19 & 0.574 & 1.78 \\
 & 13 & 8 & 9.39 & 1.16 & 10.1 & 1.05 & 7.75 & 1.10 & 4.40 & 1.75 & 1.15 & 2.78 & 0.612 & 1.14 \\
\cmidrule(l){2-15}
\rowcolor[gray]{0.94}  & 31 & 1 & 23.3 & 0.58 & 23.8 & 0.58 & 19.1 & 0.63 & 7.51 & 1.62 & 2.29 & 3.74 & 0.601 & 6.74 \\
 & 31 & 2 & 11.6 & 0.92 & 11.8 & 0.90 & 10.2 & 0.87 & 4.21 & 2.07 & 1.27 & 4.07 & 0.327 & 4.28 \\
 & 31 & 4 & 9.21 & 1.11 & 4.65 & 2.28 & 3.15 & 2.79 & 3.17 & 2.80 & 0.976 & 4.31 & 0.292 & 3.49 \\
 & 31 & 8 & 6.51 & 1.67 & 7.08 & 1.50 & 4.81 & 1.77 & 2.34 & 3.29 & 0.544 & 5.88 & 0.289 & 2.42 \\
\cmidrule(l){2-15}
\rowcolor[gray]{0.94}  & 51 & 1 & 20.8 & 0.64 & 22.2 & 0.62 & 14.8 & 0.82 & 5.19 & 2.35 & 1.51 & 5.68 & 0.392 & 10.33 \\
 & 51 & 2 & 11.1 & 0.96 & 10.7 & 0.99 & 8.42 & 1.05 & 2.85 & 3.06 & 0.826 & 6.26 & 0.210 & 6.67 \\
 & 51 & 4 & 7.69 & 1.33 & 3.28 & 3.23 & 3.28 & 2.68 & 2.08 & 4.27 & 0.632 & 6.66 & 0.163 & 6.26 \\
 & 51 & 8 & 4.65 & 2.34 & 5.25 & 2.02 & 3.51 & 2.42 & 1.55 & 4.96 & 0.448 & 7.14 & 0.248 & 2.81 \\
\cmidrule(l){2-15}
\rowcolor[gray]{0.94}  & 101 & 1 & 15.0 & 0.89 & 16.8 & 0.82 & 10.1 & 1.20 & 2.97 & 4.11 & 0.826 & 10.38 & 0.212 & 19.10 \\
 & 101 & 2 & 8.00 & 1.34 & 8.72 & 1.22 & 5.68 & 1.56 & 1.64 & 5.32 & 0.447 & 11.57 & 0.112 & 12.50 \\
 & 101 & 4 & 4.88 & 2.09 & 3.14 & 3.38 & 2.40 & 3.67 & 1.17 & 7.59 & 0.228 & 18.46 & 0.136 & 7.50 \\
\multirow{-16}{*}{TF32} & 101 & 8 & 3.28 & 3.32 & 2.92$^{\dagger}$ & 3.63 & 2.10 & 4.04 & 0.847 & 9.08 & 0.398 & 8.04 & 0.252 & 2.77 \\
\bottomrule
\end{tabular}
\caption{Absolute cascaded-baseline throughput and matched RAGC-C3 speedup on one A800 at $B{=}1$, FP32 and TF32; conventions as in Table~\ref{tab:rawlen_a800_b128_a}.}
\label{tab:rawlen_a800_b1_a}
\end{table*}

\begin{table*}[p]
\centering
\footnotesize
\setlength{\tabcolsep}{2.92pt}
\captionsetup{skip=5pt}
\renewcommand{\arraystretch}{1}
\setlength{\aboverulesep}{1.1pt}
\setlength{\belowrulesep}{1.1pt}
\begin{tabular}{lll *{12}{r}}
\toprule
\makebox[23.5pt][l]{Prec.} & \makebox[25pt][l]{$L$} & \makebox[28pt][l]{$k$} & \multicolumn{2}{c}{$7^2$} & \multicolumn{2}{c}{$14^2$} & \multicolumn{2}{c}{$28^2$} & \multicolumn{2}{c}{$56^2$} & \multicolumn{2}{c}{$112^2$} & \multicolumn{2}{c}{$224^2$} \\
\cmidrule(lr){4-5}\cmidrule(lr){6-7}\cmidrule(lr){8-9}\cmidrule(lr){10-11}\cmidrule(lr){12-13}\cmidrule(lr){14-15}
 & & & \makebox[28pt][r]{kFPS} & \makebox[28.5pt][r]{$\times$} & \makebox[28pt][r]{kFPS} & \makebox[28.5pt][r]{$\times$} & \makebox[28pt][r]{kFPS} & \makebox[28.5pt][r]{$\times$} & \makebox[28pt][r]{kFPS} & \makebox[28.5pt][r]{$\times$} & \makebox[28pt][r]{kFPS} & \makebox[28.5pt][r]{$\times$} & \makebox[28pt][r]{kFPS} & \makebox[28.5pt][r]{$\times$} \\
\midrule
\rowcolor[gray]{0.94}  & 13 & 1 & 23.3 & 0.69 & 24.4 & 0.64 & 22.7 & 0.68 & 12.5 & 1.26 & 4.21 & 3.63 & 1.11 & 6.06 \\
 & 13 & 2 & 11.9 & 0.87 & 11.8 & 0.89 & 11.6 & 0.91 & 7.23 & 1.44 & 2.46 & 2.92 & 0.597 & 3.28 \\
 & 13 & 4 & 11.6 & 0.88 & 11.5 & 0.88 & 10.2 & 1.00 & 4.46 & 2.09 & 1.67 & 3.56 & 0.739 & 2.21 \\
 & 13 & 8 & 9.13 & 1.13 & 6.73 & 1.55 & 5.52 & 1.77 & 4.30 & 2.23 & 2.53 & 1.82 & 0.624 & 1.97 \\
\cmidrule(l){2-15}
\rowcolor[gray]{0.94}  & 31 & 1 & 23.3 & 0.69 & 23.8 & 0.65 & 19.1 & 0.81 & 7.34 & 2.15 & 2.23 & 6.86 & 0.581 & 11.58 \\
 & 31 & 2 & 11.4 & 0.91 & 10.9 & 0.96 & 9.67 & 1.09 & 4.58 & 2.27 & 1.22 & 5.89 & 0.344 & 5.70 \\
 & 31 & 4 & 10.1 & 1.01 & 9.30 & 1.09 & 5.46 & 1.87 & 4.96 & 1.88 & 0.828 & 7.19 & 0.417 & 3.91 \\
 & 31 & 8 & 6.26 & 1.65 & 5.28 & 1.97 & 4.50 & 2.17 & 4.32 & 2.22 & 2.92 & 1.58 & 0.741 & 1.66 \\
\cmidrule(l){2-15}
\rowcolor[gray]{0.94}  & 51 & 1 & 20.3 & 0.79 & 21.7 & 0.71 & 14.8 & 1.05 & 5.01 & 3.15 & 1.46 & 10.48 & 0.379 & 17.76 \\
 & 51 & 2 & 10.5 & 0.99 & 9.86 & 1.06 & 8.14 & 1.29 & 2.73 & 3.81 & 0.789 & 9.10 & 0.189 & 10.37 \\
 & 51 & 4 & 7.45 & 1.37 & 7.03$^{\dagger}$ & 1.44 & 4.17 & 2.45 & 1.79 & 5.20 & 0.503 & 11.83 & 0.539 & 3.02 \\
 & 51 & 8 & 5.37 & 1.92 & 4.48 & 2.32 & 2.98 & 3.28 & 4.14 & 2.31 & 1.84 & 2.51 & 0.539 & 2.28 \\
\cmidrule(l){2-15}
\rowcolor[gray]{0.94}  & 101 & 1 & 14.4 & 1.11 & 14.2 & 1.09 & 8.07 & 1.92 & 2.86 & 5.52 & 0.791 & 19.34 & 0.203 & 33.15 \\
 & 101 & 2 & 7.81 & 1.33 & 7.51 & 1.40 & 5.46 & 1.92 & 1.57 & 6.62 & 0.426 & 16.85 & 0.0806 & 24.32 \\
 & 101 & 4 & 5.55$^{\dagger}$ & 1.84 & 5.37 & 1.88 & 3.09 & 3.30 & 1.05 & 8.86 & 0.383 & 15.54 & 0.323 & 5.05 \\
\multirow{-16}{*}{FP16} & 101 & 8 & 2.65$^{\dagger}$ & 3.89 & 3.16 & 3.29 & 1.93 & 5.06 & 3.40 & 2.81 & 1.13 & 4.08 & 0.323 & 3.81 \\
\bottomrule
\end{tabular}
\caption{As Table~\ref{tab:rawlen_a800_b1_a}, FP16 and BF16 at $B{=}1$.}
\label{tab:rawlen_a800_b1_b}
\end{table*}

\begin{table*}[p]
\centering
\footnotesize
\setlength{\tabcolsep}{2.92pt}
\captionsetup{skip=5pt}
\renewcommand{\arraystretch}{0.916}
\setlength{\aboverulesep}{1.1pt}
\setlength{\belowrulesep}{1.1pt}
\begin{tabular}{lll *{12}{r}}
\toprule
\multicolumn{3}{l}{\emph{Table~\ref{tab:rawlen_a800_b1_b} (continued)}} & \multicolumn{2}{c}{$7^2$} & \multicolumn{2}{c}{$14^2$} & \multicolumn{2}{c}{$28^2$} & \multicolumn{2}{c}{$56^2$} & \multicolumn{2}{c}{$112^2$} & \multicolumn{2}{c}{$224^2$} \\
\cmidrule(lr){4-5}\cmidrule(lr){6-7}\cmidrule(lr){8-9}\cmidrule(lr){10-11}\cmidrule(lr){12-13}\cmidrule(lr){14-15}
\makebox[23.5pt][l]{Prec.} & \makebox[25pt][l]{$L$} & \makebox[28pt][l]{$k$} & \makebox[28pt][r]{kFPS} & \makebox[28.5pt][r]{$\times$} & \makebox[28pt][r]{kFPS} & \makebox[28.5pt][r]{$\times$} & \makebox[28pt][r]{kFPS} & \makebox[28.5pt][r]{$\times$} & \makebox[28pt][r]{kFPS} & \makebox[28.5pt][r]{$\times$} & \makebox[28pt][r]{kFPS} & \makebox[28.5pt][r]{$\times$} & \makebox[28pt][r]{kFPS} & \makebox[28.5pt][r]{$\times$} \\
\midrule
\rowcolor[gray]{0.94}  & 13 & 1 & 23.8 & 0.68 & 23.8 & 0.68 & 23.3 & 0.68 & 12.7 & 1.24 & 4.17 & 3.84 & 1.09 & 6.17 \\
 & 13 & 2 & 0.196$^{\dagger}$ & 54.08 & 0.197 & 52.79 & 0.216 & 48.61 & 0.212 & 49.53 & 0.194 & 37.01 & 0.156 & 12.56 \\
 & 13 & 4 & 0.385 & 26.75 & 0.390 & 26.15 & 0.397 & 26.20 & 0.390 & 24.08 & 0.308 & 19.22 & 0.256 & 6.48 \\
 & 13 & 8 & 0.760 & 13.82 & 0.843 & 12.57 & 0.762 & 12.69 & 0.640 & 14.81 & 0.655 & 7.07 & 0.337 & 3.65 \\
\cmidrule(l){2-15}
\rowcolor[gray]{0.94}  & 31 & 1 & 23.8 & 0.68 & 23.8 & 0.68 & 19.1 & 0.83 & 7.23 & 2.19 & 2.20 & 7.27 & 0.574 & 11.72 \\
 & 31 & 2 & 0.197 & 53.81 & 0.213 & 48.83 & 0.174 & 60.34 & 0.163 & 64.42 & 0.153 & 46.93 & 0.134 & 14.63 \\
 & 31 & 4 & 0.392 & 26.28 & 0.351 & 29.06 & 0.340 & 30.59 & 0.319 & 29.44 & 0.267 & 22.17 & 0.165 & 10.06 \\
 & 31 & 8 & 0.690 & 15.22 & 0.648 & 16.36 & 0.623 & 15.52 & 0.553 & 17.14 & 0.524 & 8.84 & 0.207 & 5.94 \\
\cmidrule(l){2-15}
\rowcolor[gray]{0.94}  & 51 & 1 & 22.2 & 0.73 & 20.3 & 0.80 & 14.8 & 1.07 & 4.98 & 3.17 & 1.45 & 11.03 & 0.376 & 17.90 \\
 & 51 & 2 & 0.200 & 53.00 & 0.178 & 58.43 & 0.135 & 77.78 & 0.132 & 79.55 & 0.118 & 60.85 & 0.107 & 18.32 \\
 & 51 & 4 & 0.386 & 26.68 & 0.285 & 35.79 & 0.257 & 40.47 & 0.249 & 37.71 & 0.209 & 28.33 & 0.114 & 14.56 \\
 & 51 & 8 & 0.540 & 19.44 & 0.485 & 21.86 & 0.475 & 20.36 & 0.471 & 20.13 & 0.435 & 10.64 & 0.128 & 9.61 \\
\cmidrule(l){2-15}
\rowcolor[gray]{0.94}  & 101 & 1 & 16.3 & 1.00 & 16.3 & 1.00 & 9.48 & 1.67 & 2.82 & 5.60 & 0.786 & 20.36 & 0.202 & 33.32 \\
 & 101 & 2 & 0.166 & 63.86 & 0.131 & 79.39 & 0.0865 & 121.39 & 0.0840 & 125.00 & 0.0741 & 96.90 & 0.0646 & 30.34 \\
 & 101 & 4 & 0.275 & 37.45 & 0.183 & 55.74 & 0.163 & 63.80 & 0.158 & 59.43 & 0.132 & 44.85 & 0.0549 & 30.24 \\
\multirow{-16}{*}{BF16} & 101 & 8 & 0.377 & 27.85 & 0.306 & 34.64 & 0.321 & 30.12 & 0.319 & 29.72 & 0.267 & 17.34 & 0.0719 & 17.11 \\
\bottomrule
\end{tabular}
\end{table*}

\begin{table*}[p]
\centering
\footnotesize
\setlength{\tabcolsep}{2.92pt}
\captionsetup{skip=5pt}
\renewcommand{\arraystretch}{0.916}
\setlength{\aboverulesep}{1.1pt}
\setlength{\belowrulesep}{1.1pt}
\begin{tabular}{ll *{12}{r}}
\toprule
\makebox[23.5pt][l]{Prec.} & \makebox[59pt][l]{Configuration} & \multicolumn{2}{c}{$7^2$} & \multicolumn{2}{c}{$14^2$} & \multicolumn{2}{c}{$28^2$} & \multicolumn{2}{c}{$56^2$} & \multicolumn{2}{c}{$112^2$} & \multicolumn{2}{c}{$224^2$} \\
\cmidrule(lr){3-4}\cmidrule(lr){5-6}\cmidrule(lr){7-8}\cmidrule(lr){9-10}\cmidrule(lr){11-12}\cmidrule(lr){13-14}
 & & \makebox[28pt][r]{kFPS} & \makebox[28.5pt][r]{$\times$} & \makebox[28pt][r]{kFPS} & \makebox[28.5pt][r]{$\times$} & \makebox[28pt][r]{kFPS} & \makebox[28.5pt][r]{$\times$} & \makebox[28pt][r]{kFPS} & \makebox[28.5pt][r]{$\times$} & \makebox[28pt][r]{kFPS} & \makebox[28.5pt][r]{$\times$} & \makebox[28pt][r]{kFPS} & \makebox[28.5pt][r]{$\times$} \\
\midrule
 & DW-Std & 30.5$^{\dagger}$ & base & 30.5$^{\dagger}$ & base & 34.1 & base & 12.0 & base & 3.75 & base & 0.950 & base \\
 & DW-iGEMM & --- & --- & --- & --- & --- & --- & --- & --- & --- & --- & --- & --- \\
 & RAGC-C1 $k{=}1$ & 8.80 & 0.29 & 9.30$^{\dagger}$ & 0.30 & 8.49 & 0.25 & 7.88 & 0.66 & 5.74 & 1.53 & 1.68 & 1.77 \\
 & RAGC-C1 $k{=}2$ & 7.69 & 0.25 & 7.81$^{\dagger}$ & 0.26 & 7.63$^{\dagger}$ & 0.22 & 6.34 & 0.53 & 2.41 & 0.64 & 0.514 & 0.54 \\
 & RAGC-C1 $k{=}4$ & 7.69 & 0.25 & 7.17 & 0.24 & 6.98 & 0.20 & 4.88 & 0.41 & 1.34 & 0.36 & 0.299 & 0.31 \\
 & RAGC-C1 $k{=}8$ & 7.41 & 0.24 & 7.81$^{\dagger}$ & 0.26 & 6.42$^{\dagger}$ & 0.19 & 2.90 & 0.24 & 0.778 & 0.21 & 0.166 & 0.17 \\
 & RAGC-C2 $k{=}1$ & 22.7 & 0.74 & 21.7 & 0.71 & 20.5 & 0.60 & 17.8$^{\dagger}$ & 1.48 & 10.1 & 2.69 & 1.85 & 1.95 \\
 & RAGC-C2 $k{=}2$ & 15.3 & 0.50 & 15.0 & 0.49 & 14.6 & 0.43 & 10.9 & 0.91 & 2.90 & 0.77 & 0.533 & 0.56 \\
 & RAGC-C2 $k{=}4$ & 15.5 & 0.51 & 15.3 & 0.50 & 13.4 & 0.39 & 7.23 & 0.60 & 1.48 & 0.39 & 0.317 & 0.33 \\
 & RAGC-C2 $k{=}8$ & 14.6 & 0.48 & 14.7 & 0.48 & 10.4 & 0.30 & 3.54 & 0.29 & 0.819 & 0.22 & 0.167 & 0.18 \\
\rowcolor[gray]{0.94}  & RAGC-C3 $k{=}1$ & 39.1 & 1.28 & 37.6$^{\dagger}$ & 1.23 & 33.7 & 0.99 & 27.9 & 2.32 & 13.2 & 3.52 & 2.60 & 2.74 \\
\rowcolor[gray]{0.94}  & RAGC-C3 $k{=}2$ & 27.9 & 0.91 & 28.1 & 0.92 & 26.4 & 0.77 & 20.3 & 1.69 & 5.01 & 1.34 & 0.917 & 0.97 \\
\rowcolor[gray]{0.94}  & RAGC-C3 $k{=}4$ & 27.9 & 0.91 & 27.1$^{\dagger}$ & 0.89 & 22.3 & 0.65 & 13.9 & 1.16 & 3.75 & 1.00 & 0.641 & 0.67 \\
\rowcolor[gray]{0.94}  & RAGC-C3 $k{=}8$ & 27.9 & 0.91 & 22.1$^{\dagger}$ & 0.72 & 15.3 & 0.45 & 9.67 & 0.81 & 2.30 & 0.61 & 0.363 & 0.38 \\
 & S1D-13 $k{=}1$ & 65.9$^{\dagger}$ & 2.16 & 65.8$^{\dagger}$ & 2.16 & 30.5$^{\dagger}$ & 0.89 & 21.2$^{\dagger}$ & 1.77 & 8.00 & 2.13 & 2.00 & 2.11 \\
 & S1D-13 $k{=}2$ & 40.7 & 1.33 & 40.7 & 1.33 & 22.8$^{\dagger}$ & 0.67 & 14.6$^{\dagger}$ & 1.22 & 4.87 & 1.30 & 1.13 & 1.19 \\
 & S1D-13 $k{=}4$ & 35.2$^{\dagger}$ & 1.15 & 35.1 & 1.15 & 20.3$^{\dagger}$ & 0.60 & 8.88 & 0.74 & 4.10 & 1.09 & 0.987 & 1.04 \\
\multirow{-18}{*}{FP32} & S1D-13 $k{=}8$ & 21.7 & 0.71 & 21.7 & 0.71 & 14.4$^{\dagger}$ & 0.42 & 9.77 & 0.81 & 4.57 & 1.22 & 1.10 & 1.16 \\
\midrule
 & DW-Std & 57.4 & base & 25.0$^{\dagger}$ & base & 28.7 & base & 11.2 & base & 3.74 & base & 0.912 & base \\
 & DW-iGEMM & --- & --- & --- & --- & --- & --- & --- & --- & --- & --- & --- & --- \\
 & RAGC-C1 $k{=}1$ & 8.22 & 0.14 & 8.08 & 0.32 & 8.88$^{\dagger}$ & 0.31 & 8.72 & 0.78 & 6.98 & 1.87 & 1.75 & 1.92 \\
 & RAGC-C1 $k{=}2$ & 7.81$^{\dagger}$ & 0.14 & 7.75$^{\dagger}$ & 0.31 & 6.57 & 0.23 & 6.46 & 0.58 & 2.59 & 0.69 & 0.569 & 0.62 \\
 & RAGC-C1 $k{=}4$ & 7.39 & 0.13 & 7.19 & 0.29 & 7.23$^{\dagger}$ & 0.25 & 5.74$^{\dagger}$ & 0.51 & 1.42 & 0.38 & 0.348 & 0.38 \\
 & RAGC-C1 $k{=}8$ & 7.75$^{\dagger}$ & 0.14 & 7.75$^{\dagger}$ & 0.31 & 6.82 & 0.24 & 3.31 & 0.30 & 0.799 & 0.21 & 0.203 & 0.22 \\
 & RAGC-C2 $k{=}1$ & 19.5 & 0.34 & 19.8 & 0.79 & 18.8 & 0.66 & 18.8$^{\dagger}$ & 1.68 & 9.77 & 2.61 & 1.99 & 2.18 \\
 & RAGC-C2 $k{=}2$ & 15.3 & 0.27 & 15.3 & 0.61 & 12.7 & 0.44 & 13.2 & 1.18 & 3.13 & 0.84 & 0.587 & 0.64 \\
 & RAGC-C2 $k{=}4$ & 15.2 & 0.26 & 15.0 & 0.60 & 13.4 & 0.47 & 8.80 & 0.79 & 1.59 & 0.43 & 0.357 & 0.39 \\
 & RAGC-C2 $k{=}8$ & 15.0 & 0.26 & 15.0 & 0.60 & 13.1 & 0.46 & 4.32 & 0.39 & 0.835 & 0.22 & 0.205 & 0.22 \\
\rowcolor[gray]{0.94}  & RAGC-C3 $k{=}1$ & 34.9 & 0.61 & 35.1 & 1.40 & 31.5 & 1.10 & 31.5 & 2.81 & 20.1 & 5.37 & 2.84 & 3.11 \\
\rowcolor[gray]{0.94}  & RAGC-C3 $k{=}2$ & 27.9 & 0.49 & 27.1$^{\dagger}$ & 1.08 & 23.3 & 0.81 & 22.9 & 2.04 & 6.30 & 1.68 & 1.10 & 1.21 \\
\rowcolor[gray]{0.94}  & RAGC-C3 $k{=}4$ & 27.9 & 0.49 & 18.8$^{\dagger}$ & 0.75 & 22.7 & 0.79 & 19.9 & 1.78 & 4.27 & 1.14 & 0.833 & 0.91 \\
\rowcolor[gray]{0.94}  & RAGC-C3 $k{=}8$ & 27.1 & 0.47 & 27.9$^{\dagger}$ & 1.12 & 23.3 & 0.81 & 16.1 & 1.44 & 2.58 & 0.69 & 0.568 & 0.62 \\
 & S1D-13 $k{=}1$ & 65.1$^{\dagger}$ & 1.13 & 65.1$^{\dagger}$ & 2.60 & 54.3 & 1.89 & 24.4$^{\dagger}$ & 2.18 & 8.07 & 2.16 & 2.00 & 2.19 \\
 & S1D-13 $k{=}2$ & 41.3$^{\dagger}$ & 0.72 & 41.3 & 1.65 & 33.7 & 1.17 & 14.2 & 1.27 & 4.87 & 1.30 & 1.12 & 1.23 \\
 & S1D-13 $k{=}4$ & 34.9 & 0.61 & 34.9$^{\dagger}$ & 1.40 & 24.6 & 0.86 & 9.04 & 0.81 & 4.09 & 1.09 & 1.02 & 1.12 \\
\multirow{-18}{*}{TF32} & S1D-13 $k{=}8$ & 25.7 & 0.45 & 25.9 & 1.04 & 15.0$^{\dagger}$ & 0.52 & 9.67 & 0.86 & 4.58 & 1.22 & 1.06 & 1.16 \\
\bottomrule
\end{tabular}
\caption{Absolute operator throughput and speedup on one consumer RTX~4090 (kFPS; 256 channels; $B{=}1$), FP32 and TF32, for all cache levels and grouping factors. Table~\ref{tab:4090} is the compact $k{=}1$ view of the same measurements. Only $B{=}1$ was recorded on this card; no $B{=}128$ result is reported, derived or discussed. DW-iGEMM raised an unsupported-configuration error at every cell on this platform. $^{\dagger}$: CV above the recorded 5\% threshold.}
\label{tab:raw_4090_a}
\end{table*}

\begin{table*}[p]
\centering
\footnotesize
\setlength{\tabcolsep}{2.92pt}
\captionsetup{skip=5pt}
\renewcommand{\arraystretch}{0.916}
\setlength{\aboverulesep}{1.1pt}
\setlength{\belowrulesep}{1.1pt}
\begin{tabular}{ll *{12}{r}}
\toprule
\makebox[23.5pt][l]{Prec.} & \makebox[59pt][l]{Configuration} & \multicolumn{2}{c}{$7^2$} & \multicolumn{2}{c}{$14^2$} & \multicolumn{2}{c}{$28^2$} & \multicolumn{2}{c}{$56^2$} & \multicolumn{2}{c}{$112^2$} & \multicolumn{2}{c}{$224^2$} \\
\cmidrule(lr){3-4}\cmidrule(lr){5-6}\cmidrule(lr){7-8}\cmidrule(lr){9-10}\cmidrule(lr){11-12}\cmidrule(lr){13-14}
 & & \makebox[28pt][r]{kFPS} & \makebox[28.5pt][r]{$\times$} & \makebox[28pt][r]{kFPS} & \makebox[28.5pt][r]{$\times$} & \makebox[28pt][r]{kFPS} & \makebox[28.5pt][r]{$\times$} & \makebox[28pt][r]{kFPS} & \makebox[28.5pt][r]{$\times$} & \makebox[28pt][r]{kFPS} & \makebox[28.5pt][r]{$\times$} & \makebox[28pt][r]{kFPS} & \makebox[28.5pt][r]{$\times$} \\
\midrule
 & DW-Std & 29.6 & base & 51.4$^{\dagger}$ & base & 31.5 & base & 10.6 & base & 3.34 & base & 0.833 & base \\
 & DW-iGEMM & --- & --- & --- & --- & --- & --- & --- & --- & --- & --- & --- & --- \\
 & RAGC-C1 $k{=}1$ & 9.48$^{\dagger}$ & 0.32 & 8.35 & 0.16 & 8.58 & 0.27 & 7.52 & 0.71 & 7.18 & 2.15 & 2.53 & 3.04 \\
 & RAGC-C1 $k{=}2$ & 7.25 & 0.24 & 7.75$^{\dagger}$ & 0.15 & 7.29 & 0.23 & 7.34 & 0.69 & 3.40 & 1.02 & 0.811 & 0.97 \\
 & RAGC-C1 $k{=}4$ & 7.81$^{\dagger}$ & 0.26 & 7.14 & 0.14 & 7.81$^{\dagger}$ & 0.25 & 6.13 & 0.58 & 2.27 & 0.68 & 0.452 & 0.54 \\
 & RAGC-C1 $k{=}8$ & 7.19 & 0.24 & 7.81$^{\dagger}$ & 0.15 & 7.18 & 0.23 & 4.67 & 0.44 & 1.23 & 0.37 & 0.236 & 0.28 \\
 & RAGC-C2 $k{=}1$ & 22.7 & 0.77 & 22.3 & 0.43 & 22.7 & 0.72 & 22.7 & 2.14 & 12.8 & 3.83 & 3.09 & 3.71 \\
 & RAGC-C2 $k{=}2$ & 15.3 & 0.52 & 15.3 & 0.30 & 15.3 & 0.49 & 14.8 & 1.40 & 4.67 & 1.40 & 0.871 & 1.05 \\
 & RAGC-C2 $k{=}4$ & 15.5 & 0.52 & 15.0 & 0.29 & 15.3 & 0.49 & 10.4 & 0.98 & 2.64 & 0.79 & 0.465 & 0.56 \\
 & RAGC-C2 $k{=}8$ & 14.6 & 0.49 & 15.3 & 0.30 & 15.3 & 0.49 & 6.64 & 0.63 & 1.33 & 0.40 & 0.240 & 0.29 \\
\rowcolor[gray]{0.94}  & RAGC-C3 $k{=}1$ & 20.8$^{\dagger}$ & 0.70 & 42.5 & 0.83 & 42.5 & 1.35 & 42.5 & 4.01 & 25.0 & 7.49 & 5.37 & 6.45 \\
\rowcolor[gray]{0.94}  & RAGC-C3 $k{=}2$ & 27.9$^{\dagger}$ & 0.94 & 27.9 & 0.54 & 27.1 & 0.86 & 27.1 & 2.56 & 9.31 & 2.79 & 1.79 & 2.15 \\
\rowcolor[gray]{0.94}  & RAGC-C3 $k{=}4$ & 27.9 & 0.94 & 25.2$^{\dagger}$ & 0.49 & 27.9$^{\dagger}$ & 0.89 & 25.7 & 2.42 & 8.07$^{\dagger}$ & 2.42 & 1.35 & 1.62 \\
\rowcolor[gray]{0.94}  & RAGC-C3 $k{=}8$ & 28.5 & 0.96 & 26.4$^{\dagger}$ & 0.51 & 27.1 & 0.86 & 21.2 & 2.00 & 4.81 & 1.44 & 0.966 & 1.16 \\
 & S1D-13 $k{=}1$ & 66.7 & 2.25 & 65.1 & 1.27 & 54.3 & 1.72 & 20.8$^{\dagger}$ & 1.96 & 7.57 & 2.27 & 2.08 & 2.50 \\
 & S1D-13 $k{=}2$ & 42.5 & 1.44 & 40.7$^{\dagger}$ & 0.79 & 33.7 & 1.07 & 14.8 & 1.40 & 4.93 & 1.48 & 1.27 & 1.52 \\
 & S1D-13 $k{=}4$ & 36.2$^{\dagger}$ & 1.22 & 34.9$^{\dagger}$ & 0.68 & 21.7 & 0.69 & 8.96 & 0.85 & 4.16 & 1.25 & 1.11 & 1.33 \\
\multirow{-18}{*}{FP16} & S1D-13 $k{=}8$ & 21.7$^{\dagger}$ & 0.73 & 25.2 & 0.49 & 15.6 & 0.50 & 9.67 & 0.91 & 4.67 & 1.40 & 1.16 & 1.39 \\
\midrule
 & DW-Std & 29.6$^{\dagger}$ & base & 29.6 & base & 26.4$^{\dagger}$ & base & 9.96 & base & 3.29 & base & 0.860 & base \\
 & DW-iGEMM & --- & --- & --- & --- & --- & --- & --- & --- & --- & --- & --- & --- \\
 & RAGC-C1 $k{=}1$ & 8.35 & 0.28 & 9.30$^{\dagger}$ & 0.31 & 9.30$^{\dagger}$ & 0.35 & 8.80 & 0.88 & 5.66 & 1.72 & 2.54 & 2.95 \\
 & RAGC-C1 $k{=}2$ & 8.07$^{\dagger}$ & 0.27 & 7.08 & 0.24 & 7.08 & 0.27 & 6.45 & 0.65 & 3.39 & 1.03 & 0.821 & 0.95 \\
 & RAGC-C1 $k{=}4$ & 7.27 & 0.25 & 7.75$^{\dagger}$ & 0.26 & 7.57$^{\dagger}$ & 0.29 & 5.92$^{\dagger}$ & 0.59 & 2.13 & 0.65 & 0.444 & 0.52 \\
 & RAGC-C1 $k{=}8$ & 7.88$^{\dagger}$ & 0.27 & 6.75 & 0.23 & 6.83 & 0.26 & 4.44 & 0.45 & 1.23 & 0.37 & 0.231 & 0.27 \\
 & RAGC-C2 $k{=}1$ & 20.4 & 0.69 & 22.7$^{\dagger}$ & 0.77 & 22.7 & 0.86 & 22.2 & 2.23 & 11.5 & 3.50 & 3.07 & 3.57 \\
 & RAGC-C2 $k{=}2$ & 15.0 & 0.51 & 15.0 & 0.51 & 15.1 & 0.57 & 14.6 & 1.47 & 4.54 & 1.38 & 0.862 & 1.00 \\
 & RAGC-C2 $k{=}4$ & 15.0$^{\dagger}$ & 0.51 & 15.0 & 0.51 & 15.0 & 0.57 & 9.96 & 1.00 & 2.68 & 0.81 & 0.461 & 0.54 \\
 & RAGC-C2 $k{=}8$ & 15.3 & 0.52 & 15.0 & 0.51 & 14.9 & 0.56 & 6.65 & 0.67 & 1.35 & 0.41 & 0.234 & 0.27 \\
\rowcolor[gray]{0.94}  & RAGC-C3 $k{=}1$ & 36.3$^{\dagger}$ & 1.23 & 40.7 & 1.38 & 42.5 & 1.61 & 40.7$^{\dagger}$ & 4.09 & 19.1 & 5.81 & 5.61 & 6.52 \\
\rowcolor[gray]{0.94}  & RAGC-C3 $k{=}2$ & 27.1 & 0.92 & 28.1 & 0.95 & 28.7 & 1.09 & 27.9$^{\dagger}$ & 2.80 & 7.94 & 2.41 & 1.79 & 2.08 \\
\rowcolor[gray]{0.94}  & RAGC-C3 $k{=}4$ & 27.9$^{\dagger}$ & 0.94 & 27.9 & 0.94 & 27.1 & 1.03 & 22.2 & 2.23 & 8.00 & 2.43 & 1.34 & 1.56 \\
\rowcolor[gray]{0.94}  & RAGC-C3 $k{=}8$ & 27.9$^{\dagger}$ & 0.94 & 28.6 & 0.97 & 27.9$^{\dagger}$ & 1.06 & 21.7 & 2.18 & 4.88 & 1.48 & 0.945 & 1.10 \\
 & S1D-13 $k{=}1$ & 65.1 & 2.20 & 65.1 & 2.20 & 54.3 & 2.06 & 23.3 & 2.34 & 7.45 & 2.26 & 2.03 & 2.36 \\
 & S1D-13 $k{=}2$ & 41.2 & 1.39 & 31.5$^{\dagger}$ & 1.06 & 32.6 & 1.23 & 13.6$^{\dagger}$ & 1.37 & 4.52 & 1.37 & 1.20 & 1.40 \\
 & S1D-13 $k{=}4$ & 34.9 & 1.18 & 21.2$^{\dagger}$ & 0.72 & 22.9 & 0.87 & 8.49 & 0.85 & 4.05 & 1.23 & 1.03 & 1.20 \\
\multirow{-18}{*}{BF16} & S1D-13 $k{=}8$ & 24.4$^{\dagger}$ & 0.82 & 21.7$^{\dagger}$ & 0.73 & 12.7 & 0.48 & 9.57 & 0.96 & 4.56 & 1.39 & 1.21 & 1.41 \\
\bottomrule
\end{tabular}
\caption{As Table~\ref{tab:raw_4090_a}, FP16 and BF16 on the RTX~4090 at $B{=}1$.}
\label{tab:raw_4090_b}
\end{table*}

\begin{table*}[p]
\centering
\footnotesize
\setlength{\tabcolsep}{2.92pt}
\captionsetup{skip=5pt}
\renewcommand{\arraystretch}{0.916}
\setlength{\aboverulesep}{1.1pt}
\setlength{\belowrulesep}{1.1pt}
\begin{tabular}{lll *{12}{r}}
\toprule
\makebox[23.5pt][l]{Prec.} & \makebox[25pt][l]{$L$} & \makebox[28pt][l]{$k$} & \multicolumn{2}{c}{$7^2$} & \multicolumn{2}{c}{$14^2$} & \multicolumn{2}{c}{$28^2$} & \multicolumn{2}{c}{$56^2$} & \multicolumn{2}{c}{$112^2$} & \multicolumn{2}{c}{$224^2$} \\
\cmidrule(lr){4-5}\cmidrule(lr){6-7}\cmidrule(lr){8-9}\cmidrule(lr){10-11}\cmidrule(lr){12-13}\cmidrule(lr){14-15}
 & & & \makebox[28pt][r]{kFPS} & \makebox[28.5pt][r]{$\times$} & \makebox[28pt][r]{kFPS} & \makebox[28.5pt][r]{$\times$} & \makebox[28pt][r]{kFPS} & \makebox[28.5pt][r]{$\times$} & \makebox[28pt][r]{kFPS} & \makebox[28.5pt][r]{$\times$} & \makebox[28pt][r]{kFPS} & \makebox[28.5pt][r]{$\times$} & \makebox[28pt][r]{kFPS} & \makebox[28.5pt][r]{$\times$} \\
\midrule
\rowcolor[gray]{0.94}  & 13 & 1 & 69.8 & 0.56 & 65.1 & 0.58 & 56.9 & 0.59 & 21.2 & 1.32 & 8.07 & 1.64 & 1.97 & 1.32 \\
 & 13 & 2 & 43.2 & 0.65 & 42.5 & 0.66 & 34.9 & 0.76 & 14.4 & 1.41 & 5.01 & 1.00 & 1.12 & 0.82 \\
 & 13 & 4 & 37.6 & 0.74 & 36.2 & 0.75 & 21.7 & 1.03 & 9.24 & 1.50 & 4.28 & 0.88 & 1.00 & 0.64 \\
 & 13 & 8 & 27.3 & 1.02 & 21.7 & 1.02 & 16.0 & 0.96 & 9.48 & 1.02 & 4.56$^{\dagger}$ & 0.50 & 1.06 & 0.34 \\
\cmidrule(l){2-15}
\rowcolor[gray]{0.94}  & 31 & 1 & 61.0 & 0.64 & 56.7 & 0.66 & 25.7 & 1.31 & 15.0 & 1.86 & 4.54 & 2.91 & 1.12 & 2.32 \\
 & 31 & 2 & 39.1 & 0.71 & 33.7 & 0.83 & 23.4 & 1.13 & 8.07 & 2.52 & 2.17 & 2.31 & 0.631 & 1.45 \\
 & 31 & 4 & 21.2 & 1.32 & 24.4 & 1.11 & 14.2 & 1.57 & 6.38 & 2.18 & 2.15 & 1.74 & 0.538 & 1.19 \\
 & 31 & 8 & 17.4 & 1.60 & 14.8 & 1.49 & 11.0 & 1.39 & 5.88 & 1.64 & 2.20 & 1.05 & 0.566 & 0.64 \\
\cmidrule(l){2-15}
\rowcolor[gray]{0.94}  & 51 & 1 & 54.3 & 0.72 & 51.4 & 0.73 & 25.0 & 1.35 & 10.3 & 2.71 & 3.08 & 4.29 & 0.762 & 3.41 \\
 & 51 & 2 & 32.6 & 0.86 & 30.5 & 0.92 & 17.4 & 1.52 & 5.58 & 3.64 & 1.74 & 2.88 & 0.424 & 2.16 \\
 & 51 & 4 & 19.5 & 1.43 & 18.1 & 1.50 & 9.86 & 2.26 & 4.28 & 3.25 & 1.46 & 2.57 & 0.354 & 1.81 \\
 & 51 & 8 & 12.5 & 2.23 & 11.8 & 1.87 & 7.88 & 1.94 & 4.17 & 2.32 & 1.31 & 1.76 & 0.499 & 0.73 \\
\cmidrule(l){2-15}
\rowcolor[gray]{0.94}  & 101 & 1 & 25.7 & 1.52 & 25.7 & 1.46 & 18.1 & 1.86 & 6.55 & 4.26 & 1.80 & 7.33 & 0.427 & 6.09 \\
 & 101 & 2 & 22.2 & 1.26 & 19.5 & 1.44 & 11.8 & 2.24 & 3.34 & 6.08 & 1.01 & 4.96 & 0.241 & 3.80 \\
 & 101 & 4 & 12.5 & 2.23 & 12.5 & 2.17 & 6.42 & 3.47 & 2.68 & 5.19 & 0.762 & 4.92 & 0.196 & 3.27 \\
\multirow{-16}{*}{FP32} & 101 & 8 & 7.30 & 3.82 & 6.88 & 3.21 & 4.81 & 3.18 & 2.41 & 4.01 & 0.736 & 3.12 & 0.520 & 0.70 \\
\bottomrule
\end{tabular}
\caption{Absolute cascaded-baseline throughput and matched RAGC-C3 speedup on one RTX~4090 at $B{=}1$, FP32 and TF32. The $\times$ columns are the source of Table~\ref{tab:len4090} and of the RTX rows of Table~\ref{tab:stagecross}. $^{\dagger}$: CV above the recorded 5\% threshold.}
\label{tab:rawlen_4090_a}
\end{table*}

\begin{table*}[p]
\centering
\footnotesize
\setlength{\tabcolsep}{2.92pt}
\captionsetup{skip=5pt}
\renewcommand{\arraystretch}{1}
\setlength{\aboverulesep}{1.1pt}
\setlength{\belowrulesep}{1.1pt}
\begin{tabular}{lll *{12}{r}}
\toprule
\multicolumn{3}{l}{\emph{Table~\ref{tab:rawlen_4090_a} (continued)}} & \multicolumn{2}{c}{$7^2$} & \multicolumn{2}{c}{$14^2$} & \multicolumn{2}{c}{$28^2$} & \multicolumn{2}{c}{$56^2$} & \multicolumn{2}{c}{$112^2$} & \multicolumn{2}{c}{$224^2$} \\
\cmidrule(lr){4-5}\cmidrule(lr){6-7}\cmidrule(lr){8-9}\cmidrule(lr){10-11}\cmidrule(lr){12-13}\cmidrule(lr){14-15}
\makebox[23.5pt][l]{Prec.} & \makebox[25pt][l]{$L$} & \makebox[28pt][l]{$k$} & \makebox[28pt][r]{kFPS} & \makebox[28.5pt][r]{$\times$} & \makebox[28pt][r]{kFPS} & \makebox[28.5pt][r]{$\times$} & \makebox[28pt][r]{kFPS} & \makebox[28.5pt][r]{$\times$} & \makebox[28pt][r]{kFPS} & \makebox[28.5pt][r]{$\times$} & \makebox[28pt][r]{kFPS} & \makebox[28.5pt][r]{$\times$} & \makebox[28pt][r]{kFPS} & \makebox[28.5pt][r]{$\times$} \\
\midrule
\rowcolor[gray]{0.94}  & 13 & 1 & 65.1 & 0.54 & 66.6 & 0.53 & 54.3 & 0.58 & 22.7 & 1.39 & 8.21 & 2.45 & 1.97 & 1.44 \\
 & 13 & 2 & 40.7 & 0.69 & 42.5 & 0.64 & 33.7 & 0.69 & 15.5 & 1.48 & 4.86 & 1.30 & 1.12 & 0.98 \\
 & 13 & 4 & 34.9 & 0.80 & 34.9 & 0.54 & 25.7 & 0.88 & 9.57 & 2.08 & 4.29 & 1.00 & 1.03 & 0.81 \\
 & 13 & 8 & 25.7 & 1.05 & 26.4 & 1.06 & 15.0 & 1.55 & 9.86 & 1.63 & 4.70 & 0.55 & 1.07 & 0.53 \\
\cmidrule(l){2-15}
\rowcolor[gray]{0.94}  & 31 & 1 & 57.4 & 0.61 & 54.3 & 0.65 & 40.2 & 0.78 & 15.5 & 2.03 & 4.52 & 4.45 & 1.12 & 2.54 \\
 & 31 & 2 & 37.6 & 0.74 & 34.9 & 0.78 & 21.7 & 1.07 & 8.07 & 2.84 & 2.61 & 2.41 & 0.631 & 1.74 \\
 & 31 & 4 & 21.2 & 1.32 & 21.7 & 0.87 & 13.6$^{\dagger}$ & 1.67 & 6.69 & 2.97 & 2.27 & 1.88 & 0.538 & 1.55 \\
 & 31 & 8 & 17.2 & 1.58 & 15.8 & 1.77 & 9.96 & 2.34 & 5.88 & 2.74 & 2.10 & 1.23 & 0.564 & 1.01 \\
\cmidrule(l){2-15}
\rowcolor[gray]{0.94}  & 51 & 1 & 51.4 & 0.68 & 51.4 & 0.68 & 27.8$^{\dagger}$ & 1.13 & 10.2 & 3.09 & 3.12 & 6.44 & 0.762 & 3.73 \\
 & 51 & 2 & 32.6 & 0.86 & 29.9 & 0.91 & 17.2$^{\dagger}$ & 1.35 & 5.55 & 4.13 & 1.77 & 3.56 & 0.424 & 2.59 \\
 & 51 & 4 & 19.5 & 1.43 & 18.1 & 1.04 & 9.96 & 2.28 & 4.42 & 4.50 & 1.40 & 3.05 & 0.351 & 2.37 \\
 & 51 & 8 & 12.5 & 2.17 & 11.8 & 2.36 & 7.84 & 2.97 & 4.05 & 3.98 & 1.40 & 1.84 & 0.497 & 1.14 \\
\cmidrule(l){2-15}
\rowcolor[gray]{0.94}  & 101 & 1 & 25.7 & 1.36 & 25.7 & 1.37 & 18.1 & 1.74 & 6.60 & 4.77 & 1.76 & 11.42 & 0.427 & 6.65 \\
 & 101 & 2 & 22.2 & 1.26 & 21.2 & 1.28 & 11.8 & 1.97 & 3.26 & 7.02 & 0.956 & 6.59 & 0.240 & 4.58 \\
 & 101 & 4 & 12.4 & 2.25 & 12.1 & 1.55 & 6.42 & 3.54 & 2.71 & 7.34 & 0.799 & 5.34 & 0.208 & 4.00 \\
\multirow{-16}{*}{TF32} & 101 & 8 & 7.30 & 3.71 & 7.08 & 3.94 & 4.78 & 4.87 & 2.46 & 6.54 & 0.904 & 2.85 & 0.519 & 1.09 \\
\bottomrule
\end{tabular}
\end{table*}

\begin{table*}[p]
\centering
\footnotesize
\setlength{\tabcolsep}{2.92pt}
\captionsetup{skip=5pt}
\renewcommand{\arraystretch}{1}
\setlength{\aboverulesep}{1.1pt}
\setlength{\belowrulesep}{1.1pt}
\begin{tabular}{lll *{12}{r}}
\toprule
\makebox[23.5pt][l]{Prec.} & \makebox[25pt][l]{$L$} & \makebox[28pt][l]{$k$} & \multicolumn{2}{c}{$7^2$} & \multicolumn{2}{c}{$14^2$} & \multicolumn{2}{c}{$28^2$} & \multicolumn{2}{c}{$56^2$} & \multicolumn{2}{c}{$112^2$} & \multicolumn{2}{c}{$224^2$} \\
\cmidrule(lr){4-5}\cmidrule(lr){6-7}\cmidrule(lr){8-9}\cmidrule(lr){10-11}\cmidrule(lr){12-13}\cmidrule(lr){14-15}
 & & & \makebox[28pt][r]{kFPS} & \makebox[28.5pt][r]{$\times$} & \makebox[28pt][r]{kFPS} & \makebox[28.5pt][r]{$\times$} & \makebox[28pt][r]{kFPS} & \makebox[28.5pt][r]{$\times$} & \makebox[28pt][r]{kFPS} & \makebox[28.5pt][r]{$\times$} & \makebox[28pt][r]{kFPS} & \makebox[28.5pt][r]{$\times$} & \makebox[28pt][r]{kFPS} & \makebox[28.5pt][r]{$\times$} \\
\midrule
\rowcolor[gray]{0.94}  & 13 & 1 & 69.8 & 0.30 & 65.1$^{\dagger}$ & 0.65 & 54.3 & 0.78 & 24.7 & 1.72 & 7.63 & 3.28 & 2.09 & 2.57 \\
 & 13 & 2 & 42.5 & 0.66 & 42.5 & 0.66 & 33.7 & 0.80 & 15.8 & 1.72 & 4.93 & 1.89 & 1.26 & 1.42 \\
 & 13 & 4 & 37.2 & 0.75 & 34.9 & 0.72 & 24.4 & 1.14 & 9.77 & 2.63 & 3.91 & 2.06 & 1.11 & 1.22 \\
 & 13 & 8 & 21.7 & 1.31 & 25.7 & 1.03 & 14.8 & 1.83 & 9.68 & 2.19 & 4.61 & 1.04 & 1.16 & 0.83 \\
\cmidrule(l){2-15}
\rowcolor[gray]{0.94}  & 31 & 1 & 61.0$^{\dagger}$ & 0.34 & 57.4 & 0.74 & 37.6 & 1.13 & 14.4$^{\dagger}$ & 2.95 & 4.38 & 5.71 & 1.16 & 4.63 \\
 & 31 & 2 & 37.6 & 0.74 & 34.9 & 0.80 & 21.2$^{\dagger}$ & 1.28 & 8.34 & 3.25 & 2.60 & 3.58 & 0.664 & 2.70 \\
 & 31 & 4 & 26.9 & 1.04 & 21.7 & 1.16 & 13.8$^{\dagger}$ & 2.02 & 5.25 & 4.90 & 2.22 & 3.64 & 0.567 & 2.38 \\
 & 31 & 8 & 16.0 & 1.78 & 14.4 & 1.83 & 8.57 & 3.16 & 5.58 & 3.80 & 2.10 & 2.29 & 0.602 & 1.60 \\
\cmidrule(l){2-15}
\rowcolor[gray]{0.94}  & 51 & 1 & 54.3 & 0.38 & 51.4 & 0.83 & 28.7 & 1.48 & 10.6 & 4.01 & 3.01 & 8.31 & 0.770 & 6.97 \\
 & 51 & 2 & 31.5 & 0.89 & 28.7 & 0.97 & 17.2 & 1.58 & 5.81 & 4.66 & 1.72 & 5.41 & 0.459 & 3.90 \\
 & 51 & 4 & 19.1 & 1.46 & 17.6 & 1.43 & 9.86 & 2.83 & 4.05 & 6.35 & 1.44 & 5.60 & 0.355 & 3.80 \\
 & 51 & 8 & 12.2 & 2.34 & 11.3 & 2.34 & 6.77 & 4.00 & 3.71 & 5.71 & 1.33 & 3.62 & 0.397 & 2.43 \\
\cmidrule(l){2-15}
\rowcolor[gray]{0.94}  & 101 & 1 & 25.7 & 0.81 & 25.7$^{\dagger}$ & 1.65 & 17.8 & 2.39 & 6.60 & 6.44 & 1.74 & 14.37 & 0.421 & 12.76 \\
 & 101 & 2 & 19.9 & 1.40 & 20.4 & 1.37 & 11.5 & 2.36 & 3.64 & 7.45 & 0.947 & 9.83 & 0.249 & 7.19 \\
 & 101 & 4 & 12.7$^{\dagger}$ & 2.20 & 11.6 & 2.17 & 6.30 & 4.43 & 2.49 & 10.32 & 0.780 & 10.35 & 0.310 & 4.35 \\
\multirow{-16}{*}{FP16} & 101 & 8 & 6.98 & 4.08 & 6.83 & 3.87 & 4.27 & 6.35 & 2.22 & 9.55 & 0.904 & 5.32 & 0.558 & 1.73 \\
\midrule
\rowcolor[gray]{0.94}  & 13 & 1 & 66.3 & 0.55 & 65.1 & 0.63 & 54.3 & 0.78 & 22.2 & 1.83 & 7.63 & 2.50 & 2.07 & 2.71 \\
 & 13 & 2 & 42.2 & 0.64 & 40.7 & 0.69 & 16.0$^{\dagger}$ & 1.79 & 14.4$^{\dagger}$ & 1.94 & 4.65 & 1.71 & 1.20 & 1.49 \\
 & 13 & 4 & 34.9 & 0.80 & 34.9 & 0.80 & 24.4 & 1.11 & 8.96 & 2.48 & 3.91 & 2.05 & 1.04 & 1.29 \\
 & 13 & 8 & 24.5 & 1.14 & 21.2 & 1.35 & 13.8 & 2.02 & 9.77 & 2.22 & 4.67 & 1.04 & 1.21 & 0.78 \\
\cmidrule(l){2-15}
\rowcolor[gray]{0.94}  & 31 & 1 & 61.0 & 0.60 & 54.3 & 0.75 & 22.2$^{\dagger}$ & 1.91 & 15.3 & 2.66 & 4.34 & 4.40 & 1.12 & 5.01 \\
 & 31 & 2 & 37.4 & 0.72 & 32.6 & 0.86 & 20.8 & 1.38 & 8.39 & 3.33 & 2.08 & 3.82 & 0.673 & 2.66 \\
 & 31 & 4 & 21.7 & 1.29 & 22.7 & 1.23 & 14.5$^{\dagger}$ & 1.87 & 4.79 & 4.63 & 2.02 & 3.96 & 0.518 & 2.59 \\
 & 31 & 8 & 16.0 & 1.74 & 12.8$^{\dagger}$ & 2.23 & 8.21 & 3.40 & 5.50 & 3.95 & 2.21 & 2.21 & 0.568 & 1.66 \\
\cmidrule(l){2-15}
\rowcolor[gray]{0.94}  & 51 & 1 & 51.4 & 0.71 & 48.8$^{\dagger}$ & 0.83 & 28.2 & 1.51 & 10.5 & 3.88 & 2.94 & 6.50 & 0.745 & 7.53 \\
 & 51 & 2 & 21.7 & 1.25 & 27.8$^{\dagger}$ & 1.01 & 16.6 & 1.73 & 5.47 & 5.10 & 1.68 & 4.73 & 0.446 & 4.01 \\
 & 51 & 4 & 19.1 & 1.46 & 16.6 & 1.68 & 9.30 & 2.91 & 3.88 & 5.72 & 1.30 & 6.15 & 0.334 & 4.01 \\
 & 51 & 8 & 10.9 & 2.56 & 10.6 & 2.70 & 6.50 & 4.29 & 3.71 & 5.85 & 1.41 & 3.46 & 0.356 & 2.65 \\
\cmidrule(l){2-15}
\rowcolor[gray]{0.94}  & 101 & 1 & 36.2$^{\dagger}$ & 1.00 & 25.7 & 1.58 & 17.8 & 2.39 & 6.47 & 6.29 & 1.68 & 11.37 & 0.415 & 13.52 \\
 & 101 & 2 & 20.0 & 1.35 & 18.1 & 1.55 & 10.8 & 2.66 & 3.44 & 8.11 & 0.960 & 8.27 & 0.241 & 7.43 \\
 & 101 & 4 & 11.4 & 2.45 & 11.4 & 2.45 & 5.85 & 4.63 & 2.36 & 9.41 & 0.702 & 11.40 & 0.172 & 7.79 \\
\multirow{-16}{*}{BF16} & 101 & 8 & 6.51 & 4.29 & 6.18 & 4.63 & 3.92 & 7.12 & 2.22 & 9.77 & 0.740 & 6.59 & 0.183 & 5.16 \\
\bottomrule
\end{tabular}
\caption{As Table~\ref{tab:rawlen_4090_a}, FP16 and BF16 on the RTX~4090 at $B{=}1$; their $\times$ columns are the source of Table~\ref{tab:len4090}.}
\label{tab:rawlen_4090_b}
\end{table*}

\twocolumn[{\begin{minipage}{\textwidth}
\centering
\footnotesize
\setlength{\tabcolsep}{11.38pt}
\renewcommand{\arraystretch}{1.0}
\begin{tabular}{ll *{8}{r}}
\toprule
Prec. & Configuration & \multicolumn{2}{c}{$7^2$} & \multicolumn{2}{c}{$14^2$} & \multicolumn{2}{c}{$28^2$} & \multicolumn{2}{c}{$56^2$} \\
\cmidrule(lr){3-4}\cmidrule(lr){5-6}\cmidrule(lr){7-8}\cmidrule(lr){9-10}
 & & kFPS & $\times$ & kFPS & $\times$ & kFPS & $\times$ & kFPS & $\times$ \\
\midrule
 & DW-Std & 3.23 & base & 1.28 & base & 0.381 & base & 0.0894 & base \\
 & DW-iGEMM & --- & --- & --- & --- & --- & --- & --- & --- \\
 & RAGC-C1 $k{=}1$ & 9.69 & 3.00 & 6.80 & 5.31 & 3.25 & 8.53 & 0.744$^{\dagger}$ & 8.32 \\
 & RAGC-C1 $k{=}8$ & 3.44$^{\dagger}$ & 1.07 & 1.06 & 0.83 & 0.357 & 0.94 & 0.0427$^{\dagger}$ & 0.48 \\
 & RAGC-C2 $k{=}1$ & 14.8$^{\dagger}$ & 4.58 & 10.6 & 8.28 & 4.11 & 10.79 & 1.03 & 11.52 \\
 & RAGC-C2 $k{=}8$ & 4.35$^{\dagger}$ & 1.35 & 1.65 & 1.29 & 0.375 & 0.98 & 0.0515$^{\dagger}$ & 0.58 \\
\rowcolor[gray]{0.94}  & RAGC-C3 $k{=}1$ & 26.9 & 8.33 & 32.7 & 25.55 & 14.4 & 37.80 & 2.81 & 31.43 \\
\rowcolor[gray]{0.94}  & RAGC-C3 $k{=}8$ & 19.9 & 6.16 & 10.5 & 8.20 & 2.64 & 6.93 & 0.355 & 3.97 \\
 & S1D $L{=}13$, $k{=}1$ & 12.8 & 3.96 & 7.61 & 5.95 & 3.42 & 8.98 & 0.889 & 9.94 \\
 & S1D $L{=}13$, $k{=}8$ & 10.8 & 3.34 & 5.83 & 4.55 & 2.06 & 5.41 & 0.520 & 5.82 \\
 & S1D $L{=}101$, $k{=}1$ & 4.34 & 1.34 & 2.03 & 1.59 & 0.680 & 1.78 & 0.158 & 1.77 \\
\multirow{-12}{*}{FP32} & S1D $L{=}101$, $k{=}8$ & 3.67 & 1.14 & 1.51 & 1.18 & 0.392 & 1.03 & 0.0746 & 0.83 \\
\midrule
 & DW-Std & 0.205$^{\dagger}$ & base & 0.182$^{\dagger}$ & base & 0.0561 & base & 0.0158 & base \\
 & DW-iGEMM & --- & --- & --- & --- & --- & --- & --- & --- \\
 & RAGC-C1 $k{=}1$ & 2.10 & 10.24 & 0.276 & 1.52 & 0.0479 & 0.85 & 0.0066 & 0.42 \\
 & RAGC-C1 $k{=}8$ & 0.324 & 1.58 & 0.0827 & 0.45 & 0.0175 & 0.31 & 0.0023 & 0.15 \\
 & RAGC-C2 $k{=}1$ & 6.17 & 30.10 & 0.340 & 1.87 & 0.0510 & 0.91 & 0.0067 & 0.42 \\
 & RAGC-C2 $k{=}8$ & 0.366 & 1.79 & 0.0871 & 0.48 & 0.0179 & 0.32 & 0.0023 & 0.15 \\
\rowcolor[gray]{0.94}  & RAGC-C3 $k{=}1$ & 9.42 & 45.95 & 0.354 & 1.95 & 0.0522 & 0.93 & 0.0068 & 0.43 \\
\rowcolor[gray]{0.94}  & RAGC-C3 $k{=}8$ & 0.424 & 2.07 & 0.0956 & 0.53 & 0.0190 & 0.34 & 0.0024 & 0.15 \\
 & S1D $L{=}13$, $k{=}1$ & 0.460$^{\dagger}$ & 2.24 & 0.393$^{\dagger}$ & 2.16 & 0.226$^{\dagger}$ & 4.03 & 0.0783 & 4.96 \\
 & S1D $L{=}13$, $k{=}8$ & 0.217 & 1.06 & 0.194$^{\dagger}$ & 1.07 & 0.0532 & 0.95 & 0.0135 & 0.85 \\
 & S1D $L{=}101$, $k{=}1$ & 0.154$^{\dagger}$ & 0.75 & 0.142$^{\dagger}$ & 0.78 & 0.0448$^{\dagger}$ & 0.80 & 0.0125 & 0.79 \\
\multirow{-12}{*}{BF16} & S1D $L{=}101$, $k{=}8$ & 0.0293 & 0.14 & 0.0272 & 0.15 & 0.0070 & 0.12 & 0.0018 & 0.11 \\
\bottomrule
\end{tabular}
\captionof{table}{All CPU absolute throughputs present in the submitted measurement record, with the matched speedup over DW-Std $13{\times}13$ (kFPS; Intel Core~i7-13700K, four threads, $B{=}1$, 256 channels). This record fully backs Table~\ref{tab:cpu} and supplies the $k\in\{1,8\}$, $L\in\{13,101\}$ endpoints of Table~\ref{tab:cpu_serial}. The archive does not contain the intermediate $k\in\{2,4\}$ or $L\in\{31,51\}$ raw CPU length-sweep cells, which are reported as ratios only. ``---'': unsupported CUDA-only iGEMM. $^{\dagger}$: CV above the recorded 3\% threshold. Shading marks C3.}
\label{tab:raw_cpu}
\par\bigskip
\end{minipage}}]

% END GENERATED RAW-THROUGHPUT TABLES

\section{Matched Controls and Deployment Measurements}
\label{sec:controlled_deployment}
Sections~\ref{sec:matched_controls} and~\ref{sec:extended_resolutions} test what changes when a kernel is evaluated on a different grid. Sections~\ref{sec:fft_backend}--\ref{sec:extra_platforms} compare backends for a fixed operator or a fixed network shape. The accuracy controls use trained checkpoints. The deployment experiments time fixed-shape forwards with synthetic inputs. Timing tables specify the execution mode and baseline.

\subsection{Kernel Generation, Grouping and Block Placement}
\label{sec:matched_controls}
In the generation control, both models keep the same block layout, channel grouping $k=[1,2,4,8]$, $1/(kN)$ normalization and a separately trained, fixed-pixel local table. Only the source of the global taps changes. The table baseline learns the taps at the training resolution and resamples them by one-dimensional cubic interpolation along the offset axis. Table~\ref{tab:matched_generator} uses the same Stage-4 support for both tasks within each row. The deployed model instead chooses 5 for classification and 3 for segmentation, explaining why its headline pair is 83.4/49.3.

\begin{table}[!htb]
\centering\footnotesize
\setlength{\tabcolsep}{15.36pt}
\begin{tabular}{@{}lrrr@{}}
\toprule
Global taps + local table & $\Ls^{(4)}$ & Top-1 & mIoU\\
\midrule
Cubic table & 5 & 83.2 & 48.2\\
Coordinate MLP & 5 & 83.4 & 48.5\\
Cubic table & 3 & 83.2 & 48.3\\
Coordinate MLP & 3 & 83.2 & 49.3\\
\bottomrule
\end{tabular}
\caption{Matched generator comparison on ImageNet-1K ($224^2$ top-1, \%) and ADE20K (single-scale mIoU). Stages 1--3 use $\Ls=13$. At fixed local support, the MLP adds 0.3 or 1.0 mIoU.}
\label{tab:matched_generator}
\end{table}

The earlier cubic baseline in Sec.~\ref{sec:app_interp} replaces \emph{both} the MLP and the separate local table. At $560^2$, this normalized table obtains 81.2 top-1, RAGC 81.8 and the fixed-kernel host 72.4. Most of the transfer is shared by the two full-axis models. The 0.6-point gap at $560^2$ and the 1.4-mIoU gap on ADE20K compare complete parameterizations. Table~\ref{tab:matched_generator} isolates the generator at fixed local support. Table~4 of the main paper also gives 47.4 mIoU without normalization and 47.6 without local taps.

\paragraph{Grouped square convolution.}
At the RAGC-T global positions, a conventional grouped $13{\times}13$ square convolution with $k=[1,2,4,8]$ gives 83.0 top-1, 47.9 mIoU and 11 min 24 s per training epoch. RAGC-T gives 83.4, 49.3 and 6 min 34 s, respectively. Two further controls each reach 48.4 mIoU: depthwise full-axis RAGC ($k=1$ in every stage), and grouped static-only 13-tap \emph{axial} convolution. The fixed-position depthwise square Dilated Reparam Block reaches 48.8. These comparisons distinguish square support, global axial support and within-group coupling.

\paragraph{Changing the number of global blocks.}
Table~\ref{tab:replacement_ratio} changes only the first stage in its first three rows. Their ImageNet top-1 was reported unchanged. The fully global network also changes Stages 2--4. The default mixture gives the highest mIoU among these choices. One linear axial mixer can express at most $k$ separable spatial terms per input/output channel pair. A DW $3{\times}3$ block can supply a non-separable local filter. The table tests placement and count together in Stage~1, so this proposed mechanism remains a hypothesis.

\begin{table}[!htb]
\centering\footnotesize
\setlength{\tabcolsep}{15.37pt}
\begin{tabular}{@{}lrr@{}}
\toprule
Layout & Global blocks / total & mIoU\\
\midrule
Stage 1: GGG & 16/27 & 48.7\\
Stage 1: GDG (default) & 15/27 & 49.3\\
Stage 1: DDD & 13/27 & 48.2\\
All stages: G only & 27/27 & 48.1\\
\bottomrule
\end{tabular}
\caption{RAGC-T replacement ratios. G denotes RAGC and D a DW $3{\times}3$ block. The default and all-G rows also appear in the original layout ablations.}
\label{tab:replacement_ratio}
\end{table}

\subsection{Lower Resolutions and Rectangular Inputs}
\label{sec:extended_resolutions}
All models use the $224^2$ ImageNet-1K checkpoint, a single view, PIL bicubic resizing and ImageNet normalization. For a square target $S\le224$, resize the shorter side to $\lfloor S/0.875\rfloor$ with aspect ratio preserved, then center-crop $S{\times}S$. For larger squares, resize directly to $S{\times}S$. For a rectangle $(H,W)$, define $p_d=0.875$ for $d\le224$ and $p_d=1$ otherwise. Resize to $(\lfloor H/p_H\rfloor,\lfloor W/p_W\rfloor)$, then center-crop to $(H,W)$ if either side is at most 224. The two rectangles in Table~\ref{tab:small_rect} thus use direct resizing. Larger squares and rectangular resizes can change the source aspect ratio.

\begin{table}[!htb]
\centering{\small
\setlength{\tabcolsep}{8.55pt}
\begin{tabular}{@{}lrrrrr@{}}
\toprule
Input & Host & DW13 & Cubic & Cubic+L & RAGC\\
\midrule
$128^2$ & 76.3 & 76.3 & 74.2 & 75.33 & 76.2\\
$160^2$ & 80.7 & 80.6 & 80.0 & 80.20 & 80.5\\
$192^2$ & 82.3 & 82.2 & 82.0 & 82.16 & 82.3\\
$224^2$ & 83.2 & 83.2 & 83.1 & 83.15 & 83.4\\
$256^2$ & 83.6 & 83.6 & 83.4 & 83.51 & 83.7\\
$320^2$ & 83.6 & 83.6 & 83.8 & 83.81 & 84.0\\
$384^2$ & 83.0 & 82.7 & 83.5 & 83.57 & 83.8\\
$448^2$ & 81.5 & 80.0 & 82.9 & 83.13 & 83.4\\
$512^2$ & 77.3 & 76.0 & 82.2 & 82.46 & 82.7\\
$560^2$ & 72.4 & 71.3 & 81.2 & 81.53 & 81.8\\
\midrule
$384{\times}560$ & 80.9 & 79.7 & 82.6 & 82.69 & 82.9\\
$560{\times}384$ & 80.7 & 79.1 & 82.2 & 82.37 & 82.7\\
\bottomrule
\end{tabular}}
\caption{Zero-shot ImageNet-1K top-1 (\%) from $224^2$ training. Host is UniRepLKNet-T. DW13 uses the RAGC layout with dilated reparameterization. Cubic learns only a resampled global table. Cubic+L and RAGC both retain fixed-pixel local taps of lengths $(13,13,13,5)$. The Cubic+L column gives the logged accuracy on 50,000 validation images.}
\label{tab:small_rect}
\end{table}

At $560^2$, the fixed-kernel host obtains 72.4 top-1. The normalized cubic table reaches 81.2 on its own and 81.53 with local taps. RAGC with the same local support reaches 81.8. The matched cubic model also reaches 82.69 and 82.37 at $384{\times}560$ and $560{\times}384$, respectively, compared with 82.9 and 82.7 for RAGC. On smaller squares the comparison is mixed. At $160^2$, for example, the host reaches 80.7, RAGC 80.5 and Cubic+L 80.20. These are single-checkpoint evaluations without target-resolution fine-tuning.

\subsection{Exact Zero-Padded FFT Comparison}
\label{sec:fft_backend}
Table~\ref{tab:fft_comparison} compares cuFFT with dense C3 on an A800
in Eager mode ($C=256$, $H=W=N$). Both compute the same grouped axial
convolution with zero padding, residuals and layout changes on both axes.
The FFT path embeds the Toeplitz products in longer circular products and
retains the linear-convolution outputs. This preserves the zero-padded
boundary condition. FlashFFTConv \citep{appendix_fu2024flashfftconv} studies FFT
acceleration for long sequences. Our measured FFT backend is cuFFT.

\begin{table}[!htb]
\centering{\small
\setlength{\tabcolsep}{7.04pt}
\begin{tabular}{@{}lrrrrrrrr@{}}
\toprule
& & & \multicolumn{6}{c}{Feature-map side $N$}\\
\cmidrule(l){4-9}
& $k$ & $B$ & 56 & 112 & 160 & 224 & 448 & 896\\
\midrule
FP32 & 1 & 1 & 0.16 & 0.12 & --- & 0.41 & 0.77 & 1.18\\
FP32 & 1 & 8 & 0.27 & 0.26 & --- & 0.45 & 0.77 & 1.29\\
FP32 & 8 & 1 & $^{\dagger}$ & 0.75 & 1.67 & 2.46 & --- & ---\\
FP32 & 8 & 8 & 0.71 & 1.09 & 1.17 & 2.14 & --- & ---\\
\midrule
FP16 & 1 & 1 & 0.09 & 0.04 & --- & 0.08 & 0.12 & 0.11\\
FP16 & 1 & 8 & 0.11 & 0.12 & --- & 0.14 & 0.21 & 0.21\\
FP16 & 8 & 1 & 0.14 & 0.15 & 0.25 & 0.34 & --- & ---\\
FP16 & 8 & 8 & 0.19 & 0.23 & 0.21 & 0.32 & --- & ---\\
\bottomrule
\end{tabular}}
\caption{A800 Eager throughput of exact cuFFT relative to dense C3, $C=256$. Values above 1 favour cuFFT. Each cell uses the faster stable cuFFT implementation tested at that point. Dashes mark untested sizes. $^{\dagger}$The C3 timing exceeded the stability threshold at this point.}
\label{tab:fft_comparison}
\end{table}

In FP32 the first sampled cuFFT win is at $N=896$ for $k=1$ and either batch size. For $k=8$ it moves to $N=160$ at $B=1$ and $N=112$ at $B=8$. All valid FP16 samples favour C3 through the largest tested sides of 896 ($k=1$) and 224 ($k=8$). At $k=8$, $B=8$, $N=224$, cuFFT delivers 2.14 times C3 throughput in FP32 and 0.32 times C3 throughput in FP16. Dense multiplication is quadratic in the length of one axial line. At fixed grouping the FFT product takes $O(N\log N)$ work per line. The measured crossover depends on precision and backend.

\subsection{Classifier Latency, Cache Costs and Downstream Forwards}
\label{sec:model_deployment}
Table~\ref{tab:a800_models} compares three implementations on full
Tiny-shaped classifiers with the same deploy-time layer fusions.
Native DW13 uses standard depthwise $13{\times}13$ convolution. Dense
C3 caches expanded block-Toeplitz matrices. Our Triton implementation
(\emph{Fused}) caches compact taps and builds weight tiles during the two
axial products.
Its width kernel writes an intermediate layout that the height kernel
reads directly. The height kernel restores NCHW and can add a folded
BatchNorm bias. We checked Fused against dense C3.

We evaluate each implementation in both dispatch modes. \emph{Eager}
dispatches operations individually. \emph{Graph} captures a fixed-shape
forward once and replays it in a single CUDA Graph launch per request.
Each timed Graph call first copies the input to a static device buffer.
Capture and warm-up are outside the timed region. Three separately
scheduled single-GPU replicas each use three repeats of 20 warm-up and
30 timed Graph forwards. We pool the Graph latencies, apply IQR filtering
and report the median.

\begin{table}[!htb]
\centering{\small
\setlength{\tabcolsep}{12.84pt}
\begin{tabular}{@{}rlrrrr@{}}
\toprule
Side & Mode & $B$ & DW13 & C3 & Fused\\
\midrule
224 & Eager & 1 & 65 & 59 & 51\\
224 & Eager & 32 & 1360 & 1843 & 1602\\
224 & Graph & 1 & 285 & 286 & 313\\
224 & Graph & 32 & 1434 & 2170 & 2236\\
\midrule
512 & Eager & 1 & 67 & 65 & 54\\
512 & Eager & 32 & 308 & 456 & 510\\
512 & Graph & 1 & 159 & 193 & 215\\
512 & Graph & 32 & 312 & 465 & 522\\
\bottomrule
\end{tabular}}
\caption{A800 FP16 classifier throughput in images/s, rounded to integers. Each row compares the three implementations at the same input size, batch size and dispatch mode. Graph timing includes the device-to-device input copy.}
\label{tab:a800_models}
\end{table}

At $512^2$ and $B=1$, native DW13 leads in Eager (67 images/s, versus
65 for C3 and 54 for Fused). Under Graph, DW13, C3 and Fused reach
159, 193 and 215 images/s, respectively. DW13 and Fused take 6.306 and
4.646 ms per request. At $B=32$, Fused leads in both modes, with
510 images/s in Eager and 522 in Graph.

\paragraph{Setup and residency.}
At $512^2$, $B=1$, FP16, the cached weights occupy 75 MiB for C3 and
4.45 MiB for Fused. Per block, C3 stores $Ck(H^2+W^2)$ weights and Fused
stores $Ck(2H+2W-2)$ taps. These counts exclude shared geometry and
activation buffers. Peak allocated memory during Graph setup and replay is 208 and 136.8 MiB, respectively. A warm Fused rebuild takes 13 ms, and graph setup takes 141 ms. Steady-state times exclude preprocessing, host-to-device transfer, model
loading, first execution, kernel compilation, cache construction and graph capture.

The extra warm cache-construction and graph-setup cost over DW13 amortizes in about 45 requests. The estimate divides the extra setup time by the saving per forward and assumes repeated requests at one resident shape with fixed weights. A new shape requires its own cache and graph. Table~\ref{tab:cachemem} gives separate shape-based FP32 storage estimates.

In a separate A800 test, inputs alternated between $224^2$ and $512^2$ at $B=1$ in FP16. With space for one graph, neither shape survived until its next request. Fused had a 0\% warm hit rate and a median request wall time of 145.75 ms. Keeping both graphs resident gave a 100\% warm hit rate and reduced Fused wall time to 8.83 ms. Under that policy native DW13 took 7.43 ms and C3 took 8.36 ms. Peak resident weight-cache payloads were 6.34 MiB for Fused and 89.36 MiB for C3, exclusive of graph pools. These wall times include request handling and are separate from the fixed-shape device-event timings.

\paragraph{Fixed-shape downstream forwards.}
Table~\ref{tab:down_deploy} compares each downstream model with two DW13 baselines. One uses the RAGC block positions, and the other uses the published UniRepLKNet positions. Within each same-GPU replica we take the faster of native and iGEMM DW13 before computing the speedup. Native DW13 supplied the baseline in every pair. The table gives the median of three paired ratios.

\begin{table}[!htb]
\centering{\small
\setlength{\tabcolsep}{9.2pt}
\begin{tabular}{@{}llrrrr@{}}
\toprule
& & \multicolumn{2}{c}{Matched layout} & \multicolumn{2}{c}{Host layout}\\
\cmidrule(lr){3-4}\cmidrule(l){5-6}
Network & Mode & C3 & Fused & C3 & Fused\\
\midrule
UPerNet & Eager & 0.953 & 0.846 & 0.937 & 0.841\\
UPerNet & Graph & 1.072 & 1.091 & 1.075 & 1.094\\
\midrule
Cascade & Eager & 1.131 & 1.073 & 0.985 & 0.934\\
Cascade & Graph & 1.147 & 1.127 & 1.109 & 1.092\\
\bottomrule
\end{tabular}}
\caption{Relative throughput of A800 downstream tensor forwards at $B=1$ with AMP FP16. Each column pair uses the indicated DW13 baseline. Values above 1 favour RAGC. UPerNet uses $512{\times}512$ inputs and Cascade uses $800{\times}1344$.}
\label{tab:down_deploy}
\end{table}

With Graph replay, median latencies for matched DW13, dense C3 and Fused are 11.237/10.486/10.305 ms for UPerNet and 37.623/32.814/33.363 ms for Cascade. Fused has the higher throughput on UPerNet and dense C3 on Cascade. Eager UPerNet favours DW13. These measurements use random weights and synthetic inputs. The detector uses fixed proposals and RoI routing and excludes proposal/final NMS and mask pasting. The reported times cover the forward pass at the stated shape and exclude setup.

\subsection{Blackwell and Hopper}
\label{sec:extra_platforms}
Tables~\ref{tab:additional_models} and~\ref{tab:h200_models} report a common classifier grid on RTX~5090 (Blackwell, 32\,GB) and H200 (Hopper). Each Tiny-shaped timing model uses random weights and the same deploy-time layer fusions. The RAGC timing models use 13 local taps in every stage. The deployed RAGC classifier uses five local taps in Stage~4. C2 gathers a matrix from cached taps, C3 reads a cached dense matrix, and Fused constructs matrix tiles inside the two Triton kernels.

Native DW13 leads on both devices at $B=1$ in FP16 Eager. With fixed-shape Graph replay, RTX~5090 gives 450 images/s for Fused and 413 for DW13. On H200 the corresponding throughputs are 381 and 314. At $B=32$ in FP16 Graph, they reach 841 and 627 on RTX~5090 and 1,141 and 694 on H200. These are comparisons of CUDA-event medians at matching settings across runs. Each run uses 30 warm-up iterations and five timed repeats of 50 iterations. Graph replay includes a device-to-device input refresh.

At this feature-map size, FP16 Graph takes 0.043 ms for Fused and 0.076 ms for C3 (Table~\ref{tab:5090_op}). The additional FP32 Eager comparison favours iGEMM at 0.094 ms, followed by Fused at 0.101 ms. The classifier and operator tables time different scopes.

\noindent
\begin{minipage}[t]{\columnwidth}
\begin{minipage}{\columnwidth}
\centering{\small
\setlength{\tabcolsep}{5.1pt}
\begin{tabular}{@{}llrrrrrr@{}}
\toprule
Precision & Mode & $B$ & DW13 & iGEMM & C2 & C3 & Fused\\
\midrule
FP32 & Eager & 1 & 135 & 57 & 90 & 117 & 102\\
 &  & 8 & 332 & 241 & 349 & 357 & 363\\
 &  & 16 & 329 & 291 & 349 & 353 & 358\\
 &  & 32 & 317 & 316 & 337 & 339 & 343\\
\addlinespace[2pt]
 & Graph & 1 & 190 & 59 & 178 & 193 & 200\\
 &  & 8 & 340 & 241 & 365 & 369 & 376\\
 &  & 16 & 331 & 289 & 354 & 356 & 361\\
 &  & 32 & 319 & 314 & 339 & 340 & 344\\
\midrule
FP16 & Eager & 1 & 128 & 13 & 87 & 112 & 101\\
 &  & 8 & 624 & 96 & 682 & 768 & 805\\
 &  & 16 & 635 & 174 & 783 & 803 & 859\\
 &  & 32 & 621 & 290 & 767 & 778 & 819\\
\addlinespace[2pt]
 & Graph & 1 & 413 & 13 & 358 & 420 & 450\\
 &  & 8 & 657 & 96 & 802 & 837 & 886\\
 &  & 16 & 655 & 175 & 822 & 841 & 887\\
 &  & 32 & 627 & 291 & 785 & 792 & 841\\
\bottomrule
\end{tabular}}
\captionof{table}{RTX~5090 full classifier throughput (images/s) at $512^2$. DW13 is native depthwise convolution. TF32 is disabled in FP32. All entries passed the timing stability check. Fused was timed separately under the same protocol. Graph iGEMM uses the stream-corrected retest.}
\label{tab:additional_models}
\end{minipage}
\par\bigskip\noindent
\begin{minipage}{\columnwidth}
\centering{\small
\setlength{\tabcolsep}{11.09pt}
\begin{tabular}{@{}llrrrr@{}}
\toprule
Precision & Mode & $B$ & DW13 & C3 & Fused\\
\midrule
FP32 & Eager & 1 & 172 & 152 & 147\\
 &  & 8 & 333 & 369 & 384\\
 &  & 16 & 355 & 398 & 413\\
 &  & 32 & 377 & 425 & 446\\
\addlinespace[2pt]
 & Graph & 1 & 196 & 204 & 213\\
 &  & 8 & 343 & 384 & 400\\
 &  & 16 & 362 & 407 & 423\\
 &  & 32 & 381 & 429 & 451\\
\midrule
FP16 & Eager & 1 & 175 & 149 & 146\\
 &  & 8 & 589 & 820 & 880\\
 &  & 16 & 648 & 946 & 1015\\
 &  & 32 & 683 & 1027 & 1110\\
\addlinespace[2pt]
 & Graph & 1 & 314 & 358 & 381\\
 &  & 8 & 621 & 885 & 964\\
 &  & 16 & 667 & 989 & 1073\\
 &  & 32 & 694 & 1054 & 1141\\
\bottomrule
\end{tabular}}
\captionof{table}{H200 full classifier throughput (images/s) at $512^2$, using the same model geometry, precision and timing protocol as Table~\ref{tab:additional_models}. The native DW13 and C3 runs are compared with separate Fused runs. All entries passed the timing stability check.}
\label{tab:h200_models}
\end{minipage}
\par\bigskip\noindent
\begin{minipage}{\columnwidth}
\centering{\small
\setlength{\tabcolsep}{6.78pt}
\begin{tabular}{@{}llrrrrr@{}}
\toprule
Mode & Prec. & DW13 & iGEMM & C2 & C3 & Fused\\
\midrule
Graph & FP32 & 0.386 & 0.102 & 0.159 & 0.151 & 0.090\\
Graph & FP16 & 0.388 & 0.357 & 0.087 & 0.076 & 0.043\\
Eager & FP32 & 0.383 & 0.094 & 0.209 & 0.140 & 0.101\\
Eager & FP16 & 0.389 & 0.369 & 0.145 & 0.079 & 0.061\\
\bottomrule
\end{tabular}}
\captionof{table}{RTX~5090 operator latency (median ms/batch) at $B=128$, $C=256$, $k=4$, $H=W=14$. Lower is faster. The iGEMM Graph entries come from the stream-corrected retest under the same operator settings.}
\label{tab:5090_op}
\end{minipage}
\end{minipage}\par

\end{document}